\documentclass[10pt]{article} 
\usepackage[preprint]{tmlr}

\usepackage{amsmath,amsfonts,bm}

\def\eqref#1{equation~\ref{#1}}

\def\1{\bm{1}}

\DeclareMathAlphabet{\mathsfit}{\encodingdefault}{\sfdefault}{m}{sl}
\SetMathAlphabet{\mathsfit}{bold}{\encodingdefault}{\sfdefault}{bx}{n}

\usepackage{hyperref}
\hypersetup{
    colorlinks=true,
    linkcolor=blue,
    urlcolor=blue,
    citecolor=black,
}
\usepackage[all]{hypcap}
\usepackage{url}
\usepackage[table, dvipsnames]{xcolor}
\usepackage{booktabs}
\usepackage{graphicx}
\usepackage{arydshln}
\usepackage{multirow}
\usepackage{tabularray}
\usepackage{siunitx}
\usepackage[hang,flushmargin]{footmisc}
\usepackage[nameinlink]{cleveref}
\usepackage{pifont}

\title{Robustness and Out-of-Distribution Generalization in\\ Object Detection and Instance Segmentation Models}

\author{\name Johannes Theodoridis \email Jo.Theodoridis@googlemail.com \\
      \addr University of Tübingen\\
      Hochschule der Medien Stuttgart\\
      Institute for Applied Artificial Intelligence
      \AND
      \name Johannes Maucher \email maucher@hdm-stuttgart.de \\
      \addr Hochschule der Medien Stuttgart\\
      Institute for Applied Artificial Intelligence
      \AND
      \name Andreas Schilling \email schilling@uni-tuebingen.de\\
      \addr University of Tübingen
      }

\def\month{12}  
\def\year{2026} 
\def\openreview{\url{https://openreview.net/forum?id=M2Kw5EHTsC}} 

\begin{document}

\maketitle

\vspace{2.2cm}

\begin{abstract}
In this work, we contribute a comprehensive and standardized comparison of \mbox{deep learning} methods for object detection and instance segmentation with a focus on model robustness and out-of-distribution (ood) generalization. More specifically, we are interested in the effect of model architecture and detection framework. Although it has become more common to report such metrics for classification models, data is largely lacking for downstream tasks. Another challenge is that the standard hyperparameters for training and evaluation have evolved in parallel with model development over the years. Instead of simply testing pre-trained models, we therefore revisit the literature and retrain many influential computer vision systems on the MS-COCO dataset using an updated and standardized setup. On average, our models improve the bounding box and mask performance of their respective counterparts in the literature by $+1.85$ and $+2.15$ $mAP$. In comparison, the average incremental improvement between consecutive methods in the literature is only $+0.45$ and $+0.65$ $mAP$, highlighting the importance of baseline tuning. In addition, we evaluate all models on the alternative label sets Sama-COCO and COCO-ReM, compute Boundary IoU scores where applicable and report robustness and ood-performance for NAO, COCO-O, COCO-C and Object-Centric Stylized COCO. For many detection methods, this is the first time that performance on these benchmarks is reported. Notably, we find that a well-designed model architecture can potentially offer similar or even greater gains in robustness and ood-performance than specialized data augmentation or simple model scaling. Finally, we contribute a unique longitudinal perspective by reporting all metrics for the entire training process alongside a corresponding TIDE error analysis.\\

Code, models and \texttt{wandb} runs are available here:\\ \\
\texttt{https://github.com/JohannesTheo/robust-detection-baselines}
\end{abstract}

\vspace{0.75cm}

\section{Introduction}\label{sec:introduction}

In computer vision, end-to-end deep learning \citep{schmidhuber_deep_2015, lecun_deep_2015} has become the dominant solution method over the past decade. At the same time, researchers have pointed out a variety of weaknesses when learning \textit{distributed representations}. For example, deep neural networks are vulnerable to adversarial examples and attacks \citep{szegedy_intriguing_2014,goodfellow_explaining_2015, wei_physical_2024}, lack robustness against image corruptions \citep{hendrycks_benchmarking_2019}, and have been shown to be prone to biases in the dataset or architecture \citep{torralba_unbiased_2011, liu_decades_2025, geirhos_imagenet-trained_2019}. Another weakness is the performance gap in unseen domains, also known as out-of-distribution (ood) or domain generalization (DG) \citep{hendrycks_many_2021, wang_generalizing_2023, zhou_domain_2023}. A fundamental research question in deep learning is the trade-off between learning from data and modeling the architecture. Since specialized solutions and additional training data have been extensively explored for the above problems, we focus on model design and ask: how much can architectures contribute to robustness and ood generalization?

\begin{figure}[h!]
\centering
\includegraphics[width=\linewidth]{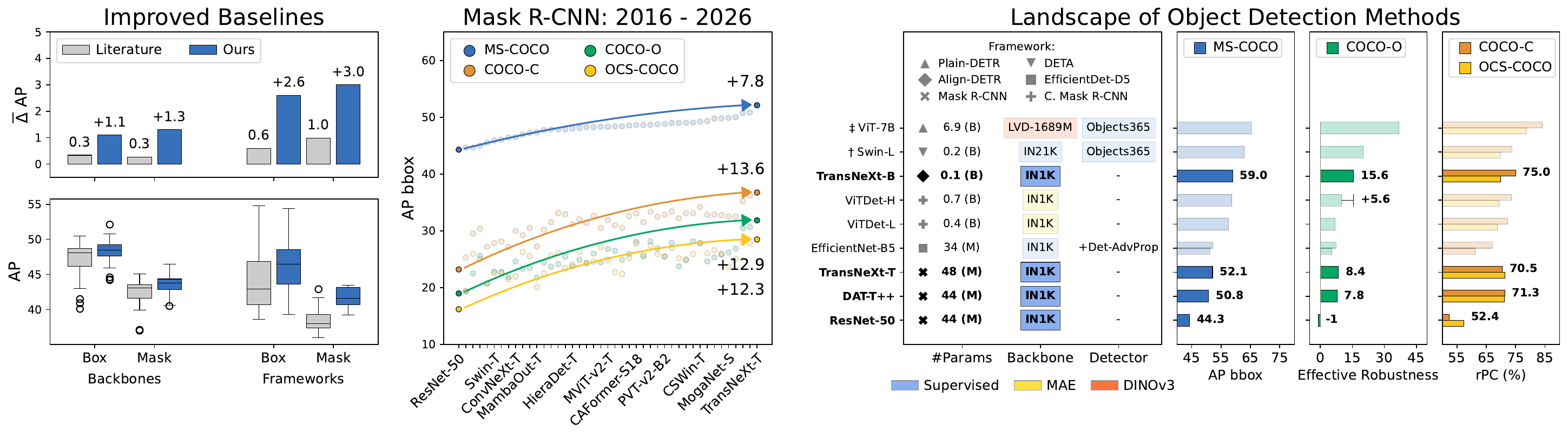}
\caption{
\small\textbf{Left:} We highlight the importance of baseline tuning by comparing the mean improvement of our models against the mean delta between consecutive methods in the literature. In the case of Mask R-CNN, and compared to MS-COCO, backbone architectures have improved nearly twice as much over the past decade in terms of ood generalization and robustness. \textbf{Right:} The best performing strategies in object detection combine model scaling with additional pre-training. This results in significantly better in-distribution performance and ood generalization. The choice of architecture and framework on the other hand, continues to play a key role for model robustness. Our findings indicate, that strong backbones might be an alternative or complementary solution to advanced data augmentation strategies such as Det-AdvProp \citep{chen_robust_2021}. In combination with a favorable detection framework, they surpass the previously best-known method for ood generalization without additional training data by $+5.6$ ER $(+56\%)$. Detailed results can be found in \Cref{subsec:appendix_introduction}.
}
\label{fig:figure_one}
\end{figure}

Vision Foundation Models (VFMs) \citep{wang_internimage_2023, fang_eva-02_2024, tschannen_siglip_2025, bolya_perception_2025, simeoni_dinov3_2025, ravi_sam_2025} clearly favor the learning-based approach, and their architectures are primarily designed for scalability, with task-specific modeling kept to a minimum. In combination with knowledge distillation \citep{hinton_distilling_2015, mirzadeh_improved_2020, zhu_efficient_2026}, they are of great practical relevance but impractical for basic research with limited resources. A second drawback is that pre-training with \textit{web-scale} data complicates the evaluation, but more importantly, the definition of ood and domain generalization. In this work, we define out-of-distribution relative to the clean MS-COCO dataset used for finetuning and limit weight initialization to pre-training on ImageNet. At the modeling end of the spectrum, vision architectures and their effect on robustness and generalization have been extensively studied for the supervised classification task \citep{geirhos_imagenet-trained_2019,zhou_understanding_2022,wang_can_2023,goldblum_battle_2023,vishniakov_convnet_2024,tian_role_2025}. For downstream tasks, less extensive research has been conducted and upon closer inspection, we find that many classic and modern object detection and instance segmentation methods are either missing in the literature or are tested against outdated baselines. In response, we revisit the literature, search for improved training hyperparameters and conduct a comprehensive and standardized comparison by retraining deep learning methods on these tasks. The new and improved baselines as shown in \autoref{fig:figure_one} can be used as a starting point for future research and as a context reference for alternative solutions in the areas of robustness and generalization. In summary, we make the following contributions:

\begin{itemize}
    \item \textbf{Improved Baselines:} We retrain 275+ models on the MS-COCO dataset with an improved training setup, covering 44 backbone architectures and 33 detection and instance segmentation frameworks.
    \item \textbf{Missing Data:} All models are evaluated for robustness and ood generalization, covering natural adversarial objects, image corruptions, texture bias, and ood objects from unseen domains. In addition, we evaluate Boundary IoU and performance on two alternative sets of ground-truth labels.
    \item \textbf{Longitudinal Perspective:} All metrics are evaluated throughout the training process. This perspective is not common in publications, but we consider it insightful for both research and teaching.
    \item \textbf{Error Analysis:} We run a TIDE error analysis to enable a data-driven path for future research. It reveals the error types of existing models and the general challenges of robustness and generalization.
\end{itemize}


\section{Method}\label{sec:method}

To advance architecture research with respect to robustness and ood generalization, our main goal is to explore as many different methods as possible. In a world of limited resources, this requires a systematic search space and involves trade-offs, which we explain in the following. In an ideal world, for instance, a complete hyperparameter search should be conducted for every model separately. In practice, this will drastically reduce the number of possible comparisons, posing a nontrivial dilemma for our approach. Ultimately, only the decentralized research community can fully solve this problem by improving experimental standards. In our case, we choose to limit the hyperparameter search to known settings from the literature and a reference model. Although this is not ideal, we are willing to accept this compromise in favor of comparing more architectures, under one condition. Every model trained using our standardized settings must at least match\footnote{For Co-DETR, DAB-DETR, and Conditional DETR we make small exceptions which are explained in \Cref{subsec:appendix_literature_comparison}.} or exceed the previously reported performance. For similar reasons, we accept MS-COCO \citep{lin_microsoft_2014} as training dataset and select four compatible benchmarks to test model robustness and ood generalization.

A second challenge is the combinatorial explosion of possible architecture and framework variations. Since most detection methods are modular by design, we start our exploration with a high-level decomposition of vision backbones and detection frameworks. As a shared reference model, we select Mask R-CNN \citep{he_mask_2017} with a ResNet-50 backbone \citep{he_deep_2016}. In both cases, we keep the other main component fixed and ablate the effects of improved backbone architectures and modern framework design. Moving forward, we select the best performing backbone candidates and investigate their scaling behavior with respect to robustness and ood generalization. Finally, we verify whether the results obtained hold true across different frameworks. In addition, we conduct ablations on micro architecture, performance variance and alternative ground truth labels. We conclude our study with a unique longitudinal perspective on robustness and ood generalization and a comprehensive error analysis.

\subsection{Implementation}

All models are trained and evaluated with an improved runtime implementation based on \texttt{MMDetection} \citep{chen_mmdetection_2019}. For training, our custom runner enforces deterministic operations, fixes the random seeds of data shuffling, data augmentation, and model initialization separately and can log the loss on validation data to detect overfitting. Conversely, we also evaluate model performance on training data. On a single compute node, our fast and fully parallel test loop achieves up to a $50\times$ speedup compared to a naive sequential implementation. While this is generally useful, it primarily enables us to evaluate extensive robustness benchmarks during the training process and to perform an additional error analysis without overly straining our computing resources. For model implementations, we harness the full range of open source frameworks including \texttt{TorchVision} \citep{maintainers_torchvision_2016}, \texttt{Detectron 2} \citep{wu_detectron2_2019}, \texttt{PyTorch Image Models} \citep{wightman_pytorch_2019}, \texttt{MMDetection} and \texttt{MMPreTrain} \citep{contributors_openmmlabs_2023}. Note that many state-of-the-art methods, in particular backbone models, are not included in these frameworks by default and must also be ported to be compatible with \texttt{MMDetection}. Due to accumulated technical debt, simple configuration updates are often not enough and additional work is required including bug fixes, partial re-implementations and new model wrappers. All experiments are conducted on NVIDIA A100 and 4000 Ada GPUs. 

For measuring model complexities and latency times, we extend the \texttt{MMDetection} tooling to support new methods and architectures. We test on $1024 \times 1024$ images and use A100 GPUs for all models. For MAC and activation counting, we deactivate fused operations whenever possible. For latency measurements, we activate fused operations and measure the average timing of 250 iterations after 250 warm-up iterations at full precision and with a batch size of one, for both inference and training. Please note that latency values depend on many factors and not only on the implemented method and architecture. For HTC and Cascade Mask R-CNN we temporarily update their \texttt{MMDetection} implementation (when measuring MACs and Acts), and limit the mask heads to a maximum of 100 detections (instead of 1000). This makes them comparable to Mask R-CNN which has this limit enabled by default in \texttt{MMDetection}.

\subsection{Hyperparameter Search}\label{subsec:hyperparamater} 

Over the years, the object detection community has proposed several updates to the optimization process and data augmentation strategy, also known as the training recipe. To conserve resources for our main study, we limit our search space to these settings and choose the best performing combination as our new default training recipe. In general, but in particular since we use a simple Mask R-CNN baseline for the search, this approach is not ideal, and we discuss important limitations of this compromise in \Cref{sec:limitations}. However, despite the obvious shortcomings, our new settings improve the bounding box and mask performance of existing models by, respectively, $+1.85$ and $+2.15$ $mAP$ on average. In comparison, the average incremental improvements reported in the literature are only $+0.3$ and $+0.3$ $mAP$ for Mask R-CNN models with different vision backbones and $+0.6$ and $+1.0$ $mAP$ for detection frameworks using a ResNet-50 baseline. If available, we adopt model-specific configurations as proposed in the literature and assume that these values have been optimized. For small ViT models (ViTDet, HieraDet, TrVDet), we tune layer-wise learning rate decay (LLRD) since no reference configurations have been published but larger models depend on this setting. Similarly, we investigate drop-path (stochastic depth) rates for small ViT models as well as Robust-ResNet and CAFormer, all within a reasonable resource budget. Details and results of the hyperparameter search can be found in \Cref{subsec:appendix_hyperparamater}.

\subsection{Dataset Selection}

\begin{figure}[h!]
\centering
\includegraphics[width=0.49\linewidth]{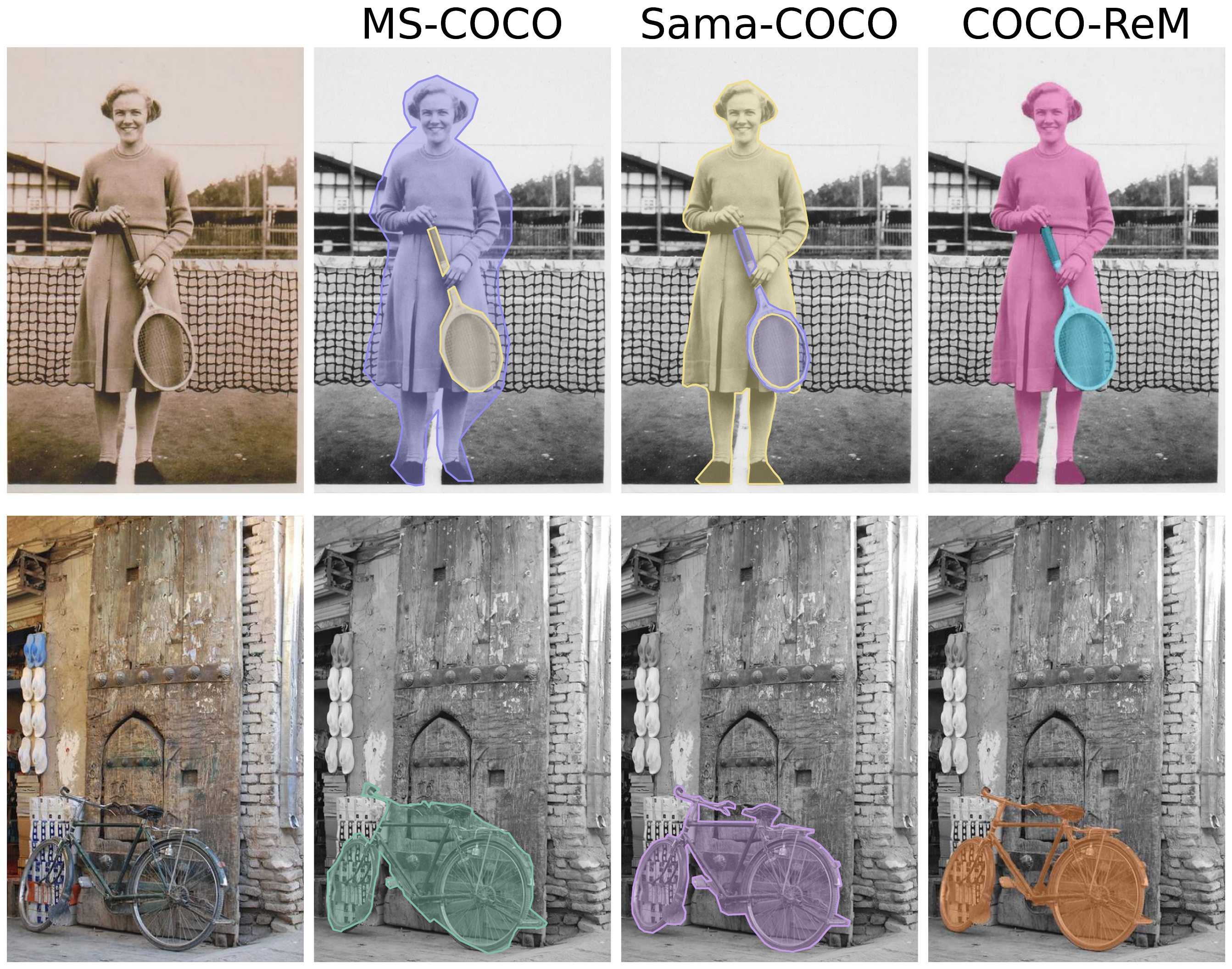}
\includegraphics[width=0.49\linewidth]{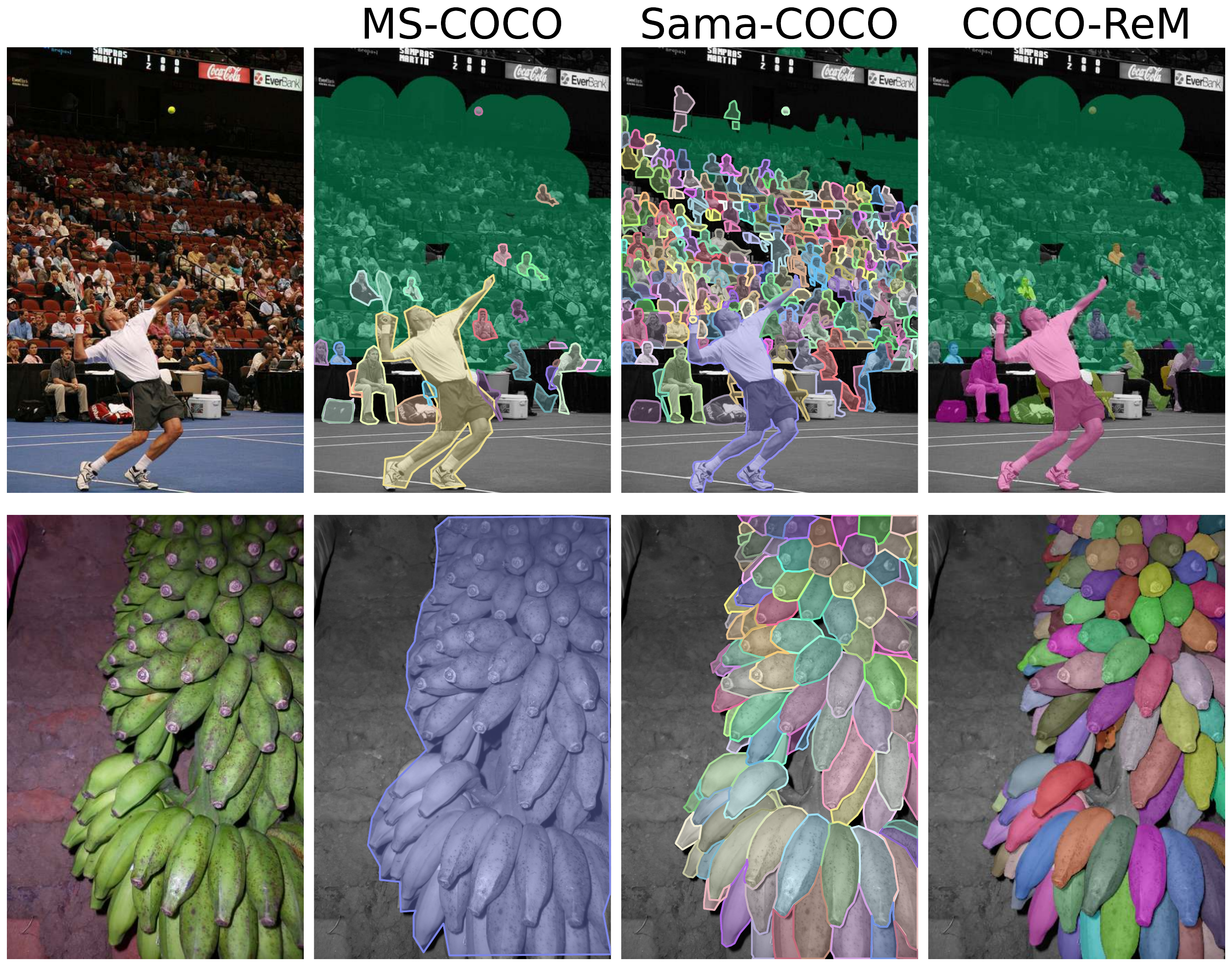}
\caption{\small\textbf{Comparison of ground-truth labels for instance segmentation.} We display the original image in color and overlay the annotations of MS-COCO, Sama-COCO and COCO-ReM on a grayscale version for better visibility. In Sama-COCO, many unused \textit{crowd labels}, displayed in dark green, are annotated as individual instances.}
\label{fig:label_comparison}
\end{figure}

By default, all models are trained on the \textbf{MS-COCO} dataset \citep{lin_microsoft_2014} and are evaluated on the \texttt{val2017} split. In addition, we consider the alternative and improved ground-truth label sets \textbf{Sama-COCO} \citep{zimmermann_benchmarking_2023} and \textbf{COCO-ReM} (Refined Masks) \citep{singh_benchmarking_2025} as displayed in \autoref{fig:label_comparison}.

\begin{figure}[h!]
\centering
\includegraphics[]{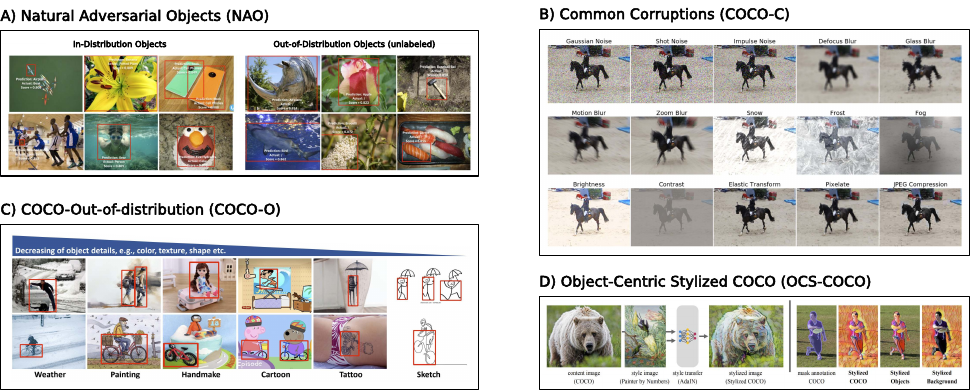}
\caption{\small \textbf{Benchmarks for robustness and out-of-distribution generalization:} In addition to MS-COCO, we evaluate the performance of all models on the displayed datasets. Images are taken from the respective publications.}
\label{fig:dataset}
\end{figure}

\begin{figure}[h!]
\centering
\includegraphics[width=0.9\linewidth]{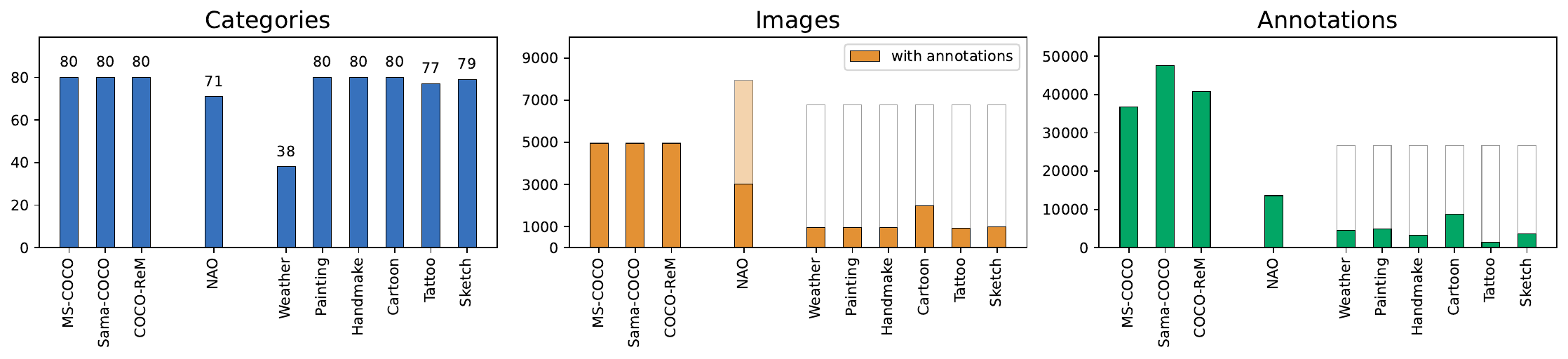}
\caption{\small \textbf{Comparison of benchmark statistics:} We display the number of categories, images and annotations. The shaded part of NAO represents images without annotations (ood categories). NAO and some sub-datasets in COCO-O do not cover all MS-COCO categories. OCS-COCO and COCO-C use the same annotations as MS-COCO.}
\label{fig:dataset_stats}
\end{figure}

From the robustness and ood generalization literature, we select four benchmark datasets that are compatible to MS-COCO in the sense of domain generalization, meaning that they cover the same categories but pose different challenges in the visual domain. \autoref{fig:dataset} displays the additional benchmark datasets and \autoref{fig:dataset_stats} provides a statistical comparison of categories, images and annotations.

The first additional test set is \textbf{Natural Adversarial Objects (NAO and NAO w/o)} \citep{lau_natural_2021}. Following \cite{hendrycks_natural_2021}, NAO sources real-world examples from OpenImages \citep{kuznetsova_open_2020} that are either misclassified with high confidence by a pre-trained model or include objects that are not part of the MS-COCO classes. In the latter case, images contain no annotations. NAO includes all images while NAO w/o refers to the subset of images with known categories and does not include any images with unlabeled ood objects.

The second benchmark is \textbf{COCO-Out-of-distribution (COCO-O)} \citep{mao_coco-o_2023}. It contains six sub-datasets \textit{weather, painting, handmake, cartoon, tattoo} and \textit{sketch}. The ordering here is intentional and represents a natural distribution shift of decreasing object details, i.e. of increasingly abstract objects.

The third dataset covers robustness against \textbf{common corruptions (COCO-C)} \citep{michaelis_benchmarking_2019}. Inspired by \cite{hendrycks_benchmarking_2019}, 15 image corruptions are applied at five severity levels to the \texttt{val2017} split. In total, this requires 75 separate evaluation runs. Since the annotations remain unchanged, we can evaluate MS-COCO, Sama-COCO and COCO-ReM in parallel for this benchmark.

The fourth benchmark, \textbf{Object-Centric Stylized COCO (OCS-COCO)} \citep{theodoridis_trapped_2022}, is focused on texture bias. It extends the seminal works of Stylized-ImageNet \citep{geirhos_imagenet-trained_2019} and Stylized COCO \citep{michaelis_benchmarking_2019} by controlling the strength of the style transfer algorithm over 11 steps. In addition, the area of effect is limited with an object-centric masking procedure resulting in three subsets, Stylized-COCO, \mbox{-Objects}, and \mbox{-Background}. In total, this benchmark requires 33 separate evaluation runs.

\subsection{Performance Metrics}\label{subsec:metrics}

By default, we report the \textbf{mean Average Precision} ($mAP$) as introduced by \cite{lin_microsoft_2014} and use the abbreviation $AP$ interchangeably to reduce visual clutter in large tables. For models that predict instance masks, we can also specify the \textbf{Boundary IoU} \citep{cheng_boundary_2021} metric for MS-COCO, COCO-C and OCS-COCO. The annotations of NAO and COCO-O, on the other hand, are limited to bounding boxes only.

For benchmarks with sub-datasets, we follow the respective literature and report the proposed averages and relative metrics. For COCO-O, we compute the average $mAP$ over the six sub-datasets ($AP_{ood}$) and relate the result to MS-COCO by calculating the \textbf{Effective Robustness} ($ER$). More specifically, $ER = AP_{ood} - 0.45 \times AP_{id}$, which measures the distance to the expected performance gain. The defining slope in the $ER$ calculation was estimated by the authors with a linear regression on the results of 11 classical detectors. The summary for COCO-C is computed by the \textbf{mean performance under corruption} ($mPC$), where $mPC$ is calculated as $\overline{P_{c,s}}$, the mean over corruption types $c$ and severity levels $s$ and with $P$ set to $AP$ by default. The \textbf{relative performance under corruption} ($rPC$) can be obtained by calculating $rPC = mPC / P_{clean}$, with \textit{clean} representing the corresponding metric obtained without image corruption. For OCS-COCO, we adopt the definitions of $mPC$ and $rPC$, but calculate $\overline{P_{\alpha}}$ separately per dataset version, with $\alpha$ representing the strength of the style transfer in feature space.

For each evaluation, we perform an additional \textbf{error analysis} using the \textbf{TIDE} \citep{bolya_tide_2020} toolkit. It defines six error types, classification (Cls), localization (Loc), both (Cls+Loc), duplicate (Dup), background confusion (Bkgd) and missing detection (Missed), which are measured \textit{individually}, meaning that each number quantifies the expected performance gain if this specific error type were corrected by an oracle, but none of the others. As an alternative, error curves can be computed \textit{progressively}, i.e. accumulating one after another, as implemented by \texttt{pycocotools}. Although both are valid, \cite{bolya_tide_2020} found that the progressive approach ``misrepresents the weight of each error type and is strongly biased towards error types fixed last'', which motivates the use of individually calculated errors moving forward. In the literature, TIDE errors are often reported only for a specific Intersection over Union (IoU) threshold, e.g. the errors at $AP_{50}$. In this work, we calculate errors for the entire IoU range $AP_{50} \to AP_{95}$ and report the mean value, similar to the standard calculation of $mAP$.

By default, the summary of \texttt{pycocotools} prints 12 metrics, of which only a fraction is usually published or recorded in code releases. In the main part of our work, we report standard metrics as well, but in general, we think this is unnecessarily limiting. To enable secondary analysis without re-evaluating every model, we save over 200k distinct (sub-)metrics per checkpoint and log a subset of 8267 values to \texttt{wandb} for easy exploration.

\subsection{Evaluation Protocol}\label{subsec:evaluation_protocol}

In our experiments, we exclusively use the common \textbf{shortest edge} evaluation protocol where the shorter edge of an image is resized to $800$ pixels while preserving the aspect ratio. If the larger edge exceeds 1333 pixels, the image is instead scaled down so that the larger edge does not exceed this limit. In addition, we enforce a strict limit of 100 instances per image and align post-hoc methods to avoid any unfair advantage.

In \Cref{subsec:appendix_evaluation_protocol} we show two examples of how evaluation can go wrong based on OCS-COCO and COCO-O. This is not to expose the authors, but to emphasize the involved complexity, the value of reproduction, and the necessary rigor that is required, even for well established metrics and methods.

\subsection{Deep Learning Methods for Object Detection and Instance Segmentation}\label{subsec:model_background}

In this section, we discuss vision backbones and detection frameworks and provide an overview of our selection in \autoref{tab:backbone_architectures} and \autoref{tab:framework_architectures}. Within the limits of our resources, we aim to maintain a balance between historically influential and state-of-the-art methods. As a starting point for future work, we list additional models in \Cref{subsec:appendix_model_selection} including short explanations of why these were not considered. Also not included are models that require distilled VFM checkpoints such as Encoder-only Mask Transformer (EoMT) \citep{kerssies_your_2025} and modern real-time methods such as RT-DETR \citep{zhao_detrs_2024, lv_rt-detrv2_2024, wang_rt-detrv3_2025}, D-FINE \citep{peng_d-fine_2025} or RF-DETR \citep{robinson_rf-detr_2026}. Both approaches rely heavily on additional training data, which is a logical next step for further comparisons, but not the focus of this study. Please note that the latter decisions depict a clear selection bias towards methods and architectures that work well within the training and optimization settings used in this study.

\bgroup
\begin{table}[h!]
\def\arraystretch{1.25}  
\label{tab:backbone_architectures}
\caption{\small\textbf{Selection of Backbone Architectures.} $\dag$ indicates non-hierarchical architectures that require the use of Adapters or up-sampling. $\ddag$ indicates that the method was introduced with layer-wise learning rate decay by the authors. Methods with \ding{72} have not been reported in the literature on MS-COCO.}
\begin{center}
\resizebox{\columnwidth}{!}{%
\begin{tabular}{c|l|l|l|l|l}
\toprule
\multicolumn{6}{c}{\textbf{Architecture Families of Vision Backbones.}} \\
\midrule
Year & \textbf{\color[HTML]{3771bc}{\ding{108}}} \textbf{CNN} & \textbf{\color[HTML]{e39134}{\ding{108}}} \textbf{ViT} & \textbf{\color[HTML]{02a665}{\ding{108}}} \textbf{Hybrid} & \textbf{\color[HTML]{FCC61D}{\ding{108}}} \textbf{Metaformer*} & \textbf{\color[HTML]{A913BA}{\ding{108}}} \textbf{RNN or SSM} \\
\hline
\multirow{1}{*}{2016} & \textbf{ResNet} \citep{he_deep_2016}  &  &  &  &  \\
\hline
\multirow{1}{*}{2019} & \textbf{ResNet + DCNv2} \citep{zhu_deformable_2019}  &  &  &  &  \\
\hline
\multirow{2}{*}{2021} &                                                    & \textbf{PVT} \citep{wang_pyramid_2021}          & \textbf{VisFormer} \citep{chen_visformer_2021} &  &  \\
                      &                                                    & \textbf{Swin} \citep{liu_swin_2021}             &  &  &  \\
\hline
\multirow{6}{*}{2022} & \textbf{ConvNeXt} \citep{liu_convnet_2022} $\ddag$ & \textbf{PVT-v2} \citep{wang_pvtv2_2022}         & \textbf{FAN-Hybrid} \citep{zhou_understanding_2022} & \textbf{FocalNet} \citep{yang_focal_2022} & \\
                      & \textbf{HorNet} \citep{rao_hornet_2022} $\ddag$    & \textbf{Swin-v2} \citep{liu_swin_2022}          & \textbf{MPViT} \citep{lee_mpvit_2022}               & \textbf{PoolFormer} \citep{yu_metaformer_2022} &  \\
                      &                                                    & \textbf{MViT-v2} \citep{li_mvitv2_2022}         & \textbf{MaxViT} \citep{tu_maxvit_2022}        &  &  \\
                      &                                                    & \textbf{ViTDet} \citep{li_exploring_2022} $\dag$ $\ddag$ &  &  &  \\
                      &                                                    & \textbf{CSWin} \citep{dong_cswin_2022}          &  &  & \\
                      &                                                    & \textbf{DAT} \citep{xia_vision_2022}            &  &  & \\
\hline
\multirow{5}{*}{2023} & \textbf{Robust-ResNet} \citep{wang_can_2023} $\dag$ \ding{72} & \textbf{BiFormer} \citep{zhu_biformer_2023}     & \textbf{UniFormer} \citep{li_uniformer_2023}  &  &  \\
                      & \textbf{ConvNeXt-v2} \citep{woo_convnext_2023} $\ddag$ & \textbf{NAT} \citep{hassani_neighborhood_2023}  & \textbf{ViT-Adapter} \citep{chen_vision_2023} &  &  \\
                      & \textbf{SLaK} \citep{liu_more_2023} $\ddag$        & \textbf{DiNAT} \citep{hassani_dilated_2023}     & \textbf{SMT} \citep{lin_scale-aware_2023}     &  &  \\
                      & \textbf{InternImage} \citep{wang_internimage_2023} $\ddag$ & \textbf{GC-ViT} \citep{hatamizadeh_global_2023} &  &  &  \\
                      &                                                    & \textbf{DAT++} \citep{xia_dat_2023}             &  &  &  \\
\hline                      
\multirow{3}{*}{2024} & \textbf{MogaNet} \citep{li_moganet_2024}           & \textbf{TransNeXt} \citep{shi_transnext_2024}                    & \textbf{ViT-CoMer} \citep{xia_vit-comer_2024} $\ddag$ & \textbf{PoolFormer-v2} \citep{yu_metaformer_2024} \ding{72} & \textbf{Vim} \citep{zhu_vision_2024} $\dag$ \\
                      & \textbf{ConvFormer} \citep{yu_metaformer_2024}     & \textbf{TrVDet (EVA-02)} \citep{fang_eva-02_2024} $\dag$ $\ddag$ & \textbf{CAFormer} \citep{yu_metaformer_2024}          &                                                   & \textbf{VMamba} \citep{liu_vmamba_2024} \\
                      &                                                    & \textbf{HieraDet} \citep{bolya_window_2024} $\ddag$              &                                                       &                                                   & \textbf{MS-VMamba} \citep{shi_multi-scale_2024} \\ \hline
\multirow{2}{*}{2025} & \textbf{MambaOut} \citep{yu_mambaout_2025}         &                                                                  &                                                       &                                                   & \textbf{Vision-RWKV} \citep{duan_vision-rwkv_2025} $\dag$ $\ddag$ \\
                      &                                                    &                                                                  &                                                       &                                                   & \textbf{Vision-LSTM} \citep{alkin_vision-lstm_2025} $\dag$ \ding{72} \\
\hline
\end{tabular}}
\end{center}
\end{table}
\egroup

\bgroup
\begin{table}[h!]
\def\arraystretch{1.25}  
\label{tab:framework_architectures}
\caption{\small\textbf{Selection of Object Detection and Instance Segmentation Frameworks.} $\uparrow$ indicates bottom-up processing. Methods with $\ddag$ are added for reference but are not reproduced. DyHead and UniHead are improved detection heads and can be used with other frameworks as well. PointRend is a multi-stage keypoint alternative for the mask head of Mask R-CNN. Co-DETR is trained in collaboration with ATSS and Faster R-CNN. Note that RepPoints and VarifocalNet are not part of the R-CNN family but kept as is to preserve a clean and readable table.
}
\begin{center}
\resizebox{\columnwidth}{!}{%
\begin{tabular}{c|l|l|l|l|}
\toprule
\multicolumn{3}{l}{\textbf{Object Detection and Instance Segmentation Frameworks}} & \multicolumn{2}{r}{\textbf{\color[HTML]{3771bc}{\ding{108}}} \textbf{Anchors} \textbf{\color[HTML]{02a665}{\ding{108}}} \textbf{Keypoints} \textbf{\color[HTML]{e39134}{\ding{108}}} \textbf{Centers} \textbf{\color[HTML]{FCC61D}{\ding{108}}} \textbf{Queries} \textbf{\color[HTML]{A913BA}{\ding{108}}} \textbf{Noise}} \\
\midrule
\multirow{2}{*}{Year} & \ding{115} One-Stage & \ding{117} Two-Stage & \multicolumn{2}{l|}{ \ding{118} Multi-Stage} \\ \cline{2-5}
                      & & \multicolumn{2}{c|}{R-CNN Models} & DETR Models \\ \hline
\multirow{1}{*}{2015} & & \textbf{\color[HTML]{3771bc}{\ding{117}}} \textbf{Faster R-CNN} \citep{ren_faster_2015} & & \\ \hline
\multirow{1}{*}{2016} & \textbf{\color[HTML]{e39134}{\ding{115}}} \textbf{YOLO} \citep{redmon_you_2016} $\ddag$ & & & \\ \hline
\multirow{1}{*}{2017} & \textbf{\color[HTML]{3771bc}{\ding{115}}} \textbf{RetinaNet} \citep{lin_focal_2017} & \textbf{\color[HTML]{3771bc}{\ding{117}}} \textbf{Mask R-CNN} \citep{he_mask_2017} & & \\ \hline
\multirow{1}{*}{2018} & \textbf{\color[HTML]{02a665}{\ding{115}}} \textbf{CornerNet} \citep{law_cornernet_2018} $\ddag$ & & \textbf{\color[HTML]{3771bc}{\ding{118}}} \textbf{Cascade R-CNN} \citep{cai_cascade_2018} $\ddag$ & \\ \hline
\multirow{2}{*}{2019} & \textbf{\color[HTML]{e39134}{\ding{115}}} \textbf{FCOS} \citep{tian_fcos_2019} & \textbf{\color[HTML]{3771bc}{\ding{117}}} \textbf{Mask Scoring R-CNN} \citep{huang_mask_2019} & \textbf{\color[HTML]{3771bc}{\ding{118}}} \textbf{Cascade Mask R-CNN} \citep{cai_cascade_2019} & \\
                      & \textbf{\color[HTML]{02a665}{\ding{115}}} \textbf{CenterNet} \citep{duan_centernet_2019} $\ddag$ &\textbf{\color[HTML]{02a665}{\ding{117}}} \textbf{RepPoints} \citep{yang_reppoints_2019} & \textbf{\color[HTML]{3771bc}{\ding{118}}} \textbf{HTC} \citep{chen_hybrid_2019} & \\ \hline
\multirow{4}{*}{2020} & \textbf{\color[HTML]{3771bc}{\ding{115}}} \textbf{ATSS} \citep{zhang_bridging_2020} & \textbf{\color[HTML]{3771bc}{\ding{117}}} \textbf{Dynamic R-CNN} \citep{zhang_dynamic_2020} & & \textbf{\color[HTML]{FCC61D}{\ding{118}}} \textbf{DETR} \citep{carion_end--end_2020} $\ddag$ \\
                      & \textbf{\color[HTML]{3771bc}{\ding{115}}} \textbf{EfficientDet} \citep{tan_efficientdet_2020} &\textbf{\color[HTML]{3771bc}{\ding{117}}} \textbf{PointRend} \citep{kirillov_pointrend_2020} (\textbf{\color[HTML]{02a665}{\ding{118}}}) & & \\
                      & \textbf{\color[HTML]{e39134}{\ding{115}}} \textbf{FoveaBox} \citep{kong_foveabox_2020} & & & \\
                      & \textbf{\color[HTML]{e39134}{\ding{115}}} \textbf{SOLO v2} \citep{wang_solov2_2020} $\uparrow$ & & & \\ \hline
\multirow{2}{*}{2021} & \textbf{\color[HTML]{3771bc}{\ding{115}}} \textbf{ATSS + DyHead} \citep{dai_dynamic_2021} & \textbf{\color[HTML]{e39134}{\ding{117}}} \textbf{VarifocalNet} \citep{zhang_varifocalnet_2021} & \textbf{\color[HTML]{FCC61D}{\ding{118}}} \textbf{Sparse R-CNN} \citep{sun_sparse_2021} & \textbf{\color[HTML]{FCC61D}{\ding{118}}} \textbf{Conditional DETR} \citep{meng_conditional_2021} \\
                      & &  & \textbf{\color[HTML]{FCC61D}{\ding{118}}} \textbf{QueryInst} \citep{fang_instances_2021} & \textbf{\color[HTML]{FCC61D}{\ding{118}}} \textbf{Deformable DETR} \citep{zhu_deformable_2021} \\ \hline
\multirow{4}{*}{2022} & & & \textbf{\color[HTML]{FCC61D}{\ding{118}}} \textbf{AdaMixer} \citep{gao_adamixer_2022} & \textbf{\color[HTML]{FCC61D}{\ding{118}}} \textbf{DAB-DETR} \citep{liu_dab-detr_2022} \\
                      & & & & \textbf{\color[HTML]{FCC61D}{\ding{118}}} \textbf{DETA} \citep{ouyang-zhang_nms_2022} \\
                      & & & & \textbf{\color[HTML]{FCC61D}{\ding{118}}} \textbf{Mask2Former} \citep{cheng_masked-attention_2022} $\uparrow$ \\ \hline
\multirow{4}{*}{2023} & & & \textbf{\color[HTML]{A913BA}{\ding{118}}} \textbf{DiffusionDet} \citep{chen_diffusiondet_2023} & \textbf{\color[HTML]{FCC61D}{\ding{118}}} \textbf{DINO} \citep{zhang_dino_2023} \\
                      & & & & \textbf{\color[HTML]{FCC61D}{\ding{118}}} \textbf{Co-DETR} \citep{zong_detrs_2023} (\textbf{\color[HTML]{3771bc}{\ding{115}}}, \textbf{\color[HTML]{3771bc}{\ding{117}}}) \\
                      & & & & \textbf{\color[HTML]{FCC61D}{\ding{118}}} \textbf{DDQ-DETR} \citep{zhang_dense_2023} \\ 
                      & & & & \textbf{\color[HTML]{FCC61D}{\ding{118}}} \textbf{OneFormer} \citep{jain_oneformer_2023} $\uparrow \ddag$ \\ \hline
\multirow{1}{*}{2024} & & & & \textbf{\color[HTML]{FCC61D}{\ding{118}}} \textbf{Align-DETR} \citep{cai_align-detr_2024} \\ \hline
\multirow{1}{*}{2025} & \textbf{\color[HTML]{3771bc}{\ding{115}}} \textbf{ATSS + UniHead} \citep{zhou_unihead_2025} & & & \textbf{\color[HTML]{FCC61D}{\ding{118}}} \textbf{EoMT} \citep{kerssies_your_2025} $\uparrow \ddag$ \\ \hline
\end{tabular}}
\end{center}
\end{table}
\egroup

\subsubsection{Architecture Families of Vision Backbones}\label{sssec:background_backbones}

The dominance of deep learning methods in computer vision was initiated by the early success of GPU accelerated \textbf{Convolutional Neural Networks (CNN)} \citep{ciresan_multi-column_2012, krizhevsky_imagenet_2012, simonyan_very_2015, szegedy_going_2015}. Even today, the seminal ResNet \citep{srivastava_training_2015, he_deep_2016} architecture is frequently used in benchmark comparisons, acting as the historical  baseline of the community. Although research interest has shifted to other architectures in recent years, CNNs are still very competitive thanks to constant improvements and modern designs such as ConvNeXt \citep{liu_convnet_2022}, InternImage \citep{wang_internimage_2023} or MogaNet \citep{li_moganet_2024}. Interestingly, even a reverse trend can be observed. For example, HorNet \citep{rao_hornet_2022} and ConvFormer \citep{yu_metaformer_2024} replace the self-attention module of the Transformer \citep{vaswani_attention_2017} encoder with, respectively, recursive gated or depthwise separable convolutions. Similarly, MambaOut \citep{yu_mambaout_2025} provides evidence that the recurrent state space model in Mamba blocks \citep{gu_mamba_2024} is, in fact, not necessary for \textit{short-sequence} tasks such as image classification. However, for \textit{long-sequence} tasks like object detection with larger images, it is still beneficial. Aside from the updated meta-architecture, all three can be considered CNN models.

Following the pioneering but non-hierarchical \textbf{Vision Transformer (ViT)} \citep{dosovitskiy_image_2021}, many strategies have been proposed to utilize self-/attention in vision backbones for dense predictions. The main difficulty, compared to classification, is the use of much larger images and the quadratic complexity of the Transformer with respect to the sequence length. To mitigate this problem, a common solution is to restrict the attention mechanism to a smaller and often local window of fixed size, e.g. by re-using the patch size from classification pre-training. Closely related and crucial is the construction of hierarchical feature maps and (global) communication between windows. Influential strategies include progressive shrinking \citep{wang_pyramid_2021}, pooling attention \citep{fan_multiscale_2021}, shifted window \citep{liu_swin_2021} or hybrid window attention \citep{li_mvitv2_2022}, a combination of the last two. As an alternative, \citet{ali_xcit_2021} and \citet{li_exploring_2022} learn a lightweight resampling strategy to build hierarchical feature maps. \citet{chen_vision_2023} reuse the spatial bias of a CNN and extract multiscale features with cross-attention using adapter modules \citep{rebuffi_learning_2017, houlsby_parameter-efficient_2019, stickland_bert_2019}. For methods with non-overlapping windows like ViTDet \citep{li_exploring_2022} or MaxViT \citep{tu_maxvit_2022}, a global communication strategy between windows becomes necessary, but might also be added in general to improve information flow. A final challenge is the required positional bias and its specific implementation, e.g. as absolute or relative positional embedding. Although self-attention does not explicitly depend on image size, positional bias often does, and adapting to different sequence lengths is an active part of ViT research. The currently best performing version which is also adopted by many VFM architectures is Rotary Position Embedding (RoPE) \citep{su_roformer_2024}. As an alternative to explicit modeling, \citet{ryali_hiera_2023} show that spatial bias can be learned implicitly from appropriately structured Masked AutoEncoder (MAE) \citep{he_masked_2022} pre-training. The full potential of this paradigm can be observed when scaling model size, data, and compute time together, as shown in the multimodal VFM method Segment Anything Model 2 \citep{ravi_sam_2025}.

\textbf{Hybrid Architectures (Hybrid)} have been created to explicitly combine the strengths of CNNs and ViTs, or more generally, convolution and attention. The basic intuition is that standard convolution kernels better capture local features (high frequencies), while attention mechanisms efficiently add global or long-range dependencies (low frequencies). Within the family of fully attentional networks (FANs) \citep{zhou_understanding_2022}, hybrid models perform best using convolution blocks in the early stages and FAN blocks after downsampling in the later stages. Likewise, Scale-Aware Modulation Transformer (SMT) \citep{lin_scale-aware_2023} position convolutional modulation blocks and Transformer modules in the first two and last two stages respectively. Note that strictly speaking, many ViT models can be considered hybrid as well. For example, CSWin \citep{dong_cswin_2022}, BiFormer \citep{zhu_biformer_2023} or the pooling attention of MViTv2 \citep{li_mvitv2_2022} all use some sort of convolution operation in their micro-architecture to either downsample, aggregate, or enhance local features before, or as part of, their respective attention function. However, we do not classify such methods as hybrid unless a combination is explicitly stated as the main objective or is found to be essential to the overall architecture, such as the MBConv \citep{howard_mobilenets_2017} block in MaxViT \citep{tu_maxvit_2022} models.

\textbf{MetaFormer (MetaFormer*)}, as defined by \citet{yu_metaformer_2022}, describe models that follow the meta-architecture of the Transformer encoder but abstract (and typically replace) self-attention as their token mixer operation. In general, a token mixer can be any function that defines an information flow between (i.e. a mixing of) sequential tokens. In practice, surprisingly simple functions such as MLPs \citep{tolstikhin_mlp-mixer_2021, touvron_resmlp_2023} or even random mixing \citep{yu_metaformer_2024} can be used. Technically, many CNN and ViT methods described above are MetaFormer as well. However, within this work, we only subsume models under this category, marked with *, that use token mixers that do not fit well in any other category, such as pooling \citep{yu_metaformer_2022,yu_metaformer_2024} or focal modulation \citep{yang_focal_2022}.

\textbf{Recurrent Neural Networks (RNN) and State Space Models (SSM)} for spatial computer vision in 2D, represent two new and rather unexpected additions. Unexpected because both methods assume the problem to be strictly sequential, i.e. autoregressive, meaning that all information in a sequence can always be aggregated from the previous and current state alone. In most vision tasks, but certainly in detection and segmentation, this assumption is clearly violated. Note that ViT models also represent images as a sequence of patches, but do not enforce autoregressive processing. In most cases, the self-/attention function is implemented with a global view, so that the mixing of two tokens is independent of their actual position. To test this theory, \citet{yu_mambaout_2025} conducted an interesting experiment with causal masking \citep{raffel_exploring_2020} showing that ViT performance will actually decrease when sequential constraints are imposed on token mixing. In practice, models such as Vision-LSTM (ViL) \citep{alkin_vision-lstm_2025}, Vision Mamba (Vim) \citep{zhu_vision_2024} or Visual SSM (VMamba) \citep{liu_vmamba_2024} mitigate this issue effectively with alternating, bi- or multidirectional scanning of the sequence. For an in-depth and theory-focused discussion of the differences and commonalities between attention, RNNs, and SSMs, see \citet{sieber_understanding_2024}.

\subsubsection{Object Detection and Instance Segmentation Frameworks}\label{sssec:bacbkground_frameworks}

\begin{figure}[h]
\centering
\includegraphics[width=\linewidth]{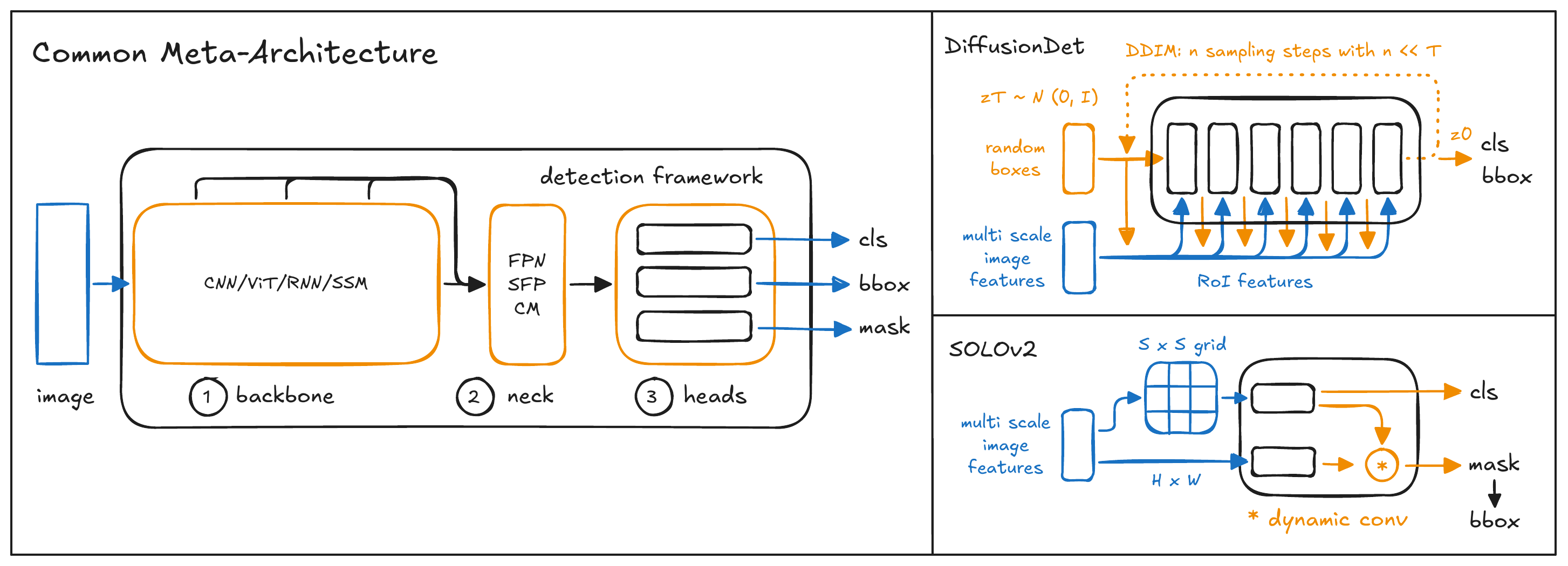}
\caption{\small \textbf{Left:} The common meta-architecture in object detection:
\ding{192} A backbone model extracts learnable features from an image. \ding{193} A neck module enhances, or builds, a multi-scale feature pyramid. \ding{194} Specialized detection heads make the final predictions. \textbf{Right:} Examples of two different detection head strategies: DiffusionDet is based on Sparse R-CNN \citep{sun_sparse_2021}, but trained as a denoising diffusion process with random boxes as proposals. We follow \cite{chen_diffusiondet_2023} and use $T=1000$ and $n=4$. In general, $n$ can be as small as one, representing a single forward pass. The bottom-up method SOLO v2 \citep{wang_solov2_2020} predicts classes and dynamic convolution kernels in a discrete $S\times S$ grid, to reduce the computational complexity before processing the larger $H\times W$ feature maps.}
\label{fig:frameworks_meta}
\end{figure}

Object Detection and Instance Segmentation are multitask problems in which a model must jointly address classification, localization, and dense prediction of instance masks. As shown in \autoref{fig:frameworks_meta}, most detection models follow a common meta-architecture. First, a backbone model is used to extract learnable feature maps from an image. This representation is then processed by a neck module to either enhance, or build, a multi-scale feature pyramid for the downstream task. The remainder of the model implements the detection and segmentation algorithms and typically includes specialized heads for each task. Not shown in the meta-architecture are the algorithmic differences. In the following, we first give a quick overview of neck architectures and then discuss important framework properties which are commonly used for categorization.

\paragraph{Neck Architectures} The Feature Pyramid Network (FPN) by \cite{lin_feature_2017} has become a default choice in the literature, despite notable improvements such as PANet \citep{liu_path_2018}, NAS-FPN \citep{ghiasi_nas-fpn_2019} or BiFPN \cite{tan_efficientdet_2020}. For non-hierarchical backbones such as plain ViTs, feature maps must be rescaled into a multi-scale representation first. As explored by \cite{li_exploring_2022}, this can be done with a Simple Feature Pyramid (SFP) from the last feature map and without the top-down and lateral connections of an FPN. Even simpler is the Channel Mapper (CM), which only affects the channel dimension. This neck type is used by DETR \citep{carion_end--end_2020} models, where additional processing usually happens in the subsequent encoder-decoder transformer architecture. For simplicity, we treat everything after the CM as a framework specific stage but emphasize that important, scale related processing is happening there such as multi-scale deformable attention (MSDA) \citep{zhu_deformable_2021} or selective resampling \citep{cheng_masked-attention_2022}.

\paragraph{What is the processing order?} \textbf{Top-down} frameworks such as Mask R-CNN first predict the bounding boxes to limit spatial extend of the subsequent instance segmentation. \textbf{Bottom-up} methods, including SOLO \citep{wang_solo_2020, wang_solo_2021}, Mask2Former \citep{cheng_masked-attention_2022} and Encoder-Only Mask Transformer \citep{kerssies_your_2025}, first predict instance masks from which the bounding boxes can be derived.

\paragraph{How often are predictions refined?} \textbf{One-stage} methods like RetinaNet \citep{lin_focal_2017}, FCOS \citep{tian_fcos_2019} or EfficientDet \citep{tan_efficientdet_2020} regress bounding boxes in one go and became popular due to their computational efficiency. \textbf{Two-stage} frameworks on the other hand refine an initial estimate of bounding boxes, referred to as \textit{proposals}, to obtain higher quality predictions. Popularized by the seminal R-CNN \citep{girshick_rich_2014} method, the single-model successors Faster R-CNN \citep{ren_faster_2015} and Mask R-CNN \citep{he_mask_2017} have become de facto baselines in the field, comparable to the ResNet architecture for classification. \textbf{Multi-stage} refinement is the logical extension of this principle and typically performs best at the expense of additional computations. Popular frameworks are Cascade R-CNN \citep{cai_cascade_2018} and Hybrid Task Cascade (HTC) \citep{chen_hybrid_2019}, but we also consider DETR in this category since the decoder refines queries multiple times. In addition, Deformable DETR \citep{zhu_deformable_2021} re-introduced proposals and box refinement (++), which became the default in many modern DETR variants. Note that despite iterative refinement, individual stages generally do not share parameters \citep{zhao_recursivedet_2023}. An interesting special case is presented by DiffusionDet \citep{chen_diffusiondet_2023}. In contrast to other frameworks, it can effectively reuse its cascading detection head to further improve the results in an \textbf{iterative evaluation}. As the authors point out, the model benefits from ``the iterative denoising property of diffusion models'', which proves to be a flexible alternative to the more common box regression approach.

\paragraph{How is the detection problem formalized?} \mbox{\textbf{Anchor-based}} methods like Faster R-CNN or RetinaNet regress small delta values in relation to predefined \textit{anchor boxes}. During training, the class imbalance between foreground and background candidates is mitigated either by sampling heuristics or, more commonly in one-stage detectors, by a loss function such as Dice Loss \citep{milletari_v-net_2016} or Focal Loss \citep{lin_focal_2017}. \textit{\textbf{Anchor-free}} methods have been proposed to reduce the dependence on predefined and computationally expensive anchor boxes. \textbf{Keypoint-based} detectors like CornerNet \citep{law_cornernet_2018} or CenterNet \citep{zhou_objects_2019, duan_centernet_2019} derive box predictions from a set of estimated relevant \textit{instance keypoints}. \textbf{Center-based} methods such as YOLOv1 \citep{redmon_you_2016} or FCOS \citep{tian_fcos_2019} predict box dimensions relative to the \textit{center of a ground-truth instance or grid cell}. This eliminates the need to tune the dimensions of preset anchor boxes and avoids expensive IoU matching calculations during training. In order to perform well, all of the above detectors start from a large set of initial predictions which are gradually reduced for evaluation. Usually, this requires dedicated and often hand-crafted post-processing methods such as Non-Maximum Suppression (NMS). \textbf{Query-based} detectors, as pioneered in DETR, can avoid these steps by assigning predictions from \textit{object queries} to ground truth labels with a bipartite matching loss. Although this ``effectively remove[s] the need for many hand-designed components'' - \citep{carion_end--end_2020}, it must be noted that anchor-like representations, and even NMS were reintroduced in most follow-up works to improve convergence and performance \citep{meng_conditional_2021, sun_sparse_2021, zhu_deformable_2021, liu_dab-detr_2022, ouyang-zhang_nms_2022}. \textbf{Noise-based} detectors ``formulate object detection as \textit{a denoising diffusion process from noisy boxes to object boxes}'' - \citep{chen_diffusiondet_2023}. In training, the model learns to denoise the diffused ground-truth bounding box labels. At test time, it can then produce a flexible and dynamic number of predictions from randomly generated labels, which is not possible with a fixed number of object queries. This general principle also extends to semantic and instance segmentation \citep{ji_ddp_2023,gu_diffusioninst_2024}.

\paragraph{How general is the method?} \textbf{Universal architectures} such as K-Net \citep{zhang_k-net_2021}, MaskFormer \citep{cheng_per-pixel_2021} or Mask2Former \citep{cheng_masked-attention_2022} unify semantic, instance, and panoptic segmentation in a single architecture, but require task specific training for good performance. OneFormer \citep{jain_oneformer_2023} solves this problem with \textit{conditioning task tokens} that enable true multitask training and task specific inference. \textbf{Specialized architectures}, on the other hand, aim to advance explicit sub-problems such as mask and boundary quality \citep{cheng_boundary-preserving_2020,kirillov_pointrend_2020,zhang_refinemask_2021} or object occlusion \citep{ke_deep_2021}.

Note that \textbf{general improvements} are also very common without changing the categorization of a method. This can be anything from small improvements \citep{wu_group_2018, li_benchmarking_2021, li_exploring_2022} to completely reworked detection heads like DyHead \citep{dai_dynamic_2021} or UniHead \citep{zhou_unihead_2025}. Also popular are improved scoring and ranking techniques, as presented in Mask Scoring R-CNN \citep{huang_mask_2019} or VarifocalNet \citep{zhang_varifocalnet_2021}. Another example is Dynamic R-CNN \citep{zhang_dynamic_2020} which improves over Faster R-CNN by using statistics from the training process for loss shaping and label assignment.

\section{Related Work}\label{sec:related_work}

Architecture comparisons and ablation studies on robustness and ood generalization have become quite popular for classification models \citep{recht_imagenet_2019, hendrycks_benchmarking_2019, hendrycks_many_2021, hendrycks_natural_2021, geirhos_imagenet-trained_2019, zhou_understanding_2022, wang_what_2023, gavrikov_can_2024, shi_transnext_2024, liu_comprehensive_2025, tian_role_2025}. In particular, the debate between CNN and ViT models has attracted much attention, with the latter often being preferred \citep{naseer_intriguing_2021, bai_are_2021, tuli_are_2021, geirhos_partial_2021, mahmood_robustness_2021, zhou_convnets_2021, raghu_vision_2021, gu_are_2022, avidan_impartial_2022, idrissi_imagenet-x_2023, vishniakov_convnet_2024}. At the same time, strong hybrid models \citep{zhou_understanding_2022}, large kernel CNNs \citep{chen_revealing_2024}, and architectures such as Robust-ResNet \citep{wang_can_2023}, indicate that meta- and micro-architecture might play a more important role than previously thought, shifting the focus from ``convolution vs. attention'' to a more general perspective.

For detection and segmentation models, less extensive research has been conducted, arguably due to the added complexity. The authors of COCO-C and NAO compare only a small number of architectures as part of their benchmark release \citep{michaelis_benchmarking_2019, lau_natural_2021}. \cite{goldblum_battle_2023} focus on the effect of backbone architecture and pre-training strategy, but evaluate only a single detection framework in a synthetic-to-real setting (Sim10k $\to$ Cityscapes). \cite{kamann_benchmarking_2020} and \cite{boone_rood-mri_2023} provide in-depth ablation studies for semantic segmentation with a focus on common corruptions and artifacts in medical data. \cite{dalva_benchmarking_2024} benchmark models for instance segmentation on common corruptions and domain generalization (MS-COCO $\to$ Cityscapes and BDD), but miss many recent methods. In addition, corruptions are evaluated only at one severity level and the selected corruptions follow ImageNet-C \citep{hendrycks_benchmarking_2019}, which is slightly different from COCO-C. To the best of our knowledge, only OCS-COCO \citep{theodoridis_trapped_2022} and COCO-O \citep{mao_coco-o_2023} conduct large-scale comparisons of object detection and instance segmentation methods. However, both works evaluate pre-trained models, which inevitably entangles the effects of architectures and training recipes.

The benchmarks and problem setting we consider in this work can be categorized as single-source domain generalization (S-DG) \citep{wang_generalizing_2023, zhou_domain_2023}. Unfortunately, the existing literature on S-DG for object detection (S-DGOD) \citep{wu_single-domain_2022,vidit_clip_2023,liu_unbiased_2024,wu_g-nas_2024, lee_object-aware_2024, danish_improving_2024,li_prompt-driven_2024,xu_physaug_2025,li_towards_2025, zhang_rt-sdgod_2026} is entirely focused on the Diverse Weather Dataset (DWD) \citep{wu_single-domain_2022} and Cityscapes-C \citep{michaelis_benchmarking_2019}, making a direct comparison to COCO-based datasets and standard object detection difficult.

Finally, we highlight some interesting approaches from adjacent fields. As an alternative to 2D corruptions in COCO-C, \cite{kar_3d_2022} propose 3D aware corruptions that are semantically informed and respect the geometry of a scene. As an alternative to style transfer in OCS-COCO, attribute editing with diffusion models could be used to benchmark generalization, as shown for classification \citep{li_imagenet-e_2023}, semantic segmentation \citep{yin_benchmarking_2024, suryanto_cityscape-adverse_2025, yin_benchmarking_2026} and concept bottleneck models \citep{bader_sub_2025}. Another option is Visual Anagrams \citep{geng_visual_2024}, which could be adapted to study \textit{shape vs. texture bias} in object detection. \cite{lynce_influence_2025} and \cite{heinert_shape_2025} propose a cue-decomposition approach to better understand the influence of specific cues on the training and robustness of semantic segmentation models. \cite{jeon_analysis_2025} combine synthetic and real-world datasets to investigate the effect of concurrent distribution shifts in classification. \cite{xu_machines_2026} compare the alignment and failures of humans and deep learning architectures in a novel and human-centred ood framework.

\section{Limitations}\label{sec:limitations}

Since we focus on improving baselines, a systematic exploration of existing and potentially complementary solution methods is left for future work. Nonetheless, we provide a brief overview of methods for object detection that can improve single-source domain generalization and robustness against common image corruptions. Please note that the closely related subfield of adversarial robustness is not covered here, but should be considered when researching explicit solution methods, see \cite{costa_how_2024} and \cite{li_survey_2024} for an overview. In general, many approaches aim to learn domain-invariant features or features that are robust to small perturbations in the input. From a semantic perspective, a popular strategy is to increase the object-centric shape or contour bias of a system. This can be achieved with specialized data augmentation \citep{geirhos_imagenet-trained_2019, li_shape-texture_2021, tripathi_edges_2023}, adaptive training schedules \citep{lu_adopting_2025} or causal feature disentanglement \citep{li_towards_2025}. Related, but not semantically motivated, is the objective of mitigating spurious correlations and high-frequency bias, both of which are known to promote shortcut-learning \citep{geirhos_shortcut_2020, wang_what_2023}. Common countermeasures include adversarial training \citep{chen_robust_2021, bai_improving_2022}, physics-informed data augmentation \citep{xu_physaug_2025} or methods that artificially increase domain diversity \citep{liu_unbiased_2024, lee_object-aware_2024, danish_improving_2024}. Other approaches for learning domain-invariant representations include self-distillation of disentangled features \citep{wu_single-domain_2022}, dynamic and object-centric prompt learning \citep{li_prompt-driven_2024}, or specialized loss functions for NAS and real-time methods \citep{wu_g-nas_2024, zhang_rt-sdgod_2026}. As an alternative, pre-trained VFMs and VLMs can be used to transfer semantic domain concepts \citep{vidit_clip_2023} or more directly, as frozen vision backbones \citep{simeoni_dinov3_2025}. While effective, this new paradigm violates our definition of out-of-distribution established in \Cref{sec:introduction}. Importantly, it also poses new challenges as pointed out by \cite{shi_lca---line_2024}, because ``evaluations with `Effective Robustness', which use ID accuracy as an indicator of OOD accuracy [as done in \cite{simeoni_dinov3_2025} and this work], encounter limitations when models are trained with diverse supervision and distributions''.

From an architecture perspective, a logical next step is to revisit the literature on robust classification and to consolidate methods that are still missing in object detection \citep{teti_lcanets_2022, mao_discrete_2022, chefer_optimizing_2022, mao_towards_2022, guo_improving_2023, guo_robustifying_2023, li_trade-off_2023, bair_adaptive_2024}. Other interesting directions include post hoc methods such as SATA \citep{nikzad_sata_2025}, Lipschitz-constrained models for object detection \citep{luo_lipschitz_2026, lebe_lipssd_2026}, and, more fundamentally, a re-examination of Invariant Risk Minimization \citep{arjovsky_invariant_2020, norman_unsupervised_2026}.

While our strict focus on MS-COCO is necessary for a controlled comparison, it creates two important limitations that we emphasize in the following. First, it remains unclear whether our results for natural images generalize to vastly different domains such as medical or aerial images. In general, different sensor systems and widely differing perspectives can cause image corruptions and distribution shifts that are not covered in this work. We also want to highlight that even for natural images, smaller but important challenges such as photographer bias still exist \citep{torralba_unbiased_2011, kirillov_segment_2023, liu_decades_2025}. Similarly, it remains to be seen whether our conclusions for 2D images can be generalized to 3D object detection and instance segmentation. These methods typically operate on 2.5D (RGB-D images) or 3D representations (e.g. point clouds) that are captured with active depth sensors, LiDAR or radar. This creates specific challenges such as sensor calibration or physically induced sparsity and distortions, which do not occur (or are not as pronounced) in plain 2D images.

From a statistical point of view, our comparison must be considered a shallow sample of potential model performances. As pointed out by multiple works \citep{reimers_why_2018, picard_torchmanual_seed3407_2021, bouthillier_accounting_2021, dehghani_benchmark_2021, ulmer_experimental_2022}, reporting single run evaluations is insufficient to conclude that method A is better than method B, in particular when performance is very close. Unfortunately, this is common practice in the literature on computer vision. Ideally, one should quantify the inherent variance of the hyperparameter search, the training procedure, the optimization process, and, importantly, also the data splits. In practice, this becomes computationally infeasible very quickly even with advanced search strategies \citep{bouthillier_accounting_2021}. Instead of re-training with different data splits, bootstrapping the validation set with confidence intervals could be a more efficient alternative to approximate this variance. However, while this is easy for a single dataset like MS-COCO, performing controlled re-sampling across many datasets (as required for COCO-C or OCS-COCO) becomes a small technical challenge that we leave for future work. With sufficient data, advanced statistical tests \citep{dror_hitchhikers_2018} such as Almost Stochastic Order \citep{del_barrio_optimal_2018, dror_deep_2019, ulmer_deep-significance_2022} could be performed. In our case, we explicitly refrain from doing so. However, as an absolute minimum, we quantify the variance of seven selected models with five random seeds each.

\section{Robust Baselines}\label{sec:robust_baselines}

In this section, we present the main result of our study. In summary, we train and evaluate over 275+ models, covering 44 backbone architectures and 33 detection frameworks. Vision backbones and detection frameworks are first explored separately, but share Mask R-CNN with a ResNet-50 backbone as a common reference point due to its historical importance. In addition, we conduct experiments on micro-architecture and quantify the variance of random seeds. Finally, we scale a selection of backbone models with Mask R-CNN and compare the best performing candidates across different frameworks methods. The code for reproduction, model checkpoints and \texttt{wandb} runs is available here: \newline

\texttt{https://github.com/JohannesTheo/robust-detection-baselines}\newline

\subsubsection*{Training Setup and Implementation Details}

All models are trained for 36 epochs ($3\times$ schedule) with a batch size of 16, unless explicitly noted otherwise. For training, we use Large Scale Jitter \citep{ghiasi_simple_2021} data augmentation ($1024 \times 1024$ with $r\in [0.1,2.0]$) and the AdamW optimizer \citep{loshchilov_decoupled_2019}. Specifically, we follow the learning rate schedule of Swin-Transformer \citep{liu_swin_2021}. The only exception is AdaMixer \citep{gao_adamixer_2022}, for which we accept the proposed optimizer settings after extensive experimentation. Details on both schedules can be found in \Cref{subsec:appendix_training_setup}. By default, all backbone models are initialized from supervised ImageNet-1K pre-training. All models are trained with the same fixed random seeds for data shuffling and data augmentation.

In our backbone comparison, we accept checkpoints with MAE pre-training for ConvNeXt-v2 and HieraDet due to availability. Similarly, we use EVA-02 \citep{fang_eva-02_2024} checkpoints for TrVDet, which are pre-trained on IN-21K with masked image modeling (MIM) \citep{bao_beit_2022} and EVA-CLIP \citep{fang_eva_2023} as teacher. For ViTDet-S, we use supervised DeiT \citep{touvron_training_2021} checkpoints following \cite{chen_vision_2023}, but also ablate the improved DeiT III version \citep{avidan_deit_2022}. For larger ViTDet models, we use MAE checkpoints as proposed by \cite{li_exploring_2022}. To compensate for the improved pre-training strategies of other architectures, we use updated IN-1K weights for ResNet-50 \citep{vryniotis_how_2021, wightman_resnet_2021} in all experiments. For ViTDet, TrVDet, Vim and Vision-LSTM, we utilize a Simple Feature Pyramid (SFP) \citep{li_exploring_2022} instead of FPN, and build a hierarchical representation from the last feature map. We ablate this choice in \Cref{subsec:appendix_neck_ablation} and find that SFP is optimal for ViT models on MS-COCO, but not necessarily for other benchmarks. Since the differences are small and because methods are usually optimized for MS-COCO, we keep SFP as proposed in the literature. We use the non-hierarchical CNN model Robust-ResNet in the Up-Inverted-DW configuration and find that in this case, standard FPN works best when up-sampling the 4 intermediate stages.

In our framework comparison, all one-stage and R-CNN models are trained with an FPN neck, except for EfficientDet, which uses BiFPN and AdaMixer, which adaptively samples and mixes multi-scale features. DETR models utilize a simple CM, followed by a method specific encoder-decoder architecture. For DiffusionDet, we report the average of three evaluations with fixed random seeds. For Cascade and Mask R-CNN, \cite{wu_group_2018} proposed a few updates which have been adopted and extended by \cite{li_benchmarking_2021, li_exploring_2022} for ViTDet and by \cite{liu_swin_2021}  for SwinTransformer. We keep the original frameworks unchanged and explicitly ablate these versions as v2 and v2s, respectively, see \Cref{subsec:appendix_implementation_details} for details and more background.

\subsection{Robust Vision Backbones}\label{subsec:robust_vision_backbones}

\begin{figure}[b!]
\begin{center}
\includegraphics[width=\textwidth]{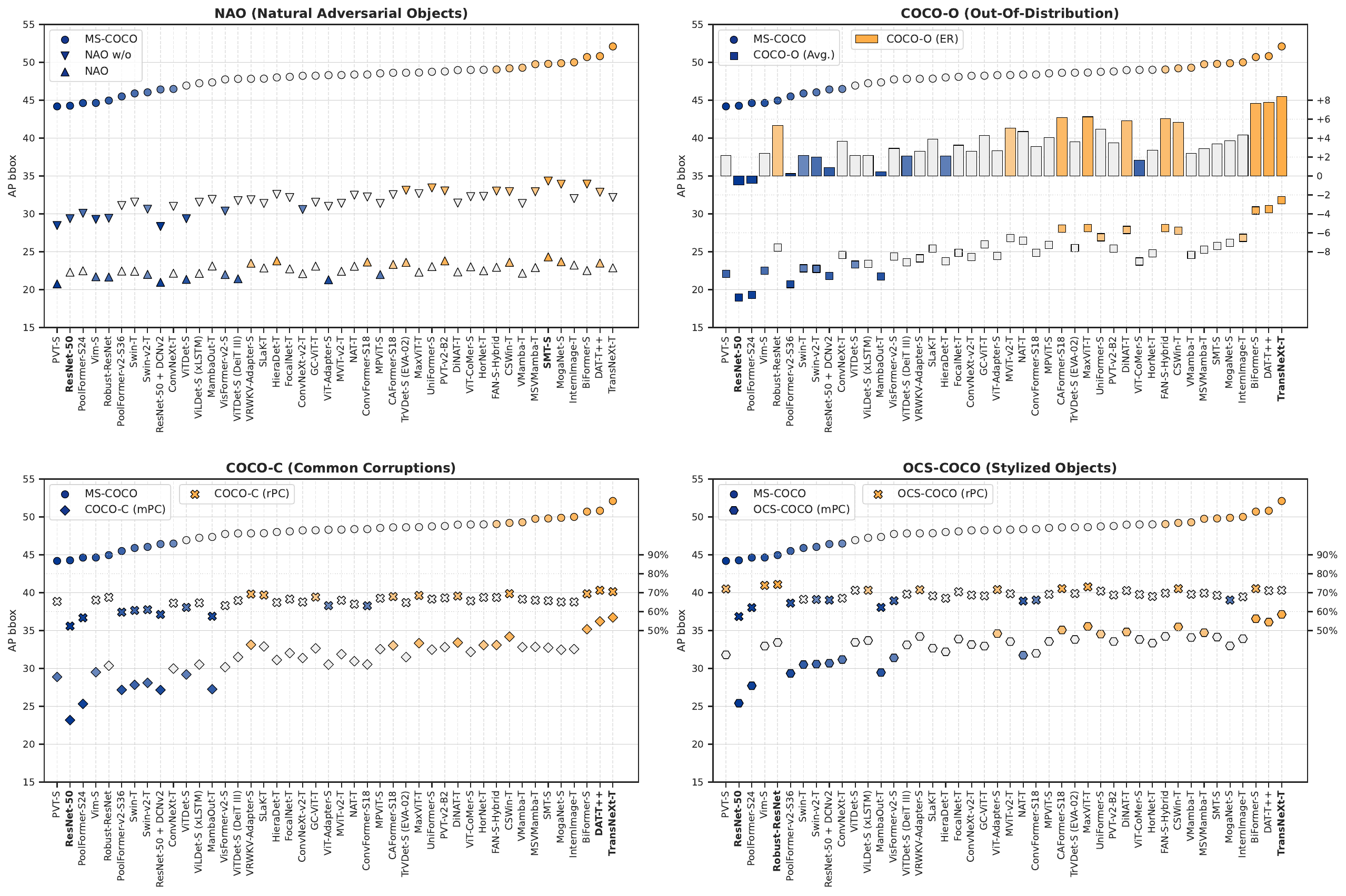}
\end{center}
\caption{\small\textbf{Small Vision Backbones with Mask R-CNN:}
Models are sorted by $AP^b$ performance on MS COCO. We highlight the 10 best (orange) and the 10 worst (blue) models separately for each metric and dataset.
}
\label{fig:robust_vision_backbones}
\end{figure}

In \autoref{fig:robust_vision_backbones} and \autoref{tab:robust_vision_backbones}, we present the results of small vision backbones with Mask R-CNN. Additional results can be found in \Cref{subsec:appendix_robust_vision_backbones}. On average, our new baselines improve the existing literature on MS-COCO by \mbox{$+1.1$ $AP^b$} and \mbox{$+1.3$ $AP^m$}, see \Cref{subsec:appendix_literature_comparison} for details. In the following, we highlight our key observations, followed by a short discussion of micro-architecture and performance variance per dataset.

For most models, this is the first time that metrics on robustness and ood generalization are reported. As shown in \autoref{fig:figure_one}, the improvements in these areas, except for NAO, are nearly twice as large as the performance gains achieved on MS-COCO. Furthermore, based on the color-coded highlights in \Cref{tab:robust_vision_backbones}, it can be seen that in-distribution performance is not necessarily an indicator of robustness or ood generalization. In fact, five out of ten of the best performing models on MS-COCO are not competitive on COCO-O, COCO-C and OCS-COCO. Even at the bottom of the table, models such as Vim-S, PVT-S, but especially Robust-ResNet show that architecture research below the SOTA on MS-COCO can be meaningful and interesting. For instance, the best performing backbone, TransNeXt-T, was developed starting from PVT and PVT-v2. 

\bgroup
\begin{table}[h!]
\def\arraystretch{1.25}  
\caption{\small \textbf{Small Vision Backbones with Mask R-CNN:} Models are sorted by $AP^b$ performance on MS COCO (not compute-normalized). On average, our baselines improve the literature by \mbox{$+1.1$ $AP^b$} and \mbox{$+1.3$ $AP^m$}. $\dag$ indicates the use of SFP instead of FPN. $\ddag$ indicates the use of LLRD. For OCS-COCO, we display the stylized (o)bjects subset. Additional results for COCO-C and OCS-COCO can be found in \Cref{subsec:appendix_robust_vision_backbones}. Relative metrics are calculated with full precision and rounded afterwards.
We highlight the top 10 (orange) and bottom 10 (blue) models for each metric. Please note that TrVDet was pre-trained on IN-21K using a very large EVA-CLIP teacher (+). All other models are initialized from IN-1K weights, usually trained with supervised learning (SL) except for ConvNeXt-v2 and HieraDet.}
\label{tab:robust_vision_backbones}
\begin{center}
\resizebox{\columnwidth}{!}{%
\begin{tabular}{l|c|ccc|cc|cc|cc|cc|c|c|}
 \toprule
 \multicolumn{6}{l}{\textbf{Mask R-CNN}} &
 \multicolumn{9}{r}{
 \textbf{\color[HTML]{3771bc}{\ding{108}}} \textbf{CNN} \textbf{\color[HTML]{e39134}{\ding{108}}} \textbf{ViT}  \textbf{\color[HTML]{02a665}{\ding{108}}}  \textbf{Hybrid} \textbf{\color[HTML]{FCC61D}{\ding{108}}}  \textbf{Metaformer*}  \textbf{\color[HTML]{A913BA}{\ding{108}}} \textbf{RNN or SSM}} \\
 \midrule
 \multirow{2}{*}{Backbone:} & Init. & \multicolumn{3}{c|}{MS COCO} & NAO & w/o & \multicolumn{2}{c|}{COCO-O} & \multicolumn{2}{c|}{COCO-C} & \multicolumn{2}{c|}{OCS-COCO (o)} & Params & MACs \\
 & Weights & $AP^b$ & $AP^m$ & $AP^o$ & $AP^b$ & $AP^b$ & $AP^b_{ood}$ & $ER$ &  $mPC^b$ &  $rPC^b$ &  $mPC^b$ &  $rPC^b$ & (M) & (G) \\
 \hline
\bfseries \color[HTML]{e39134}{\ding{108}} \hyperlink{cite.shi_transnext_2024}{TransNeXt-T} & SL & {\cellcolor[HTML]{F8D2A3}} \bfseries 52.1 & {\cellcolor[HTML]{F8D2A3}} \bfseries 46.5 & {\cellcolor[HTML]{F8D2A3}} \bfseries 31.1 & 22.9 & 32.2 & {\cellcolor[HTML]{F8D2A3}} \bfseries 31.8 & {\cellcolor[HTML]{F8D2A3}} \bfseries 8.4 & {\cellcolor[HTML]{F8D2A3}} \bfseries 36.7 & {\cellcolor[HTML]{F7D5AC}} 70.5 & {\cellcolor[HTML]{F8D2A3}} \bfseries 37.1 & 71.3 & 47.9 & 357 \\
\bfseries \color[HTML]{e39134}{\ding{108}} \hyperlink{cite.xia_dat_2023}{DAT-T++} & SL & {\cellcolor[HTML]{F7D5AC}} 50.8 & {\cellcolor[HTML]{F7D5AC}} 45.5 & {\cellcolor[HTML]{F7D5AC}} 30.2 & {\cellcolor[HTML]{F4EADE}} 23.5 & {\cellcolor[HTML]{F3F0EE}} 32.9 & {\cellcolor[HTML]{F7D5AC}} 30.6 & {\cellcolor[HTML]{F7D5AC}} 7.8 & {\cellcolor[HTML]{F7D5AC}} 36.2 & {\cellcolor[HTML]{F8D2A3}} \bfseries 71.3 & {\cellcolor[HTML]{F7D9B4}} 36.1 & 71.1 & 43.6 & 301 \\
\color[HTML]{e39134}{\ding{108}} \hyperlink{cite.zhu_biformer_2023}{BiFormer-S} & SL & {\cellcolor[HTML]{F7D9B4}} 50.7 & {\cellcolor[HTML]{F7D9B4}} 45.5 & {\cellcolor[HTML]{F7D9B4}} 30.0 & 22.5 & {\cellcolor[HTML]{F7D5AC}} 33.9 & {\cellcolor[HTML]{F7D9B4}} 30.5 & {\cellcolor[HTML]{F7D9B4}} 7.6 & {\cellcolor[HTML]{F7D9B4}} 35.2 & {\cellcolor[HTML]{F6DCBD}} 69.4 & {\cellcolor[HTML]{F7D5AC}} 36.6 & {\cellcolor[HTML]{F6DFC5}} 72.1 & 45.2 & 287 \\
\color[HTML]{3771bc}{\ding{108}} \hyperlink{cite.wang_internimage_2023}{InternImage-T} & SL & {\cellcolor[HTML]{F6DCBD}} 50.0 & {\cellcolor[HTML]{F6DCBD}} 45.1 & {\cellcolor[HTML]{F6DCBD}} 29.7 & 23.2 & 32.0 & {\cellcolor[HTML]{F3F0EE}} 26.8 & 4.3 & 32.6 & 65.1 & 33.9 & 67.8 & 48.9 & 275 \\
\color[HTML]{3771bc}{\ding{108}} \hyperlink{cite.li_moganet_2024}{MogaNet-S} & SL & {\cellcolor[HTML]{F6DFC5}} 49.9 & {\cellcolor[HTML]{F6DFC5}} 44.8 & {\cellcolor[HTML]{F6DFC5}} 29.7 & {\cellcolor[HTML]{F6DCBD}} 23.7 & {\cellcolor[HTML]{F7D9B4}} 33.9 & 26.2 & 3.7 & 32.5 & 65.1 & 33.0 & {\cellcolor[HTML]{D8DEE9}} 66.1 & 45.0 & 276 \\
\bfseries \color[HTML]{02a665}{\ding{108}} \hyperlink{cite.lin_scale-aware_2023}{SMT-S} & SL & {\cellcolor[HTML]{F5E3CD}} 49.8 & {\cellcolor[HTML]{F4E6D6}} 44.5 & {\cellcolor[HTML]{F4E6D6}} 29.6 & {\cellcolor[HTML]{F8D2A3}} \bfseries 24.3 & {\cellcolor[HTML]{F8D2A3}} \bfseries 34.3 & 25.8 & 3.4 & 32.7 & 65.8 & 34.1 & 68.6 & 42.2 & 350 \\
\color[HTML]{A913BA}{\ding{108}} \hyperlink{cite.shi_multi-scale_2024}{MSVMamba-T} & SL & {\cellcolor[HTML]{F4E6D6}} 49.8 & {\cellcolor[HTML]{F5E3CD}} 44.7 & {\cellcolor[HTML]{F5E3CD}} 29.6 & 22.9 & {\cellcolor[HTML]{F3EDE7}} 32.9 & 25.3 & 2.9 & 32.8 & 66.0 & {\cellcolor[HTML]{F4EADE}} 34.7 & 69.8 & 51.8 & 281 \\
\color[HTML]{A913BA}{\ding{108}} \hyperlink{cite.liu_vmamba_2024}{VMamba-T} & SL & {\cellcolor[HTML]{F4EADE}} 49.3 & {\cellcolor[HTML]{F3EDE7}} 44.4 & {\cellcolor[HTML]{F3EDE7}} 29.2 & 22.2 & 31.4 & 24.6 & 2.4 & 32.8 & 66.6 & 34.1 & 69.1 & 49.8 & 276 \\
\color[HTML]{e39134}{\ding{108}} \hyperlink{cite.dong_cswin_2022}{CSWin-T} & SL & {\cellcolor[HTML]{F3EDE7}} 49.2 & {\cellcolor[HTML]{F3F0EE}} 44.3 & 29.1 & {\cellcolor[HTML]{F5E3CD}} 23.6 & {\cellcolor[HTML]{F4EADE}} 32.9 & {\cellcolor[HTML]{F4EADE}} 27.8 & {\cellcolor[HTML]{F4EADE}} 5.7 & {\cellcolor[HTML]{F6DCBD}} 34.2 & {\cellcolor[HTML]{F7D9B4}} 69.5 & {\cellcolor[HTML]{F6DFC5}} 35.5 & {\cellcolor[HTML]{F5E3CD}} 72.1 & 42.0 & 285 \\
\color[HTML]{02a665}{\ding{108}} \hyperlink{cite.zhou_understanding_2022}{FAN-S-Hybrid} & SL & {\cellcolor[HTML]{F3F0EE}} 49.1 & {\cellcolor[HTML]{F4EADE}} 44.4 & {\cellcolor[HTML]{F4EADE}} 29.3 & 23.0 & {\cellcolor[HTML]{F4E6D6}} 33.0 & {\cellcolor[HTML]{F6DFC5}} 28.1 & {\cellcolor[HTML]{F5E3CD}} 6.1 & {\cellcolor[HTML]{F4EADE}} 33.1 & 67.5 & 34.2 & 69.8 & 48.7 & 446 \\
\hdashline
\textbf{\color[HTML]{3771bc}{\ding{108}}} \hyperlink{cite.rao_hornet_2022}{HorNet-T} $\ddag$ & SL & 49.0 & 44.1 & 29.1 & 22.5 & 32.3 & 24.8 & 2.7 & {\cellcolor[HTML]{F3EDE7}} 33.1 & 67.5 & 33.3 & 68.0 & 42.6 & 254 \\
\textbf{\color[HTML]{02a665}{\ding{108}}} \hyperlink{cite.xia_vit-comer_2024}{ViT-CoMer-S} $\ddag$ & SL & 49.0 & 43.7 & 28.4 & 23.0 & 32.3 & 23.7 & {\cellcolor[HTML]{BFCADF}} 1.7 & 32.2 & 65.7 & 33.8 & 69.0 & 50.3 & 504 \\
\color[HTML]{e39134}{\ding{108}} \hyperlink{cite.hassani_dilated_2023}{DiNAT-T} & SL & 49.0 & 44.2 & {\cellcolor[HTML]{F3F0EE}} 29.1 & 22.3 & 31.4 & {\cellcolor[HTML]{F4E6D6}} 27.9 & {\cellcolor[HTML]{F4E6D6}} 5.8 & {\cellcolor[HTML]{F6DFC5}} 33.4 & {\cellcolor[HTML]{F4EADE}} 68.2 & {\cellcolor[HTML]{F4E6D6}} 34.8 & 71.1 & 47.5 & 263 \\
\color[HTML]{e39134}{\ding{108}} \hyperlink{cite.wang_pvtv2_2022}{PVT-v2-B2} & SL & 48.8 & 44.1 & 28.9 & {\cellcolor[HTML]{F7D9B4}} 23.8 & {\cellcolor[HTML]{F5E3CD}} 33.0 & 25.4 & 3.5 & 32.8 & 67.2 & 33.6 & 68.8 & 45.0 & 316 \\
\color[HTML]{02a665}{\ding{108}} \hyperlink{cite.li_uniformer_2023}{UniFormer-S} & SL & 48.8 & 44.3 & 29.1 & 23.0 & {\cellcolor[HTML]{F6DCBD}} 33.4 & {\cellcolor[HTML]{F3EDE7}} 26.9 & 5.0 & 32.5 & 66.6 & {\cellcolor[HTML]{F3F0EE}} 34.5 & 70.8 & 41.2 & 275 \\
\color[HTML]{02a665}{\ding{108}} \hyperlink{cite.tu_maxvit_2022}{MaxViT-T} & SL & 48.7 & 44.0 & 29.0 & 22.3 & 32.7 & {\cellcolor[HTML]{F6DCBD}} 28.1 & {\cellcolor[HTML]{F6DCBD}} 6.2 & {\cellcolor[HTML]{F5E3CD}} 33.3 & {\cellcolor[HTML]{F4E6D6}} 68.5 & {\cellcolor[HTML]{F6DCBD}} 35.5 & {\cellcolor[HTML]{F7D9B4}} 73.1 & 50.8 & 286 \\
\textbf{\color[HTML]{e39134}{\ding{108}}} \hyperlink{cite.fang_eva-02_2024}{TrVDet-S (EVA-02)} $\dag \ddag$ & \footnotesize \cellcolor[HTML]{FFE140} MIM+ & 48.6 & 42.9 & 27.5 & {\cellcolor[HTML]{F4E6D6}} 23.6 & {\cellcolor[HTML]{F6DFC5}} 33.1 & 25.5 & 3.6 & 31.5 & 64.8 & 33.8 & 69.6 & 42.5 & 324 \\
\color[HTML]{02a665}{\ding{108}} \hyperlink{cite.yu_metaformer_2024}{CAFormer-S18} & SL & 48.6 & 44.2 & 28.4 & {\cellcolor[HTML]{F3F0EE}} 23.3 & 32.5 & {\cellcolor[HTML]{F5E3CD}} 28.1 & {\cellcolor[HTML]{F6DFC5}} 6.2 & {\cellcolor[HTML]{F3F0EE}} 33.0 & {\cellcolor[HTML]{F3EDE7}} 67.9 & {\cellcolor[HTML]{F5E3CD}} 35.1 & {\cellcolor[HTML]{F6DCBD}} 72.1 & 43.4 & 354 \\
\color[HTML]{02a665}{\ding{108}} \hyperlink{cite.lee_mpvit_2022}{MPViT-S} & SL & 48.6 & 43.7 & 28.5 & {\cellcolor[HTML]{D8DEE9}} 22.0 & 31.4 & 25.9 & 4.1 & 32.5 & 67.0 & 33.6 & 69.1 & 42.7 & 274 \\
\color[HTML]{3771bc}{\ding{108}} \hyperlink{cite.yu_metaformer_2024}{ConvFormer-S18} & SL & 48.4 & 43.7 & 28.2 & {\cellcolor[HTML]{F6DFC5}} 23.6 & 32.2 & 24.9 & 3.1 & 30.5 & {\cellcolor[HTML]{E4E7EE}} 63.1 & 32.0 & {\cellcolor[HTML]{E4E7EE}} 66.1 & 43.8 & 255 \\
\color[HTML]{e39134}{\ding{108}} \hyperlink{cite.hassani_neighborhood_2023}{NAT-T} & SL & 48.4 & 43.9 & 28.9 & 23.1 & 32.5 & 26.5 & 4.7 & 31.0 & 64.0 & {\cellcolor[HTML]{F0F1F3}} 31.7 & {\cellcolor[HTML]{B2C0DA}} 65.6 & 47.5 & 263 \\
\color[HTML]{e39134}{\ding{108}} \hyperlink{cite.li_mvitv2_2022}{MViT-v2-T} & SL & 48.3 & 43.9 & 28.7 & 22.4 & 31.4 & 26.8 & {\cellcolor[HTML]{F3F0EE}} 5.1 & 31.9 & 66.0 & 33.5 & 69.4 & 43.7 & 284 \\
\color[HTML]{02a665}{\ding{108}} \hyperlink{cite.chen_vision_2023}{ViT-Adapter-S} & SL & 48.3 & 43.3 & 28.3 & {\cellcolor[HTML]{99ACCF}} 21.3 & 31.0 & 24.4 & 2.7 & 30.5 & {\cellcolor[HTML]{F0F1F3}} 63.2 & {\cellcolor[HTML]{F3EDE7}} 34.6 & {\cellcolor[HTML]{F4EADE}} 71.6 & 47.8 & 415 \\
\color[HTML]{e39134}{\ding{108}} \hyperlink{cite.hatamizadeh_global_2023}{GC-ViT-T} & SL & 48.2 & 43.8 & 28.6 & 23.1 & 31.5 & 26.0 & 4.3 & 32.7 & {\cellcolor[HTML]{F3F0EE}} 67.7 & 32.9 & 68.3 & 48.3 & 338 \\
\color[HTML]{3771bc}{\ding{108}} \hyperlink{cite.woo_convnext_2023}{ConvNeXt-v2-T} $\ddag$ & \footnotesize \cellcolor[HTML]{FFE140} FCMAE & 48.2 & 43.7 & 28.3 & 22.1 & {\cellcolor[HTML]{E4E7EE}} 30.6 & 24.3 & 2.6 & 31.4 & 65.1 & 33.2 & 68.7 & 48.1 & 267 \\
\color[HTML]{FCC61D}{\ding{108}} \hyperlink{cite.yang_focal_2022}{FocalNet-T} & SL & 48.1 & 43.7 & 28.6 & 22.7 & 32.1 & 24.9 & 3.3 & 32.0 & 66.6 & 33.9 & 70.5 & 49.4 & 276 \\
\textbf{\color[HTML]{e39134}{\ding{108}}} \hyperlink{cite.bolya_window_2024}{HieraDet-T} $\ddag$ & \footnotesize \cellcolor[HTML]{FFE140} MAE+SL & 48.0 & 43.6 & 28.1 & {\cellcolor[HTML]{F7D5AC}} 23.8 & 32.6 & 23.7 & {\cellcolor[HTML]{E4E7EE}} 2.1 & 31.1 & 64.8 & 32.2 & 67.1 & 47.2 & 317 \\
\textbf{\color[HTML]{3771bc}{\ding{108}}} \hyperlink{cite.liu_more_2023}{SLaK-T} $\ddag$ & SL & 47.8 & 43.6 & 28.3 & 22.9 & 31.4 & 25.4 & 3.9 & 32.9 & {\cellcolor[HTML]{F5E3CD}} 68.8 & 32.7 & 68.3 & 49.6 & 328 \\
\textbf{\color[HTML]{02a665}{\ding{108}}} \hyperlink{cite.duan_vision-rwkv_2025}{VRWKV-Adapter-S} $\ddag$ & SL & 47.8 & 42.9 & 27.8 & {\cellcolor[HTML]{F3EDE7}} 23.5 & 31.9 & 24.1 & 2.6 & {\cellcolor[HTML]{F4E6D6}} 33.1 & {\cellcolor[HTML]{F6DFC5}} 69.3 & 34.2 & {\cellcolor[HTML]{F3EDE7}} 71.5 & 49.6 & 365 \\
\textbf{\color[HTML]{e39134}{\ding{108}}} \hyperlink{cite.li_exploring_2022}{ViTDet-S (DeiT III)} $\dag \ddag$ & SL & 47.8 & 42.7 & {\cellcolor[HTML]{F0F1F3}} 27.2 & {\cellcolor[HTML]{B2C0DA}} 21.4 & 31.7 & 23.6 & {\cellcolor[HTML]{D8DEE9}} 2.1 & 31.5 & 65.9 & 33.1 & 69.2 & 42.6 & 328 \\
\color[HTML]{02a665}{\ding{108}} \hyperlink{cite.chen_visformer_2021}{VisFormer-v2-S} & SL & 47.7 & 43.2 & 28.2 & {\cellcolor[HTML]{E4E7EE}} 22.0 & {\cellcolor[HTML]{D8DEE9}} 30.4 & 24.4 & 2.9 & 30.2 & 63.2 & {\cellcolor[HTML]{E4E7EE}} 31.4 & {\cellcolor[HTML]{BFCADF}} 65.8 & 42.8 & 267 \\
\color[HTML]{3771bc}{\ding{108}} \hyperlink{cite.yu_mambaout_2025}{MambaOut-T} & SL & 47.4 & 42.8 & 27.9 & 23.1 & 31.9 & {\cellcolor[HTML]{A6B7D5}} 21.7 & {\cellcolor[HTML]{A6B7D5}} 0.4 & {\cellcolor[HTML]{B2C0DA}} 27.3 & {\cellcolor[HTML]{99ACCF}} 57.6 & {\cellcolor[HTML]{A6B7D5}} 29.5 & {\cellcolor[HTML]{99ACCF}} 62.2 & 43.1 & 267 \\
\textbf{\color[HTML]{A913BA}{\ding{108}}} \hyperlink{cite.alkin_vision-lstm_2025}{ViLDet-S (xLSTM)} $\dag$ & SL & 47.2 & 42.6 & 27.3 & 22.2 & 31.5 & 23.4 & 2.2 & 30.5 & 64.6 & 33.7 & {\cellcolor[HTML]{F3F0EE}} 71.3 & 45.0 & 511 \\
\textbf{\color[HTML]{e39134}{\ding{108}}} \hyperlink{cite.li_exploring_2022}{ViTDet-S} $\dag$ & SL & 46.9 & {\cellcolor[HTML]{CBD4E4}} 41.8 & {\cellcolor[HTML]{CBD4E4}} 26.7 & {\cellcolor[HTML]{A6B7D5}} 21.4 & {\cellcolor[HTML]{A6B7D5}} 29.4 & {\cellcolor[HTML]{F0F1F3}} 23.3 & 2.2 & {\cellcolor[HTML]{E4E7EE}} 29.2 & {\cellcolor[HTML]{D8DEE9}} 62.2 & 33.4 & 71.3 & 42.6 & 328 \\
\hdashline
\textbf{\color[HTML]{3771bc}{\ding{108}}} \hyperlink{cite.liu_convnet_2022}{ConvNeXt-T} $\ddag$ & SL & {\cellcolor[HTML]{F0F1F3}} 46.5 & 42.5 & 27.4 & 22.2 & 31.0 & 24.6 & 3.7 & 30.0 & 64.5 & {\cellcolor[HTML]{D8DEE9}} 31.2 & 67.1 & 48.1 & 267 \\
\color[HTML]{3771bc}{\ding{108}} \hyperlink{cite.zhu_deformable_2019}{ResNet-50 + DCNv2} & SL & {\cellcolor[HTML]{E4E7EE}} 46.4 & {\cellcolor[HTML]{F0F1F3}} 42.2 & {\cellcolor[HTML]{E4E7EE}} 27.1 & {\cellcolor[HTML]{8DA3CB}} 21.0 & {\cellcolor[HTML]{8099C5}} \bfseries 28.3 & {\cellcolor[HTML]{B2C0DA}} 21.8 & {\cellcolor[HTML]{B2C0DA}} 0.9 & {\cellcolor[HTML]{99ACCF}} 27.2 & {\cellcolor[HTML]{A6B7D5}} 58.5 & {\cellcolor[HTML]{CBD4E4}} 30.7 & {\cellcolor[HTML]{CBD4E4}} 66.1 & 45.3 & 269 \\
\color[HTML]{e39134}{\ding{108}} \hyperlink{cite.liu_swin_2022}{Swin-v2-T} & SL & {\cellcolor[HTML]{D8DEE9}} 46.0 & {\cellcolor[HTML]{E4E7EE}} 42.1 & 27.2 & {\cellcolor[HTML]{F0F1F3}} 22.0 & {\cellcolor[HTML]{F0F1F3}} 30.6 & {\cellcolor[HTML]{D8DEE9}} 22.7 & {\cellcolor[HTML]{CBD4E4}} 2.0 & {\cellcolor[HTML]{CBD4E4}} 28.1 & {\cellcolor[HTML]{CBD4E4}} 61.0 & {\cellcolor[HTML]{BFCADF}} 30.6 & {\cellcolor[HTML]{F0F1F3}} 66.4 & 47.9 & 269 \\
\color[HTML]{e39134}{\ding{108}} \hyperlink{cite.liu_swin_2021}{Swin-T} & SL & {\cellcolor[HTML]{CBD4E4}} 45.9 & {\cellcolor[HTML]{D8DEE9}} 42.0 & {\cellcolor[HTML]{D8DEE9}} 27.0 & 22.4 & 31.5 & {\cellcolor[HTML]{E4E7EE}} 22.8 & {\cellcolor[HTML]{F0F1F3}} 2.2 & {\cellcolor[HTML]{BFCADF}} 27.8 & {\cellcolor[HTML]{BFCADF}} 60.6 & {\cellcolor[HTML]{B2C0DA}} 30.5 & 66.5 & 47.8 & 272 \\
\color[HTML]{FCC61D}{\ding{108}} \hyperlink{cite.yu_metaformer_2024}{PoolFormer-v2-S36} & SL & {\cellcolor[HTML]{BFCADF}} 45.5 & {\cellcolor[HTML]{BFCADF}} 41.4 & {\cellcolor[HTML]{BFCADF}} 26.1 & 22.4 & 31.1 & {\cellcolor[HTML]{99ACCF}} 20.7 & {\cellcolor[HTML]{99ACCF}} 0.3 & {\cellcolor[HTML]{A6B7D5}} 27.2 & {\cellcolor[HTML]{B2C0DA}} 59.7 & {\cellcolor[HTML]{99ACCF}} 29.3 & {\cellcolor[HTML]{A6B7D5}} 64.5 & 50.4 & 276 \\
\bfseries \color[HTML]{3771bc}{\ding{108}} \hyperlink{cite.wang_can_2023}{Robust-ResNet} & SL & {\cellcolor[HTML]{B2C0DA}} 45.0 & {\cellcolor[HTML]{A6B7D5}} 40.6 & {\cellcolor[HTML]{99ACCF}} 25.7 & {\cellcolor[HTML]{BFCADF}} 21.7 & {\cellcolor[HTML]{BFCADF}} 29.4 & 25.6 & {\cellcolor[HTML]{F3EDE7}} 5.4 & 30.4 & 67.5 & 33.4 & {\cellcolor[HTML]{F8D2A3}} \bfseries 74.3 & 54.2 & 267 \\
\textbf{\color[HTML]{A913BA}{\ding{108}}} \hyperlink{cite.zhu_vision_2024}{Vim-S} $\dag$ & SL & {\cellcolor[HTML]{A6B7D5}} 44.6 & {\cellcolor[HTML]{8099C5}} \bfseries 40.0 & {\cellcolor[HTML]{8099C5}} \bfseries 24.9 & {\cellcolor[HTML]{CBD4E4}} 21.7 & {\cellcolor[HTML]{99ACCF}} 29.3 & {\cellcolor[HTML]{CBD4E4}} 22.5 & 2.4 & {\cellcolor[HTML]{F0F1F3}} 29.5 & 66.1 & 33.0 & {\cellcolor[HTML]{F7D5AC}} 73.8 & 47.8 & 288 \\
\color[HTML]{FCC61D}{\ding{108}} \hyperlink{cite.yu_metaformer_2022}{PoolFormer-S24} & SL & {\cellcolor[HTML]{99ACCF}} 44.6 & {\cellcolor[HTML]{B2C0DA}} 40.9 & {\cellcolor[HTML]{B2C0DA}} 26.0 & 22.5 & {\cellcolor[HTML]{CBD4E4}} 30.1 & {\cellcolor[HTML]{8DA3CB}} 19.3 & {\cellcolor[HTML]{8DA3CB}} -0.8 & {\cellcolor[HTML]{8DA3CB}} 25.3 & {\cellcolor[HTML]{8DA3CB}} 56.7 & {\cellcolor[HTML]{8DA3CB}} 27.7 & {\cellcolor[HTML]{8DA3CB}} 62.1 & 41.0 & 244 \\
\bfseries \color[HTML]{3771bc}{\ding{108}} \hyperlink{cite.he_deep_2016}{ResNet-50} & SL & {\cellcolor[HTML]{8DA3CB}} 44.3 & {\cellcolor[HTML]{99ACCF}} 40.6 & {\cellcolor[HTML]{A6B7D5}} 25.9 & 22.3 & {\cellcolor[HTML]{B2C0DA}} 29.4 & {\cellcolor[HTML]{8099C5}} \bfseries 19.0 & {\cellcolor[HTML]{8099C5}} \bfseries -1.0 & {\cellcolor[HTML]{8099C5}} \bfseries 23.2 & {\cellcolor[HTML]{8099C5}} \bfseries 52.4 & {\cellcolor[HTML]{8099C5}} \bfseries 25.4 & {\cellcolor[HTML]{8099C5}} \bfseries 57.4 & 44.4 & 264 \\
\color[HTML]{e39134}{\ding{108}} \hyperlink{cite.wang_pyramid_2021}{PVT-S} & SL & {\cellcolor[HTML]{8099C5}} \bfseries 44.2 & {\cellcolor[HTML]{8DA3CB}} 40.5 & {\cellcolor[HTML]{8DA3CB}} 25.5 & {\cellcolor[HTML]{8099C5}} \bfseries 20.8 & {\cellcolor[HTML]{8DA3CB}} 28.5 & {\cellcolor[HTML]{BFCADF}} 22.1 & 2.2 & {\cellcolor[HTML]{D8DEE9}} 28.9 & 65.4 & 31.8 & {\cellcolor[HTML]{F4E6D6}} 72.0 & 44.1 & 312 \\
\end{tabular}}
\end{center}
\end{table}
\egroup

\clearpage

In general, ViT based models appear to perform better than CNN based architectures, but details matter a lot. For example, ConvNeXt-T and ConvNeXt-v2-T outperform plain ViT variants such as ViTDet-S or HieraDet-T in many robustness and ood categories. The three best performing models are all from the ViT family but include very advanced spatial processing modules. Notable is also the strong performance of hybrid models such as CAFormer-S18 and MaxViT-T. A comparison of MambaOut-T with VMamba-T and MSVMamba-T, clearly demonstrates the effect and advantage of SSM-based architectures for long sequence tasks, such as object detection. At the same time, they still exhibit a generalization gap compared to advanced CNN, ViT, or Hybrid architectures. Please note that the RNN methods Vision-LSTM (xLSTM) and Vision-RWKV are not perfectly comparable, because their object detection variants implement two different strategies for non-hierarchical backbones. For a clean separation of concepts, we recommend comparing VRWKV-Adapter-S with ViT-Adapter-S, and ViLDet-S with ViTDet-S. In general, the Adapter strategy performs better, but our improved ViTDet-S baseline ($+2.4$ $AP^b$), reveals that the gap is much smaller than previously reported by \mbox{\citet{chen_vision_2023}} and \citet{xia_vit-comer_2024}. Finally, please recall that TrVDet-S was pre-trained with a very large EVA-CLIP model as teacher. Although it is the best performing \textit{plain} ViT model in our comparison, it is not strictly aligned with our ood definition. In consequence, any conclusion about its specific ViT architecture remain entangled without additional ablations. To some extend, the same logic must be applied to ViTDet (DeiT III) and to ConvNeXt-v2 and HieraDet which are initialized from improved supervised or MAE pre-trained weights.

\begin{figure}[h!]
\centering
\includegraphics[width=\linewidth]{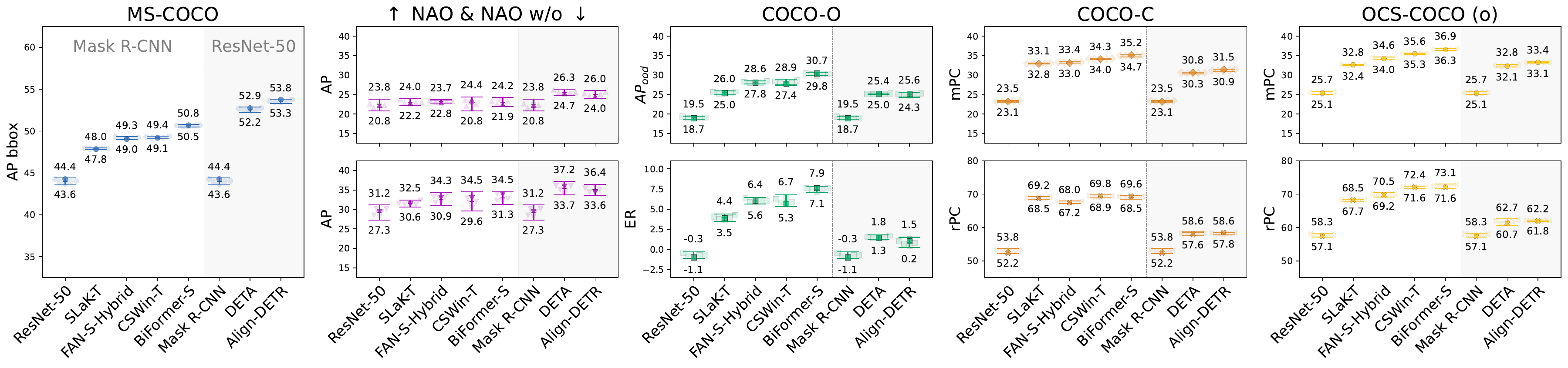}
\caption{\small\textbf{Performance distribution of five random seeds:} We display the $99\%$ confidence intervals of a Student's t-distribution for each method. Mask R-CNN with ResNet-50 is shown twice. Please see \Cref{subsec:ci_random_seeds} for more details.}
\label{fig:model_variance}
\end{figure}

\bgroup
\begin{table}[h!]
\def\arraystretch{1.25}  
\caption{\small \textbf{Performance in context:} We compare the mean $95\%$ and $99\%$ CI spans to the mean delta between sorted methods and the total improvement for each benchmark used in this study. Please see main text for details.}
\label{tab:backbones_variance}
\begin{center}
\resizebox{\columnwidth}{!}{%
\scriptsize
\begin{tabular}{l|c|c|cc|cc|cc|cc}
 \toprule
 \multirow{2}{*}{Statistic (Backbones):} & \multirow{2}{*}{Reference} & \multicolumn{1}{c|}{MS COCO} & NAO & w/o & \multicolumn{2}{c|}{COCO-O} & \multicolumn{2}{c|}{COCO-C} & \multicolumn{2}{c}{OCS-COCO (o)} \\
 & & $AP^b$ & $AP^b$ & $AP^b$ & $AP^b$ & $ER$ &  $mPC^b$ &  $rPC^b$ &  $mPC^b$ &  $rPC^b$ \\ \hline
 mean 95\% / 99\% CI span & \autoref{tab:noise_ci_span} & \bfseries  0.25 / 0.41 & \bfseries 1.40 / 2.32 & \bfseries 2.07 / 3.44 & \bfseries 0.60 / 0.99 & \bfseries 0.58 / 0.97 & \bfseries 0.23 / 0.38 & \bfseries 0.62 / 1.03 & \bfseries 0.29 / 0.49 & \bfseries 0.66 / 1.10 \\ \hline
 mean $\Delta$ between sorted models & \autoref{tab:robust_vision_backbones} & 0.2 & 0.1 & 0.1 & 0.3 & 0.2 & 0.3 & 0.4 & 0.3 & 0.4 \\ \hline 
 min $\to$ max range of all models & \autoref{tab:robust_vision_backbones} & 7.9 & 3.6 & 6.0 & 12.9 & 9.4 & 13.6 & 18.9 & 11.7 & 16.9 \\ \hline \hline
 \multirow{2}{*}{Statistic (Frameworks):} & & & & & & & & & & \\
  & & & & & & & & & & \\ \hline
 mean 95\% / 99\% CI span & \autoref{tab:noise_ci_span} & \bfseries  0.41 / 0.68 & \bfseries 1.34 / 2.22 & \bfseries 2.03 / 3.37 & \bfseries 0.49 / 0.82 & \bfseries 0.54 / 0.89 & \bfseries 0.31 / 0.51 & \bfseries 0.71 / 1.18 & \bfseries 0.32 / 0.54 & \bfseries 0.71 / 1.18 \\ \hline
 mean $\Delta$ between sorted models & \autoref{tab:robust_frameworks} & 0.5 & 0.2 & 0.3 & 0.3 & 0.1 & 0.3 & 0.2 & 0.3 & 0.2  \\ \hline
 min $\to$ max range of all models & \autoref{tab:robust_frameworks} & 15.2 & 7.1 & 9.8 & 8.1 & 4.4 & 10.0 & 6.5 & 9.8 & 6.8  \\ 
\end{tabular}}
\end{center}
\end{table}
\egroup

Since the differences between consecutive methods are very small, we train additional models and quantify the performance range that must be expected in practice, e.g. when seeding is not fixed or deterministic. In \autoref{fig:model_variance}, we display the $99\%$ confidence intervals of a Student's t-distribution for each model, estimated from five random seeds. For reference, we highlight the seed that was used to train the reported models in \autoref{tab:robust_vision_backbones} and \autoref{tab:robust_frameworks}. As can be seen, performance distributions vary a lot across benchmarks and careful analysis is required. For instance, Mask R-CNN with FAN and CSWin backbones remain statistically unresolved for MS-COCO and COCO-O, but are clearly separated on COCO-C and OCS-COCO. In \autoref{tab:backbones_variance}, we compare the mean span of confidence intervals (CI) for backbones and frameworks to the average improvement of consecutive methods and the total improvement on a specific benchmark (see \Cref{subsec:ci_random_seeds} for individual values and more details). In general, statistically significant progress has been made on all benchmarks. At the same time, the mean difference between consecutive methods is much smaller than the average CI spans in all cases. As a practical recommendation, we suggest to treat single performance values carefully when they are within the range of two CI spans and as unresolved when they are closer than one CI span. Please note that we only capture the variance of five random seeds here. Other sources of variance such as different train-val splits are not captured but important to consider as highlighted in \Cref{sec:limitations}.

\begin{figure}[h!]
\centering
\includegraphics[width=\linewidth]{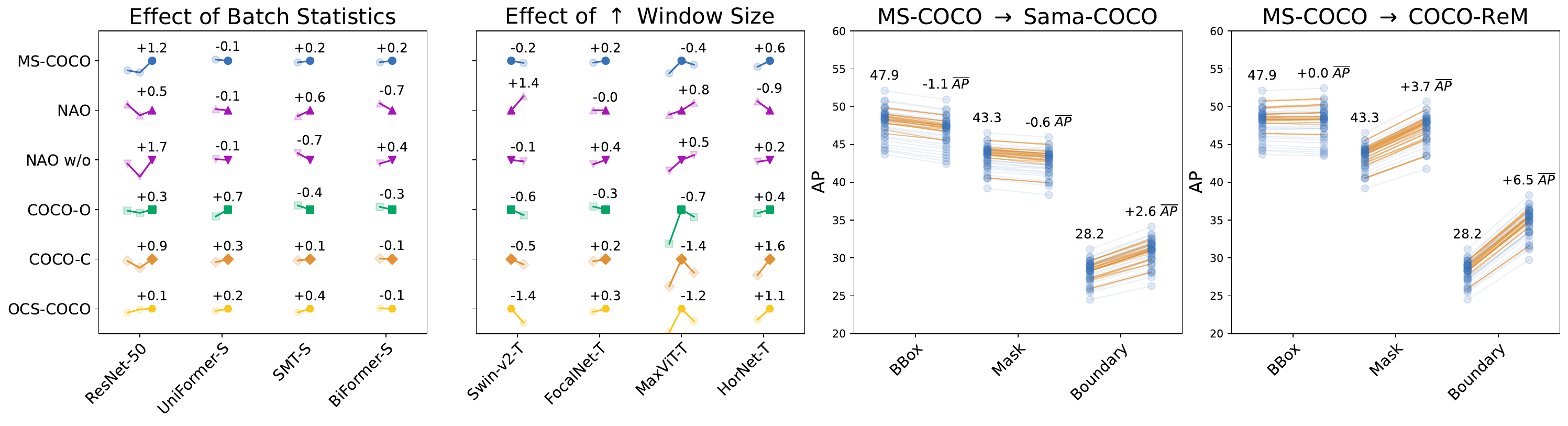}
\caption{\small\textbf{Backbone ablations:} Highlighted models are used in the main experiment. From left to right: Frozen vs. synchronized batch statistics. For ResNet-50, we prepend \texttt{FrozenBatchNorm} with frozen weights. Window sizes and receptive fields: Swin-v2 \texttt{(w8, w16)}, FocalNet \texttt{(srf, lrf)}, MaxViT \texttt{(w7, w28, w32)}, HorNet \texttt{(7x7, gf)}. Evaluation on Sama-COCO and  COCO-ReM: Orange lines indicate local rank changes. All models are trained on MS-COCO.}
\label{fig:sbn_window_size}
\end{figure}

In \autoref{fig:sbn_window_size}, we display additional ablations. All new models are trained on MS-COCO and with the same random seeds as in the main comparison. Since we use synchronized Batch Normalization (BN) \citep{ioffe_batch_2015} by default in our study, we ablate this choice against BN with \textit{frozen batch statistics} and additionally, \textit{frozen weights} for ResNet-50. For MS-COCO, synchronized BN has a significant positive effect for ResNet-50 but remains unresolved for other models and most benchmarks. Furthermore, we compare the effect of increasing the window size or receptive field. Except for Swin-v2, this has a positive effect but not without limits, as indicated by MaxViT-T. On the right hand side, we display the generalization of all Mask R-CNN models in \Cref{tab:robust_vision_backbones} to alternative ground-truth labels. Sama-COCO is generally more challenging for our baselines, while COCO-ReM is surprisingly on par with the evaluation of MS-COCO, or even easier. In both cases, the boundary metric is improved. When performance is close, the ranking of models can change locally, but the global ranking remains the same, regardless of which labeling approach is used for evaluation.

\subsection{Robust Detection Frameworks}\label{subsec:robust_frameworks}

\begin{figure}[t!]
\begin{center}
\includegraphics[width=\textwidth]{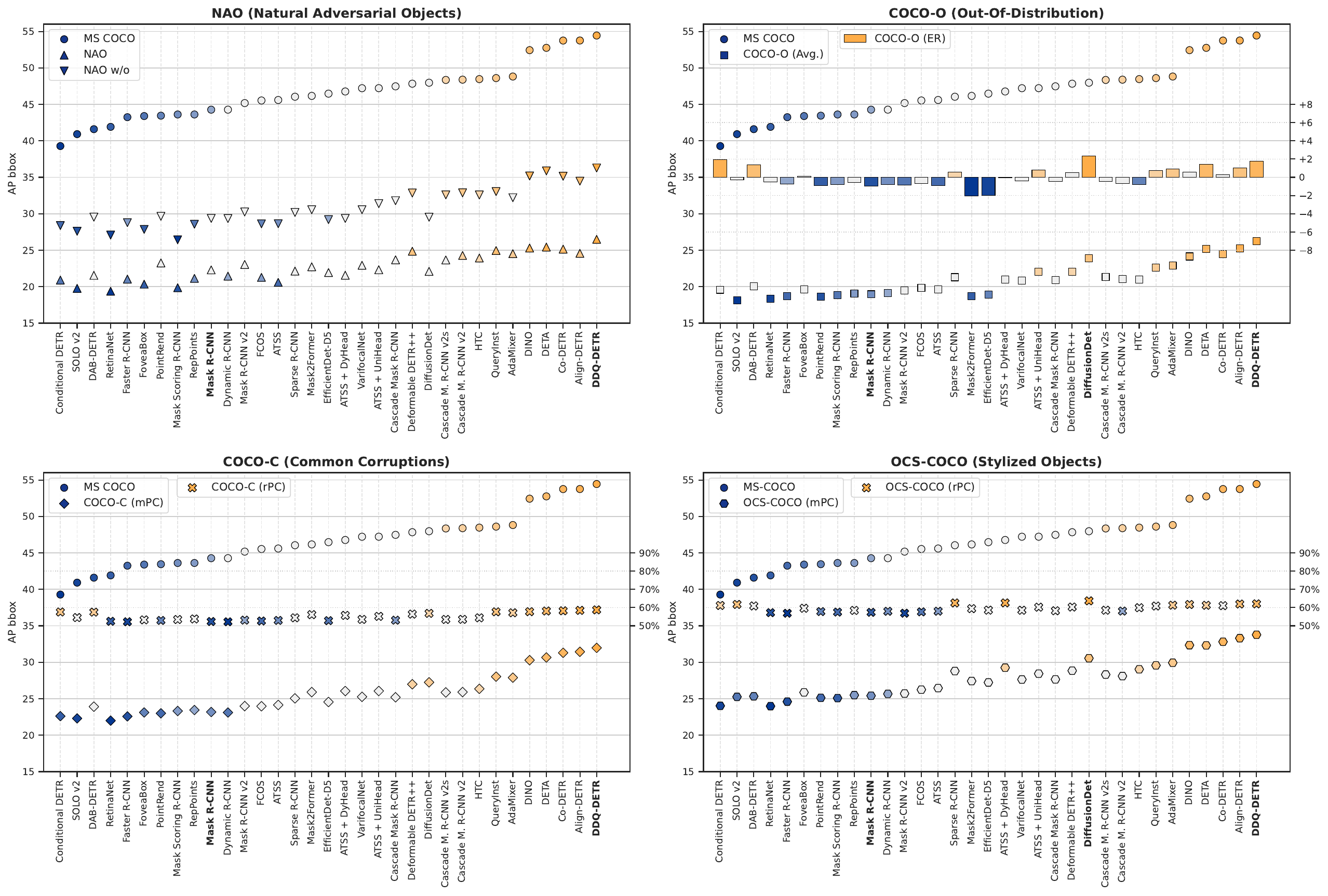}
\end{center}
\caption{\small\textbf{Object Detection Frameworks with ResNet-50:}
Models are sorted by $AP^b$ performance on MS COCO. We highlight the 10 best (orange) and the 10 worst (blue) models separately for each metric and dataset.}
\label{fig:robust_fameworks}
\end{figure}

In \autoref{fig:robust_fameworks} and \autoref{tab:robust_frameworks}, we present the results for different object detection and instance segmentation frameworks with ResNet-50 backbone. Additional results can be found in \Cref{subsec:appendix_robust_detection_frameworks}. Compared to the literature, our baselines improve on average by \mbox{$+2.6$ $AP^b$} and \mbox{$+3.0$ $AP^m$} on MS-COCO, see \Cref{subsec:appendix_literature_comparison} for details. In the following, we again highlight our key observations.

As is commonly known, modern detection frameworks can provide huge performance gains on in-distribution data, even with comparably weak backbone models such as ResNet-50. New insights can be gained from our additional evaluations. For example, given the sequential processing order in object detection models, it is reasonable to assume that the backbone represents a limiting bottleneck. However, this is not the case for MS-COCO, where DDQ-DETR with ResNet-50 significantly outperforms Mask R-CNN with TransNeXt-T by $+2.3$ $AP^b$. At the same time, none of the framework baselines is competitive on COCO-O, COCO-C and OCS-COCO, despite non-trivial gains over Mask R-CNN. On the other hand, DDQ-DETR beats the best performing backbone baseline on NAO and NAO w/o by $2.2$ and $2.0$ $AP^b$, indicating that different types of errors are best addressed at different points within the overall system. Please note that, although our findings in \Cref{fig:model_variance} and \Cref{tab:backbones_variance} suggest that these findings could be statistically significant, they are not fully resolved (based on our own recommendation) and must be treated accordingly. Nonetheless, these findings enable a more nuanced perspective on generalization that would remain hidden in a pure analysis of backbones, frameworks, or in-distribution performance. Our second observation is that DETR, and more generally, query-based models tend to perform better than other approaches. Even at the bottom of the ranking, the single-scale methods Conditional DETR and DAB-DETR exhibit favorable robustness and ood generalization. Notably, all of these methods borrow, or improve, ideas from classic R-CNN models including learnable anchors, (two-stage) proposals, or iterative bounding box refinement. The importance of these details can be found in the literature. Both \cite{theodoridis_trapped_2022} and \cite{mao_coco-o_2023} find the original DETR, and in the latter case, also Deformable DETR without the improvements (without ++), to underperform on OCS-COCO and COCO-O. Finally, we observe an unusual jump in absolute performance for DETR methods that use $900$ queries, starting with DINO and DETA. In response, we retrain adjacent query-based methods using settings aligned to DETA. For Deformable DETR++ this has a positive effect but not for any of the other methods. While CO-DETR drops to rank five below DINO, the methods DDQ-DETR, Align-DETR and DETA remain unchanged and constitute the best performing frameworks with aligned settings. For a definitive ranking, more evidence is required but our small experiment highlights the importance of aligning details such as the number of queries and feature scales. The results of this ablation and an extended discussion can be found in \Cref{subsec:appendix_frameworks_query_ablation}.

\bgroup
\begin{table}[t!]
\def\arraystretch{1.25}  
\caption{\small\textbf{Object Detection and Instance Segmentation Frameworks with ResNet-50:} Models are sorted by $AP^b$ performance on MS COCO (not compute-normalized).  On average, our baselines improve the literature by \mbox{$+2.6$ $AP^b$} and \mbox{$+3.0$ $AP^m$}. $\uparrow$ indicates bottom-up processing. Mask- and Cascade Mask R-CNN v2/s were used in the VitDet and Swin-Transformer publication, respectively. Additional results for COCO-C and OCS-COCO can be found in \Cref{subsec:appendix_robust_detection_frameworks}. Relative metrics are calculated with full precision and rounded afterwards. We highlight the top 10 (orange) and bottom 10 (blue) models for each metric. We report inference (and training) parameters for Co-DETR and disclose the used number of feature sizes for the top five methods (s). Please note that this choice has a huge effect on MAC count. When aligned as in \Cref{tab:query_ablation} all five methods have similar MACs.
}
\label{tab:robust_frameworks}
\begin{center}
\resizebox{\columnwidth}{!}{%
\begin{tabular}{l|ccc|cc|cc|cc|cc|c|c|}
 \toprule
 \multicolumn{1}{l}{ \textbf{ResNet-50}} & \multicolumn{13}{r}{ \ding{115} One-Stage \ding{117} Two-Stage \ding{118} Multi-Stage | \textbf{\color[HTML]{3771bc}{\ding{108}}} \textbf{Anchors} \textbf{\color[HTML]{02a665}{\ding{108}}} \textbf{Keypoints} \textbf{\color[HTML]{e39134}{\ding{108}}} \textbf{Centers} \textbf{\color[HTML]{FCC61D}{\ding{108}}} \textbf{Queries} \textbf{\color[HTML]{A913BA}{\ding{108}}} \textbf{Noise}} \\
 \midrule
 \multirow{2}{*}{Framework:} & \multicolumn{3}{c|}{MS COCO} & NAO & w/o & \multicolumn{2}{c|}{COCO-O} & \multicolumn{2}{c|}{COCO-C} & \multicolumn{2}{c|}{OCS-COCO (o)} & Params & MACs \\
 & $AP^b$ & $AP^m$ & $AP^o$ & $AP^b$ & $AP^b$ & $AP^b_{ood}$ & $ER$ &  $mPC^b$ &  $rPC^b$ &  $mPC^b$ &  $rPC^b$ & (M) & (G) \\
 \hline
\textbf{\color[HTML]{FCC61D}{\ding{118}}} \textbf{\hyperlink{cite.zhang_dense_2023}{DDQ-DETR}} (5s) & {\cellcolor[HTML]{F8D2A3}} \bfseries 54.4 & -- & -- & {\cellcolor[HTML]{F8D2A3}} \bfseries 26.5 & {\cellcolor[HTML]{F8D2A3}} \bfseries 36.3 & {\cellcolor[HTML]{F8D2A3}} \bfseries 26.3 & {\cellcolor[HTML]{F7D9B4}} 1.8 & {\cellcolor[HTML]{F8D2A3}} \bfseries 32.0 & {\cellcolor[HTML]{F8D2A3}} \bfseries 58.7 & {\cellcolor[HTML]{F8D2A3}} \bfseries 33.8 & {\cellcolor[HTML]{F6DCBD}} 62.0 & 49.0 & 862 \\
\textbf{\color[HTML]{FCC61D}{\ding{118}}} \hyperlink{cite.cai_align-detr_2024}{Align-DETR} (4s) & {\cellcolor[HTML]{F7D5AC}} 53.8 & -- & -- & {\cellcolor[HTML]{F4E6D6}} 24.6 & {\cellcolor[HTML]{F6DFC5}} 34.5 & {\cellcolor[HTML]{F7D5AC}} 25.2 & {\cellcolor[HTML]{F5E3CD}} 1.0 & {\cellcolor[HTML]{F7D5AC}} 31.4 & {\cellcolor[HTML]{F7D5AC}} 58.5 & {\cellcolor[HTML]{F7D5AC}} 33.3 & {\cellcolor[HTML]{F6DFC5}} 61.9 & 47.7 & 287 \\
\textbf{\color[HTML]{FCC61D}{\ding{118}}} \hyperlink{cite.zong_detrs_2023}{Co-DETR} (\textbf{\color[HTML]{3771bc}{\ding{115}}}, \textbf{\color[HTML]{3771bc}{\ding{117}}}) (5s) & {\cellcolor[HTML]{F7D9B4}} 53.7 & -- & -- & {\cellcolor[HTML]{F6DCBD}} 25.2 & {\cellcolor[HTML]{F6DCBD}} 35.1 & {\cellcolor[HTML]{F6DCBD}} 24.5 & 0.3 & {\cellcolor[HTML]{F7D9B4}} 31.3 & {\cellcolor[HTML]{F7D9B4}} 58.2 & {\cellcolor[HTML]{F7D9B4}} 32.8 & 61.0 & 48.9 (65.2) & 856 \\
\textbf{\color[HTML]{FCC61D}{\ding{118}}} \hyperlink{cite.ouyang-zhang_nms_2022}{DETA} (5s*) & {\cellcolor[HTML]{F6DCBD}} 52.7 & -- & -- & {\cellcolor[HTML]{F7D5AC}} 25.4 & {\cellcolor[HTML]{F7D5AC}} 35.9 & {\cellcolor[HTML]{F7D9B4}} 25.2 & {\cellcolor[HTML]{F6DCBD}} 1.5 & {\cellcolor[HTML]{F6DCBD}} 30.7 & {\cellcolor[HTML]{F6DCBD}} 58.1 & {\cellcolor[HTML]{F6DFC5}} 32.3 & {\cellcolor[HTML]{F3EDE7}} 61.3 & 48.5 & 290 \\
\textbf{\color[HTML]{FCC61D}{\ding{118}}} \hyperlink{cite.zhang_dino_2023}{DINO} (4s) & {\cellcolor[HTML]{F6DFC5}} 52.4 & -- & -- & {\cellcolor[HTML]{F7D9B4}} 25.3 & {\cellcolor[HTML]{F7D9B4}} 35.2 & {\cellcolor[HTML]{F6DFC5}} 24.1 & 0.6 & {\cellcolor[HTML]{F6DFC5}} 30.3 & {\cellcolor[HTML]{F6DFC5}} 57.8 & {\cellcolor[HTML]{F6DCBD}} 32.3 & {\cellcolor[HTML]{F4E6D6}} 61.7 & 47.7 & 287 \\
\color[HTML]{FCC61D}{\ding{118}} \hyperlink{cite.gao_adamixer_2022}{AdaMixer} & {\cellcolor[HTML]{F5E3CD}} 48.8 & -- & -- & {\cellcolor[HTML]{F4EADE}} 24.5 & 32.2 & {\cellcolor[HTML]{F4E6D6}} 22.9 & {\cellcolor[HTML]{F4E6D6}} 0.9 & {\cellcolor[HTML]{F4E6D6}} 27.9 & {\cellcolor[HTML]{F3EDE7}} 57.1 & {\cellcolor[HTML]{F4E6D6}} 29.9 & {\cellcolor[HTML]{F4EADE}} 61.3 & 134.8 & 131 \\
\color[HTML]{FCC61D}{\ding{118}} \hyperlink{cite.fang_instances_2021}{QueryInst} & {\cellcolor[HTML]{F4E6D6}} 48.6 & {\cellcolor[HTML]{F5E5D3}} 43.1 & {\cellcolor[HTML]{F5E5D3}} 28.6 & {\cellcolor[HTML]{F6DFC5}} 25.0 & {\cellcolor[HTML]{F5E3CD}} 33.0 & {\cellcolor[HTML]{F4EADE}} 22.6 & {\cellcolor[HTML]{F3EDE7}} 0.7 & {\cellcolor[HTML]{F5E3CD}} 28.0 & {\cellcolor[HTML]{F5E3CD}} 57.7 & {\cellcolor[HTML]{F4EADE}} 29.6 & 60.9 & 172.7 & 336 \\
\color[HTML]{3771bc}{\ding{118}} \hyperlink{cite.chen_hybrid_2019}{HTC} & {\cellcolor[HTML]{F4EADE}} 48.5 & {\cellcolor[HTML]{F7DAB7}} 43.4 & {\cellcolor[HTML]{F7DAB7}} 29.0 & {\cellcolor[HTML]{F3F0EE}} 23.9 & {\cellcolor[HTML]{F3F0EE}} 32.6 & 21.0 & {\cellcolor[HTML]{CBD4E4}} -0.8 & {\cellcolor[HTML]{F3F0EE}} 26.4 & 54.4 & {\cellcolor[HTML]{F3F0EE}} 29.0 & 59.9 & 80.3 & 432 \\
\color[HTML]{3771bc}{\ding{118}} \hyperlink{cite.li_benchmarking_2021}{Cascade M. R-CNN v2} & {\cellcolor[HTML]{F3EDE7}} 48.4 & 42.3 & 27.5 & {\cellcolor[HTML]{F3EDE7}} 24.3 & {\cellcolor[HTML]{F4E6D6}} 32.9 & 21.1 & -0.7 & 25.9 & 53.6 & 28.1 & {\cellcolor[HTML]{F0F1F3}} 58.1 & 81.9 & 795 \\
\color[HTML]{3771bc}{\ding{118}} \hyperlink{cite.wu_group_2018}{Cascade M. R-CNN v2s} & {\cellcolor[HTML]{F3F0EE}} 48.3 & 42.3 & 27.7 & 23.7 & {\cellcolor[HTML]{F3EDE7}} 32.6 & 21.3 & -0.5 & 25.9 & 53.5 & 28.3 & 58.6 & 82.2 & 743 \\
\hdashline
\bfseries \color[HTML]{A913BA}{\ding{118}} \hyperlink{cite.chen_diffusiondet_2023}{DiffusionDet} & 48.0 & -- & -- & 22.1 & 29.5 & {\cellcolor[HTML]{F5E3CD}} 23.9 & {\cellcolor[HTML]{F8D2A3}} \bfseries 2.3 & {\cellcolor[HTML]{F4EADE}} 27.3 & {\cellcolor[HTML]{F3F0EE}} 56.8 & {\cellcolor[HTML]{F5E3CD}} 30.6 & {\cellcolor[HTML]{F8D2A3}} \bfseries 63.7 & 110.7 & 327 \\
\color[HTML]{FCC61D}{\ding{118}} \hyperlink{cite.zhu_deformable_2021}{Deformable DETR++} & 47.8 & -- & -- & {\cellcolor[HTML]{F5E3CD}} 24.9 & {\cellcolor[HTML]{F4EADE}} 32.8 & {\cellcolor[HTML]{F3F0EE}} 22.1 & 0.5 & {\cellcolor[HTML]{F3EDE7}} 27.0 & 56.4 & 28.8 & 60.3 & 41.2 & 208 \\
\color[HTML]{3771bc}{\ding{118}} \hyperlink{cite.cai_cascade_2019}{Cascade Mask R-CNN} & 47.5 & 41.9 & 27.2 & 23.7 & 31.8 & 20.9 & -0.5 & 25.2 & {\cellcolor[HTML]{E4E7EE}} 53.1 & 27.7 & 58.2 & 77.3 & 398 \\
\color[HTML]{3771bc}{\ding{115}} \hyperlink{cite.zhou_unihead_2025}{ATSS + UniHead} & 47.2 & -- & -- & 22.3 & 31.4 & {\cellcolor[HTML]{F3EDE7}} 22.1 & {\cellcolor[HTML]{F4EADE}} 0.8 & 26.1 & 55.2 & 28.4 & 60.2 & 31.9 & 209 \\
\color[HTML]{e39134}{\ding{117}} \hyperlink{cite.zhang_varifocalnet_2021}{VarifocalNet} & 47.2 & -- & -- & 22.9 & 30.6 & 20.8 & -0.4 & 25.3 & 53.5 & 27.6 & 58.5 & 32.9 & 223 \\
\color[HTML]{3771bc}{\ding{115}} \hyperlink{cite.dai_dynamic_2021}{ATSS + DyHead} & 46.8 & -- & -- & 21.6 & 29.4 & 21.0 & -0.1 & 26.1 & 55.7 & {\cellcolor[HTML]{F3EDE7}} 29.3 & {\cellcolor[HTML]{F7D5AC}} 62.6 & 39.1 & 233 \\
\color[HTML]{3771bc}{\ding{115}} \hyperlink{cite.tan_efficientdet_2020}{EfficientDet-D5} & 46.5 & -- & -- & 21.9 & {\cellcolor[HTML]{F0F1F3}} 29.2 & {\cellcolor[HTML]{CBD4E4}} 18.9 & {\cellcolor[HTML]{8DA3CB}} -2.0 & 24.6 & {\cellcolor[HTML]{BFCADF}} 52.8 & 27.2 & 58.6 & 31.8 & 395 \\
\bfseries \textbf{\color[HTML]{FCC61D}{\ding{118}}} \hyperlink{cite.cheng_masked-attention_2022}{Mask2Former} $\uparrow$ & 46.2 & {\cellcolor[HTML]{F8CE9B}} \bfseries 43.5 & {\cellcolor[HTML]{F8CE9B}} \bfseries 30.4 & 22.7 & 30.6 & {\cellcolor[HTML]{A6B7D5}} 18.7 & {\cellcolor[HTML]{8099C5}} \bfseries -2.1 & 25.9 & 56.1 & 27.4 & 59.4 & 44.0 & 263 \\
\color[HTML]{FCC61D}{\ding{118}} \hyperlink{cite.sun_sparse_2021}{Sparse R-CNN} & 46.0 & -- & -- & 22.1 & 30.2 & 21.3 & {\cellcolor[HTML]{F3F0EE}} 0.6 & 25.1 & 54.4 & 28.8 & {\cellcolor[HTML]{F7D9B4}} 62.5 & 106.3 & 172 \\
\color[HTML]{3771bc}{\ding{115}} \hyperlink{cite.zhang_bridging_2020}{ATSS} & 45.6 & -- & -- & {\cellcolor[HTML]{B2C0DA}} 20.6 & {\cellcolor[HTML]{D8DEE9}} 28.6 & 19.6 & {\cellcolor[HTML]{B2C0DA}} -0.9 & 24.1 & {\cellcolor[HTML]{D8DEE9}} 53.0 & 26.5 & {\cellcolor[HTML]{E4E7EE}} 58.0 & 32.3 & 210 \\
\color[HTML]{e39134}{\ding{115}} \hyperlink{cite.tian_fcos_2019}{FCOS} & 45.5 & -- & -- & {\cellcolor[HTML]{E4E7EE}} 21.3 & {\cellcolor[HTML]{CBD4E4}} 28.6 & 19.8 & -0.7 & 24.0 & {\cellcolor[HTML]{B2C0DA}} 52.6 & 26.2 & {\cellcolor[HTML]{BFCADF}} 57.6 & 32.3 & 210 \\
\color[HTML]{3771bc}{\ding{117}} \hyperlink{cite.li_benchmarking_2021}{Mask R-CNN v2} & 45.2 & {\cellcolor[HTML]{C1CCE0}} 40.4 & {\cellcolor[HTML]{C1CCE0}} 25.6 & 23.0 & 30.2 & 19.5 & {\cellcolor[HTML]{BFCADF}} -0.9 & 24.0 & {\cellcolor[HTML]{F0F1F3}} 53.1 & 25.7 & {\cellcolor[HTML]{8DA3CB}} 56.9 & 46.3 & 431 \\
\color[HTML]{3771bc}{\ding{117}} \hyperlink{cite.zhang_dynamic_2020}{Dynamic R-CNN} & 44.3 & -- & -- & {\cellcolor[HTML]{F0F1F3}} 21.4 & 29.3 & {\cellcolor[HTML]{F0F1F3}} 19.2 & {\cellcolor[HTML]{D8DEE9}} -0.8 & {\cellcolor[HTML]{BFCADF}} 23.1 & {\cellcolor[HTML]{8099C5}} \bfseries 52.2 & {\cellcolor[HTML]{F0F1F3}} 25.7 & {\cellcolor[HTML]{D8DEE9}} 58.0 & 41.8 & 211 \\
\hdashline
\bfseries \color[HTML]{3771bc}{\ding{117}} \hyperlink{cite.he_mask_2017}{Mask R-CNN} & {\cellcolor[HTML]{F0F1F3}} 44.3 & {\cellcolor[HTML]{F0F1F3}} 40.6 & {\cellcolor[HTML]{F0F1F3}} 25.9 & 22.3 & 29.4 & {\cellcolor[HTML]{D8DEE9}} 19.0 & {\cellcolor[HTML]{99ACCF}} -1.0 & {\cellcolor[HTML]{D8DEE9}} 23.2 & {\cellcolor[HTML]{99ACCF}} 52.4 & {\cellcolor[HTML]{D8DEE9}} 25.4 & {\cellcolor[HTML]{A6B7D5}} 57.4 & 44.4 & 264 \\
\color[HTML]{02a665}{\ding{117}} \hyperlink{cite.yang_reppoints_2019}{RepPoints} & {\cellcolor[HTML]{E4E7EE}} 43.6 & -- & -- & {\cellcolor[HTML]{D8DEE9}} 21.1 & {\cellcolor[HTML]{BFCADF}} 28.6 & {\cellcolor[HTML]{E4E7EE}} 19.1 & -0.6 & {\cellcolor[HTML]{F0F1F3}} 23.4 & 53.8 & {\cellcolor[HTML]{E4E7EE}} 25.5 & 58.4 & 36.8 & 221 \\
\color[HTML]{3771bc}{\ding{117}} \hyperlink{cite.huang_mask_2019}{Mask Scoring R-CNN} & {\cellcolor[HTML]{D8DEE9}} 43.6 & 41.4 & 26.0 & {\cellcolor[HTML]{99ACCF}} 19.9 & {\cellcolor[HTML]{8099C5}} \bfseries 26.4 & {\cellcolor[HTML]{BFCADF}} 18.9 & {\cellcolor[HTML]{E4E7EE}} -0.8 & {\cellcolor[HTML]{E4E7EE}} 23.3 & 53.5 & {\cellcolor[HTML]{A6B7D5}} 25.1 & {\cellcolor[HTML]{B2C0DA}} 57.5 & 60.7 & 303 \\
\textbf{\color[HTML]{3771bc}{\ding{117}}} \hyperlink{cite.kirillov_pointrend_2020}{PointRend} (\textbf{\color[HTML]{02a665}{\ding{118}}}) & {\cellcolor[HTML]{CBD4E4}} 43.5 & 40.7 & 27.3 & 23.3 & 29.6 & {\cellcolor[HTML]{99ACCF}} 18.6 & {\cellcolor[HTML]{A6B7D5}} -0.9 & {\cellcolor[HTML]{B2C0DA}} 23.0 & {\cellcolor[HTML]{CBD4E4}} 52.9 & {\cellcolor[HTML]{B2C0DA}} 25.1 & {\cellcolor[HTML]{CBD4E4}} 57.8 & 60.2 & 215 \\
\color[HTML]{e39134}{\ding{115}} \hyperlink{cite.kong_foveabox_2020}{FoveaBox} & {\cellcolor[HTML]{BFCADF}} 43.4 & -- & -- & {\cellcolor[HTML]{A6B7D5}} 20.3 & {\cellcolor[HTML]{A6B7D5}} 27.9 & 19.6 & 0.1 & {\cellcolor[HTML]{CBD4E4}} 23.1 & 53.3 & 25.9 & 59.6 & 38.6 & 259 \\
\color[HTML]{3771bc}{\ding{117}} \hyperlink{cite.ren_faster_2015}{Faster R-CNN} & {\cellcolor[HTML]{B2C0DA}} 43.2 & -- & -- & {\cellcolor[HTML]{CBD4E4}} 21.0 & {\cellcolor[HTML]{E4E7EE}} 28.8 & {\cellcolor[HTML]{B2C0DA}} 18.7 & {\cellcolor[HTML]{F0F1F3}} -0.7 & {\cellcolor[HTML]{99ACCF}} 22.6 & {\cellcolor[HTML]{8DA3CB}} 52.2 & {\cellcolor[HTML]{99ACCF}} 24.6 & {\cellcolor[HTML]{8099C5}} \bfseries 56.9 & 41.8 & 211 \\
\color[HTML]{3771bc}{\ding{115}} \hyperlink{cite.lin_focal_2017}{RetinaNet} & {\cellcolor[HTML]{A6B7D5}} 41.9 & -- & -- & {\cellcolor[HTML]{8099C5}} \bfseries 19.4 & {\cellcolor[HTML]{8DA3CB}} 27.1 & {\cellcolor[HTML]{8DA3CB}} 18.4 & -0.5 & {\cellcolor[HTML]{8099C5}} \bfseries 22.0 & {\cellcolor[HTML]{A6B7D5}} 52.5 & {\cellcolor[HTML]{8099C5}} \bfseries 24.0 & {\cellcolor[HTML]{99ACCF}} 57.2 & 38.0 & 245 \\
\color[HTML]{FCC61D}{\ding{118}} \hyperlink{cite.liu_dab-detr_2022}{DAB-DETR} & {\cellcolor[HTML]{99ACCF}} 41.6 & -- & -- & 21.6 & 29.5 & 20.1 & {\cellcolor[HTML]{F6DFC5}} 1.4 & 23.9 & {\cellcolor[HTML]{F4EADE}} 57.5 & {\cellcolor[HTML]{CBD4E4}} 25.3 & 60.9 & 43.7 & 106 \\
\textbf{\color[HTML]{e39134}{\ding{115}}} \hyperlink{cite.wang_solov2_2020}{SOLO v2} $\uparrow$ & {\cellcolor[HTML]{8DA3CB}} 40.9 & {\cellcolor[HTML]{92A7CC}} \bfseries 39.2 & {\cellcolor[HTML]{92A7CC}} \bfseries 25.0 & {\cellcolor[HTML]{8DA3CB}} 19.8 & {\cellcolor[HTML]{99ACCF}} 27.6 & {\cellcolor[HTML]{8099C5}} \bfseries 18.1 & -0.3 & {\cellcolor[HTML]{8DA3CB}} 22.3 & 54.5 & {\cellcolor[HTML]{BFCADF}} 25.3 & {\cellcolor[HTML]{F5E3CD}} 61.7 & 46.6 & 249 \\
\color[HTML]{FCC61D}{\ding{118}} \hyperlink{cite.meng_conditional_2021}{Conditional DETR} & {\cellcolor[HTML]{8099C5}} \bfseries 39.3 & -- & -- & {\cellcolor[HTML]{BFCADF}} 20.9 & {\cellcolor[HTML]{B2C0DA}} 28.4 & 19.6 & {\cellcolor[HTML]{F7D5AC}} 1.9 & {\cellcolor[HTML]{A6B7D5}} 22.6 & {\cellcolor[HTML]{F4E6D6}} 57.6 & {\cellcolor[HTML]{8DA3CB}} 24.0 & {\cellcolor[HTML]{F3F0EE}} 61.2 & 43.5 & 104 \\
\end{tabular}}
\end{center}
\end{table}
\egroup

\subsection{Scaling Backbones and Framework Combinations}\label{subsec:scale}
    
\begin{figure}[h!]
\centering
\includegraphics[width=\linewidth]{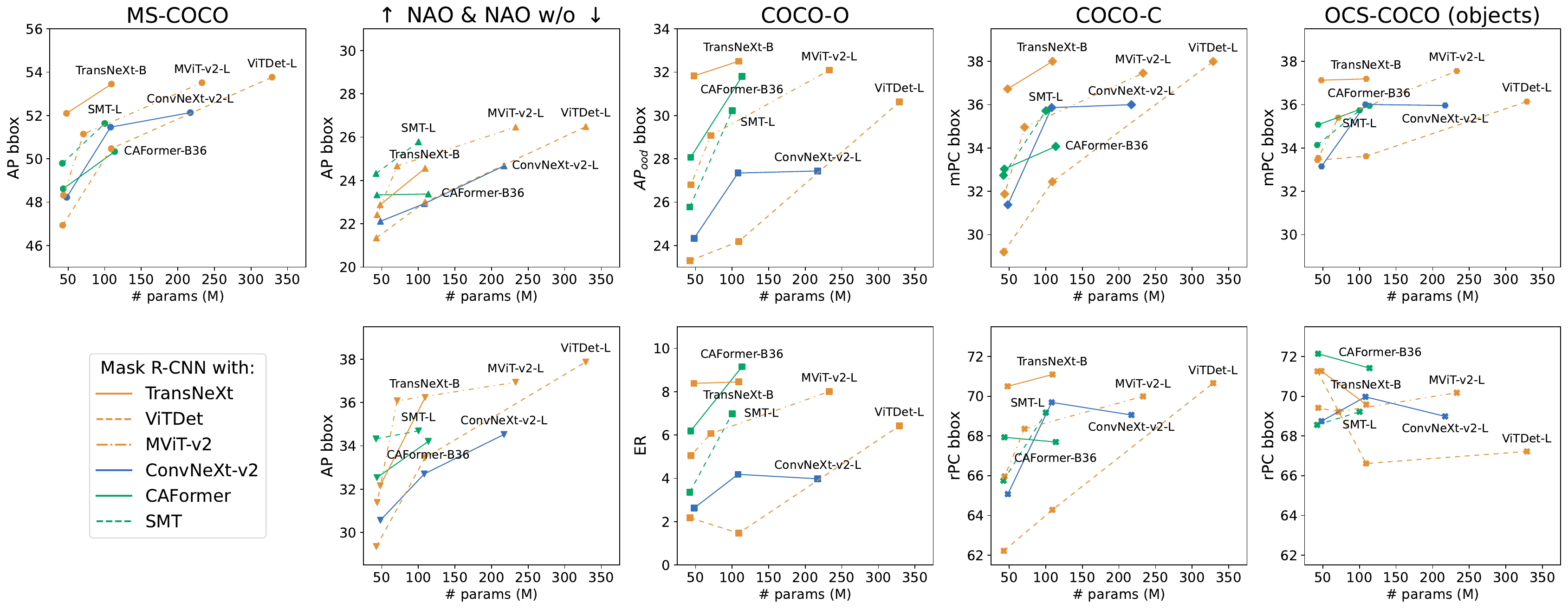}
\caption{\small\textbf{The scaling behavior of vision backbones:} All models are trained with standard Mask R-CNN and NMS post-processing. We focus on parameter count here but provide the same analysis for runtime in \Cref{subsec:appendix_scale}. Please note that MViT-v2-L and SMT-L are initialized from supervised IN21K weights due to compatibility and availability. ViTDet and ConvNeXt-v2 models are pre-trained with MAE and FCMAE on IN1K.}
\label{fig:scaling_backbones}
\end{figure}

We conclude our baseline comparison with an exploration of scale and additional framework combinations. First, we explore Mask R-CNN with a selection of larger backbone models. Subsequently, we test interesting candidates and a control model with different framework combinations. In \Cref{fig:scaling_backbones} we select and compare six vision backbones with a focus on parameter count. Due to its practical relevance, we provide the same analysis with a focus on runtime, as well as additional models, in \Cref{subsec:appendix_scale}. For a fair comparison, all models are trained and tested with standard Mask R-CNN and NMS post-processing. In the literature, ViTDet models were introduced with an improved detector (v2) and ConvNeXt-v2 used soft NMS \citep{bodla_soft-nms_2017}, which we find to provide $\approx +1$ $AP$ compared to standard NMS. In general, ViTDet and MViT-v2 show strong scaling behavior, but neither architecture is competitive at smaller model sizes. The best performing architecture, TransNeXt, performs very well with significantly fewer parameters. However, the improvements in scaling are less pronounced and further exploration is limited by runtime and memory constraints. The CAFormer and SMT hybrid architectures scale best in terms of ood generalization in COCO-O. In terms of robustness against common corruptions, scaling improvements for COCO-C largely follow the trends of in-distribution performance on MS-COCO. For texture bias as measured in OCS-COCO, improvements are more limited and even result in a negative trend of relative performance. Our comparison reflects the current trade-off in the field. Comparably simple architectures require scale, but benefit from highly optimized implementations. Specialized architectures are parameter efficient, but lack computationally efficient implementations. Improvements in this direction are a logical next step and priority for future work.

\begin{figure}[h!]
\centering
\includegraphics[width=\linewidth]{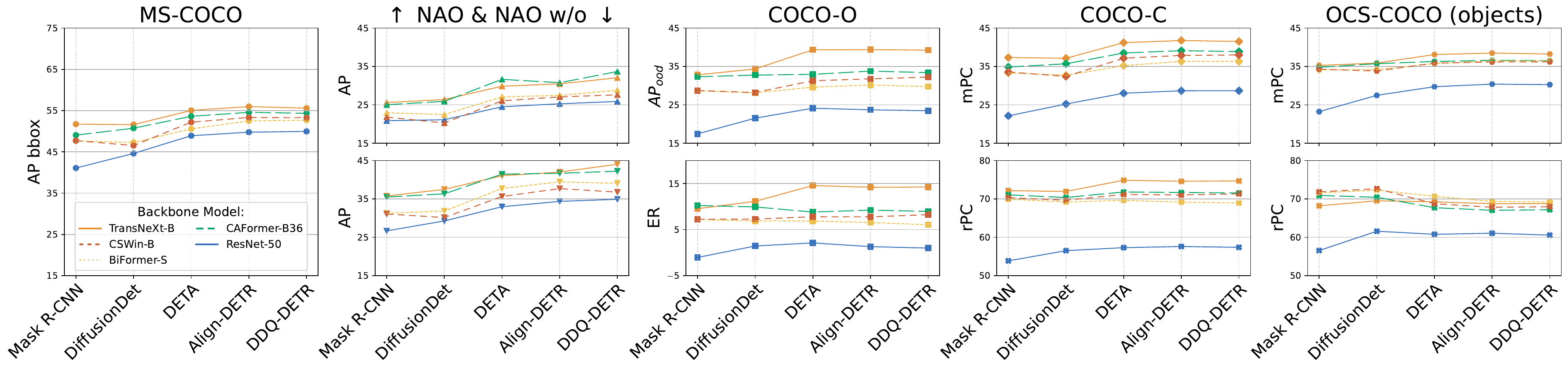}
\caption{\small\textbf{Compositional effect of vision backbones and detection frameworks:} All models are trained with the same settings as in the main experiments but only for 12 epochs ($1\times$ schedule).}
\label{fig:framework_combinations}
\end{figure}

In \autoref{fig:framework_combinations}, we investigate the compositional effect of five backbones with five different detection frameworks. Due to resource limitations, these models are trained for 12 epochs ($1\times$ schedule). In general, the ranking of the methods in this experiment is consistent with our previous findings. However, some additional and interesting observations can be made regarding compositional effects. For in-distribution performance on MS-COCO, the performance gap between backbone architectures closes with stronger detection frameworks. The results for NAO and NAO w/o confirm that our previous findings can be generalized as the choice of framework is more important than the backbone architecture for natural adversarial objects. For the remaining benchmarks, however, we observe the opposite. The performance of TransNeXt-B and CAFormer-B36 is very close when combined with Mask R-CNN or DiffusionDet, but clearly separated when combined with modern DETR-based detection frameworks. This effect is more pronounced and best observed in COCO-O. Finally, we select Align-DETR with TransNeXt-B and train one model for 36 epochs to better understand the potential of a strong combination. The results are displayed in \Cref{fig:figure_one} and \Cref{subsec:appendix_introduction}. Although limited in scope, this final experiment indicates that model architecture and detection algorithm are more important for robustness against common corruptions than training with additional data (DETA + Swin-L). The latter approach is still superior in terms of ood generalization but the gap is much smaller than previously reported for methods without additional data. With correct evaluation, the previously best model in this category, Cascade Mask R-CNN v2 with ViTDet-H, achieves $36.4$ $AP_{ood}$ ($+2.1$) and $10.0$ $ER$ ($+2.1$) on COCO-O. In comparison, our Align-DETR with TransNeXt-B combination achieves $42.2$ $AP_{ood}$ and $15.6$ $ER$. This represents an improvement of $+5.8$ $(+16\%)$ and $+5.6$ $(+56\%)$, respectively, and would have placed it among the top 5 in the published ranking, surpassing many other methods with additional training data.

\section{A Longitudinal Perspective and Error Analysis}\label{sec:long_perspective}

\begin{figure}[h!]
\centering
\includegraphics[width=\linewidth]{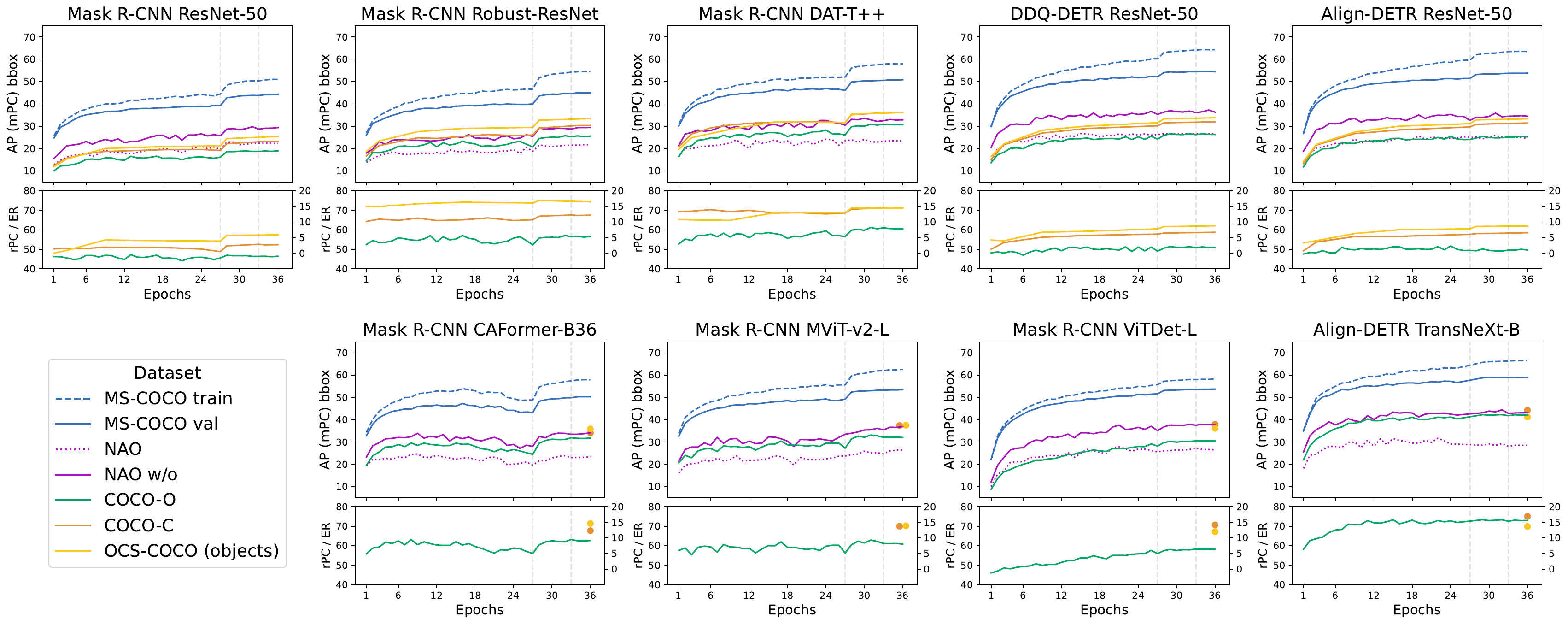}
\caption{\small\textbf{A longitudinal perspective on generalization:} Top parts display absolute performances. Bottom parts show the corresponding relative metrics. For large models, we evaluate OCS-COCO/-C only at the final epoch.}
\label{fig:longitudinal}
\end{figure}

In this section, we present additional results that are usually not communicated in publications or code releases, but are available for all our baseline models. In \Cref{fig:longitudinal}, we compare the performance of selected models on a subset of training data (the first 5000 images), the standard MS-COCO \texttt{val2017} split, and the performance on ood and robustness benchmarks throughout the training process. In general, we observe that the gap between the training and validation set widens over time, but since the performance on the validation set does not decrease, we do not classify this behavior as overfitting. The only unstable model in our selection is Mask R-CNN with CAFormer-B36, clearly showing the limitations of a standardized hyperparameter setting. Particularly interesting are the relative metrics for ood generalization and robustness. Over time, they remain relatively constant, but between models, large differences can be observed depending on framework and backbone architecture. We leave a complete and more in-depth analysis for future work.

\begin{figure}[h!]
\centering
\includegraphics[width=\linewidth]{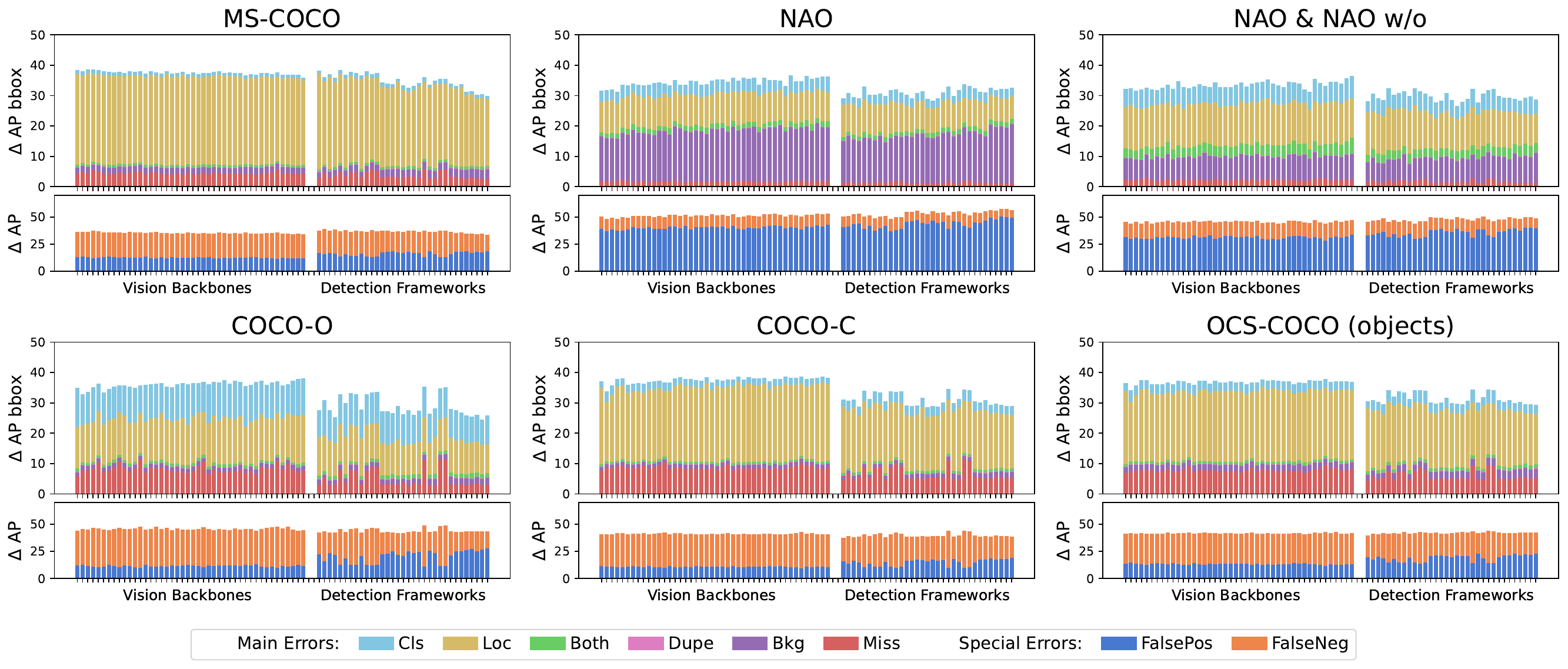}
\caption{\small\textbf{TIDE error analysis:} For every baseline model and dataset, we display the absolute performance delta that can be expected when individual errors are fixed by an oracle. For a detailed description, please see \Cref{subsec:metrics}.}
\label{fig:error_analysis}
\end{figure}

In \Cref{fig:error_analysis}, we compare the TIDE errors of our improved baselines, grouped by experiment and sorted by performance on MS-COCO. Our initial motivation was to uncover the difference between methods as a data-driven starting point for future work. However, we observe that most of the methods display very similar error patterns. As a result, we obtain a comprehensive overview of the challenges per benchmark. For instance, MS-COCO is clearly dominated by localization errors (Loc). NAO and NAO w/o display the largest amount of background confusions (Bkg) and false positive errors. The most classification errors (Cls) are made in COCO-O. The visible framework outliers in this benchmark are Faster R-CNN, Mask R-CNN and Cascade Mask R-CNN variants. Finally, model robustness, as measured in COCO-C and OCS-COCO, seems to be primarily a problem of reduced localization performance or even completely missed instances. In hindsight, these results seem logical, but we believe that it makes sense to confirm even expected assumptions with data. For example, one limitation of TIDE is that tests are performed separately. If two methods make similar amounts of localization errors, it remains unclear if they are actually missing the same instances or not. In consequence, future work should also focus on improving test methods and evaluation frameworks.

\newpage

\section{Conclusion}\label{sec:conclusion}

In this work, we contribute a comprehensive and standardized comparison of deep learning architectures for object detection and instance segmentation with a focus on model robustness and out-of-distribution (ood) generalization. To this end, we retrain more than 275 models on MS-COCO with an updated and standardized set of hyperparameters. The results are improved baselines, covering many influential backbone architectures and detection frameworks. For every baseline model, we report missing data for robustness and ood generalization benchmarks and release additional metrics in the form of a longitudinal perspective and a TIDE error analysis. Our experiments are structured as a decomposition of vision backbones and detection frameworks, followed by an ablation of scale and compositional performance. To provide context for our results, we ablate the effect of random seeds for a selection of models.

As a result of our exploration, we find that the choice of backbone architecture and detection algorithm is not only key to model robustness, but can also significantly improve ood generalization without additional pre-training, see \Cref{fig:figure_one}. In general, specialized Vision Transformer and hybrid architectures perform best, but details matter a lot. For instance, improved Convolutional Neural Networks such as Robust-ResNet indicate that robustness and ood generalization do not necessarily depend on strong in-distribution performance. Overall, our study can be used in two ways. Either as a solid foundation for future architecture research or as a reference context for the evaluation of complementary approaches, such as advanced data augmentation.

\subsubsection*{Broader Impact Statement}

Our study provides a comprehensive system-level comparison of deep learning methods by presenting numerous previously unknown performance metrics for four common robustness and ood benchmarks. The main goal of this study is to provide researchers with a solid data foundation that can help them allocate resources more effectively for future research projects. However, our study should not be mistaken for a compliance ready analysis or used as evidence of reliability in safety-critical real-world deployment. Benchmarks are limited by design and can only partially, but never fully, capture the complexity of the real world.

\subsubsection*{Acknowledgments}

Training and evaluation runs were performed mostly on the national supercomputer Vulcan at the High Performance Computing Center Stuttgart (HLRS) under the grant number ROBVIS/44278. Additional runs including development and ablations have been conducted on the HdM IAAI Deep Learning cluster. We thank both institutions for the technical support and the HdM AI-Lab for initial review and discussion. In total, $\approx 10k+$ node-hours have been used to train and evaluate the models in this work.

\bibliography{Robvis}
\bibliographystyle{tmlr}

\newpage
\appendix
\section*{Appendix}

\section{Introduction}\label{subsec:appendix_introduction}

\bgroup
\begin{table}[h!]
\def\arraystretch{1.25}  
\caption{\small \textbf{Detailed results for the right plot in \autoref{fig:figure_one}.} Highlighted models in bold are trained by us. The ViTDet models are trained and evaluated on $1024\times1024$ images with padding and use the improved Cascade Mask R-CNN version to which we refer as v2 (see \Cref{subsec:appendix_implementation_details} for details). The EfficientDet-D5 models use $1280\times1280$ images with padding. Our models are trained on $1024\times1024$ images with padding and evaluated with the shortest edge $800$ protocol. In comparison, DETA Swin-L and Plain-DETR with ViT-7B (frozen DINOv3 backbone) are trained (and evaluated) on images with a shortest edge base size that is $1.5\times$ ($\dag$) and $2.5\times$ ($\ddag$) larger. Note that for DINOv3, we evaluate the shortest edge 1536 version, as reported in Appendix D9 in \cite{simeoni_dinov3_2025}.}
\label{tab:figure_one_details}
\begin{center}
\resizebox{\columnwidth}{!}{%
\begin{tabular}{l|l|c|l|c|c|cc|cc|cc|}
 \toprule
 \multicolumn{3}{l}{\textbf{Landscape of Object Detection Methods}} &
 \multicolumn{9}{r}{
 Pre-Training Method: \textbf{\color[HTML]{6495ED}{\ding{108}}} \textbf{Supervised} \textbf{\color[HTML]{FFD700}{\ding{108}}} \textbf{MAE} \textbf{\color[HTML]{FF4500}{\ding{108}}} \textbf{DINOv3}} \\
 \midrule
 \multirow{2}{*}{Backbone} & \multirow{2}{*}{Framework} & \multirow{2}{*}{Params} & \multirow{2}{*}{Pre-Training I} & \multirow{2}{*}{Pre-Training II} & \multicolumn{1}{c|}{MS COCO} & \multicolumn{2}{c|}{COCO-O} & \multicolumn{2}{c|}{COCO-C} & \multicolumn{2}{c|}{OCS-COCO (o)} \\
 & & & & & $AP^b$ & $AP^b_{ood}$ & $ER$ &  $mPC^b$ &  $rPC^b$ &  $mPC^b$ &  $rPC^b$ \\
 \hline
 $\ddag$ ViT-7B \ding{100}      & Plain-DETR      & 6.9 (B) & \textbf{\color[HTML]{FF4500}{\ding{108}}} LVD-1689M & \textbf{\color[HTML]{6495ED}{\ding{108}}} Objects365 & 65.4 & 66.3 & 36.9 & 55.0 & 84.1 & 51.4 & 78.6 \\
 $\dag$ Swin-L      & DETA            & 0.2 (B) & \textbf{\color[HTML]{6495ED}{\ding{108}}} IN21K & \textbf{\color[HTML]{6495ED}{\ding{108}}} Objects365 & 62.9 & 48.5 & 20.2 & 46.3 & 73.7 & 43.9 & 69.8 \\
 \hdashline
 \bfseries TransNeXt-B & \bfseries Align-DETR      & \bfseries 0.1 (B) & \textbf{\color[HTML]{6495ED}{\ding{108}}} \bfseries IN1K & -- & \bfseries 59.0 & \bfseries 42.2 & \bfseries 15.6 & \bfseries 44.3 &  \bfseries 75.0 & \bfseries 41.3 & \bfseries 69.9 \\
 ViTDet-H    &  Cascade Mask R-CNN (v2) &  0.7 (B) &  \textbf{\color[HTML]{FFD700}{\ding{108}}} IN1K &  -- &  58.7 &  36.4 &  10.0 &  43.3 &  73.6 &  40.7 & 69.4 \\
 ViTDet-L    & Cascade Mask R-CNN (v2) & 0.4 (B) & \textbf{\color[HTML]{FFD700}{\ding{108}}} IN1K & -- & 57.6 &  33.0 & 7.0 & 41.7 & 72.3 & 39.6 & 68.8 \\
 EfficientNet-B5 & EfficientDet-D5 & 34 (M)  & \textbf{\color[HTML]{6495ED}{\ding{108}}} IN1K & +Det-AdvProp & 52.2 & 30.8 & 7.3 & 35.0 & 67.1 & -- & -- \\
 EfficientNet-B5 & EfficientDet-D5 & 34 (M)  & \textbf{\color[HTML]{6495ED}{\ding{108}}} IN1K & -- & 51.2 & 28.5 & 5.4 & 31.4 & 61.3 & -- & -- \\
 \bfseries TransNeXt-T & \bfseries Mask R-CNN      & \bfseries 48 (M)  & \textbf{\color[HTML]{6495ED}{\ding{108}}} \bfseries IN1K & -- & \bfseries 52.1 & \bfseries 31.8 &  \bfseries 8.4 & \bfseries 36.7 & \bfseries 70.5 & \bfseries 37.1 & \bfseries 71.3 \\
 \bfseries DAT-T++     & \bfseries Mask R-CNN      & \bfseries 44 (M)  & \textbf{\color[HTML]{6495ED}{\ding{108}}} \bfseries IN1K & -- & \bfseries 50.8 & \bfseries 30.6 &  \bfseries 7.8 & \bfseries 36.2 & \bfseries 71.3 & \bfseries 36.1 & \bfseries 71.1 \\
 \bfseries ResNet-50   & \bfseries Mask R-CNN      & \bfseries 44 (M)  & \textbf{\color[HTML]{6495ED}{\ding{108}}} \bfseries IN1K & -- & \bfseries 44.3 & \bfseries 19.0 & \bfseries -1.0 & \bfseries 23.2 & \bfseries 52.4 & \bfseries 25.4 & \bfseries 57.4 \\
\end{tabular}}
\end{center}
\end{table}
\egroup

\section{Method}

\subsection{Hyperparameter Search}\label{subsec:appendix_hyperparamater}

In \Cref{tab:hyperparameter_search} we display the results of our \textbf{community-guided hyperparameter search}. We start from well-known reference baselines (highlighted in blue) and explore different combinations and updates for a classic Mask R-CNN model with Feature Pyramid Network and ResNet-50 backbone. \texttt{Torchvision} settings are closest to the original Mask R-CNN setup of \cite{he_mask_2017}. The performance of the highlighted \texttt{MMDetection} and \texttt{Detectron 2} models is often used as a reference in publications. Regarding additional optimizer and learning rate schedules, we only examine the Swin-Transformer configuration described in \cite{liu_swin_2021}. It has become a de-facto standard in the object detection literature and uses the AdamW \citep{loshchilov_decoupled_2019} optimizer instead of Stochastic Gradient Descent with momentum. This choice is clearly the most limiting dimension in our hyperparameter search. Ideally, a much broader and separate search should be conducted per model architecture. Since our final training setup improves almost all methods in the literature (see \Cref{subsec:appendix_literature_comparison}), we accept this limitation to invest more computing resources in our main study. The weight initialization versions v1 and v2 refer to the ResNet-50 weights in \texttt{Torchvision}. The v2 version was developed in \cite{vryniotis_how_2021} and \cite{wightman_resnet_2021}. The default data augmentation strategies in \texttt{MMDetection} and \texttt{Detectron 2} implement similar basic multi-scale settings. For DETR, \cite{carion_end--end_2020} used a stronger multi-scale version that includes random cropping. The Large Scale Jitter (LSJ) strategy \citep{ghiasi_simple_2021} is similar in effect, but samples from a continuous instead of a predefined range. We ablate three popular variants of Batch Normalization: \textit{synchronized} tracks the correct batch statistics and updates the scale and shift parameters, \textit{eval} only updates the scale and shift parameters (popular in \texttt{MMDetection}) and \textit{frozen} keeps everything fixed to the values learned during pre-training (FrozenBatchNorm). Our best-performing baseline achieves an improvement of $+3.4$ $AP^b$ compared to existing reference weights. All models in our main study (except AdaMixer) are trained with these settings.

\bgroup
\begin{table}[t!]
\def\arraystretch{1.25}  
\caption{\small \textbf{Community-guided Hyperparameter Search:} Models are sorted by $AP^b$ performance. Highlighted in blue are the default settings of \texttt{MMDetection}, \texttt{Detectron 2} and \texttt{Torchvision}. In comparison, we achieve $+3.4$ $AP^b$.}
\label{tab:hyperparameter_search}
\begin{center}
\resizebox{\columnwidth}{!}{%
\begin{tabular}{|c|c|c|c|c|c|c|c|c|c|c|c|c|}
\toprule
\multicolumn{12}{l}{\textbf{Mask R-CNN with Feature Pyramid Network and ResNet-50}} \\
 \midrule
\multicolumn{3}{|c|}{MS COCO} & Weight & Optimizer & Learning Rate & Number of & Data & \multicolumn{3}{c|}{Random Seed} & Batch & Mixed Precision \\
 $AP^b$ & $AP^m$ & $AP^o$ & Initialization & Algorithm & Schedule & Epochs & Augmentation & Model & Shuffle & Data & Normalization &  \\
 \hline
{\cellcolor[HTML]{F8D2A3}} \bfseries 44.3 & {\cellcolor[HTML]{F8D2A3}} \bfseries 40.6 & {\cellcolor[HTML]{F8D2A3}} \bfseries 25.9 & \bfseries IN1K v2 & \bfseries AdamW & \bfseries Swin & \bfseries 36 & \bfseries LSJ & \bfseries 0 & \bfseries 0 & \bfseries 0 & \bfseries synchronized & \bfseries -- \\
{\cellcolor[HTML]{F7D5AC}} 44.0 & {\cellcolor[HTML]{F7D9B4}} 40.3 & {\cellcolor[HTML]{F7D9B4}} 25.7 & IN1K v2 & AdamW & Swin & 36 & LSJ & 0 & 0 & 0 & synchronized & automatic \\
{\cellcolor[HTML]{F7D9B4}} 43.9 & {\cellcolor[HTML]{F7D5AC}} 40.3 & {\cellcolor[HTML]{F7D5AC}} 25.8 & IN1K v2 & AdamW & Swin & 36 & LSJ & 1 & 0 & 0 & synchronized & -- \\
{\cellcolor[HTML]{F6DCBD}} 43.9 & {\cellcolor[HTML]{F6DCBD}} 40.1 & {\cellcolor[HTML]{F6DCBD}} 25.6 & IN1K v2 & AdamW & Swin & 36 & LSJ & 2 & 0 & 0 & synchronized & -- \\
{\cellcolor[HTML]{F6DFC5}} 43.3 & {\cellcolor[HTML]{F5E3CD}} 39.7 & {\cellcolor[HTML]{F6DFC5}} 25.2 & IN1K v1 & AdamW & Swin & 36 & LSJ & 0 & 0 & 0 & synchronized & automatic \\
{\cellcolor[HTML]{F5E3CD}} 43.3 & {\cellcolor[HTML]{F6DFC5}} 39.7 & {\cellcolor[HTML]{F5E3CD}} 25.1 & IN1K v2 & AdamW & Swin & 36 & LSJ & 0 & 0 & 0 & frozen & -- \\
{\cellcolor[HTML]{F4E6D6}} 43.3 & {\cellcolor[HTML]{F4EADE}} 39.6 & {\cellcolor[HTML]{F4EADE}} 25.1 & IN1K v1 & AdamW & Swin & 36 & LSJ & 2 & 0 & 0 & synchronized & -- \\
{\cellcolor[HTML]{F4EADE}} 43.3 & {\cellcolor[HTML]{F3EDE7}} 39.6 & 24.9 & IN1K v1 & AdamW & Swin & 36 & LSJ & 0 & 0 & 0 & synchronized & -- \\
{\cellcolor[HTML]{F3EDE7}} 43.2 & {\cellcolor[HTML]{F4E6D6}} 39.6 & {\cellcolor[HTML]{F3EDE7}} 24.9 & IN1K v1 & AdamW & Swin & 36 & LSJ & 1 & 0 & 0 & synchronized & -- \\
{\cellcolor[HTML]{F3F0EE}} 43.1 & 39.5 & 24.8 & IN1K v1 & AdamW & Swin & 36 & LSJ & 0 & 0 & 0 & eval & -- \\
\hdashline
43.1 & {\cellcolor[HTML]{F3F0EE}} 39.5 & {\cellcolor[HTML]{F3F0EE}} 24.9 & IN1K v2 & AdamW & Swin & 36 & LSJ & 0 & 0 & 0 & eval & -- \\
42.9 & 39.5 & {\cellcolor[HTML]{F4E6D6}} 25.1 & IN1K v2 & AdamW & Swin & 36 & LSJ & 0 & 0 & 0 & eval & automatic \\
42.4 & 38.3 & 24.3 & IN1K v1 & AdamW & Swin & 36 & DETR & 0 & 0 & 0 & eval & -- \\
42.3 & 38.4 & 24.4 & IN1K v2 & AdamW & Swin & 36 & DETR & 0 & 0 & 0 & eval & -- \\
41.6 & 38.3 & 23.8 & IN1K v1 & AdamW & Swin & 36 & LSJ & 0 & 0 & 0 & frozen & -- \\
41.2 & 37.3 & 22.8 & IN1K v1 & SGD & MMDetection & 36 & LSJ & 1 & 0 & 0 & synchronized & -- \\
41.0 & 37.1 & 22.8 & IN1K v1 & SGD & MMDetection & 36 & LSJ & 0 & 0 & 0 & synchronized & -- \\
41.0 & 37.2 & 22.6 & IN1K v1 & SGD & MMDetection & 36 & LSJ & 2 & 0 & 0 & synchronized & -- \\
{\cellcolor[HTML]{CBD4E4}} \bfseries 40.9 & {\cellcolor[HTML]{CBD4E4}} \bfseries 37.0 & {\cellcolor[HTML]{CBD4E4}} \bfseries 23.1 & {\cellcolor[HTML]{CBD4E4}} \bfseries IN1K v1 & {\cellcolor[HTML]{CBD4E4}} \bfseries SGD & {\cellcolor[HTML]{CBD4E4}} \bfseries MMDetection & {\cellcolor[HTML]{CBD4E4}} \bfseries 36 & {\cellcolor[HTML]{CBD4E4}} \bfseries MMDetection & {\cellcolor[HTML]{CBD4E4}} \bfseries 0 & {\cellcolor[HTML]{CBD4E4}} \bfseries 0 & {\cellcolor[HTML]{CBD4E4}} \bfseries 0 & {\cellcolor[HTML]{CBD4E4}} \bfseries eval & {\cellcolor[HTML]{CBD4E4}} \bfseries -- \\
40.9 & 37.4 & 23.8 & IN1K v2 & AdamW & Swin & 36 & MMDetection & 0 & 0 & 0 & eval & -- \\
{\cellcolor[HTML]{CBD4E4}} \bfseries 40.9 & {\cellcolor[HTML]{CBD4E4}} \bfseries 36.9 & {\cellcolor[HTML]{CBD4E4}} \bfseries 23.0 & {\cellcolor[HTML]{CBD4E4}} \bfseries IN1K v1 & {\cellcolor[HTML]{CBD4E4}} \bfseries SGD & {\cellcolor[HTML]{CBD4E4}} \bfseries Detectron 2 & {\cellcolor[HTML]{CBD4E4}} \bfseries 37 & {\cellcolor[HTML]{CBD4E4}} \bfseries Detectron 2 & {\cellcolor[HTML]{CBD4E4}} \bfseries 0 & {\cellcolor[HTML]{CBD4E4}} \bfseries 0 & {\cellcolor[HTML]{CBD4E4}} \bfseries 0 & {\cellcolor[HTML]{CBD4E4}} \bfseries eval & {\cellcolor[HTML]{CBD4E4}} \bfseries -- \\
40.8 & 37.3 & 23.5 & IN1K v1 & AdamW & Swin & 36 & MMDetection & 0 & 0 & 0 & eval & -- \\
40.6 & 36.4 & 22.7 & IN1K v1 & SGD & MMDetection & 36 & DETR & 0 & 0 & 0 & eval & -- \\
40.5 & 36.9 & 22.6 & IN1K v1 & SGD & MMDetection & 36 & LSJ & 0 & 0 & 0 & frozen & -- \\
40.1 & 36.5 & 22.4 & IN1K v1 & SGD & MMDetection & 36 & LSJ & 0 & 0 & 0 & eval & -- \\
39.2 & 35.4 & 21.8 & IN1K v1 & SGD & MMDetection & 36 & Horizontal Flip & 0 & 0 & 0 & eval & -- \\
{\cellcolor[HTML]{CBD4E4}} \bfseries 39.0 & {\cellcolor[HTML]{CBD4E4}} \bfseries 35.3 & {\cellcolor[HTML]{CBD4E4}} \bfseries 21.7 & {\cellcolor[HTML]{CBD4E4}} \bfseries IN1K v1 & {\cellcolor[HTML]{CBD4E4}} \bfseries SGD & {\cellcolor[HTML]{CBD4E4}} \bfseries Torchvision & {\cellcolor[HTML]{CBD4E4}} \bfseries 26 & {\cellcolor[HTML]{CBD4E4}} \bfseries Horizontal Flip & {\cellcolor[HTML]{CBD4E4}} \bfseries 0 & {\cellcolor[HTML]{CBD4E4}} \bfseries 0 & {\cellcolor[HTML]{CBD4E4}} \bfseries 0 & {\cellcolor[HTML]{CBD4E4}} \bfseries eval & {\cellcolor[HTML]{CBD4E4}} \bfseries -- \\
38.6 & 35.8 & 22.0 & random & AdamW & Swin & 36 & LSJ & 0 & 0 & 0 & synchronized & -- \\
37.8 & 34.7 & 21.9 & IN1K v2 & AdamW & Swin & 36 & Horizontal Flip & 0 & 0 & 0 & eval & -- \\
36.7 & 33.7 & 21.2 & IN1K v1 & AdamW & Swin & 36 & Horizontal Flip & 0 & 0 & 0 & eval & -- \\
34.0 & 32.0 & 19.0 & random & AdamW & Swin & 36 & LSJ & 0 & 0 & 0 & eval & -- \\
30.7 & 28.5 & 16.8 & IN1K v2 & SGD & MMDetection & 36 & Horizontal Flip & 0 & 0 & 0 & eval & -- \\
30.5 & 28.4 & 16.7 & IN1K v2 & SGD & MMDetection & 36 & MMDetection & 1 & 0 & 1 & eval & -- \\
30.5 & 28.3 & 16.7 & IN1K v2 & SGD & MMDetection & 36 & MMDetection & 0 & 0 & 0 & eval & -- \\
29.5 & 27.1 & 16.0 & IN1K v2 & SGD & MMDetection & 36 & DETR & 0 & 0 & 0 & eval & -- \\
28.1 & 26.4 & 15.1 & IN1K v2 & SGD & MMDetection & 36 & LSJ & 0 & 0 & 0 & eval & -- \\
28.0 & 26.3 & 15.1 & IN1K v2 & SGD & MMDetection & 36 & LSJ & 0 & 0 & 0 & eval & -- \\
19.1 & 18.6 & 9.9 & random & SGD & MMDetection & 36 & LSJ & 0 & 0 & 0 & eval & -- \\
\end{tabular}
}
\end{center}
\end{table}
\egroup

\begin{figure}[h!]
\centering
\includegraphics[width=\linewidth]{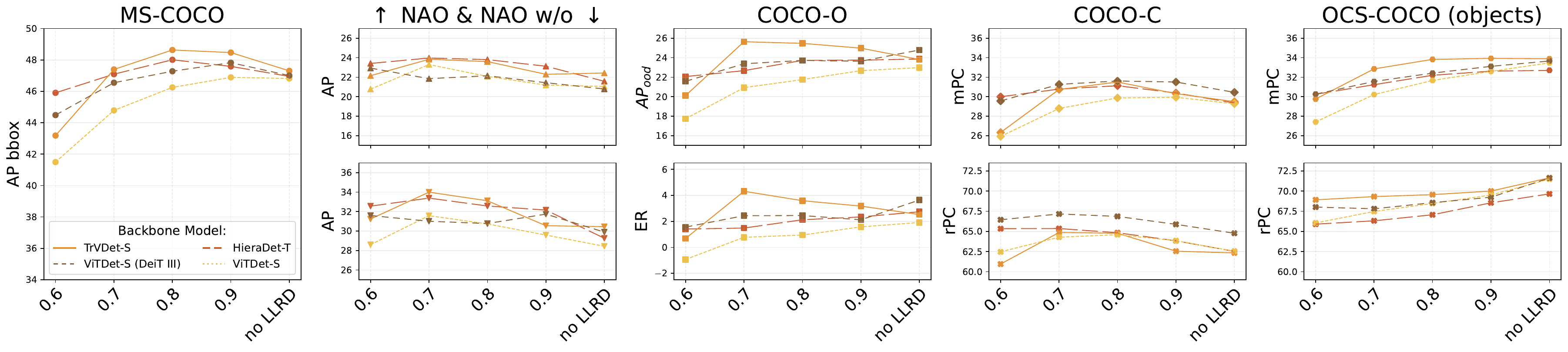}
\caption{\small\textbf{Optimizing layer-wise learning rate decay (LLRD) for small ViT models}. For the main study, we select the best performing setting on MS-COCO per model.}
\label{fig:LLRD}
\end{figure}

\begin{figure}[h!]
\centering
\includegraphics[width=\linewidth]{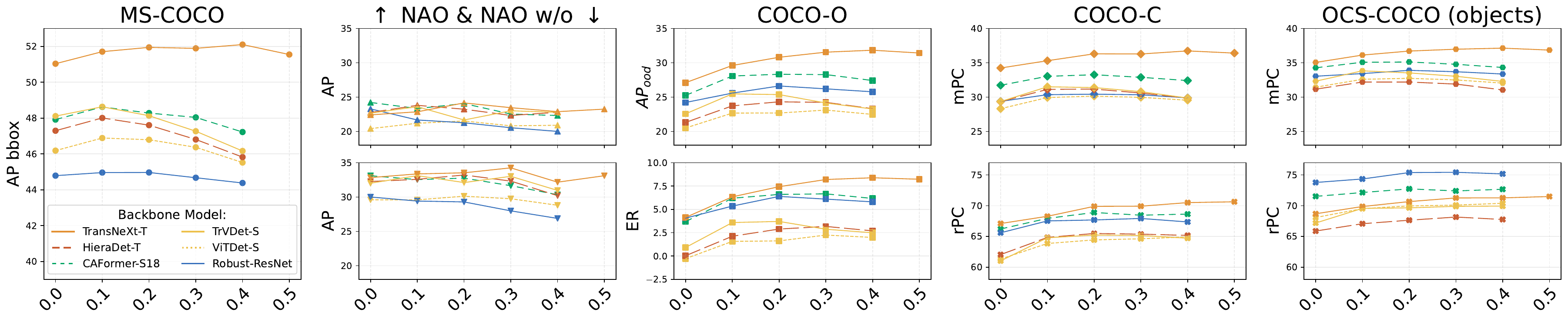}
\caption{\small\textbf{Optimizing drop-path (stochastic depth) rates for models without reference configuration.} For the main study, we select a value of $0.1$ as default for these models which is optimal on MS-COCO. Please note that TransNeXt-T is displayed as a control to understand the interplay of architecture and drop-path. It was introduced with a value of $0.4$ in the literature and we keep this version in our main study.}
\label{fig:drop_path}
\end{figure}

\clearpage
In \Cref{fig:LLRD} we search for optimal values of layer-wise learning rate decay for small ViT models that have no reference configuration in the literature. In the main study, we select the models that perform best on MS-COCO and use $0.8$ for HieraDet-T and TrVDet-S, $0.9$ for ViTDet-S (Deit-III) and $1.0$ (no LLRD) for ViTDet-S. We also ran sanity-checks for ConvNeXtT, ConvNeXt-v2-T, VRKWV-Adapter-S and HorNet-T without LLRD to ensure that values from the literature are optimal (results are not displayed for clarity but available in the code release). Similarly, we investigate drop-path (stochastic depth) rates in \Cref{fig:drop_path} and use a value of $0.1$ for all models without reference configuration in the main study. Please note that both search spaces are not exhaustive and can not replace a complete hyperparameter optimization for an individual model.

\subsection{Evaluation Protocol}\label{subsec:appendix_evaluation_protocol}

In \autoref{tab:correc_eval}, we display two cases of incorrect evaluation that result in misleading or exaggerated conclusions. Both errors are non-trivial to find and went undetected through per-review at high-ranking conference.

First, \cite{theodoridis_trapped_2022} report that in OCS-COCO, bottom-up methods such as SOLOv2 \citep{wang_solov2_2020} outperform other frameworks on medium and large objects. With correct evaluation, we find that the gap for medium and large objects is less pronounced than reported, and in fact much larger for small instances, reversing the conclusion. The evaluation mistake is rooted in the size assignment of \texttt{pycocotools}. More precisely, the area size of a prediction will always be calculated from the bounding box, regardless of the selected IoU type. Unmatched predictions with an area outside the predefined ranges for $APs$, $APm$ and $APl$ will be ignored for each metric. For that reason, \texttt{Detectron 2} and \texttt{MMDetection} silently remove box predictions to evaluate segmentation scores based on the area of the predicted masks. Not removing box predictions is usually not a serious mistake, but unfortunately, the official implementation of SOLOv2 adds zeroed bounding boxes to its mask predictions to prevent runtime errors. Since \cite{theodoridis_trapped_2022} performed their segmentation evaluation directly in \texttt{pycocotools} and without dropping the fake bounding boxes, their reported values for SOLOv2 for $APs$, $APm$ and $APl$ are incorrect and the conclusion misleading.

Second, \cite{mao_coco-o_2023} report that in COCO-O, ``the most effectively robust detector ViTDet-H \citep{li_exploring_2022}, which is trained on standard data (COCO, ImageNet-1K), achieves merely 7.885 [ER] and even cannot enter the top 10 of the ranking list''. Unfortunately, the authors relate the scores of two different and bugged evaluation protocols ($34.3$ $AP^b_{ood}$ $-$ $0.45\times58.7$ $AP^b$ $\to 7.885$ $ER$). Originally, ViTDet models were evaluated with a fixed image size of $1024\times1024$. For that reason, the nested configuration hierarchy in \texttt{Detectron 2} includes an argument \texttt{square\_pad=1024} as part of its \texttt{SimpleFeaturePyramid} implementation. Despite the name, this setting will also crop larger images and, therefore, switching to the shortest edge $800\times1333$ protocol without deactivating it will produce incorrect results. After correction, ViTDet-H still remains outside the top 10 of COCO-O, but performs much better than reported. We use the correct fixed-size (FS) setting $1024\times1024$ as a reference in our study.

\bgroup
\begin{table}[h!]
\def\arraystretch{1.25}  
\caption{\small\textbf{Two examples of incorrect evaluation:} We use the same models as in the original studies. The detectors in the top segment all use a ResNet-50 model as backbone. ViTDet-H in the bottom segment uses the improved Cascade Mask R-CNN (v2) detector. Please note that the exact MS-COCO $AP_b$ for ViTDet-H (FS $1024 \times 1024$) is $58.745$ and rounds to $58.7$ in \Cref{tab:figure_one_details} and \Cref{fig:figure_one}. For a detailed explanations of the evaluation mistakes please see the main text.}
\begin{center}
\resizebox{\columnwidth}{!}{%
\begin{tabular}{l|l|cc|cc|cc|cc|cccc}
 \toprule
 \multirow{1}{*}{Method} & \multirow{1}{*}{Evaluation Details} & \multicolumn{2}{c|}{MS COCO} & NAO & w/o & \multicolumn{2}{c|}{COCO-O} & \multicolumn{2}{c|}{COCO-C} & \multicolumn{4}{c}{OCS-COCO (o)} \\
 & & $AP^b$ & $AP^m$ & $AP^b$ & $AP^b$ & $AP^b_{ood}$ & $ER$ & $mPC^b$ & $rPC^b$ & $rPC^m$ &  $rPC_S^m$ & $rPC_M^m$ & $rPC_L^m$ \\
 \hline
 Mask R-CNN &  & 40.97 & 37.15 & 21.12 & 26.96 & 18.97 & 0.53 & 20.26 & 49.44  & 59.74 & 35.16 & 56.95 & 71.97 \\
 Cascade Mask R-CNN& & 44.32 & 38.43 & 22.24 & 28.48 & 20.43 & 0.49 & 22.12 & 49.9 & 60.17 & 34.5 & 57.16 & 73.48 \\
 SOLO v2 & segm area: mask & 38.31 & 37.55 & 16.8 & 24.33 & 17.48 & 0.24 & 19.49 & 50.88 & \bfseries 63.42 & \bfseries 41.04 & \bfseries 58.31 & \bfseries 72.6 \\
 SOLO v2 & segm area: bbox & - & - & - & - & - & - & - & - & 63.42 & 42.58 & 58.89 & 71.8 \\
 SOLO v2 & segm area: zeros & - & - & - & - & - & - & - & - & \bfseries 63.42 & \bfseries 35.55 & \bfseries 73.27 & \bfseries 84.79 \\
\hline
\hline
ViTDet-H & FS 1024x1024        & \bfseries 58.75 & 50.96 & 28.99 & 41.96 & 36.42 & 9.98 & 43.26 & 73.64 & 69.91 & 41.10 & 69.58 & 85.89 \\
 ViTDet-H & SE 800,1333 wrong & 51.87 & 45.72 & 25.12 & 37.02 & \bfseries 34.31 & 10.97 & 37.96 & 73.17 & 68.76 & 39.15 & 68.48 & 87.08 \\
 ViTDet-H & SE 800,1333 correct & 58.05 & 50.52 & 28.17 & 40.82 & 36.30 & 10.18 & 42.33 & 72.91 & 68.46 & 38.59 & 68.12 &  86.03 \\
\end{tabular}}
\end{center}
\label{tab:correc_eval}
\end{table}
\egroup

\subsection{Model Selection}\label{subsec:appendix_model_selection}

In table \Cref{tab:skipped_methods}, we list additional methods we considered but did not adopt, including the reasons for our decision, sorted by increasing effort (from left to right). With more time and resources, each of them can be adopted. Please note that we do not claim completeness and that this work is not a systematic survey. For instance, we decided to exclude efficient and real-time methods because they are developed in a (mostly) separate line of research and require optimization settings that would crucially violate our fixed training recipe. Consequently, we skipped Efficient-Net \citep{tan_efficientnet_2019}, Mobile-ViT \citep{mehta_mobilevit_2022} and MobileNet \citep{howard_mobilenets_2017, sandler_mobilenetv2_2018, howard_searching_2019, qin_mobilenetv4_2024}, the YOLO series \citep{redmon_you_2016, redmon_yolo9000_2017, wang_scaled-yolov4_2021, wang_yolov7_2023, wang_yolov9_2024, wang_yolov10_2024} and DETR based real-time methods (see \Cref{subsec:model_background}).

\bgroup
\begin{table}[t!]
\def\arraystretch{1.25}  
\caption{\small \textbf{Methods for future work:} We list additional methods we considered but did not adopt, including the reasons for our decision, sorted by increasing effort (from left to right). With time and resources, each can be adopted.}
\label{tab:skipped_methods}
\begin{center}
\resizebox{\columnwidth}{!}{%
\begin{tabular}{l|l|l|l|l|l|}
 \toprule
No Code Release & No pre-trained Weights (IN1K or IN21K) & No Small Model Version & No Detection Code & Requires Major Code Port & No Computing Resources Left \\
\hline
MixFormer \citep{chen_mixformer_2022}  & LongViT \citep{wang_when_2023} & RepLKNet \citep{ding_scaling_2022} & PiT \citep{heo_rethinking_2021}                & BMask \citep{cheng_boundary-preserving_2020} & EfficientFormerV2 \citep{li_rethinking_2023} \\
UViT \citep{chen_simple_2022}          & RMT \citep{fan_rmt_2024}       &                                    & MLP-Mixer \citep{tolstikhin_mlp-mixer_2021}    & BCNet \citep{ke_deep_2021} & MambaVision \citep{hatamizadeh_mambavision_2025} \\
LCANets \citep{teti_lcanets_2022}      &                                &                                    & EfficientNetV2 \citep{tan_efficientnetv2_2021} & RefineMask \citep{zhang_refinemask_2021} & Efficient VMamba \citep{pei_efficientvmamba_2025} \\
Discrete ViT \citep{mao_discrete_2022} &                                &                                    & ConViT \citep{dascoli_convit_2021}             & H-DETR \citep{jia_detrs_2023} & DAMamba \citep{li_damamba_2026} \\
TORA-ViTs \citep{li_trade-off_2023}    &                                &                                    & LeViT \citep{graham_levit_2021}                & Plain-DETR \citep{lin_detr_2023} & \\
                                       &                                &                                    & PatchConvNet \citep{touvron_augmenting_2021}   & CenterNet++ \citep{duan_centernet_2024} & \\
                                       &                                &                                    & RVT \citep{mao_towards_2022}                   & & \\
                                       &                                &                                    & FastViT \citep{anasosalu_vasu_fastvit_2023}    & & \\
                                       &                                &                                    & VAN \citep{guo_visual_2023}                    & & \\
                                       &                                &                                    & Token Mixers \citep{wei_active_2023, huang_adaptive_2023} & & \\
                                       &                                &                                    & SG-Former \citep{ren_sg-former_2023}           & & \\
                                       &                                &                                    & FlexiViT \citep{beyer_flexivit_2023}           & & \\
                                       &                                &                                    & ClusterFomer \citep{liang_clusterfomer_2023}   & & \\
                                       &                                &                                    & EfficientViT \citep{cai_efficientvit_2023}     & & \\
                                       &                                &                                    & MoaT \citep{yang_moat_2023}                    & & \\
                                       &                                &                                    & ResMLP \citep{touvron_resmlp_2023}             & & \\
                                       &                                &                                    & TAP-ADL \citep{guo_robustifying_2023}          & & \\
                                       &                                &                                    & InceptionNext \citep{yu_inceptionnext_2024}    & & \\
                                       &                                &                                    & Mamba-Reg \citep{wang_mamba-reg_2025}          & & \\

\end{tabular}}
\end{center}
\end{table}
\egroup

\newpage
\section{Robust Baselines}

\subsection{Training Setup}\label{subsec:appendix_training_setup}

In \Cref{tab:optim_schedules} we display the two optimizer settings and learning rate schedules that are used to train all models reported in the main study. Please not that \Cref{fig:figure_one} includes some methods that are not trained by us. For details about all settings used during the hyperparameter search explained in \Cref{subsec:appendix_hyperparamater} please see the configuration files in the code release.    

\bgroup
\begin{table}[h!]
\def\arraystretch{1.25}  
\caption{\small \textbf{Optimizer settings and learning rate schedules:} Except for AdaMixer, all models in this study are optimized with the Swin-Transformer settings as proposed by \cite{liu_swin_2021}. For AdaMixer, we ran extensive experiments but find the proposed settings of \cite{gao_adamixer_2022} to be essential to reproduce the original performance. Note that some backbone architectures were introduced with additional layer-wise learning rate decay. We ablated this choice in most cases and mark all methods that are finally trained with layer-wise learning rate decay accordingly.}
\label{tab:optim_schedules}
\begin{center}
\resizebox{0.8\columnwidth}{!}{%
\begin{tabular}{l|c|c}
 \toprule
 Source:               & \bfseries Swin-Transformer \citep{liu_swin_2021} & AdaMixer \citep{gao_adamixer_2022} \\
 \midrule
 Optimizer             & AdamW  & AdamW \\ 
 Betas                 & \num{0.9}/\num{0.999} & \num{0.9}/\num{0.999} \\ 
 Initial LR  & $1 \times 10^{-4}$ & $2.5 \times 10^{-5}$ \\ 
 Weight Decay          & $5 \times 10^{-2}$ &  $1 \times 10^{-4}$ \\ 
 LR Warm-Up            & $1 \times 10^{-3}$ over 1000 steps & $1 \times 10^{-3}$ over 500 steps \\ 
 LR Schedule           & multi-step decay schedule & multi-step decay schedule \\ 
 LR Decay Steps        & $\times 0.1$ at epochs 27 and 33 & $\times 0.1$ at epochs 24 and 33 \\ 
\hline
\end{tabular}}
\end{center}
\end{table}
\egroup

\subsection{Mean and Confidence Intervals of Random Seeds}\label{subsec:ci_random_seeds}

\begin{figure}[h!]
\centering
\includegraphics[width=\linewidth]{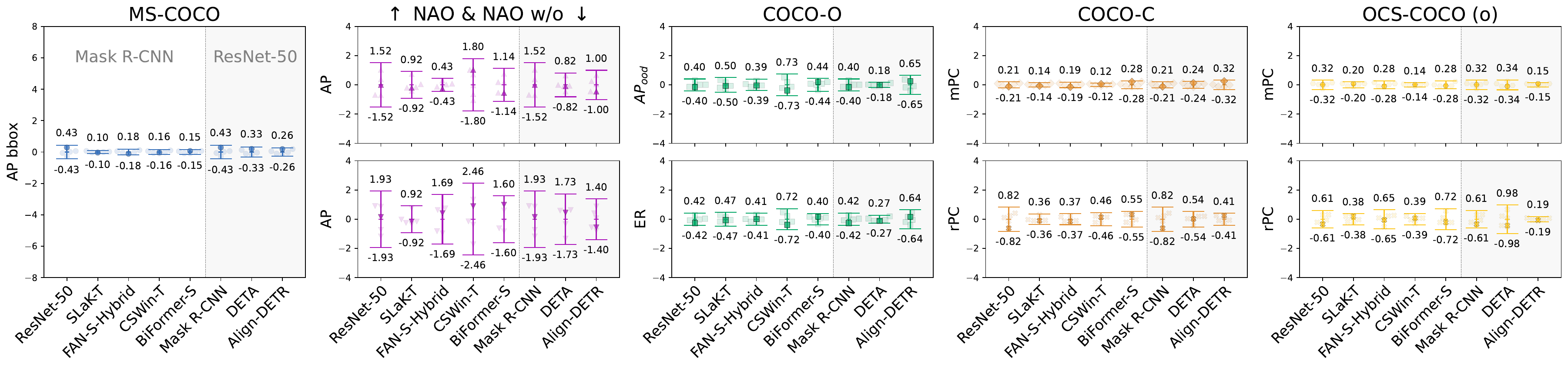}
\caption{\small\textbf{Performance distribution of five random seeds:} We display the $99\%$ confidence intervals of a Student's t-distribution for each method. This is the same figure as in the main study but mean centered.}
\label{fig:model_CI99_mean}
\end{figure}

Assuming a normal distribution for the effect of random seeding on training dynamics, we calculated and report sample means and confidence intervals based on a Student's t-distribution to account for the small sample size of only five random seeds per model. In \Cref{fig:model_CI99_mean} we display the mean centered equivalent to the figure from the main study. In \Cref{tab:noise_mean_moe} we report the estimated means and margin of errors per model and dataset. In \Cref{tab:noise_ci_span} we display the $95\%$ and $99\%$ CI span per model and dataset that are used to calculate the mean values in the main study.

\bgroup
\begin{table}[h!]
\def\arraystretch{1.25}  
\caption{\small \textbf{Sample Means and Margin of Error:} We report the mean and $\pm$ margin of error ($95\%$ / $99\%$) based on a Student’s t-distribution, estimated from five random seeds per method.}
\label{tab:noise_mean_moe}
\begin{center}
\resizebox{\columnwidth}{!}{%
\scriptsize
\begin{tabular}{l|c|cc|cc|cc|cc}
 \toprule
 \multirow{2}{*}{Mask R-CNN with:} & \multicolumn{1}{c|}{MS COCO} & NAO & w/o & \multicolumn{2}{c|}{COCO-O} & \multicolumn{2}{c|}{COCO-C} & \multicolumn{2}{c}{OCS-COCO (o)} \\
 & $AP^b$ & $AP^b$ & $AP^b$ & $AP^b$ & $ER$ &  $mPC^b$ &  $rPC^b$ &  $mPC^b$ &  $rPC^b$ \\ \hline
 ResNet-50  &  \textbf{43.99} $\pm$ 0.26 / 0.43 & \textbf{22.32} $\pm$ 0.92 / 1.52 & \textbf{29.22} $\pm$ 1.16 / 1.93 & \textbf{19.09} $\pm$ 0.24 / 0.40 & \textbf{-0.70} $\pm$ 0.26 / 0.42 & \textbf{23.31} $\pm$ 0.13 / 0.21 & \textbf{52.98} $\pm$ 0.50 / 0.82 & \textbf{25.40} $\pm$ 0.19 / 0.32 & \textbf{57.74} $\pm$ 0.37 / 0.61 \\ \hline
SLaK-T  &  \textbf{47.87} $\pm$ 0.06 / 0.10 & \textbf{23.07} $\pm$ 0.55 / 0.92 & \textbf{31.53} $\pm$ 0.55 / 0.92 & \textbf{25.49} $\pm$ 0.30 / 0.50 & \textbf{3.94} $\pm$ 0.28 / 0.47 & \textbf{32.97} $\pm$ 0.08 / 0.14 & \textbf{68.86} $\pm$ 0.22 / 0.36 & \textbf{32.60} $\pm$ 0.12 / 0.20 & \textbf{68.09} $\pm$ 0.23 / 0.38 \\ \hline
FAN-S-Hybrid  &  \textbf{49.17} $\pm$ 0.11 / 0.18 & \textbf{23.22} $\pm$ 0.26 / 0.43 & \textbf{32.60} $\pm$ 1.02 / 1.69 & \textbf{28.16} $\pm$ 0.24 / 0.39 & \textbf{6.03} $\pm$ 0.25 / 0.41 & \textbf{33.24} $\pm$ 0.12 / 0.19 & \textbf{67.60} $\pm$ 0.23 / 0.37 & \textbf{34.33} $\pm$ 0.17 / 0.28 & \textbf{69.82} $\pm$ 0.39 / 0.65 \\ \hline
CSWin-T  &  \textbf{49.23} $\pm$ 0.10 / 0.16 & \textbf{22.59} $\pm$ 1.08 / 1.80 & \textbf{32.04} $\pm$ 1.48 / 2.46 & \textbf{28.18} $\pm$ 0.44 / 0.73 & \textbf{6.02} $\pm$ 0.44 / 0.72 & \textbf{34.14} $\pm$ 0.07 / 0.12 & \textbf{69.34} $\pm$ 0.28 / 0.46 & \textbf{35.46} $\pm$ 0.09 / 0.14 & \textbf{72.04} $\pm$ 0.24 / 0.39 \\ \hline
BiFormer-S  &  \textbf{50.63} $\pm$ 0.09 / 0.15 & \textbf{23.08} $\pm$ 0.68 / 1.14 & \textbf{32.93} $\pm$ 0.97 / 1.60 & \textbf{30.26} $\pm$ 0.26 / 0.44 & \textbf{7.47} $\pm$ 0.24 / 0.40 & \textbf{34.96} $\pm$ 0.17 / 0.28 & \textbf{69.06} $\pm$ 0.33 / 0.55 & \textbf{36.62} $\pm$ 0.17 / 0.28 & \textbf{72.34} $\pm$ 0.43 / 0.72 \\ \hline \hline
ResNet-50 with: & & & & & & & & &  \\ \hline
Mask R-CNN  &  \textbf{43.99} $\pm$ 0.26 / 0.43 & \textbf{22.32} $\pm$ 0.92 / 1.52 & \textbf{29.22} $\pm$ 1.16 / 1.93 & \textbf{19.09} $\pm$ 0.24 / 0.40 & \textbf{-0.70} $\pm$ 0.26 / 0.42 & \textbf{23.31} $\pm$ 0.13 / 0.21 & \textbf{52.98} $\pm$ 0.50 / 0.82 & \textbf{25.40} $\pm$ 0.19 / 0.32 & \textbf{57.74} $\pm$ 0.37 / 0.61 \\ \hline
DETA  &  \textbf{52.55} $\pm$ 0.20 / 0.33 & \textbf{25.52} $\pm$ 0.49 / 0.82 & \textbf{35.43} $\pm$ 1.04 / 1.73 & \textbf{25.18} $\pm$ 0.11 / 0.18 & \textbf{1.54} $\pm$ 0.16 / 0.27 & \textbf{30.53} $\pm$ 0.15 / 0.24 & \textbf{58.11} $\pm$ 0.32 / 0.54 & \textbf{32.41} $\pm$ 0.21 / 0.34 & \textbf{61.69} $\pm$ 0.59 / 0.98 \\ \hline
Align-DETR  &  \textbf{53.57} $\pm$ 0.15 / 0.26 & \textbf{25.03} $\pm$ 0.60 / 1.00 & \textbf{35.03} $\pm$ 0.84 / 1.40 & \textbf{24.97} $\pm$ 0.39 / 0.65 & \textbf{0.86} $\pm$ 0.39 / 0.64 & \textbf{31.19} $\pm$ 0.19 / 0.32 & \textbf{58.22} $\pm$ 0.24 / 0.41 & \textbf{33.22} $\pm$ 0.09 / 0.15 & \textbf{62.01} $\pm$ 0.11 / 0.19 \\ \hline
\end{tabular}}
\end{center}
\end{table}
\egroup

\bgroup
\begin{table}[h!]
\def\arraystretch{1.25}  
\caption{\small \textbf{Individual and Mean Confidence Intervals:} We report the span of the confidence intervals ($95\%$ / $99\%$) per method that are used to calculate the mean CI spans used as practical recommendation in the main study.}
\label{tab:noise_ci_span}
\begin{center}
\resizebox{\columnwidth}{!}{%
\scriptsize
\begin{tabular}{l|c|cc|cc|cc|cc}
 \toprule
 \multirow{2}{*}{Mask R-CNN with:} & \multicolumn{1}{c|}{MS COCO} & NAO & w/o & \multicolumn{2}{c|}{COCO-O} & \multicolumn{2}{c|}{COCO-C} & \multicolumn{2}{c}{OCS-COCO (o)} \\
 & $AP^b$ & $AP^b$ & $AP^b$ & $AP^b$ & $ER$ &  $mPC^b$ &  $rPC^b$ &  $mPC^b$ &  $rPC^b$ \\ \hline
 ResNet-50  &  0.52 / 0.86 & 1.83 / 3.04 & 2.33 / 3.86 & 0.49 / 0.81 & 0.51 / 0.85 & 0.26 / 0.43 & 0.99 / 1.65 & 0.38 / 0.64 & 0.73 / 1.21 \\ \hline
SLaK-T  &  0.13 / 0.21 & 1.11 / 1.83 & 1.11 / 1.84 & 0.61 / 1.01 & 0.56 / 0.93 & 0.17 / 0.28 & 0.44 / 0.73 & 0.24 / 0.40 & 0.46 / 0.76 \\ \hline
FAN-S-Hybrid  &  0.22 / 0.36 & 0.52 / 0.87 & 2.04 / 3.38 & 0.48 / 0.79 & 0.49 / 0.82 & 0.23 / 0.38 & 0.45 / 0.75 & 0.34 / 0.56 & 0.78 / 1.30 \\ \hline
CSWin-T  &  0.20 / 0.33 & 2.17 / 3.60 & 2.96 / 4.91 & 0.88 / 1.47 & 0.87 / 1.44 & 0.15 / 0.25 & 0.55 / 0.91 & 0.17 / 0.28 & 0.47 / 0.78 \\ \hline
BiFormer-S  &  0.18 / 0.29 & 1.37 / 2.27 & 1.93 / 3.21 & 0.53 / 0.87 & 0.48 / 0.79 & 0.33 / 0.55 & 0.66 / 1.09 & 0.33 / 0.56 & 0.87 / 1.44 \\ \hline
mean 95\% / 99\% CI span & \bfseries  0.25 / 0.41 & \bfseries 1.40 / 2.32 & \bfseries 2.07 / 3.44 & \bfseries 0.60 / 0.99 & \bfseries 0.58 / 0.97 & \bfseries 0.23 / 0.38 & \bfseries 0.62 / 1.03 & \bfseries 0.29 / 0.49 & \bfseries 0.66 / 1.10 \\ \hline \hline
ResNet-50 with: & & & & & & & & &  \\ \hline
Mask R-CNN  &  0.52 / 0.86 & 1.83 / 3.04 & 2.33 / 3.86 & 0.49 / 0.81 & 0.51 / 0.85 & 0.26 / 0.43 & 0.99 / 1.65 & 0.38 / 0.64 & 0.73 / 1.21 \\ \hline
DETA  &  0.40 / 0.66 & 0.99 / 1.64 & 2.09 / 3.46 & 0.22 / 0.36 & 0.33 / 0.54 & 0.29 / 0.48 & 0.65 / 1.08 & 0.41 / 0.68 & 1.18 / 1.96 \\ \hline
Align-DETR  &  0.31 / 0.51 & 1.20 / 2.00 & 1.69 / 2.80 & 0.78 / 1.29 & 0.78 / 1.29 & 0.38 / 0.63 & 0.49 / 0.81 & 0.18 / 0.30 & 0.23 / 0.37 \\ \hline
mean 95\% / 99\% CI span & \bfseries  0.41 / 0.68 & \bfseries 1.34 / 2.22 & \bfseries 2.03 / 3.37 & \bfseries 0.49 / 0.82 & \bfseries 0.54 / 0.89 & \bfseries 0.31 / 0.51 & \bfseries 0.71 / 1.18 & \bfseries 0.32 / 0.54 & \bfseries 0.71 / 1.18
\end{tabular}}
\end{center}
\end{table}
\egroup

\subsection{Implementation Details}\label{subsec:appendix_implementation_details}

Over the years, a few upgrades have been proposed for Mask- and Cascade Mask R-CNN which are not always obvious in the literature. For instance, \cite{wu_group_2018} added convolutions to the classification and regression head. \mbox{\cite{li_benchmarking_2021, li_exploring_2022}} further upgraded the region proposal network and added additional normalization layers to train ViTDet models. In this work, we explicitly refer to this version as v2. Following \cite{li_benchmarking_2021}, we use synchronized BN instead of LayerNorm \citep{ba_layer_2016}. We find that it performs slightly better at an acceptable runtime cost in single-node training. The upgraded detection head was also used by \cite{liu_swin_2021} to train Swin-Transformer with Cascade Mask R-CNN. Since many publications re-use their code-base, we ablate this variant explicitly as v2s. Importantly, it does not contain the additional ViTDet upgrades, but instead replaces the L1 loss of the bounding box regression with class-aware, generalized Intersection over Union (GIoU) \citep{rezatofighi_generalized_2019} with a slightly higher parameter count.

Another implementation detail is that we initialize our HieraDet \citep{bolya_window_2024} model from IN1K Hiera \citep{ryali_hiera_2023} weights (MAE + Supervised), since no IN1K weights are available for HieraDet. The only difference between the models is the decomposed global and windowed positional bias embedding in HieraDet (Absolute Win). To obtain a decomposed representation, we simply apply the positional bias processing of HieraDet to the global positional bias of a pre-trained Hiera model, but in reverse. Everything else remains unchanged. Note that we also experimented with initialization from SAM 2 \citep{ravi_sam_2025} encoder checkpoints (slightly modified HieraDet). These models are pre-trained with the SA-1B dataset \citep{kirillov_segment_2023} and do not include relative positional bias (RPB) in order to utilize optimized attention implementations. After finetuning on MS-COCO, we find that both versions perform equally. For our main study, we use the version introduced by \cite{bolya_window_2024} (HieraDet with RPB) and initialize our model with Hiera weights (IN1K) as explained above.

\subsection{Non-Hierarchical Backbones: Simple Feature Pyramid vs. Feature Pyramid Network}\label{subsec:appendix_neck_ablation}

\begin{figure}[h!]
\centering
\includegraphics[width=\linewidth]{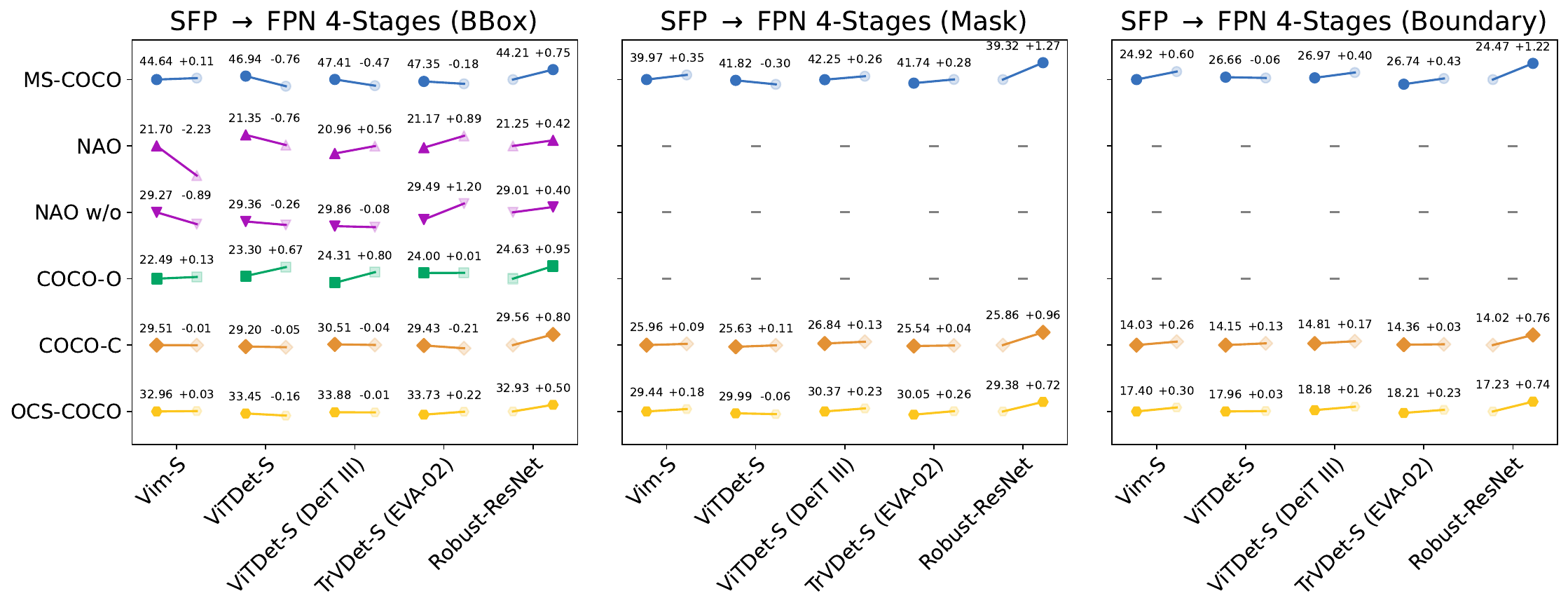}
\caption{\small\textbf{Comparison of SFP and FPN for non-hierarchical backbone models.} All models are trained with Mask R-CNN for 36 epochs. For each backbone, we display the SFP version left and FPN right. Models used in the main study are highlighted. Note that NAO, NAO w/o and COCO-O do not provide mask or boundary annotations. Please note that the ViTDet and TrVDet models displayed here are the versions trained without LLRD because this experiment was done before optimizing this setting per architecture. Note also that the no LLRD models displayed in \Cref{fig:LLRD} are re-runs and therefore slightly different.}
\label{fig:neck_ablation_sfp_fpn}
\end{figure}

In \Cref{fig:neck_ablation_sfp_fpn} we ablate the effect of replacing the Simple Feature Pyramid (SFP) with a full Feature Pyramid Network (FPN) for non-hierarchical models. Our comparison indicates that for ViT models, SFP as introduced by \cite{li_exploring_2022} works best on MS-COCO. For the CNN based Robust-ResNet, FPN works better. In all cases, non-hierarchical feature maps require up-sampling. Please note that we did not ablate ViLDet (xLSTM) due to resource constraints. For the main study, we use SFP for Vim and ViT models and FPN for Robust-ResNet. Please note that this is a limited comparison that should not be used as evidence in favor of SFP or FPN, which requires more experimentation.

\subsection{Comparison to the Literature}\label{subsec:appendix_literature_comparison}

To verify the effectiveness of the selected training recipe, we compare our main results with references from the literature in \autoref{tab:lit_comparison}. On average, our models gain \mbox{$+1.85$ $AP^b$} and \mbox{$+2.15$ $AP^m$} in the MS COCO \texttt{val2017} split. Looking specifically at small backbones, our Mask R-CNN baselines perform on average \mbox{$+1.1$ $AP^b$} and \mbox{$+1.3$ $AP^m$} better than those published in the literature. Even greater gains can be observed when comparing different frameworks with ResNet-50 backbone. Here, our improved baselines perform on average \mbox{$+2.6$ $AP^b$} and \mbox{$+3.0$ $AP^m$} better than in the corresponding publication. The fact that almost every model could be improved simply by training with an updated, yet very simple training recipe underscores the importance of hyperparameter optimization, and further improvements must be expected.

Some models are included in our study although they do not match the reported performance and we explain these exceptions as follows. Mask R-CNN Swin-T and VisFormer-v2-S are within the range of random seed variability that must be expected. DAB-DETR and Conditional DETR are trained for 50 epochs in the literature and only 36 in our study. For the latter method, our model would need to improve by $+1.6$ $AP^b$ over $14$ epochs which means $\approx +0,114$ $AP^b$ per epoch. We consider this extrapolation as acceptable. Co-DETR is trained and evaluated on $1024 \times 1024$ images in the literature and uses $300$ detections per image. Our methods are limited to $100$ detections and are evaluated on $(800, 1333)$ images. When reducing the allowed detections for the model from the literature, performance drops to $54.54$ $AP^b$ and further to $53.40$ $AP^b$ when using our image sizes. With aligned settings, our model performs better by $+0.3$ $AP^b$.

\bgroup
\begin{table}[h!]
\def\arraystretch{1.25}  
\caption{\small\textbf{Improvements on MS COCO:} We disclose important information about reference models from the literature:
the schedule (if not 3$\times$), the number of queries/proposals and the use of stochastic Gradient Decent ($\Delta$) with momentum instead of AdamW. If no comparison is possible, or in case we choose an alternative, it is for one of the following reasons: ($\bigcirc$) no detection results in general, ($\circ$) no results for a specific model or task, ($\dag$) only reported for Cascade Mask R-CNN, ($\tau$) only reported on \texttt{test-dev}. Some references are not published but in the code release ($\odot$). For classic methods we compare to ($\ast$) improved baselines which are commonly used in the literature. Models with lightly colored improvements are displayed for reference but excluded from the average calculation.}
\label{tab:lit_comparison} 
\begin{center}
\resizebox{\columnwidth}{!}{%
    \begin{tabular}[t]{l|cc|cc|c|c|cc|l|}
 \toprule
 \multicolumn{1}{l}{\textbf{Mask R-CNN}} &
 \multicolumn{9}{r}{
 \textbf{\color[HTML]{3771bc}{\ding{108}}} \textbf{CNN} \textbf{\color[HTML]{e39134}{\ding{108}}} \textbf{ViT}  \textbf{\color[HTML]{02a665}{\ding{108}}}  \textbf{Hybrid} \textbf{\color[HTML]{FCC61D}{\ding{108}}}  \textbf{Metaformer*}  \textbf{\color[HTML]{A913BA}{\ding{108}}} \textbf{RNN or SSM}} \\
 \midrule
 \multirow{2}{*}{Backbone:} & \multicolumn{4}{l|}{Ours:} & \multicolumn{5}{l|}{Literature:} \\ \cline{2-10}
     & \multicolumn{2}{c|}{$AP^b$} & \multicolumn{2}{c|}{$AP^m$} & $AP^b$ & $AP^m$ & \multicolumn{2}{l|}{Info:} & Source: \\ \hline
\textbf{\color[HTML]{e39134}{\ding{108}}} TransNeXt-T & {\cellcolor[HTML]{F8D2A3}} \bfseries 52.1 & \textbf{\cellcolor[HTML]{83DE84}+2.2} & {\cellcolor[HTML]{F8D2A3}} \bfseries 46.5 & \textbf{\cellcolor[HTML]{83DE84}+1.9} & {\cellcolor[HTML]{F7D5AC}} 49.9 & {\cellcolor[HTML]{F7D5AC}} 44.6 & $1\times$ &  & \cite{shi_transnext_2024} \\
\textbf{\color[HTML]{e39134}{\ding{108}}} DAT-T++ & {\cellcolor[HTML]{F7D5AC}} 50.8 & \textbf{\cellcolor[HTML]{83DE84}+0.3} & {\cellcolor[HTML]{F7D5AC}} 45.5 & \textbf{\cellcolor[HTML]{83DE84}+0.4} & {\cellcolor[HTML]{F8D2A3}} \bfseries 50.5 & {\cellcolor[HTML]{F8D2A3}} \bfseries 45.1 &  &  & \cite{xia_dat_2023} \\
\textbf{\color[HTML]{e39134}{\ding{108}}} BiFormer-S & {\cellcolor[HTML]{F7D9B4}} 50.7 & \textbf{\cellcolor[HTML]{83DE84}+2.9} & {\cellcolor[HTML]{F7D9B4}} 45.5 & \textbf{\cellcolor[HTML]{83DE84}+2.3} & 47.8 & 43.2 & $1\times$ &  & \cite{zhu_biformer_2023} \\
\textbf{\color[HTML]{3771bc}{\ding{108}}} InternImage-T & {\cellcolor[HTML]{F6DCBD}} 50.0 & \textbf{\cellcolor[HTML]{83DE84}+0.9} & {\cellcolor[HTML]{F6DCBD}} 45.1 & \textbf{\cellcolor[HTML]{83DE84}+1.4} & {\cellcolor[HTML]{F7D9B4}} 49.1 & {\cellcolor[HTML]{F6DFC5}} 43.7 &  &  & \cite{wang_internimage_2023} \\
\textbf{\color[HTML]{3771bc}{\ding{108}}} MogaNet-S & {\cellcolor[HTML]{F6DFC5}} 49.9 & \textbf{\cellcolor[HTML]{83DE84}+1.4} & {\cellcolor[HTML]{F6DFC5}} 44.8 & \textbf{\cellcolor[HTML]{83DE84}+1.7} & 48.5 & 43.1 &  &  & \cite{li_moganet_2024} $\odot$ \\
\textbf{\color[HTML]{02a665}{\ding{108}}} SMT-S & {\cellcolor[HTML]{F5E3CD}} 49.8 & \textbf{\cellcolor[HTML]{83DE84}+0.8} & {\cellcolor[HTML]{F4E6D6}} 44.5 & \textbf{\cellcolor[HTML]{83DE84}+1.1} & {\cellcolor[HTML]{F6DFC5}} 49.0 & {\cellcolor[HTML]{F3F0EE}} 43.4 &  &  & \cite{lin_scale-aware_2023} \\
\textbf{\color[HTML]{A913BA}{\ding{108}}} MSVMamba-T & {\cellcolor[HTML]{F4E6D6}} 49.8 & \textbf{\cellcolor[HTML]{83DE84}+1.1} & {\cellcolor[HTML]{F5E3CD}} 44.7 & \textbf{\cellcolor[HTML]{83DE84}+1.3} & {\cellcolor[HTML]{F3EDE7}} 48.7 & 43.4 &  &  & \cite{shi_multi-scale_2024} \\
\textbf{\color[HTML]{A913BA}{\ding{108}}} VMamba-T & {\cellcolor[HTML]{F4EADE}} 49.3 & \textbf{\cellcolor[HTML]{83DE84}+0.5} & {\cellcolor[HTML]{F4EADE}} 44.4 & \textbf{\cellcolor[HTML]{83DE84}+0.7} & {\cellcolor[HTML]{F4E6D6}} 48.8 & {\cellcolor[HTML]{F5E3CD}} 43.7 &  &  & \cite{liu_vmamba_2024} \\
\textbf{\color[HTML]{e39134}{\ding{108}}} CSWin-T & {\cellcolor[HTML]{F3EDE7}} 49.2 & \textbf{\cellcolor[HTML]{83DE84}+0.2} & {\cellcolor[HTML]{F3F0EE}} 44.3 & \textbf{\cellcolor[HTML]{83DE84}+0.7} & {\cellcolor[HTML]{F5E3CD}} 49.0 & {\cellcolor[HTML]{F4EADE}} 43.6 &  &  & \cite{dong_cswin_2022} \\
\textbf{\color[HTML]{02a665}{\ding{108}}} FAN-S-Hybrid & {\cellcolor[HTML]{F3F0EE}} 49.1 & \textbf{\cellcolor[HTML]{83DE84}+0.0} & {\cellcolor[HTML]{F3EDE7}} 44.4 & -- & {\cellcolor[HTML]{F6DCBD}} 49.1 & -- &  &  & \cite{zhou_understanding_2022} \\
\hdashline
\textbf{\color[HTML]{3771bc}{\ding{108}}} HorNet-T & 49.0 & -- & 44.1 & -- & -- & -- &  &  & \cite{rao_hornet_2022} $\dag$ \\
\textbf{\color[HTML]{02a665}{\ding{108}}} ViT-CoMer-S & 49.0 & \textbf{\cellcolor[HTML]{83DE84}+0.2} & 43.7 & \textbf{\cellcolor[HTML]{83DE84}+0.7} & {\cellcolor[HTML]{F4EADE}} 48.8 & 43.0 &  &  & \cite{xia_vit-comer_2024} \\
\textbf{\color[HTML]{e39134}{\ding{108}}} DiNAT-T & 49.0 & \textbf{\cellcolor[HTML]{83DE84}+0.4} & 44.2 & \textbf{\cellcolor[HTML]{83DE84}+0.7} & {\cellcolor[HTML]{F3F0EE}} 48.6 & {\cellcolor[HTML]{F3EDE7}} 43.5 &  &  & \cite{hassani_dilated_2023} \\
\textbf{\color[HTML]{e39134}{\ding{108}}} PVT-v2-B2 & 48.8 & \textbf{\cellcolor[HTML]{83DE84}+1.0} & 44.1 & \textbf{\cellcolor[HTML]{83DE84}+1.0} & 47.8 & 43.1 &  &  & \cite{wang_pvtv2_2022} $\odot$ \\
\textbf{\color[HTML]{02a665}{\ding{108}}} UniFormer-S & 48.8 & \textbf{\cellcolor[HTML]{83DE84}+0.6} & 44.3 & \textbf{\cellcolor[HTML]{83DE84}+0.9} & 48.2 & 43.4 &  &  & \cite{li_uniformer_2023} \\
\textbf{\color[HTML]{02a665}{\ding{108}}} MaxViT-T & 48.7 & -- & 44.0 & -- & -- & -- &  &  & \cite{tu_maxvit_2022} $\dag$ \\
\textbf{\color[HTML]{e39134}{\ding{108}}} TrVDet-S (EVA-02) & 48.6 & -- & 42.9 & -- & -- & -- &  &  & \cite{fang_eva-02_2024} $\circ$ \\
\textbf{\color[HTML]{02a665}{\ding{108}}} CAFormer-S18 & 48.6 & \textbf{\cellcolor[HTML]{83DE84}+0.0} & 44.2 & \textbf{\cellcolor[HTML]{83DE84}+0.5} & 48.6 & {\cellcolor[HTML]{F4E6D6}} 43.7 &  &  & \cite{yu_metaformer_2024} \\
\textbf{\color[HTML]{02a665}{\ding{108}}} MPViT-S & 48.6 & \textbf{\cellcolor[HTML]{83DE84}+0.2} & 43.7 & \textbf{\cellcolor[HTML]{F5848A}-0.2} & 48.4 & {\cellcolor[HTML]{F7D9B4}} 43.9 &  &  & \cite{lee_mpvit_2022} \\
\textbf{\color[HTML]{3771bc}{\ding{108}}} ConvFormer-S18 & 48.4 & \textbf{\cellcolor[HTML]{83DE84}+0.7} & 43.7 & \textbf{\cellcolor[HTML]{83DE84}+1.1} & 47.7 & 42.6 &  &  & \cite{yu_metaformer_2024} \\
\textbf{\color[HTML]{e39134}{\ding{108}}} NAT-T & 48.4 & \textbf{\cellcolor[HTML]{83DE84}+0.7} & 43.9 & \textbf{\cellcolor[HTML]{83DE84}+1.3} & 47.7 & 42.6 &  &  & \cite{hassani_neighborhood_2023} \\
\textbf{\color[HTML]{e39134}{\ding{108}}} MViT-v2-T & 48.3 & \textbf{\cellcolor[HTML]{83DE84}+0.0} & 43.9 & \textbf{\cellcolor[HTML]{83DE84}+0.1} & 48.3 & {\cellcolor[HTML]{F6DCBD}} 43.8 &  &  & \cite{li_mvitv2_2022} \\
\textbf{\color[HTML]{02a665}{\ding{108}}} ViT-Adapter-S & 48.3 & \textbf{\cellcolor[HTML]{83DE84}+0.1} & 43.3 & \textbf{\cellcolor[HTML]{83DE84}+0.5} & 48.2 & 42.8 &  &  & \cite{chen_vision_2023} \\
\textbf{\color[HTML]{e39134}{\ding{108}}} GC-ViT-T & 48.2 & \textbf{\cellcolor[HTML]{83DE84}+0.3} & 43.8 & \textbf{\cellcolor[HTML]{83DE84}+0.6} & 47.9 & 43.2 &  &  & \cite{hatamizadeh_global_2023} \\
\textbf{\color[HTML]{3771bc}{\ding{108}}} ConvNeXt-v2-T & 48.2 & -- & 43.7 & -- & -- & -- &  &  & \cite{woo_convnext_2023} $\circ$ \\
\textbf{\color[HTML]{FCC61D}{\ding{108}}} FocalNet-T & 48.1 & \textbf{\cellcolor[HTML]{83DE84}+0.1} & 43.7 & \textbf{\cellcolor[HTML]{83DE84}+0.8} & 48.0 & 42.9 &  &  & \cite{yang_focal_2022} \\
\textbf{\color[HTML]{e39134}{\ding{108}}} HieraDet-T & 48.0 & -- & 43.6 & -- & -- & -- &  &  & \cite{bolya_window_2024} $\circ$ \\
\textbf{\color[HTML]{3771bc}{\ding{108}}} SLaK-T & 47.8 & -- & 43.6 & -- & -- & -- &  &  & \cite{liu_more_2023} $\dag$ \\
\textbf{\color[HTML]{02a665}{\ding{108}}} VRWKV-Adapter-S & 47.8 & \textbf{\cellcolor[HTML]{83DE84}+3.0} & 42.9 & \textbf{\cellcolor[HTML]{83DE84}+2.7} & {\cellcolor[HTML]{CBD4E4}} 44.8 & {\cellcolor[HTML]{CBD4E4}} 40.2 & $1\times$ &  & \cite{duan_vision-rwkv_2025} \\
\textbf{\color[HTML]{e39134}{\ding{108}}} ViTDet-S (DeiT III) & 47.8 & \textbf{\cellcolor[HTML]{C3FAC4}+3.3} & 42.7 & \textbf{\cellcolor[HTML]{C3FAC4}+2.6} & {\cellcolor[HTML]{B2C0DA}} 44.5 & {\cellcolor[HTML]{B2C0DA}} 40.1 &  &  & \cite{chen_vision_2023} $\circ$ \\
\textbf{\color[HTML]{02a665}{\ding{108}}} VisFormer-v2-S & 47.7 & \textbf{\cellcolor[HTML]{F5848A}-0.1} & 43.2 & \textbf{\cellcolor[HTML]{83DE84}+0.7} & 47.8 & 42.5 &  &  & \cite{chen_visformer_2021} \\
\textbf{\color[HTML]{3771bc}{\ding{108}}} MambaOut-T & 47.4 & \textbf{\cellcolor[HTML]{83DE84}+2.3} & 42.8 & \textbf{\cellcolor[HTML]{83DE84}+1.8} & {\cellcolor[HTML]{D8DEE9}} 45.1 & {\cellcolor[HTML]{D8DEE9}} 41.0 &  &  & \cite{yu_mambaout_2025} \\
\textbf{\color[HTML]{A913BA}{\ding{108}}} ViLDet-S (xLSTM) & 47.2 & -- & 42.6 & -- & -- & -- &  &  & \cite{alkin_vision-lstm_2025} $\bigcirc$ \\
\textbf{\color[HTML]{e39134}{\ding{108}}} ViTDet-S & 46.9 & \textbf{\cellcolor[HTML]{83DE84}+2.4} & {\cellcolor[HTML]{CBD4E4}} 41.8 & \textbf{\cellcolor[HTML]{83DE84}+1.7} & {\cellcolor[HTML]{BFCADF}} 44.5 & {\cellcolor[HTML]{BFCADF}} 40.1 &  &  & \cite{chen_vision_2023} $\circ$ \\
\hdashline
\textbf{\color[HTML]{3771bc}{\ding{108}}} ConvNeXt-T & {\cellcolor[HTML]{F0F1F3}} 46.5 & \textbf{\cellcolor[HTML]{83DE84}+0.3} & 42.5 & \textbf{\cellcolor[HTML]{83DE84}+0.8} & {\cellcolor[HTML]{F0F1F3}} 46.2 & {\cellcolor[HTML]{F0F1F3}} 41.7 &  &  & \cite{liu_convnet_2022} \\
\textbf{\color[HTML]{3771bc}{\ding{108}}} ResNet-50 + DCNv2 & {\cellcolor[HTML]{E4E7EE}} 46.4 & \textbf{\cellcolor[HTML]{83DE84}+4.9} & {\cellcolor[HTML]{F0F1F3}} 42.2 & \textbf{\cellcolor[HTML]{83DE84}+5.1} & {\cellcolor[HTML]{99ACCF}} 41.5 & {\cellcolor[HTML]{8DA3CB}} 37.1 &  &  & \href{https://github.com/open-mmlab/mmdetection/tree/main/configs/dcnv2}{MMDetection}  \\
\textbf{\color[HTML]{e39134}{\ding{108}}} Swin-v2-T & {\cellcolor[HTML]{D8DEE9}} 46.0 & -- & {\cellcolor[HTML]{E4E7EE}} 42.1 & -- & -- & -- &  &  & \cite{liu_swin_2022} $\dag$ \\
\textbf{\color[HTML]{e39134}{\ding{108}}} Swin-T & {\cellcolor[HTML]{CBD4E4}} 45.9 & \textbf{\cellcolor[HTML]{F5848A}-0.1} & {\cellcolor[HTML]{D8DEE9}} 42.0 & \textbf{\cellcolor[HTML]{83DE84}+0.4} & {\cellcolor[HTML]{E4E7EE}} 46.0 & {\cellcolor[HTML]{E4E7EE}} 41.6 &  &  & \cite{liu_swin_2021} $\odot$ \\
\textbf{\color[HTML]{FCC61D}{\ding{108}}} PoolFormer-v2-S36 & {\cellcolor[HTML]{BFCADF}} 45.5 & -- & {\cellcolor[HTML]{BFCADF}} 41.4 & -- & -- & -- &  &  & \cite{yu_metaformer_2024} $\circ$ \\
\textbf{\color[HTML]{3771bc}{\ding{108}}} Robust-ResNet & {\cellcolor[HTML]{B2C0DA}} 45.0 & -- & {\cellcolor[HTML]{99ACCF}} 40.6 & -- & -- & -- &  &  & \cite{wang_can_2023} $\bigcirc$ \\
\textbf{\color[HTML]{A913BA}{\ding{108}}} Vim-S & {\cellcolor[HTML]{99ACCF}} 44.6 & -- & {\cellcolor[HTML]{8099C5}} \bfseries 40.0 & -- & -- & -- &  &  & \cite{zhu_vision_2024} $\dag$ \\
\textbf{\color[HTML]{FCC61D}{\ding{108}}} PoolFormer-S24 & {\cellcolor[HTML]{A6B7D5}} 44.6 & \textbf{\cellcolor[HTML]{83DE84}+4.5} & {\cellcolor[HTML]{B2C0DA}} 40.9 & \textbf{\cellcolor[HTML]{83DE84}+3.9} & {\cellcolor[HTML]{8099C5}} \bfseries 40.1 & {\cellcolor[HTML]{8099C5}} \bfseries 37.0 & $1\times$ &  & \cite{yu_metaformer_2022} \\
\textbf{\color[HTML]{3771bc}{\ding{108}}} ResNet-50 & {\cellcolor[HTML]{8DA3CB}} 44.3 & \textbf{\cellcolor[HTML]{83DE84}+3.4} & {\cellcolor[HTML]{A6B7D5}} 40.6 & \textbf{\cellcolor[HTML]{83DE84}+3.5} & {\cellcolor[HTML]{8DA3CB}} 40.9 & {\cellcolor[HTML]{99ACCF}} 37.1 &  & $\Delta$ & \href{https://github.com/open-mmlab/mmdetection/blob/main/configs/mask_rcnn/README.md}{MMDetection} $\ast$ \\
\textbf{\color[HTML]{e39134}{\ding{108}}} PVT-S & {\cellcolor[HTML]{8099C5}} \bfseries 44.2 & \textbf{\cellcolor[HTML]{83DE84}+1.2} & {\cellcolor[HTML]{8DA3CB}} 40.5 & \textbf{\cellcolor[HTML]{83DE84}+0.6} & {\cellcolor[HTML]{A6B7D5}} 43.0 & {\cellcolor[HTML]{A6B7D5}} 39.9 &  &  & \cite{wang_pyramid_2021} \\
\end{tabular}
    \quad
    \begin{tabular}[t]{l|cc|cc|c|c|lc|l|}
 \toprule
 \multicolumn{10}{l}{\textbf{ResNet-50} \hspace{10pt} 
 \ding{115} One-Stage \ding{117} Two-Stage \ding{118} Multi-Stage | \textbf{\color[HTML]{3771bc}{\ding{108}}} \textbf{Anchors} \textbf{\color[HTML]{02a665}{\ding{108}}} \textbf{Keypoints} \textbf{\color[HTML]{e39134}{\ding{108}}} \textbf{Centers} \textbf{\color[HTML]{FCC61D}{\ding{108}}} \textbf{Queries} \textbf{\color[HTML]{A913BA}{\ding{108}}} \textbf{Noise}} \\
 \midrule
 \multirow{2}{*}{Backbone:} & \multicolumn{4}{l|}{Ours:} & \multicolumn{5}{l|}{Literature:} \\ \cline{2-10}
     & \multicolumn{2}{c|}{$AP^b$} & \multicolumn{2}{c|}{$AP^m$} & $AP^b$ & $AP^m$ & \multicolumn{2}{l|}{Info:} & Source: \\ \hline
\textbf{\color[HTML]{FCC61D}{\ding{118}}} DDQ-DETR & {\cellcolor[HTML]{F8D2A3}} \bfseries 54.4 & \textbf{\cellcolor[HTML]{83DE84}+1.6} & -- & -- & {\cellcolor[HTML]{F7D5AC}} 52.8 & -- & $2\times$ & 900 & \cite{zhang_dense_2023} \\
\textbf{\color[HTML]{FCC61D}{\ding{118}}} Align-DETR & {\cellcolor[HTML]{F7D5AC}} 53.8 & \textbf{\cellcolor[HTML]{83DE84}+2.1} & -- & -- & {\cellcolor[HTML]{F7D9B4}} 51.7 & -- &  & 900 & \cite{cai_align-detr_2024} \\
\textbf{\color[HTML]{FCC61D}{\ding{118}}} Co-DETR (\textbf{\color[HTML]{3771bc}{\ding{115}}}, \textbf{\color[HTML]{3771bc}{\ding{117}}}) & {\cellcolor[HTML]{F7D9B4}} 53.7 & \textbf{\cellcolor[HTML]{F5848A}-1.1} & -- & -- & {\cellcolor[HTML]{F8D2A3}} \bfseries 54.8 & -- &  & 900 & \cite{zong_detrs_2023} \\
\textbf{\color[HTML]{FCC61D}{\ding{118}}} DETA & {\cellcolor[HTML]{F6DCBD}} 52.7 & \textbf{\cellcolor[HTML]{83DE84}+1.6} & -- & -- & {\cellcolor[HTML]{F6DFC5}} 51.1 & -- & $2\times$ & 900 & \cite{ouyang-zhang_nms_2022} \\
\textbf{\color[HTML]{FCC61D}{\ding{118}}} DINO & {\cellcolor[HTML]{F6DFC5}} 52.4 & \textbf{\cellcolor[HTML]{83DE84}+1.2} & -- & -- & {\cellcolor[HTML]{F6DCBD}} 51.2 & -- &  & 900 & \cite{zhang_dino_2023} \\
\textbf{\color[HTML]{FCC61D}{\ding{118}}} AdaMixer & {\cellcolor[HTML]{F5E3CD}} 48.8 & \textbf{\cellcolor[HTML]{83DE84}+1.8} & -- & -- & {\cellcolor[HTML]{F4E6D6}} 47.0 & -- &  & 300 & \cite{gao_adamixer_2022} \\
\textbf{\color[HTML]{FCC61D}{\ding{118}}} QueryInst & {\cellcolor[HTML]{F4E6D6}} 48.6 & \textbf{\cellcolor[HTML]{83DE84}+1.1} & {\cellcolor[HTML]{F5E5D3}} 43.1 & \textbf{\cellcolor[HTML]{83DE84}+1.4} & {\cellcolor[HTML]{F5E3CD}} 47.5 & {\cellcolor[HTML]{F7DAB7}} 41.7 &  & 300 & \href{https://github.com/open-mmlab/mmdetection/tree/main/configs/queryinst}{MMDetection} $\tau$ \\
\textbf{\color[HTML]{3771bc}{\ding{118}}} HTC & {\cellcolor[HTML]{F4EADE}} 48.5 & \textbf{\cellcolor[HTML]{83DE84}+5.3} & {\cellcolor[HTML]{F7DAB7}} 43.4 & \textbf{\cellcolor[HTML]{83DE84}+5.4} & 43.2 & 38.0 & $1.\overline{6}\times$ & $\Delta$ & \cite{chen_hybrid_2019} \\
\textbf{\color[HTML]{3771bc}{\ding{118}}} Cascade M. R-CNN v2 & {\cellcolor[HTML]{F3EDE7}} 48.4 & \textbf{\cellcolor[HTML]{C3FAC4}+4.1} & 42.3 & \textbf{\cellcolor[HTML]{C3FAC4}+3.8} & 44.3 & {\cellcolor[HTML]{F5E5D3}} 38.5 &  & $\Delta$ & \href{https://github.com/open-mmlab/mmdetection/tree/main/configs/cascade_rcnn}{MMDetection} $\ast$ ($\circ$) \\
\textbf{\color[HTML]{3771bc}{\ding{118}}} Cascade M. R-CNN v2s & {\cellcolor[HTML]{F3F0EE}} 48.3 & \textbf{\cellcolor[HTML]{C3FAC4}+4.0} & 42.3 & \textbf{\cellcolor[HTML]{C3FAC4}+3.8} & 44.3 & 38.5 &  & $\Delta$ & \href{https://github.com/open-mmlab/mmdetection/tree/main/configs/cascade_rcnn}{MMDetection} $\ast$ ($\circ$) \\
\hdashline
\textbf{\color[HTML]{A913BA}{\ding{118}}} DiffusionDet & 48.0 & \textbf{\cellcolor[HTML]{83DE84}+1.2} & -- & -- & {\cellcolor[HTML]{F4EADE}} 46.8 & -- & 5$\times$ & 500 & \cite{chen_diffusiondet_2023} \\
\textbf{\color[HTML]{FCC61D}{\ding{118}}} Deformable DETR++ & 47.8 & \textbf{\cellcolor[HTML]{83DE84}+1.6} & -- & -- & {\cellcolor[HTML]{F3EDE7}} 46.2 & -- & $4.1\overline{6}\times$ & 300 & \cite{zhu_deformable_2021} \\
\textbf{\color[HTML]{3771bc}{\ding{118}}} Cascade Mask R-CNN & 47.5 & \textbf{\cellcolor[HTML]{83DE84}+3.2} & 41.9 & \textbf{\cellcolor[HTML]{83DE84}+3.4} & 44.3 & 38.5 &  & $\Delta$ & \href{https://github.com/open-mmlab/mmdetection/tree/main/configs/cascade_rcnn}{MMDetection} $\ast$ \\
\textbf{\color[HTML]{3771bc}{\ding{115}}} ATSS + UniHead & 47.2 & \textbf{\cellcolor[HTML]{83DE84}+6.0} & -- & -- & 41.2 & -- & $1\times$ &  & \cite{zhou_unihead_2025} \\
\textbf{\color[HTML]{e39134}{\ding{117}}} VarifocalNet & 47.2 & \textbf{\cellcolor[HTML]{83DE84}+2.7} & -- & -- & 44.5 & -- & $2\times$ & $\Delta$ & \href{https://github.com/open-mmlab/mmdetection/tree/main/configs/vfnet}{MMDetection} $\tau$ \\
\textbf{\color[HTML]{3771bc}{\ding{115}}} ATSS + DyHead & 46.8 & \textbf{\cellcolor[HTML]{83DE84}+4.2} & -- & -- & 42.6 & -- & $1\times$ & $\Delta$ & \cite{dai_dynamic_2021} \\
\textbf{\color[HTML]{3771bc}{\ding{115}}} EfficientDet-D5 & 46.5 & -- & -- & -- & -- & -- &  &  & \cite{tan_efficientdet_2020} $\circ$ \\
\textbf{\color[HTML]{FCC61D}{\ding{118}}} Mask2Former & 46.2 & \textbf{\cellcolor[HTML]{83DE84}+0.5} & {\cellcolor[HTML]{F8CE9B}} \bfseries 43.5 & \textbf{\cellcolor[HTML]{83DE84}+0.6} & {\cellcolor[HTML]{F3F0EE}} 45.7 & {\cellcolor[HTML]{F8CE9B}} \bfseries 42.9 & $4.1\overline{6}\times$ & 100 & \href{https://github.com/open-mmlab/mmdetection/tree/main/configs/mask2former}{MMDetection} $\circ$ \\
\textbf{\color[HTML]{FCC61D}{\ding{118}}} Sparse R-CNN & 46.0 & \textbf{\cellcolor[HTML]{83DE84}+1.0} & -- & -- & 45.0 & -- &  & 300 & \cite{sun_sparse_2021} \\
\textbf{\color[HTML]{3771bc}{\ding{115}}} ATSS & 45.6 & \textbf{\cellcolor[HTML]{83DE84}+6.3} & -- & -- & {\cellcolor[HTML]{99ACCF}} 39.3 & -- & $1\times$ & $\Delta$ & \cite{zhang_bridging_2020} $\odot$ \\
\textbf{\color[HTML]{e39134}{\ding{115}}} FCOS & 45.5 & \textbf{\cellcolor[HTML]{83DE84}+6.9} & -- & -- & {\cellcolor[HTML]{8099C5}} \bfseries 38.6 & -- & $1\times$ & $\Delta$ & \cite{tian_fcos_2019} \\
\textbf{\color[HTML]{3771bc}{\ding{117}}} Mask R-CNN v2 & 45.2 & \textbf{\cellcolor[HTML]{C3FAC4}+4.3} & {\cellcolor[HTML]{C1CCE0}} 40.4 & \textbf{\cellcolor[HTML]{C3FAC4}+3.3} & {\cellcolor[HTML]{E4E7EE}} 40.9 & {\cellcolor[HTML]{C1CCE0}} 37.1 &  & $\Delta$ & \href{https://github.com/open-mmlab/mmdetection/blob/main/configs/mask_rcnn/README.md}{MMDetection} $\ast$ ($\circ$) \\
\textbf{\color[HTML]{3771bc}{\ding{117}}} Dynamic R-CNN & 44.3 & \textbf{\cellcolor[HTML]{83DE84}+4.4} & -- & -- & {\cellcolor[HTML]{B2C0DA}} 39.9 & -- & $2\times$ & $\Delta$ & \cite{zhang_dynamic_2020} $\odot$ \\
\hdashline
\textbf{\color[HTML]{3771bc}{\ding{117}}} Mask R-CNN & {\cellcolor[HTML]{F0F1F3}} 44.3 & \textbf{\cellcolor[HTML]{83DE84}+3.4} & {\cellcolor[HTML]{F0F1F3}} 40.6 & \textbf{\cellcolor[HTML]{83DE84}+3.5} & {\cellcolor[HTML]{F0F1F3}} 40.9 & {\cellcolor[HTML]{F0F1F3}} 37.1 &  & $\Delta$ & \href{https://github.com/open-mmlab/mmdetection/blob/main/configs/mask_rcnn/README.md}{MMDetection} $\ast$ \\
\textbf{\color[HTML]{02a665}{\ding{117}}} RepPoints & {\cellcolor[HTML]{E4E7EE}} 43.6 & \textbf{\cellcolor[HTML]{83DE84}+2.8} & -- & -- & {\cellcolor[HTML]{D8DEE9}} 40.8 & -- & $2\times$ & $\Delta$ & \cite{yang_reppoints_2019} \\
\textbf{\color[HTML]{3771bc}{\ding{117}}} Mask Scoring R-CNN & {\cellcolor[HTML]{D8DEE9}} 43.6 & \textbf{\cellcolor[HTML]{83DE84}+5.0} & 41.4 & \textbf{\cellcolor[HTML]{83DE84}+5.4} & {\cellcolor[HTML]{8DA3CB}} 38.6 & {\cellcolor[HTML]{92A7CC}} \bfseries 36.0 & $1.5\times$ & $\Delta$ & \cite{huang_mask_2019} \\
\textbf{\color[HTML]{3771bc}{\ding{117}}} PointRend (\textbf{\color[HTML]{02a665}{\ding{118}}}) & {\cellcolor[HTML]{CBD4E4}} 43.5 & \textbf{\cellcolor[HTML]{83DE84}+2.5} & 40.7 & \textbf{\cellcolor[HTML]{83DE84}+2.7} & 41.0 & 38.0 &  & $\Delta$ & \href{https://github.com/open-mmlab/mmdetection/tree/main/configs/point_rend}{MMDetection} $\circ$ \\
\textbf{\color[HTML]{e39134}{\ding{115}}} FoveaBox & {\cellcolor[HTML]{BFCADF}} 43.4 & \textbf{\cellcolor[HTML]{83DE84}+3.3} & -- & -- & {\cellcolor[HTML]{BFCADF}} 40.1 & -- & $2\times$ & $\Delta$ & \cite{kong_foveabox_2020} \\
\textbf{\color[HTML]{3771bc}{\ding{117}}} Faster R-CNN & {\cellcolor[HTML]{B2C0DA}} 43.2 & \textbf{\cellcolor[HTML]{83DE84}+2.9} & -- & -- & {\cellcolor[HTML]{CBD4E4}} 40.3 & -- &  & $\Delta$ & \href{https://github.com/open-mmlab/mmdetection/blob/main/configs/mask_rcnn/README.md}{MMDetection} $\ast$ \\
\textbf{\color[HTML]{3771bc}{\ding{115}}} RetinaNet & {\cellcolor[HTML]{A6B7D5}} 41.9 & \textbf{\cellcolor[HTML]{83DE84}+2.4} & -- & -- & {\cellcolor[HTML]{A6B7D5}} 39.5 & -- &  & $\Delta$ & \href{https://github.com/open-mmlab/mmdetection/tree/main/configs/retinanet}{MMDetection} $\ast$ \\
\textbf{\color[HTML]{FCC61D}{\ding{118}}} DAB-DETR & {\cellcolor[HTML]{99ACCF}} 41.6 & \textbf{\cellcolor[HTML]{F5848A}-0.6} & -- & -- & 42.2 & -- & $4.1\overline{6}\times$ & 300 & \cite{liu_dab-detr_2022} \\
\textbf{\color[HTML]{e39134}{\ding{115}}} SOLO v2 & {\cellcolor[HTML]{8DA3CB}} 40.9 & -- & {\cellcolor[HTML]{92A7CC}} \bfseries 39.2 & \textbf{\cellcolor[HTML]{83DE84}+1.7} & -- & 37.5 &  & $\Delta$ & \href{https://github.com/open-mmlab/mmdetection/tree/main/configs/solov2}{MMDetection} $\tau$ \\
\textbf{\color[HTML]{FCC61D}{\ding{118}}} Conditional DETR & {\cellcolor[HTML]{8099C5}} \bfseries 39.3 & \textbf{\cellcolor[HTML]{F5848A}-1.6} & -- & -- & 40.9 & -- & $4.1\overline{6}\times$ & 300 & \cite{meng_conditional_2021} \\
\end{tabular}
}
\end{center}
\end{table}
\egroup

\clearpage

\subsection{Robust Detection Frameworks - Number of Queries and Feature Map Stages}\label{subsec:appendix_frameworks_query_ablation}

In \Cref{tab:query_ablation}, we show the results for a selection of query- and noise-based frameworks from the main study. In addition, we include model versions marked with \ding{72} in blue that are fully aligned with the DETA settings, highlighted in orange. All of these models use 900 queries/proposals and work with five feature stages. Importantly, DETA only uses the last three feature stages of the backbone. The fourth and fifth stages are computed with additional convolution layers (kernel size 3, stride 2) using the channel-wise processed feature map of the previous stage. Although DETA operates on the same number of stages as other frameworks, the resulting feature scales are different. The choice of omitting the first feature map improves the runtime, because the first feature map is very large and consumes a lot of memory due to the number of activations. In our main study, DDQ-DETR and Co-DETR utilize the first feature map of the backbone model and add only one additional stage. Shifting the stages similar to DETA has a negative effect on performance, indicating that the resolution is important. Align-DETR, DINO and Deformable DETR++ utilize the last three feature maps, similar to DETA, but only add one additional stage by default in our main study. Interestingly, by adding two stages, only the latter method is improved, but arguably due to the increase in the number of queries ($300 \to 900$). Finally, AdaMixer and DiffusionDet also do not benefit from aligned DETA settings. In both cases, the original models used the first four feature maps without additional convolution. Increasing the number of queries/proposals but shifting the resolution of the feature map stages similar to DETA most likely cancels out. Again, we suspect that the resolution of the feature map stages is more important than the number of object queries or proposals. All models are trained with the same training recipe and seeds.

\bgroup
\begin{table}[!h]
\def\arraystretch{1.25}  
\caption{\small\textbf{Ablation on the number of queries and feature map stages:} Models marked with \ding{72} in blue are aligned with DETA, highlighted in orange. These models use 900 queries/proposals and five feature map stages (last three from the backbone + two additional convolution layers). All other models are references from our main study. Please note that the position and number of feature scales have a huge effect on MACs, Acts and latency. We recommend to use the aligned versions when comparing different detection algorithms.}
\label{tab:query_ablation}
\begin{center}
\resizebox{\columnwidth}{!}{%
\begin{tabular}{l|c|c|c|cc|cc|cc|cc|c|c|c|c|c|}
 \toprule
 \multicolumn{1}{l}{ \textbf{\ding{72} DETA settings}} & \multicolumn{16}{r}{ \ding{115} One-Stage \ding{117} Two-Stage \ding{118} Multi-Stage | \textbf{\color[HTML]{3771bc}{\ding{108}}} \textbf{Anchors} \textbf{\color[HTML]{FCC61D}{\ding{108}}} \textbf{Queries} \textbf{\color[HTML]{A913BA}{\ding{108}}} \textbf{Noise}} \\
 \midrule
 \multirow{2}{*}{Framework:} & Feat. & Num. & MS COCO & NAO & w/o & \multicolumn{2}{c|}{COCO-O} & \multicolumn{2}{c|}{COCO-C} & \multicolumn{2}{c|}{OCS-COCO (o)} & Params & MACs & Acts & Inf. Lat. & Train Lat. \\
 & Scales & Queries & $AP^b$ & $AP^b$ & $AP^b$ & $AP^b_{ood}$ & $ER$ &  $mPC^b$ &  $rPC^b$ &  $mPC^b$ &  $rPC^b$ & (M) & (G) & (G) & (ms) & (ms) \\
 \hline
 \color[HTML]{FCC61D}{\ding{118}} \hyperlink{cite.zhang_dense_2023}{DDQ-DETR} & 4+1 & 900 & 54.4 & 26.5 & 36.3 & 26.3 & 1.8 & 32.0 & 58.7 & 33.8 & 62.0 & 49.0 & 862 & 2.3 & 201 & 824 \\
\color[HTML]{FCC61D}{\ding{118}} \hyperlink{cite.cai_align-detr_2024}{Align-DETR} & 3+1 & 900 & 53.8 & 24.6 & 34.5 & 25.2 & 1.0 & 31.4 & 58.5 & 33.3 & 61.9 & 47.7 & 287 & 0.8 & 56 & 320 \\
\textbf{\color[HTML]{FCC61D}{\ding{118}}} \hyperlink{cite.zong_detrs_2023}{Co-DETR} (\textbf{\color[HTML]{3771bc}{\ding{115}}}, \textbf{\color[HTML]{3771bc}{\ding{117}}}) & 4+1 & 900 & 53.7 & 25.2 & 35.1 & 24.5 & 0.3 & 31.3 & 58.2 & 32.8 & 61.0 & 48.9 (65.2) & 856 & 2.3 & 148 & 882 \\
\textbf{\color[HTML]{FCC61D}{\ding{118}}} \hyperlink{cite.zhang_dense_2023}{DDQ-DETR} \ding{72} & {\cellcolor[HTML]{CBD4E4}} 3+2 & {\cellcolor[HTML]{CBD4E4}} 900 & {\cellcolor[HTML]{CBD4E4}} 53.7 & {\cellcolor[HTML]{CBD4E4}} 26.8 & {\cellcolor[HTML]{CBD4E4}} 38.0 & {\cellcolor[HTML]{CBD4E4}} 25.1 & {\cellcolor[HTML]{CBD4E4}} 0.9 & {\cellcolor[HTML]{CBD4E4}} 31.2 & {\cellcolor[HTML]{CBD4E4}} 58.2 & {\cellcolor[HTML]{CBD4E4}} 33.2 & {\cellcolor[HTML]{CBD4E4}} 61.8 & {\cellcolor[HTML]{CBD4E4}} 49.5 & {\cellcolor[HTML]{CBD4E4}} 293 & {\cellcolor[HTML]{CBD4E4}} 0.8 & {\cellcolor[HTML]{CBD4E4}} 79 & {\cellcolor[HTML]{CBD4E4}} 438 \\
\textbf{\color[HTML]{FCC61D}{\ding{118}}} \hyperlink{cite.cai_align-detr_2024}{Align-DETR} \ding{72} & {\cellcolor[HTML]{CBD4E4}} 3+2 & {\cellcolor[HTML]{CBD4E4}} 900 & {\cellcolor[HTML]{CBD4E4}} 53.1 & {\cellcolor[HTML]{CBD4E4}} 25.7 & {\cellcolor[HTML]{CBD4E4}} 35.5 & {\cellcolor[HTML]{CBD4E4}} 24.9 & {\cellcolor[HTML]{CBD4E4}} 1.0 & {\cellcolor[HTML]{CBD4E4}} 31.1 & {\cellcolor[HTML]{CBD4E4}} 58.5 & {\cellcolor[HTML]{CBD4E4}} 33.0 & {\cellcolor[HTML]{CBD4E4}} 62.3 & {\cellcolor[HTML]{CBD4E4}} 48.6 & {\cellcolor[HTML]{CBD4E4}} 291 & {\cellcolor[HTML]{CBD4E4}} 0.8 & {\cellcolor[HTML]{CBD4E4}} 58 & {\cellcolor[HTML]{CBD4E4}} 328 \\
\bfseries \textbf{\color[HTML]{FCC61D}{\ding{118}}} \hyperlink{cite.ouyang-zhang_nms_2022}{DETA} \ding{72} & {\cellcolor[HTML]{F6DCBD}} 3+2 & {\cellcolor[HTML]{F6DCBD}} 900 & {\cellcolor[HTML]{F6DCBD}} 52.7 & {\cellcolor[HTML]{F6DCBD}} 25.4 & {\cellcolor[HTML]{F6DCBD}} 35.9 & {\cellcolor[HTML]{F6DCBD}} 25.2 & {\cellcolor[HTML]{F6DCBD}} 1.5 & {\cellcolor[HTML]{F6DCBD}} 30.7 & {\cellcolor[HTML]{F6DCBD}} 58.1 & {\cellcolor[HTML]{F6DCBD}} 32.3 & {\cellcolor[HTML]{F6DCBD}} 61.3 & {\cellcolor[HTML]{F6DCBD}} 48.5 & {\cellcolor[HTML]{F6DCBD}} 290 & {\cellcolor[HTML]{F6DCBD}} 0.8 & {\cellcolor[HTML]{F6DCBD}} 73 & {\cellcolor[HTML]{F6DCBD}} 258 \\
\color[HTML]{FCC61D}{\ding{118}} \hyperlink{cite.zhang_dino_2023}{DINO} & 3+1 & 900 & 52.4 & 25.3 & 35.2 & 24.1 & 0.6 & 30.3 & 57.8 & 32.3 & 61.7 & 47.7 & 287 & 0.8 & 56 & 309 \\
\textbf{\color[HTML]{FCC61D}{\ding{118}}} \hyperlink{cite.zhang_dino_2023}{DINO} \ding{72} & {\cellcolor[HTML]{CBD4E4}} 3+2 & {\cellcolor[HTML]{CBD4E4}} 900 & {\cellcolor[HTML]{CBD4E4}} 52.3 & {\cellcolor[HTML]{CBD4E4}} 26.3 & {\cellcolor[HTML]{CBD4E4}} 35.2 & {\cellcolor[HTML]{CBD4E4}} 24.1 & {\cellcolor[HTML]{CBD4E4}} 0.6 & {\cellcolor[HTML]{CBD4E4}} 30.2 & {\cellcolor[HTML]{CBD4E4}} 57.7 & {\cellcolor[HTML]{CBD4E4}} 32.2 & {\cellcolor[HTML]{CBD4E4}} 61.5 & {\cellcolor[HTML]{CBD4E4}} 48.6 & {\cellcolor[HTML]{CBD4E4}} 291 & {\cellcolor[HTML]{CBD4E4}} 0.8 & {\cellcolor[HTML]{CBD4E4}} 57 & {\cellcolor[HTML]{CBD4E4}} 313 \\
\textbf{\color[HTML]{FCC61D}{\ding{118}}} \hyperlink{cite.zong_detrs_2023}{Co-DETR} (\textbf{\color[HTML]{3771bc}{\ding{115}}}, \textbf{\color[HTML]{3771bc}{\ding{117}}}) \ding{72} & {\cellcolor[HTML]{CBD4E4}} 3+2 & {\cellcolor[HTML]{CBD4E4}} 900 & {\cellcolor[HTML]{CBD4E4}} 51.1 & {\cellcolor[HTML]{CBD4E4}} 24.0 & {\cellcolor[HTML]{CBD4E4}} 33.9 & {\cellcolor[HTML]{CBD4E4}} 23.7 & {\cellcolor[HTML]{CBD4E4}} 0.7 & {\cellcolor[HTML]{CBD4E4}} 29.4 & {\cellcolor[HTML]{CBD4E4}} 57.5 & {\cellcolor[HTML]{CBD4E4}} 31.3 & {\cellcolor[HTML]{CBD4E4}} 61.2 & {\cellcolor[HTML]{CBD4E4}} 49.4 (65.7) & {\cellcolor[HTML]{CBD4E4}} 291 & {\cellcolor[HTML]{CBD4E4}} 0.8 & {\cellcolor[HTML]{CBD4E4}} 60 & {\cellcolor[HTML]{CBD4E4}} 526 \\
\color[HTML]{FCC61D}{\ding{118}} \hyperlink{cite.gao_adamixer_2022}{AdaMixer} & 4 & 300 & 48.8 & 24.5 & 32.2 & 22.9 & 0.9 & 27.9 & 57.1 & 29.9 & 61.3 & 134.8 & 131 & 0.4 & 32 & 124 \\
\textbf{\color[HTML]{FCC61D}{\ding{118}}} \hyperlink{cite.gao_adamixer_2022}{AdaMixer} \ding{72} & {\cellcolor[HTML]{CBD4E4}} 3+2 & {\cellcolor[HTML]{CBD4E4}} 900 & {\cellcolor[HTML]{CBD4E4}} 48.2 & {\cellcolor[HTML]{CBD4E4}} 23.7 & {\cellcolor[HTML]{CBD4E4}} 31.2 & {\cellcolor[HTML]{CBD4E4}} 22.3 & {\cellcolor[HTML]{CBD4E4}} 0.6 & {\cellcolor[HTML]{CBD4E4}} 27.7 & {\cellcolor[HTML]{CBD4E4}} 57.4 & {\cellcolor[HTML]{CBD4E4}} 29.5 & {\cellcolor[HTML]{CBD4E4}} 61.3 & {\cellcolor[HTML]{CBD4E4}} 134.9 & {\cellcolor[HTML]{CBD4E4}} 201 & {\cellcolor[HTML]{CBD4E4}} 0.7 & {\cellcolor[HTML]{CBD4E4}} 45 & {\cellcolor[HTML]{CBD4E4}} 183 \\
\textbf{\color[HTML]{FCC61D}{\ding{118}}} \hyperlink{cite.zhu_deformable_2021}{Deformable DETR++} \ding{72} & {\cellcolor[HTML]{CBD4E4}} 3+2 & {\cellcolor[HTML]{CBD4E4}} 900 & {\cellcolor[HTML]{CBD4E4}} 48.1 & {\cellcolor[HTML]{CBD4E4}} 24.7 & {\cellcolor[HTML]{CBD4E4}} 32.6 & {\cellcolor[HTML]{CBD4E4}} 22.9 & {\cellcolor[HTML]{CBD4E4}} 1.3 & {\cellcolor[HTML]{CBD4E4}} 27.2 & {\cellcolor[HTML]{CBD4E4}} 56.7 & {\cellcolor[HTML]{CBD4E4}} 29.3 & {\cellcolor[HTML]{CBD4E4}} 61.0 & {\cellcolor[HTML]{CBD4E4}} 42.1 & {\cellcolor[HTML]{CBD4E4}} 219 & {\cellcolor[HTML]{CBD4E4}} 0.7 & {\cellcolor[HTML]{CBD4E4}} 45 & {\cellcolor[HTML]{CBD4E4}} 240 \\
\color[HTML]{A913BA}{\ding{118}} \hyperlink{cite.chen_diffusiondet_2023}{DiffusionDet} & 4 & 500 & 48.0 & 22.1 & 29.5 & 23.9 & 2.3 & 27.3 & 56.8 & 30.6 & 63.7 & 110.7 & 327 & 1.0 & 86 & 138 \\
\color[HTML]{FCC61D}{\ding{118}} \hyperlink{cite.zhu_deformable_2021}{Deformable DETR++} & 3+1 & 300 & 47.8 & 24.9 & 32.8 & 22.1 & 0.5 & 27.0 & 56.4 & 28.8 & 60.3 & 41.2 & 208 & 0.6 & 44 & 238 \\
\textbf{\color[HTML]{A913BA}{\ding{118}}} \hyperlink{cite.chen_diffusiondet_2023}{DiffusionDet} \ding{72} & {\cellcolor[HTML]{CBD4E4}} 3+2 & {\cellcolor[HTML]{CBD4E4}} 900 & {\cellcolor[HTML]{CBD4E4}} 47.7 & {\cellcolor[HTML]{CBD4E4}} 22.9 & {\cellcolor[HTML]{CBD4E4}} 32.7 & {\cellcolor[HTML]{CBD4E4}} 23.8 & {\cellcolor[HTML]{CBD4E4}} 2.3 & {\cellcolor[HTML]{CBD4E4}} 26.8 & {\cellcolor[HTML]{CBD4E4}} 56.3 & {\cellcolor[HTML]{CBD4E4}} 30.4 & {\cellcolor[HTML]{CBD4E4}} 63.7 & {\cellcolor[HTML]{CBD4E4}} 115.4 & {\cellcolor[HTML]{CBD4E4}} 435 & {\cellcolor[HTML]{CBD4E4}} 1.6 & {\cellcolor[HTML]{CBD4E4}} 129 & {\cellcolor[HTML]{CBD4E4}} 166
\end{tabular}}
\end{center}
\end{table}
\egroup

\clearpage

\subsection{Scaling Backbones and Framework Combinations}\label{subsec:appendix_scale}

\begin{figure}[h]
\centering
\includegraphics[width=0.9\linewidth]{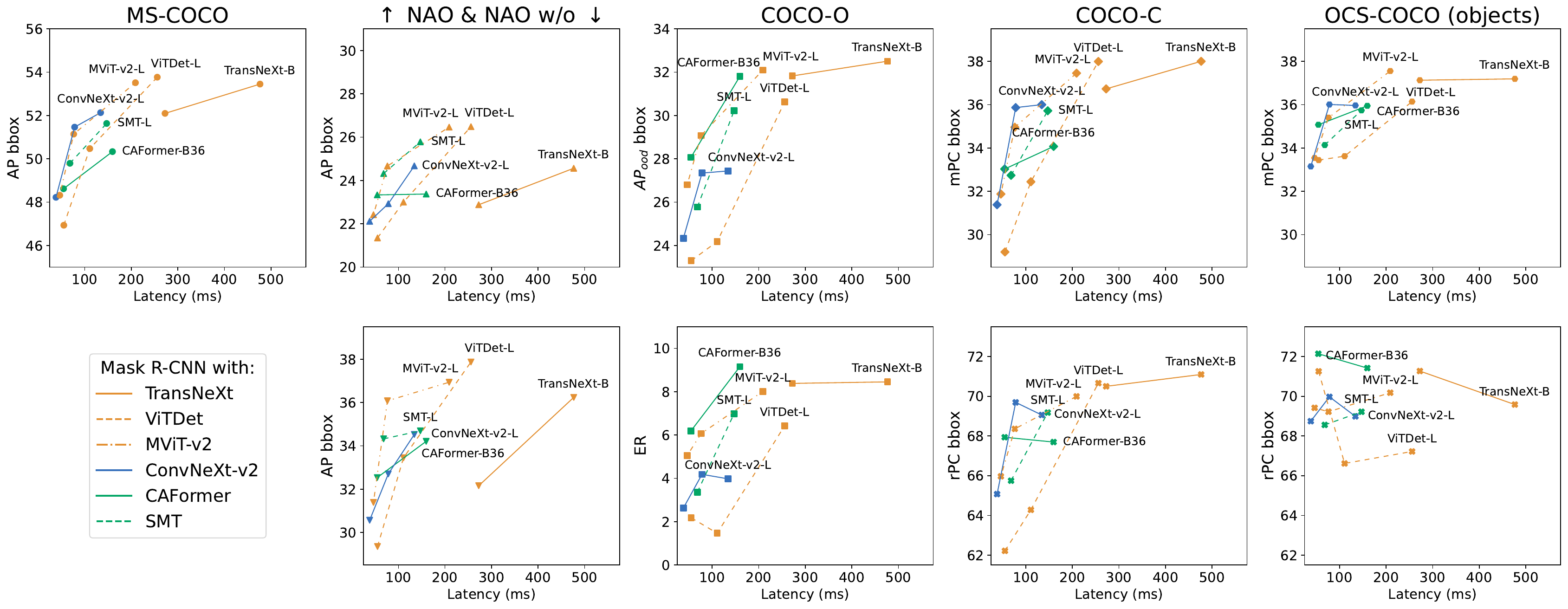}
\caption{\small\textbf{The scaling behavior of vision backbones:} Same models as \Cref{fig:scaling_backbones}. X-axis is inference latency.}
\label{fig:scaling_backbones_latency}
\end{figure}

In \Cref{fig:scaling_backbones_latency} we compare the models from \Cref{fig:scaling_backbones} by inference latency. In \Cref{tab:scale_exploration} we display detailed results as well as additional backbone architectures, including BiFormer, VMamba, InternImage, CSWin, MaxViT and ResNet. Note that size descriptors (e.g. ModelName-L) are not standardized in the literature.

\bgroup
\begin{table}[h!]
\def\arraystretch{1.25}  
\caption{\small \textbf{Scaling Vision Backbones with Mask R-CNN:} Models are grouped by architecture and then sorted by the best $AP^b$ performance on MS COCO. $\dag$ indicates the use of SFP instead of FPN. $\ddag$ indicates the use of LLRD. Relative metrics are calculated with full precision and rounded afterwards. Models are initialized from IN-1K weights, usually trained with supervised learning (SL) except for ConvNeXt-v2 and ViTDet. MViT-v2-L and SMT-L are initialized from supervised IN21K weights due to compatibility and availability.}
\label{tab:scale_exploration}
\begin{center}
\resizebox{\columnwidth}{!}{%
\begin{tabular}{l|c|ccc|cc|cc|cc|cc|c|c|c|c|c|}
 \toprule
 \multicolumn{6}{l}{\textbf{Mask R-CNN}} &
 \multicolumn{12}{r}{
 \textbf{\color[HTML]{3771bc}{\ding{108}}} \textbf{CNN} \textbf{\color[HTML]{e39134}{\ding{108}}} \textbf{ViT}  \textbf{\color[HTML]{02a665}{\ding{108}}}  \textbf{Hybrid} \textbf{\color[HTML]{FCC61D}{\ding{108}}}  \textbf{Metaformer*}  \textbf{\color[HTML]{A913BA}{\ding{108}}} \textbf{RNN or SSM}} \\
 \midrule
 \multirow{2}{*}{Backbone:} & Init. & \multicolumn{3}{c|}{MS COCO} & NAO & w/o & \multicolumn{2}{c|}{COCO-O} & \multicolumn{2}{c|}{COCO-C} & \multicolumn{2}{c|}{OCS-COCO (o)} & Params & MACs & ACTs & Inf. Lat. & Train. Lat. \\
 & Weights & $AP^b$ & $AP^m$ & $AP^o$ & $AP^b$ & $AP^b$ & $AP^b_{ood}$ & $ER$ &  $mPC^b$ &  $rPC^b$ &  $mPC^b$ &  $rPC^b$ & (M) & (G) & (G) & (ms) & (ms) \\
 \hline
\textbf{\color[HTML]{e39134}{\ding{108}}} \hyperlink{cite.li_exploring_2022}{ViTDet-L} $\dag \ddag$ & \cellcolor[HTML]{FFE140} MAE & 53.8 & 47.9 & 32.4 & 26.5 & 37.9 & 30.6 & 6.4 & 38.0 & 70.7 & 36.1 & 67.2 & 328.8 & 1695 & 2.7 & 256 & 827 \\
\textbf{\color[HTML]{e39134}{\ding{108}}} \hyperlink{cite.li_exploring_2022}{ViTDet-B} $\dag \ddag$ & \cellcolor[HTML]{FFE140} MAE & 50.5 & 45.4 & 29.9 & 23.0 & 33.5 & 24.2 & 1.5 & 32.4 & 64.3 & 33.6 & 66.6 & 109.0 & 674 & 1.5 & 111 & 356 \\
\textbf{\color[HTML]{e39134}{\ding{108}}} \hyperlink{cite.li_exploring_2022}{ViTDet-S} $\dag$ & SL & 46.9 & 41.8 & 26.7 & 21.4 & 29.4 & 23.3 & 2.2 & 29.2 & 62.2 & 33.4 & 71.3 & 42.6 & 328 & 0.8 & 55 & 206 \\
\hline
\color[HTML]{e39134}{\ding{108}} \hyperlink{cite.li_mvitv2_2022}{MViT-v2-L} & IN21K & 53.5 & 47.5 & 32.0 & 26.5 & 36.9 & 32.1 & 8.0 & 37.5 & 70.0 & 37.6 & 70.2 & 232.9 & 1077 & 2.7 & 209 & 868 \\
\color[HTML]{e39134}{\ding{108}} \hyperlink{cite.li_mvitv2_2022}{MViT-v2-B} & SL & 51.1 & 45.9 & 30.5 & 24.7 & 36.1 & 29.1 & 6.1 & 35.0 & 68.4 & 35.4 & 69.2 & 71.0 & 400 & 1.0 & 76 & 337 \\
\color[HTML]{e39134}{\ding{108}} \hyperlink{cite.li_mvitv2_2022}{MViT-v2-T} & SL & 48.3 & 43.9 & 28.7 & 22.4 & 31.4 & 26.8 & 5.1 & 31.9 & 66.0 & 33.5 & 69.4 & 43.7 & 284 & 0.6 & 46 & 192 \\
\hline
\color[HTML]{e39134}{\ding{108}} \hyperlink{cite.shi_transnext_2024}{TransNeXt-B} & SL & 53.5 & 47.5 & 32.3 & 24.6 & 36.2 & 32.5 & 8.5 & 38.0 & 71.1 & 37.2 & 69.6 & 109.2 & 728 & 6.7 & 477 & 2492 \\
\color[HTML]{e39134}{\ding{108}} \hyperlink{cite.shi_transnext_2024}{TransNeXt-T} & SL & 52.1 & 46.5 & 31.1 & 22.9 & 32.2 & 31.8 & 8.4 & 36.7 & 70.5 & 37.1 & 71.3 & 47.9 & 357 & 2.7 & 272 & 1106 \\
\hline
\textbf{\color[HTML]{3771bc}{\ding{108}}} \hyperlink{cite.woo_convnext_2023}{ConvNeXt-v2-L} $\ddag$ & \cellcolor[HTML]{FFE140} FCMAE & 52.1 & 46.6 & 31.5 & 24.7 & 34.5 & 27.4 & 4.0 & 36.0 & 69.1 & 36.0 & 69.0 & 217.1 & 896 & 1.0 & 134 & 458 \\
\textbf{\color[HTML]{3771bc}{\ding{108}}} \hyperlink{cite.woo_convnext_2023}{ConvNeXt-v2-B} $\ddag$ & \cellcolor[HTML]{FFE140} FCMAE & 51.5 & 46.1 & 30.9 & 22.9 & 32.7 & 27.3 & 4.2 & 35.9 & 69.7 & 36.0 & 70.0 & 108.1 & 496 & 0.7 & 78 & 271 \\
\textbf{\color[HTML]{3771bc}{\ding{108}}} \hyperlink{cite.woo_convnext_2023}{ConvNeXt-v2-T} $\ddag$ & \cellcolor[HTML]{FFE140} FCMAE & 48.2 & 43.7 & 28.3 & 22.1 & 30.6 & 24.3 & 2.6 & 31.4 & 65.1 & 33.2 & 68.7 & 48.1 & 267 & 0.4 & 38 & 137 \\
\hline
\color[HTML]{02a665}{\ding{108}} \hyperlink{cite.lin_scale-aware_2023}{SMT-L} & IN21K & 51.6 & 45.8 & 31.0 & 25.8 & 34.7 & 30.2 & 7.0 & 35.7 & 69.2 & 35.7 & 69.2 & 100.1 & 727 & 3.8 & 147 & 663 \\
\color[HTML]{02a665}{\ding{108}} \hyperlink{cite.lin_scale-aware_2023}{SMT-S} & SL & 49.8 & 44.5 & 29.6 & 24.3 & 34.3 & 25.8 & 3.4 & 32.7 & 65.8 & 34.1 & 68.6 & 42.2 & 350 & 2.0 & 68 & 330 \\
\hline
\color[HTML]{e39134}{\ding{108}} \hyperlink{cite.zhu_biformer_2023}{BiFormer-B} & SL & 51.6 & 46.2 & 30.8 & 23.8 & 35.0 & 29.3 & 6.0 & 35.0 & 67.7 & 37.1 & 71.8 & 76.3 & 410 & 1.5 & 85 & 520 \\
\color[HTML]{e39134}{\ding{108}} \hyperlink{cite.zhu_biformer_2023}{BiFormer-S} & SL & 50.7 & 45.5 & 30.0 & 22.5 & 33.9 & 30.5 & 7.6 & 35.2 & 69.4 & 36.6 & 72.1 & 45.2 & 287 & 1.0 & 60 & 381 \\
\hline
\color[HTML]{A913BA}{\ding{108}} \hyperlink{cite.liu_vmamba_2024}{VMamba-B} & SL & 51.1 & 45.4 & 30.2 & 23.6 & 33.3 & 27.9 & 4.9 & 35.2 & 69.0 & 35.8 & 70.1 & 107.9 & 496 & 1.7 & 54 & 234 \\
\color[HTML]{A913BA}{\ding{108}} \hyperlink{cite.liu_vmamba_2024}{VMamba-T} & SL & 49.3 & 44.4 & 29.2 & 22.2 & 31.4 & 24.6 & 2.4 & 32.8 & 66.6 & 34.1 & 69.1 & 49.8 & 276 & 0.7 & 30 & 139 \\
\hline
\textbf{\color[HTML]{3771bc}{\ding{108}}} \hyperlink{cite.wang_internimage_2023}{InternImage-B} $\ddag$ & SL & 50.9 & 45.8 & 30.4 & 23.7 & 35.0 & 27.9 & 5.0 & 34.1 & 67.0 & 34.7 & 68.2 & 115.2 & 512 & 1.0 & 83 & 298 \\
\textbf{\color[HTML]{3771bc}{\ding{108}}} \hyperlink{cite.wang_internimage_2023}{InternImage-T} $\ddag$ & SL & 50.0 & 45.1 & 29.7 & 23.2 & 32.0 & 26.8 & 4.3 & 32.6 & 65.1 & 33.9 & 67.8 & 48.9 & 275 & 0.6 & 45 & 169 \\
\hline
\color[HTML]{e39134}{\ding{108}} \hyperlink{cite.dong_cswin_2022}{CSWin-B} & SL & 50.8 & 45.5 & 30.2 & 22.5 & 31.6 & 30.6 & 7.7 & 35.2 & 69.4 & 36.5 & 72.0 & 96.9 & 540 & 1.7 & 98 & 410 \\
\color[HTML]{e39134}{\ding{108}} \hyperlink{cite.dong_cswin_2022}{CSWin-T} & SL & 49.2 & 44.3 & 29.1 & 23.6 & 32.9 & 27.8 & 5.7 & 34.2 & 69.5 & 35.5 & 72.1 & 42.0 & 285 & 0.9 & 49 & 223 \\
\hline
\color[HTML]{02a665}{\ding{108}} \hyperlink{cite.yu_metaformer_2024}{CAFormer-B36} & SL & 50.3 & 45.4 & 29.8 & 23.4 & 34.2 & 31.8 & 9.2 & 34.1 & 67.7 & 36.0 & 71.4 & 113.6 & 959 & 6.2 & 160 & 610 \\
\color[HTML]{02a665}{\ding{108}} \hyperlink{cite.yu_metaformer_2024}{CAFormer-S18} & SL & 48.6 & 44.2 & 28.4 & 23.3 & 32.5 & 28.1 & 6.2 & 33.0 & 67.9 & 35.1 & 72.1 & 43.4 & 354 & 2.0 & 55 & 203 \\
\hline
\color[HTML]{02a665}{\ding{108}} \hyperlink{cite.tu_maxvit_2022}{MaxViT-S} & SL & 50.2 & 45.2 & 29.9 & 23.9 & 33.3 & 30.5 & 7.9 & 34.9 & 69.5 & 36.4 & 72.5 & 88.6 & 408 & 2.1 & 65 & 273 \\
\color[HTML]{02a665}{\ding{108}} \hyperlink{cite.tu_maxvit_2022}{MaxViT-T} & SL & 48.7 & 44.0 & 29.0 & 22.3 & 32.7 & 28.1 & 6.2 & 33.3 & 68.5 & 35.5 & 73.1 & 50.8 & 286 & 1.4 & 48 & 215 \\
\hline
\color[HTML]{3771bc}{\ding{108}} \hyperlink{cite.he_deep_2016}{ResNet-152} & SL & 47.1 & 42.6 & 27.8 & 23.5 & 31.0 & 22.1 & 1.0 & 27.5 & 58.4 & 28.7 & 61.1 & 79.0 & 420 & 0.6 & 30 & 106 \\
\color[HTML]{3771bc}{\ding{108}} \hyperlink{cite.he_deep_2016}{ResNet-101} & SL & 46.4 & 42.3 & 27.6 & 23.1 & 30.4 & 21.6 & 0.7 & 26.5 & 57.2 & 28.5 & 61.3 & 63.4 & 342 & 0.5 & 25 & 87 \\
\color[HTML]{3771bc}{\ding{108}} \hyperlink{cite.he_deep_2016}{ResNet-50} & SL & 44.3 & 40.6 & 25.9 & 22.3 & 29.4 & 19.0 & -1.0 & 23.2 & 52.4 & 25.4 & 57.4 & 44.4 & 264 & 0.3 & 22 & 71 \\
\end{tabular}}
\end{center}
\end{table}
\egroup

\subsection{Robust Vision Backbones - Additional Results}\label{subsec:appendix_robust_vision_backbones}

In \Cref{tab:robust_vision_backbones_a1} we provide the segmentation and boundary results for COCO-C and OCS-COCO (objects) that are missing in \Cref{tab:robust_vision_backbones}. In \Cref{tab:robust_vision_backbones_a2} we provide additional results for OCS-COCO (stylized COCO) and OCS-COCO (background). In \Cref{tab:robust_vision_backbones_a3} we provide additional results for Sama-COCO and COCO-ReM as well as the corresponding COCO-C evaluations. All models are trained on MS-COCO.

\subsection{Robust Detection Frameworks - Additional Results}\label{subsec:appendix_robust_detection_frameworks}

In \Cref{tab:robust_frameworks_a1} we provide the segmentation and boundary results for COCO-C and OCS-COCO (objects) that are missing in \Cref{tab:robust_frameworks}. In \Cref{tab:robust_frameworks_a2} we provide additional results for OCS-COCO (stylized COCO) and OCS-COCO (background). In \Cref{tab:robust_frameworks_a3} we provide additional results for Sama-COCO and COCO-ReM as well as the corresponding COCO-C evaluations. All models are trained on MS-COCO.

\bgroup
\begin{table}[h!]
\def\arraystretch{1.25}  
\caption{\small \textbf{Additional Results I: COCO-C and OCS-COCO (objects) for small vision backbones} with Mask R-CNN. Models are sorted by $AP^b$ performance on MS COCO (not compute-normalized). $\dag$ indicates the use of SFP instead of FPN. $\ddag$ indicates the use of LLRD. Relative metrics are calculated with full precision and rounded afterwards. We highlight the top 10 (orange) and bottom 10 (blue) models for each metric. Please note that TrVDet was pre-trained on IN-21K using a very large EVA-CLIP teacher (+). All other models are initialized from IN-1K weights, usually trained with supervised learning (SL) except for ConvNeXt-v2 and HieraDet.}
\label{tab:robust_vision_backbones_a1}
\begin{center}
\resizebox{\columnwidth}{!}{%
\begin{tabular}{l|c|ccc|cccccc|cccccc|c|c|c|c|c|}
 \toprule
 \multicolumn{11}{l}{\textbf{Mask R-CNN}} &
 \multicolumn{11}{r}{
 \textbf{\color[HTML]{3771bc}{\ding{108}}} \textbf{CNN} \textbf{\color[HTML]{e39134}{\ding{108}}} \textbf{ViT}  \textbf{\color[HTML]{02a665}{\ding{108}}}  \textbf{Hybrid} \textbf{\color[HTML]{FCC61D}{\ding{108}}}  \textbf{Metaformer*}  \textbf{\color[HTML]{A913BA}{\ding{108}}} \textbf{RNN or SSM}} \\
 \midrule
 \multirow{2}{*}{Backbone:} & Init. & \multicolumn{3}{c|}{MS COCO} & \multicolumn{6}{c|}{COCO-C} & \multicolumn{6}{c|}{OCS-COCO (objects)} & Params & MACs & Acts & Inf. Lat. & Train Lat. \\
 & Weights & $AP^b$ & $AP^m$ & $AP^o$ & $mPC^b$ & $mPC^m$ & $mPC^o$ & $rPC^b$ & $rPC^m$ & $rPC^o$ & $mPC^b$ & $mPC^m$ & $mPC^o$ & $rPC^b$ & $rPC^m$ & $rPC^o$ & (M) & (G) & (G) & (ms) & (ms) \\
 \hline
\bfseries \color[HTML]{e39134}{\ding{108}} \hyperlink{cite.shi_transnext_2024}{TransNeXt-T} & SL & {\cellcolor[HTML]{F8D2A3}} \bfseries 52.1 & {\cellcolor[HTML]{F8D2A3}} \bfseries 46.5 & {\cellcolor[HTML]{F8D2A3}} \bfseries 31.1 & {\cellcolor[HTML]{F8D2A3}} \bfseries 36.7 & {\cellcolor[HTML]{F8D2A3}} \bfseries 32.2 & {\cellcolor[HTML]{F8D2A3}} \bfseries 18.7 & {\cellcolor[HTML]{F7D5AC}} 70.5 & {\cellcolor[HTML]{F7D5AC}} 69.1 & {\cellcolor[HTML]{F7D5AC}} 60.1 & {\cellcolor[HTML]{F8D2A3}} \bfseries 37.1 & {\cellcolor[HTML]{F8D2A3}} \bfseries 33.3 & {\cellcolor[HTML]{F8D2A3}} \bfseries 20.8 & 71.3 & {\cellcolor[HTML]{F3EDE7}} 71.6 & {\cellcolor[HTML]{F4E6D6}} 66.9 & 47.9 & 357 & 2.7 & 272 & 1106 \\
\bfseries \color[HTML]{e39134}{\ding{108}} \hyperlink{cite.xia_dat_2023}{DAT-T++} & SL & {\cellcolor[HTML]{F7D5AC}} 50.8 & {\cellcolor[HTML]{F7D5AC}} 45.5 & {\cellcolor[HTML]{F7D5AC}} 30.2 & {\cellcolor[HTML]{F7D5AC}} 36.2 & {\cellcolor[HTML]{F7D5AC}} 31.8 & {\cellcolor[HTML]{F7D5AC}} 18.3 & {\cellcolor[HTML]{F8D2A3}} \bfseries 71.3 & {\cellcolor[HTML]{F8D2A3}} \bfseries 69.9 & {\cellcolor[HTML]{F8D2A3}} \bfseries 60.6 & {\cellcolor[HTML]{F7D9B4}} 36.1 & {\cellcolor[HTML]{F7D9B4}} 32.5 & {\cellcolor[HTML]{F7D9B4}} 20.2 & 71.1 & 71.3 & {\cellcolor[HTML]{F3EDE7}} 66.8 & 43.6 & 301 & 1.3 & 78 & 719 \\
\color[HTML]{e39134}{\ding{108}} \hyperlink{cite.zhu_biformer_2023}{BiFormer-S} & SL & {\cellcolor[HTML]{F7D9B4}} 50.7 & {\cellcolor[HTML]{F7D9B4}} 45.5 & {\cellcolor[HTML]{F7D9B4}} 30.0 & {\cellcolor[HTML]{F7D9B4}} 35.2 & {\cellcolor[HTML]{F7D9B4}} 31.0 & {\cellcolor[HTML]{F7D9B4}} 17.7 & {\cellcolor[HTML]{F6DCBD}} 69.4 & {\cellcolor[HTML]{F6DCBD}} 68.1 & {\cellcolor[HTML]{F7D9B4}} 59.0 & {\cellcolor[HTML]{F7D5AC}} 36.6 & {\cellcolor[HTML]{F7D5AC}} 33.1 & {\cellcolor[HTML]{F7D5AC}} 20.4 & {\cellcolor[HTML]{F6DFC5}} 72.1 & {\cellcolor[HTML]{F6DCBD}} 72.6 & {\cellcolor[HTML]{F6DCBD}} 68.0 & 45.2 & 287 & 1.0 & 60 & 381 \\
\color[HTML]{3771bc}{\ding{108}} \hyperlink{cite.wang_internimage_2023}{InternImage-T} & SL & {\cellcolor[HTML]{F6DCBD}} 50.0 & {\cellcolor[HTML]{F6DCBD}} 45.1 & {\cellcolor[HTML]{F6DCBD}} 29.7 & 32.6 & 28.8 & 16.2 & 65.1 & 63.9 & 54.6 & 33.9 & 30.5 & 18.3 & 67.8 & 67.8 & 61.8 & 48.9 & 275 & 0.6 & 45 & 169 \\
\color[HTML]{3771bc}{\ding{108}} \hyperlink{cite.li_moganet_2024}{MogaNet-S} & SL & {\cellcolor[HTML]{F6DFC5}} 49.9 & {\cellcolor[HTML]{F6DFC5}} 44.8 & {\cellcolor[HTML]{F6DFC5}} 29.7 & 32.5 & 28.6 & 16.6 & 65.1 & 63.9 & 55.9 & 33.0 & 29.7 & 18.1 & {\cellcolor[HTML]{D8DEE9}} 66.1 & 66.4 & 61.0 & 45.0 & 276 & 0.7 & 39 & 209 \\
\color[HTML]{02a665}{\ding{108}} \hyperlink{cite.lin_scale-aware_2023}{SMT-S} & SL & {\cellcolor[HTML]{F5E3CD}} 49.8 & {\cellcolor[HTML]{F4E6D6}} 44.5 & {\cellcolor[HTML]{F4E6D6}} 29.6 & 32.7 & 28.8 & {\cellcolor[HTML]{F4EADE}} 16.7 & 65.8 & 64.6 & 56.3 & 34.1 & 30.6 & 18.9 & 68.6 & 68.7 & 63.9 & 42.2 & 350 & 2.0 & 68 & 330 \\
\color[HTML]{A913BA}{\ding{108}} \hyperlink{cite.shi_multi-scale_2024}{MSVMamba-T} & SL & {\cellcolor[HTML]{F4E6D6}} 49.8 & {\cellcolor[HTML]{F5E3CD}} 44.7 & {\cellcolor[HTML]{F5E3CD}} 29.6 & 32.8 & 28.9 & {\cellcolor[HTML]{F3F0EE}} 16.6 & 66.0 & 64.7 & 56.1 & {\cellcolor[HTML]{F4EADE}} 34.7 & {\cellcolor[HTML]{F3F0EE}} 31.1 & {\cellcolor[HTML]{F3EDE7}} 19.0 & 69.8 & 69.6 & 64.2 & 51.8 & 281 & 0.7 & 47 & 208 \\
\color[HTML]{A913BA}{\ding{108}} \hyperlink{cite.liu_vmamba_2024}{VMamba-T} & SL & {\cellcolor[HTML]{F4EADE}} 49.3 & {\cellcolor[HTML]{F3EDE7}} 44.4 & {\cellcolor[HTML]{F3EDE7}} 29.2 & 32.8 & 29.0 & 16.4 & 66.6 & 65.3 & 56.1 & 34.1 & 30.7 & 18.6 & 69.1 & 69.2 & 63.8 & 49.8 & 276 & 0.7 & 30 & 139 \\
\color[HTML]{e39134}{\ding{108}} \hyperlink{cite.dong_cswin_2022}{CSWin-T} & SL & {\cellcolor[HTML]{F3EDE7}} 49.2 & {\cellcolor[HTML]{F3F0EE}} 44.3 & 29.1 & {\cellcolor[HTML]{F6DCBD}} 34.2 & {\cellcolor[HTML]{F6DCBD}} 30.2 & {\cellcolor[HTML]{F6DCBD}} 17.1 & {\cellcolor[HTML]{F7D9B4}} 69.5 & {\cellcolor[HTML]{F7D9B4}} 68.2 & {\cellcolor[HTML]{F6DCBD}} 58.7 & {\cellcolor[HTML]{F6DFC5}} 35.5 & {\cellcolor[HTML]{F6DFC5}} 32.0 & {\cellcolor[HTML]{F6DFC5}} 19.5 & {\cellcolor[HTML]{F5E3CD}} 72.1 & {\cellcolor[HTML]{F6DFC5}} 72.1 & {\cellcolor[HTML]{F5E3CD}} 67.1 & 42.0 & 285 & 0.9 & 49 & 223 \\
\color[HTML]{02a665}{\ding{108}} \hyperlink{cite.zhou_understanding_2022}{FAN-S-Hybrid} & SL & {\cellcolor[HTML]{F3F0EE}} 49.1 & {\cellcolor[HTML]{F4EADE}} 44.4 & {\cellcolor[HTML]{F4EADE}} 29.3 & {\cellcolor[HTML]{F4EADE}} 33.1 & {\cellcolor[HTML]{F4EADE}} 29.3 & {\cellcolor[HTML]{F4E6D6}} 16.7 & 67.5 & 66.0 & 56.9 & 34.2 & {\cellcolor[HTML]{F3EDE7}} 31.1 & {\cellcolor[HTML]{F4EADE}} 19.1 & 69.8 & 70.0 & 65.1 & 48.7 & 446 & 2.0 & 79 & 287 \\
\hdashline
\textbf{\color[HTML]{3771bc}{\ding{108}}} \hyperlink{cite.rao_hornet_2022}{HorNet-T} $\ddag$ & SL & 49.0 & 44.1 & 29.1 & {\cellcolor[HTML]{F3EDE7}} 33.1 & {\cellcolor[HTML]{F3F0EE}} 29.2 & {\cellcolor[HTML]{F5E3CD}} 16.8 & 67.5 & 66.2 & {\cellcolor[HTML]{F4EADE}} 57.6 & 33.3 & 29.9 & 18.1 & 68.0 & 67.8 & 62.2 & 42.6 & 254 & 0.5 & 44 & 165 \\
\textbf{\color[HTML]{02a665}{\ding{108}}} \hyperlink{cite.xia_vit-comer_2024}{ViT-CoMer-S} $\ddag$ & SL & 49.0 & 43.7 & 28.4 & 32.2 & 28.2 & 15.7 & 65.7 & 64.5 & 55.3 & 33.8 & 30.1 & 18.2 & 69.0 & 69.0 & 64.0 & 50.3 & 504 & 1.4 & 106 & 310 \\
\color[HTML]{e39134}{\ding{108}} \hyperlink{cite.hassani_dilated_2023}{DiNAT-T} & SL & 49.0 & 44.2 & {\cellcolor[HTML]{F3F0EE}} 29.1 & {\cellcolor[HTML]{F6DFC5}} 33.4 & {\cellcolor[HTML]{F5E3CD}} 29.5 & {\cellcolor[HTML]{F3EDE7}} 16.6 & {\cellcolor[HTML]{F4EADE}} 68.2 & {\cellcolor[HTML]{F4EADE}} 66.7 & {\cellcolor[HTML]{F3F0EE}} 57.1 & {\cellcolor[HTML]{F4E6D6}} 34.8 & {\cellcolor[HTML]{F4E6D6}} 31.5 & {\cellcolor[HTML]{F5E3CD}} 19.3 & 71.1 & 71.1 & 66.1 & 47.5 & 263 & 0.6 & 41 & 189 \\
\color[HTML]{e39134}{\ding{108}} \hyperlink{cite.wang_pvtv2_2022}{PVT-v2-B2} & SL & 48.8 & 44.1 & 28.9 & 32.8 & 29.1 & 16.5 & 67.2 & 65.9 & 57.1 & 33.6 & 30.5 & 18.4 & 68.8 & 69.0 & 63.7 & 45.0 & 316 & 1.2 & 47 & 211 \\
\color[HTML]{02a665}{\ding{108}} \hyperlink{cite.li_uniformer_2023}{UniFormer-S} & SL & 48.8 & 44.3 & 29.1 & 32.5 & 28.9 & 16.3 & 66.6 & 65.2 & 56.0 & {\cellcolor[HTML]{F3F0EE}} 34.5 & {\cellcolor[HTML]{F4EADE}} 31.3 & {\cellcolor[HTML]{F4E6D6}} 19.1 & 70.8 & 70.7 & 65.7 & 41.2 & 275 & 0.7 & 37 & 159 \\
\color[HTML]{02a665}{\ding{108}} \hyperlink{cite.tu_maxvit_2022}{MaxViT-T} & SL & 48.7 & 44.0 & 29.0 & {\cellcolor[HTML]{F5E3CD}} 33.3 & {\cellcolor[HTML]{F6DFC5}} 29.5 & {\cellcolor[HTML]{F6DFC5}} 16.8 & {\cellcolor[HTML]{F4E6D6}} 68.5 & {\cellcolor[HTML]{F4E6D6}} 67.1 & {\cellcolor[HTML]{F4E6D6}} 58.0 & {\cellcolor[HTML]{F6DCBD}} 35.5 & {\cellcolor[HTML]{F6DCBD}} 32.3 & {\cellcolor[HTML]{F6DCBD}} 19.9 & {\cellcolor[HTML]{F7D9B4}} 73.1 & {\cellcolor[HTML]{F7D9B4}} 73.4 & {\cellcolor[HTML]{F7D9B4}} 68.8 & 50.8 & 286 & 1.4 & 48 & 215 \\
\textbf{\color[HTML]{e39134}{\ding{108}}} \hyperlink{cite.fang_eva-02_2024}{TrVDet-S (EVA-02)} $\dag \ddag$ & \footnotesize \cellcolor[HTML]{FFE140} MIM+ & 48.6 & 42.9 & 27.5 & 31.5 & 27.4 & 15.2 & 64.8 & 63.8 & 55.2 & 33.8 & 30.2 & 18.1 & 69.6 & 70.4 & 65.9 & 42.5 & 324 & 0.8 & 41 & 152 \\
\color[HTML]{02a665}{\ding{108}} \hyperlink{cite.yu_metaformer_2024}{CAFormer-S18} & SL & 48.6 & 44.2 & 28.4 & {\cellcolor[HTML]{F3F0EE}} 33.0 & {\cellcolor[HTML]{F4E6D6}} 29.4 & 16.1 & {\cellcolor[HTML]{F3EDE7}} 67.9 & {\cellcolor[HTML]{F3EDE7}} 66.5 & 56.6 & {\cellcolor[HTML]{F5E3CD}} 35.1 & {\cellcolor[HTML]{F5E3CD}} 31.9 & {\cellcolor[HTML]{F3F0EE}} 19.0 & {\cellcolor[HTML]{F6DCBD}} 72.1 & {\cellcolor[HTML]{F5E3CD}} 72.1 & {\cellcolor[HTML]{F4EADE}} 66.8 & 43.4 & 354 & 2.0 & 55 & 203 \\
\color[HTML]{02a665}{\ding{108}} \hyperlink{cite.lee_mpvit_2022}{MPViT-S} & SL & 48.6 & 43.7 & 28.5 & 32.5 & 28.8 & 16.2 & 67.0 & 65.8 & 56.8 & 33.6 & 30.3 & 18.5 & 69.1 & 69.4 & 64.7 & 42.7 & 274 & 0.8 & 126 & 321 \\
\color[HTML]{3771bc}{\ding{108}} \hyperlink{cite.yu_metaformer_2024}{ConvFormer-S18} & SL & 48.4 & 43.7 & 28.2 & 30.5 & 27.0 & 15.1 & {\cellcolor[HTML]{E4E7EE}} 63.1 & {\cellcolor[HTML]{F0F1F3}} 61.8 & {\cellcolor[HTML]{F0F1F3}} 53.4 & 32.0 & 28.9 & 17.1 & {\cellcolor[HTML]{E4E7EE}} 66.1 & {\cellcolor[HTML]{D8DEE9}} 66.1 & {\cellcolor[HTML]{E4E7EE}} 60.5 & 43.8 & 255 & 0.4 & 38 & 168 \\
\color[HTML]{e39134}{\ding{108}} \hyperlink{cite.hassani_neighborhood_2023}{NAT-T} & SL & 48.4 & 43.9 & 28.9 & 31.0 & 27.5 & 15.5 & 64.0 & 62.7 & 53.7 & {\cellcolor[HTML]{F0F1F3}} 31.7 & {\cellcolor[HTML]{F0F1F3}} 28.8 & 17.3 & {\cellcolor[HTML]{B2C0DA}} 65.6 & {\cellcolor[HTML]{B2C0DA}} 65.6 & {\cellcolor[HTML]{CBD4E4}} 60.0 & 47.5 & 263 & 0.6 & 40 & 184 \\
\color[HTML]{e39134}{\ding{108}} \hyperlink{cite.li_mvitv2_2022}{MViT-v2-T} & SL & 48.3 & 43.9 & 28.7 & 31.9 & 28.4 & 16.0 & 66.0 & 64.7 & 55.8 & 33.5 & 30.4 & 18.5 & 69.4 & 69.3 & 64.4 & 43.7 & 284 & 0.6 & 46 & 192 \\
\color[HTML]{02a665}{\ding{108}} \hyperlink{cite.chen_vision_2023}{ViT-Adapter-S} & SL & 48.3 & 43.3 & 28.3 & 30.5 & 26.7 & 15.1 & {\cellcolor[HTML]{F0F1F3}} 63.2 & {\cellcolor[HTML]{E4E7EE}} 61.7 & {\cellcolor[HTML]{E4E7EE}} 53.2 & {\cellcolor[HTML]{F3EDE7}} 34.6 & 30.9 & 18.8 & {\cellcolor[HTML]{F4EADE}} 71.6 & {\cellcolor[HTML]{F3F0EE}} 71.5 & 66.4 & 47.8 & 415 & 1.1 & 67 & 236 \\
\color[HTML]{e39134}{\ding{108}} \hyperlink{cite.hatamizadeh_global_2023}{GC-ViT-T} & SL & 48.2 & 43.8 & 28.6 & 32.7 & 29.1 & 16.3 & {\cellcolor[HTML]{F3F0EE}} 67.7 & {\cellcolor[HTML]{F3F0EE}} 66.3 & 56.9 & 32.9 & 29.9 & 18.0 & 68.3 & 68.2 & 62.7 & 48.3 & 338 & 1.6 & 56 & 258 \\
\textbf{\color[HTML]{3771bc}{\ding{108}}} \hyperlink{cite.woo_convnext_2023}{ConvNeXt-v2-T} $\ddag$ & \footnotesize \cellcolor[HTML]{FFE140} FCMAE & 48.2 & 43.7 & 28.3 & 31.4 & 27.8 & 15.6 & 65.1 & 63.7 & 55.2 & 33.2 & 29.8 & 17.8 & 68.7 & 68.3 & 62.8 & 48.1 & 267 & 0.4 & 38 & 137 \\
\color[HTML]{FCC61D}{\ding{108}} \hyperlink{cite.yang_focal_2022}{FocalNet-T} & SL & 48.1 & 43.7 & 28.6 & 32.0 & 28.5 & 16.0 & 66.6 & 65.2 & 56.0 & 33.9 & 30.6 & 18.5 & 70.5 & 70.0 & 64.5 & 49.4 & 276 & 0.5 & 43 & 183 \\
\textbf{\color[HTML]{e39134}{\ding{108}}} \hyperlink{cite.bolya_window_2024}{HieraDet-T} $\ddag$ & \footnotesize \cellcolor[HTML]{FFE140} MAE+SL & 48.0 & 43.6 & 28.1 & 31.1 & 27.8 & 15.3 & 64.8 & 63.6 & 54.4 & 32.2 & 29.3 & 17.4 & 67.1 & 67.3 & 61.8 & 47.2 & 317 & 0.7 & 43 & 140 \\
\textbf{\color[HTML]{3771bc}{\ding{108}}} \hyperlink{cite.liu_more_2023}{SLaK-T} $\ddag$ & SL & 47.8 & 43.6 & 28.3 & 32.9 & {\cellcolor[HTML]{F3EDE7}} 29.3 & 16.4 & {\cellcolor[HTML]{F5E3CD}} 68.8 & {\cellcolor[HTML]{F5E3CD}} 67.3 & {\cellcolor[HTML]{F5E3CD}} 58.1 & 32.7 & 29.6 & 17.6 & 68.3 & 68.1 & 62.3 & 49.6 & 328 & 0.4 & 70 & 279 \\
\textbf{\color[HTML]{02a665}{\ding{108}}} \hyperlink{cite.duan_vision-rwkv_2025}{VRWKV-Adapter-S} $\ddag$ & SL & 47.8 & 42.9 & 27.8 & {\cellcolor[HTML]{F4E6D6}} 33.1 & 29.1 & 16.3 & {\cellcolor[HTML]{F6DFC5}} 69.3 & {\cellcolor[HTML]{F6DFC5}} 67.7 & {\cellcolor[HTML]{F6DFC5}} 58.7 & 34.2 & 30.5 & 18.4 & {\cellcolor[HTML]{F3EDE7}} 71.5 & 71.2 & 66.3 & 49.6 & 365 & 0.6 & 72 & 254 \\
\textbf{\color[HTML]{e39134}{\ding{108}}} \hyperlink{cite.li_exploring_2022}{ViTDet-S (DeiT III)} $\dag \ddag$ & SL & 47.8 & 42.7 & {\cellcolor[HTML]{F0F1F3}} 27.2 & 31.5 & 27.7 & 15.2 & 65.9 & 64.8 & 55.9 & 33.1 & 29.8 & 17.7 & 69.2 & 69.7 & 65.0 & 42.6 & 328 & 0.8 & 55 & 212 \\
\color[HTML]{02a665}{\ding{108}} \hyperlink{cite.chen_visformer_2021}{VisFormer-v2-S} & SL & 47.7 & 43.2 & 28.2 & 30.2 & 26.8 & 15.1 & 63.2 & 62.0 & 53.6 & {\cellcolor[HTML]{E4E7EE}} 31.4 & {\cellcolor[HTML]{E4E7EE}} 28.4 & {\cellcolor[HTML]{E4E7EE}} 16.9 & {\cellcolor[HTML]{BFCADF}} 65.8 & {\cellcolor[HTML]{BFCADF}} 65.9 & {\cellcolor[HTML]{BFCADF}} 60.0 & 42.8 & 267 & 0.5 & 33 & 135 \\
\color[HTML]{3771bc}{\ding{108}} \hyperlink{cite.yu_mambaout_2025}{MambaOut-T} & SL & 47.4 & 42.8 & 27.9 & {\cellcolor[HTML]{B2C0DA}} 27.3 & {\cellcolor[HTML]{B2C0DA}} 24.2 & {\cellcolor[HTML]{B2C0DA}} 13.7 & {\cellcolor[HTML]{99ACCF}} 57.6 & {\cellcolor[HTML]{99ACCF}} 56.6 & {\cellcolor[HTML]{99ACCF}} 48.9 & {\cellcolor[HTML]{A6B7D5}} 29.5 & {\cellcolor[HTML]{A6B7D5}} 26.6 & {\cellcolor[HTML]{A6B7D5}} 15.7 & {\cellcolor[HTML]{99ACCF}} 62.2 & {\cellcolor[HTML]{99ACCF}} 62.2 & {\cellcolor[HTML]{99ACCF}} 56.2 & 43.1 & 267 & 0.5 & 34 & 143 \\
\textbf{\color[HTML]{A913BA}{\ding{108}}} \hyperlink{cite.alkin_vision-lstm_2025}{ViLDet-S (xLSTM)} $\dag$ & SL & 47.2 & 42.6 & 27.3 & 30.5 & 27.0 & 15.0 & 64.6 & 63.3 & 54.9 & 33.7 & 30.3 & 18.1 & {\cellcolor[HTML]{F3F0EE}} 71.3 & 71.2 & 66.5 & 45.0 & 511 & 1.4 & 138 & 621 \\
\textbf{\color[HTML]{e39134}{\ding{108}}} \hyperlink{cite.li_exploring_2022}{ViTDet-S} $\dag$ & SL & 46.9 & {\cellcolor[HTML]{CBD4E4}} 41.8 & {\cellcolor[HTML]{CBD4E4}} 26.7 & {\cellcolor[HTML]{E4E7EE}} 29.2 & {\cellcolor[HTML]{D8DEE9}} 25.6 & {\cellcolor[HTML]{F0F1F3}} 14.1 & {\cellcolor[HTML]{D8DEE9}} 62.2 & {\cellcolor[HTML]{D8DEE9}} 61.3 & {\cellcolor[HTML]{D8DEE9}} 53.1 & 33.4 & 30.0 & 18.0 & 71.3 & {\cellcolor[HTML]{F4EADE}} 71.7 & {\cellcolor[HTML]{F6DFC5}} 67.4 & 42.6 & 328 & 0.8 & 55 & 206 \\
\hdashline
\textbf{\color[HTML]{3771bc}{\ding{108}}} \hyperlink{cite.liu_convnet_2022}{ConvNeXt-T} $\ddag$ & SL & {\cellcolor[HTML]{F0F1F3}} 46.5 & 42.5 & 27.4 & 30.0 & 26.8 & 14.9 & 64.5 & 63.1 & 54.5 & {\cellcolor[HTML]{D8DEE9}} 31.2 & {\cellcolor[HTML]{D8DEE9}} 28.3 & {\cellcolor[HTML]{D8DEE9}} 16.8 & 67.1 & 66.6 & 61.2 & 48.1 & 267 & 0.4 & 35 & 116 \\
\color[HTML]{3771bc}{\ding{108}} \hyperlink{cite.zhu_deformable_2019}{ResNet-50 + DCNv2} & SL & {\cellcolor[HTML]{E4E7EE}} 46.4 & {\cellcolor[HTML]{F0F1F3}} 42.2 & {\cellcolor[HTML]{E4E7EE}} 27.1 & {\cellcolor[HTML]{99ACCF}} 27.2 & {\cellcolor[HTML]{99ACCF}} 24.2 & {\cellcolor[HTML]{A6B7D5}} 13.5 & {\cellcolor[HTML]{A6B7D5}} 58.5 & {\cellcolor[HTML]{A6B7D5}} 57.4 & {\cellcolor[HTML]{A6B7D5}} 49.6 & {\cellcolor[HTML]{CBD4E4}} 30.7 & {\cellcolor[HTML]{CBD4E4}} 28.0 & {\cellcolor[HTML]{BFCADF}} 16.4 & {\cellcolor[HTML]{CBD4E4}} 66.1 & {\cellcolor[HTML]{F0F1F3}} 66.3 & {\cellcolor[HTML]{D8DEE9}} 60.3 & 45.3 & 269 & 0.4 & 27 & 98 \\
\color[HTML]{e39134}{\ding{108}} \hyperlink{cite.liu_swin_2022}{Swin-v2-T} & SL & {\cellcolor[HTML]{D8DEE9}} 46.0 & {\cellcolor[HTML]{E4E7EE}} 42.1 & 27.2 & {\cellcolor[HTML]{CBD4E4}} 28.1 & {\cellcolor[HTML]{CBD4E4}} 25.2 & {\cellcolor[HTML]{D8DEE9}} 13.9 & {\cellcolor[HTML]{CBD4E4}} 61.0 & {\cellcolor[HTML]{CBD4E4}} 59.7 & {\cellcolor[HTML]{CBD4E4}} 51.2 & {\cellcolor[HTML]{BFCADF}} 30.6 & {\cellcolor[HTML]{B2C0DA}} 27.8 & {\cellcolor[HTML]{B2C0DA}} 16.3 & {\cellcolor[HTML]{F0F1F3}} 66.4 & {\cellcolor[HTML]{CBD4E4}} 65.9 & {\cellcolor[HTML]{B2C0DA}} 59.8 & 47.9 & 269 & 0.5 & 38 & 143 \\
\color[HTML]{e39134}{\ding{108}} \hyperlink{cite.liu_swin_2021}{Swin-T} & SL & {\cellcolor[HTML]{CBD4E4}} 45.9 & {\cellcolor[HTML]{D8DEE9}} 42.0 & {\cellcolor[HTML]{D8DEE9}} 27.0 & {\cellcolor[HTML]{BFCADF}} 27.8 & {\cellcolor[HTML]{BFCADF}} 24.9 & {\cellcolor[HTML]{BFCADF}} 13.7 & {\cellcolor[HTML]{BFCADF}} 60.6 & {\cellcolor[HTML]{BFCADF}} 59.3 & {\cellcolor[HTML]{BFCADF}} 50.9 & {\cellcolor[HTML]{B2C0DA}} 30.5 & {\cellcolor[HTML]{BFCADF}} 27.8 & {\cellcolor[HTML]{CBD4E4}} 16.4 & 66.5 & {\cellcolor[HTML]{E4E7EE}} 66.2 & {\cellcolor[HTML]{F0F1F3}} 60.7 & 47.8 & 272 & 0.5 & 37 & 136 \\
\color[HTML]{FCC61D}{\ding{108}} \hyperlink{cite.yu_metaformer_2024}{PoolFormer-v2-S36} & SL & {\cellcolor[HTML]{BFCADF}} 45.5 & {\cellcolor[HTML]{BFCADF}} 41.4 & {\cellcolor[HTML]{BFCADF}} 26.1 & {\cellcolor[HTML]{A6B7D5}} 27.2 & {\cellcolor[HTML]{A6B7D5}} 24.2 & {\cellcolor[HTML]{99ACCF}} 13.1 & {\cellcolor[HTML]{B2C0DA}} 59.7 & {\cellcolor[HTML]{B2C0DA}} 58.5 & {\cellcolor[HTML]{B2C0DA}} 50.0 & {\cellcolor[HTML]{99ACCF}} 29.3 & {\cellcolor[HTML]{99ACCF}} 26.6 & {\cellcolor[HTML]{99ACCF}} 15.3 & {\cellcolor[HTML]{A6B7D5}} 64.5 & {\cellcolor[HTML]{A6B7D5}} 64.1 & {\cellcolor[HTML]{A6B7D5}} 58.5 & 50.4 & 276 & 0.4 & 46 & 176 \\
\bfseries \color[HTML]{3771bc}{\ding{108}} \hyperlink{cite.wang_can_2023}{Robust-ResNet} & SL & {\cellcolor[HTML]{B2C0DA}} 45.0 & {\cellcolor[HTML]{A6B7D5}} 40.6 & {\cellcolor[HTML]{99ACCF}} 25.7 & 30.4 & 26.8 & 14.8 & 67.5 & 66.1 & {\cellcolor[HTML]{F3EDE7}} 57.6 & 33.4 & 30.1 & 18.0 & {\cellcolor[HTML]{F8D2A3}} \bfseries 74.3 & {\cellcolor[HTML]{F8D2A3}} \bfseries 74.2 & {\cellcolor[HTML]{F8D2A3}} \bfseries 70.0 & 54.2 & 267 & 0.3 & 22 & 107 \\
\textbf{\color[HTML]{A913BA}{\ding{108}}} \hyperlink{cite.zhu_vision_2024}{Vim-S} $\dag$ & SL & {\cellcolor[HTML]{A6B7D5}} 44.6 & {\cellcolor[HTML]{8099C5}} \bfseries 40.0 & {\cellcolor[HTML]{8099C5}} \bfseries 24.9 & {\cellcolor[HTML]{F0F1F3}} 29.5 & {\cellcolor[HTML]{F0F1F3}} 26.0 & {\cellcolor[HTML]{E4E7EE}} 14.0 & 66.1 & 64.9 & 56.3 & 33.0 & 29.4 & 17.4 & {\cellcolor[HTML]{F7D5AC}} 73.8 & {\cellcolor[HTML]{F7D5AC}} 73.7 & {\cellcolor[HTML]{F7D5AC}} 69.8 & 47.8 & 288 & 0.5 & 47 & 214 \\
\color[HTML]{FCC61D}{\ding{108}} \hyperlink{cite.yu_metaformer_2022}{PoolFormer-S24} & SL & {\cellcolor[HTML]{99ACCF}} 44.6 & {\cellcolor[HTML]{B2C0DA}} 40.9 & {\cellcolor[HTML]{B2C0DA}} 26.0 & {\cellcolor[HTML]{8DA3CB}} 25.3 & {\cellcolor[HTML]{8DA3CB}} 22.8 & {\cellcolor[HTML]{8DA3CB}} 12.4 & {\cellcolor[HTML]{8DA3CB}} 56.7 & {\cellcolor[HTML]{8DA3CB}} 55.6 & {\cellcolor[HTML]{8DA3CB}} 47.8 & {\cellcolor[HTML]{8DA3CB}} 27.7 & {\cellcolor[HTML]{8DA3CB}} 25.3 & {\cellcolor[HTML]{8DA3CB}} 14.4 & {\cellcolor[HTML]{8DA3CB}} 62.1 & {\cellcolor[HTML]{8DA3CB}} 61.7 & {\cellcolor[HTML]{8DA3CB}} 55.4 & 41.0 & 244 & 0.3 & 84 & 164 \\
\bfseries \color[HTML]{3771bc}{\ding{108}} \hyperlink{cite.he_deep_2016}{ResNet-50} & SL & {\cellcolor[HTML]{8DA3CB}} 44.3 & {\cellcolor[HTML]{99ACCF}} 40.6 & {\cellcolor[HTML]{A6B7D5}} 25.9 & {\cellcolor[HTML]{8099C5}} \bfseries 23.2 & {\cellcolor[HTML]{8099C5}} \bfseries 20.9 & {\cellcolor[HTML]{8099C5}} \bfseries 11.4 & {\cellcolor[HTML]{8099C5}} \bfseries 52.4 & {\cellcolor[HTML]{8099C5}} \bfseries 51.4 & {\cellcolor[HTML]{8099C5}} \bfseries 44.2 & {\cellcolor[HTML]{8099C5}} \bfseries 25.4 & {\cellcolor[HTML]{8099C5}} \bfseries 23.3 & {\cellcolor[HTML]{8099C5}} \bfseries 13.2 & {\cellcolor[HTML]{8099C5}} \bfseries 57.4 & {\cellcolor[HTML]{8099C5}} \bfseries 57.4 & {\cellcolor[HTML]{8099C5}} \bfseries 50.8 & 44.4 & 264 & 0.3 & 22 & 71 \\
\color[HTML]{e39134}{\ding{108}} \hyperlink{cite.wang_pyramid_2021}{PVT-S} & SL & {\cellcolor[HTML]{8099C5}} \bfseries 44.2 & {\cellcolor[HTML]{8DA3CB}} 40.5 & {\cellcolor[HTML]{8DA3CB}} 25.5 & {\cellcolor[HTML]{D8DEE9}} 28.9 & {\cellcolor[HTML]{E4E7EE}} 25.9 & {\cellcolor[HTML]{CBD4E4}} 13.8 & 65.4 & 64.0 & 54.1 & 31.8 & 29.0 & {\cellcolor[HTML]{F0F1F3}} 17.0 & {\cellcolor[HTML]{F4E6D6}} 72.0 & {\cellcolor[HTML]{F4E6D6}} 71.7 & {\cellcolor[HTML]{F3F0EE}} 66.7 & 44.1 & 312 & 1.0 & 44 & 164 \\
\end{tabular}}
\end{center}
\end{table}
\egroup

\bgroup
\begin{table}[h!]
\def\arraystretch{1.25}  
\caption{\small \textbf{Additional Results II: OCS-COCO and OCS-COCO (background) for small vision backbones} with Mask R-CNN. Models are sorted by $AP^b$ performance on MS COCO (not compute-normalized). $\dag$ indicates the use of SFP instead of FPN. $\ddag$ indicates the use of LLRD. Relative metrics are calculated with full precision and rounded afterwards. We highlight the top 10 (orange) and bottom 10 (blue) models for each metric. Please note that TrVDet was pre-trained on IN-21K using a very large EVA-CLIP teacher (+). All other models are initialized from IN-1K weights, usually trained with supervised learning (SL) except for ConvNeXt-v2 and HieraDet.}
\label{tab:robust_vision_backbones_a2}
\begin{center}
\resizebox{\columnwidth}{!}{%
\begin{tabular}{l|c|ccc|cccccc|cccccc|c|c|c|c|c|}
 \toprule
 \multicolumn{11}{l}{\textbf{Mask R-CNN}} &
 \multicolumn{11}{r}{
 \textbf{\color[HTML]{3771bc}{\ding{108}}} \textbf{CNN} \textbf{\color[HTML]{e39134}{\ding{108}}} \textbf{ViT}  \textbf{\color[HTML]{02a665}{\ding{108}}}  \textbf{Hybrid} \textbf{\color[HTML]{FCC61D}{\ding{108}}}  \textbf{Metaformer*}  \textbf{\color[HTML]{A913BA}{\ding{108}}} \textbf{RNN or SSM}} \\
 \midrule
 \multirow{2}{*}{Backbone:} & Init. & \multicolumn{3}{c|}{MS COCO} & \multicolumn{6}{c|}{OCS-COCO} & \multicolumn{6}{c|}{OCS-COCO (background)} & Params & MACs & ACTs & Inf. Lat. & Train Lat. \\
 & Weights & $AP^b$ & $AP^m$ & $AP^o$ & $mPC^b$ & $mPC^m$ & $mPC^o$ & $rPC^b$ & $rPC^m$ & $rPC^o$ & $mPC^b$ & $mPC^m$ & $mPC^o$ & $rPC^b$ & $rPC^m$ & $rPC^o$ & (M) & (G) & (G) & (ms) & (ms) \\
 \hline
\bfseries \color[HTML]{e39134}{\ding{108}} \hyperlink{cite.shi_transnext_2024}{TransNeXt-T} & SL & {\cellcolor[HTML]{F8D2A3}} \bfseries 52.1 & {\cellcolor[HTML]{F8D2A3}} \bfseries 46.5 & {\cellcolor[HTML]{F8D2A3}} \bfseries 31.1 & {\cellcolor[HTML]{F8D2A3}} \bfseries 28.5 & {\cellcolor[HTML]{F8D2A3}} \bfseries 24.2 & {\cellcolor[HTML]{F8D2A3}} \bfseries 11.3 & 54.6 & 52.0 & {\cellcolor[HTML]{F3F0EE}} 36.3 & {\cellcolor[HTML]{F8D2A3}} \bfseries 48.5 & {\cellcolor[HTML]{F8D2A3}} \bfseries 43.8 & {\cellcolor[HTML]{F8D2A3}} \bfseries 29.3 & {\cellcolor[HTML]{F6DFC5}} 93.0 & {\cellcolor[HTML]{F6DFC5}} 94.1 & {\cellcolor[HTML]{F6DFC5}} 94.3 & 47.9 & 357 & 2.7 & 272 & 1106 \\
\color[HTML]{e39134}{\ding{108}} \hyperlink{cite.xia_dat_2023}{DAT-T++} & SL & {\cellcolor[HTML]{F7D5AC}} 50.8 & {\cellcolor[HTML]{F7D5AC}} 45.5 & {\cellcolor[HTML]{F7D5AC}} 30.2 & {\cellcolor[HTML]{F6DCBD}} 27.8 & {\cellcolor[HTML]{F6DFC5}} 23.7 & {\cellcolor[HTML]{F7D9B4}} 11.0 & 54.8 & {\cellcolor[HTML]{F3F0EE}} 52.1 & 36.3 & {\cellcolor[HTML]{F7D9B4}} 47.4 & {\cellcolor[HTML]{F7D9B4}} 42.9 & {\cellcolor[HTML]{F7D5AC}} 28.5 & {\cellcolor[HTML]{F6DCBD}} 93.2 & {\cellcolor[HTML]{F6DCBD}} 94.1 & {\cellcolor[HTML]{F7D5AC}} 94.6 & 43.6 & 301 & 1.3 & 78 & 719 \\
\bfseries \color[HTML]{e39134}{\ding{108}} \hyperlink{cite.zhu_biformer_2023}{BiFormer-S} & SL & {\cellcolor[HTML]{F7D9B4}} 50.7 & {\cellcolor[HTML]{F7D9B4}} 45.5 & {\cellcolor[HTML]{F7D9B4}} 30.0 & {\cellcolor[HTML]{F7D5AC}} 27.9 & {\cellcolor[HTML]{F7D9B4}} 23.8 & {\cellcolor[HTML]{F6DCBD}} 11.0 & {\cellcolor[HTML]{F3EDE7}} 55.1 & {\cellcolor[HTML]{F3EDE7}} 52.3 & {\cellcolor[HTML]{F3EDE7}} 36.5 & {\cellcolor[HTML]{F7D5AC}} 47.5 & {\cellcolor[HTML]{F7D5AC}} 43.0 & {\cellcolor[HTML]{F7D9B4}} 28.4 & {\cellcolor[HTML]{F8D2A3}} \bfseries 93.7 & {\cellcolor[HTML]{F7D5AC}} 94.5 & {\cellcolor[HTML]{F7D9B4}} 94.5 & 45.2 & 287 & 1.0 & 60 & 381 \\
\color[HTML]{3771bc}{\ding{108}} \hyperlink{cite.wang_internimage_2023}{InternImage-T} & SL & {\cellcolor[HTML]{F6DCBD}} 50.0 & {\cellcolor[HTML]{F6DCBD}} 45.1 & {\cellcolor[HTML]{F6DCBD}} 29.7 & 25.0 & 21.4 & 9.5 & 50.1 & 47.5 & 31.9 & 45.2 & 41.1 & 26.7 & 90.4 & 91.2 & 89.9 & 48.9 & 275 & 0.6 & 45 & 169 \\
\color[HTML]{3771bc}{\ding{108}} \hyperlink{cite.li_moganet_2024}{MogaNet-S} & SL & {\cellcolor[HTML]{F6DFC5}} 49.9 & {\cellcolor[HTML]{F6DFC5}} 44.8 & {\cellcolor[HTML]{F6DFC5}} 29.7 & 23.6 & 20.2 & 9.1 & {\cellcolor[HTML]{F0F1F3}} 47.4 & {\cellcolor[HTML]{F0F1F3}} 45.1 & {\cellcolor[HTML]{F0F1F3}} 30.6 & {\cellcolor[HTML]{F3F0EE}} 45.2 & 41.0 & 26.9 & 90.6 & 91.6 & 90.7 & 45.0 & 276 & 0.7 & 39 & 209 \\
\color[HTML]{02a665}{\ding{108}} \hyperlink{cite.lin_scale-aware_2023}{SMT-S} & SL & {\cellcolor[HTML]{F5E3CD}} 49.8 & {\cellcolor[HTML]{F4E6D6}} 44.5 & {\cellcolor[HTML]{F4E6D6}} 29.6 & 25.9 & 22.1 & 10.2 & 52.1 & 49.7 & 34.5 & {\cellcolor[HTML]{F6DCBD}} 46.1 & {\cellcolor[HTML]{F5E3CD}} 41.5 & {\cellcolor[HTML]{F6DFC5}} 27.5 & {\cellcolor[HTML]{F4EADE}} 92.6 & 93.3 & 93.0 & 42.2 & 350 & 2.0 & 68 & 330 \\
\color[HTML]{A913BA}{\ding{108}} \hyperlink{cite.shi_multi-scale_2024}{MSVMamba-T} & SL & {\cellcolor[HTML]{F4E6D6}} 49.8 & {\cellcolor[HTML]{F5E3CD}} 44.7 & {\cellcolor[HTML]{F5E3CD}} 29.6 & {\cellcolor[HTML]{F3EDE7}} 26.6 & {\cellcolor[HTML]{F3EDE7}} 22.6 & {\cellcolor[HTML]{F3EDE7}} 10.3 & 53.5 & 50.6 & 34.9 & {\cellcolor[HTML]{F4E6D6}} 45.6 & {\cellcolor[HTML]{F3EDE7}} 41.3 & {\cellcolor[HTML]{F4E6D6}} 27.1 & 91.6 & 92.5 & 91.6 & 51.8 & 281 & 0.7 & 47 & 208 \\
\color[HTML]{A913BA}{\ding{108}} \hyperlink{cite.liu_vmamba_2024}{VMamba-T} & SL & {\cellcolor[HTML]{F4EADE}} 49.3 & {\cellcolor[HTML]{F3EDE7}} 44.4 & {\cellcolor[HTML]{F3EDE7}} 29.2 & 26.0 & 22.2 & 10.0 & 52.7 & 50.1 & 34.2 & {\cellcolor[HTML]{F3EDE7}} 45.3 & {\cellcolor[HTML]{F3F0EE}} 41.3 & {\cellcolor[HTML]{F3EDE7}} 26.9 & 91.9 & 93.1 & 92.1 & 49.8 & 276 & 0.7 & 30 & 139 \\
\color[HTML]{e39134}{\ding{108}} \hyperlink{cite.dong_cswin_2022}{CSWin-T} & SL & {\cellcolor[HTML]{F3EDE7}} 49.2 & {\cellcolor[HTML]{F3F0EE}} 44.3 & 29.1 & {\cellcolor[HTML]{F7D9B4}} 27.9 & {\cellcolor[HTML]{F7D5AC}} 23.9 & {\cellcolor[HTML]{F7D5AC}} 11.0 & {\cellcolor[HTML]{F6DCBD}} 56.6 & {\cellcolor[HTML]{F7D9B4}} 54.0 & {\cellcolor[HTML]{F6DCBD}} 37.9 & {\cellcolor[HTML]{F6DFC5}} 46.0 & {\cellcolor[HTML]{F6DFC5}} 41.8 & {\cellcolor[HTML]{F5E3CD}} 27.5 & {\cellcolor[HTML]{F7D9B4}} 93.4 & {\cellcolor[HTML]{F7D9B4}} 94.3 & {\cellcolor[HTML]{F6DCBD}} 94.5 & 42.0 & 285 & 0.9 & 49 & 223 \\
\bfseries  \color[HTML]{02a665}{\ding{108}} \hyperlink{cite.zhou_understanding_2022}{FAN-S-Hybrid} & SL & {\cellcolor[HTML]{F3F0EE}} 49.1 & {\cellcolor[HTML]{F4EADE}} 44.4 & {\cellcolor[HTML]{F4EADE}} 29.3 & 25.9 & 22.3 & 10.1 & 52.8 & 50.2 & 34.6 & {\cellcolor[HTML]{F5E3CD}} 45.8 & {\cellcolor[HTML]{F6DCBD}} 42.0 & {\cellcolor[HTML]{F6DCBD}} 27.9 & {\cellcolor[HTML]{F7D5AC}} 93.4 & {\cellcolor[HTML]{F8D2A3}} \bfseries 94.6 & {\cellcolor[HTML]{F8D2A3}} \bfseries 95.3 & 48.7 & 446 & 2.0 & 79 & 287 \\
\hdashline
\textbf{\color[HTML]{3771bc}{\ding{108}}} \hyperlink{cite.rao_hornet_2022}{HorNet-T} $\ddag$ & SL & 49.0 & 44.1 & 29.1 & 25.0 & 21.4 & 9.6 & 51.0 & 48.4 & 33.1 & 44.7 & 40.8 & 26.5 & 91.2 & 92.4 & 91.1 & 42.6 & 254 & 0.5 & 44 & 165 \\
\textbf{\color[HTML]{02a665}{\ding{108}}} \hyperlink{cite.xia_vit-comer_2024}{ViT-CoMer-S} $\ddag$ & SL & 49.0 & 43.7 & 28.4 & 25.1 & 21.3 & 9.6 & 51.3 & 48.8 & 33.8 & 44.7 & 40.4 & 26.1 & 91.1 & 92.6 & 91.8 & 50.3 & 504 & 1.4 & 106 & 310 \\
\color[HTML]{e39134}{\ding{108}} \hyperlink{cite.hassani_dilated_2023}{DiNAT-T} & SL & 49.0 & 44.2 & {\cellcolor[HTML]{F3F0EE}} 29.1 & {\cellcolor[HTML]{F4EADE}} 26.9 & {\cellcolor[HTML]{F4E6D6}} 23.0 & {\cellcolor[HTML]{F4EADE}} 10.5 & {\cellcolor[HTML]{F3F0EE}} 55.0 & 52.1 & 36.0 & {\cellcolor[HTML]{F4EADE}} 45.3 & 41.3 & {\cellcolor[HTML]{F4EADE}} 27.0 & {\cellcolor[HTML]{F3EDE7}} 92.5 & 93.3 & 92.8 & 47.5 & 263 & 0.6 & 41 & 189 \\
\color[HTML]{e39134}{\ding{108}} \hyperlink{cite.wang_pvtv2_2022}{PVT-v2-B2} & SL & 48.8 & 44.1 & 28.9 & 25.5 & 21.9 & 9.7 & 52.2 & 49.6 & 33.6 & 45.0 & 41.2 & 26.8 & 92.2 & 93.3 & 92.6 & 45.0 & 316 & 1.2 & 47 & 211 \\
\color[HTML]{02a665}{\ding{108}} \hyperlink{cite.li_uniformer_2023}{UniFormer-S} & SL & 48.8 & 44.3 & 29.1 & 25.9 & 22.3 & 10.0 & 53.1 & 50.2 & 34.3 & 45.0 & {\cellcolor[HTML]{F4E6D6}} 41.3 & 26.9 & 92.4 & 93.3 & 92.5 & 41.2 & 275 & 0.7 & 37 & 159 \\
\color[HTML]{02a665}{\ding{108}} \hyperlink{cite.tu_maxvit_2022}{MaxViT-T} & SL & 48.7 & 44.0 & 29.0 & {\cellcolor[HTML]{F5E3CD}} 27.3 & {\cellcolor[HTML]{F5E3CD}} 23.4 & {\cellcolor[HTML]{F6DFC5}} 10.7 & {\cellcolor[HTML]{F6DFC5}} 56.2 & {\cellcolor[HTML]{F5E3CD}} 53.2 & {\cellcolor[HTML]{F4EADE}} 37.0 & 44.9 & 41.1 & {\cellcolor[HTML]{F3F0EE}} 26.9 & 92.4 & 93.3 & 92.7 & 50.8 & 286 & 1.4 & 48 & 215 \\
\textbf{\color[HTML]{e39134}{\ding{108}}} \hyperlink{cite.fang_eva-02_2024}{TrVDet-S (EVA-02)} $\dag \ddag$ & \footnotesize \cellcolor[HTML]{FFE140} MIM+ & 48.6 & 42.9 & 27.5 & 25.7 & 21.9 & 9.9 & 52.9 & 51.0 & 36.0 & 44.9 & 40.2 & 25.5 & 92.4 & {\cellcolor[HTML]{F3EDE7}} 93.6 & 92.9 & 42.5 & 324 & 0.8 & 41 & 152 \\
\color[HTML]{02a665}{\ding{108}} \hyperlink{cite.yu_metaformer_2024}{CAFormer-S18} & SL & 48.6 & 44.2 & 28.4 & {\cellcolor[HTML]{F6DFC5}} 27.7 & {\cellcolor[HTML]{F6DCBD}} 23.8 & {\cellcolor[HTML]{F4E6D6}} 10.5 & {\cellcolor[HTML]{F7D9B4}} 57.0 & {\cellcolor[HTML]{F6DCBD}} 53.8 & {\cellcolor[HTML]{F4E6D6}} 37.0 & 44.9 & {\cellcolor[HTML]{F4EADE}} 41.3 & 26.4 & 92.4 & 93.4 & {\cellcolor[HTML]{F3F0EE}} 93.1 & 43.4 & 354 & 2.0 & 55 & 203 \\
\color[HTML]{02a665}{\ding{108}} \hyperlink{cite.lee_mpvit_2022}{MPViT-S} & SL & 48.6 & 43.7 & 28.5 & 25.2 & 21.6 & 9.6 & 52.0 & 49.5 & 33.7 & 44.9 & 41.0 & 26.6 & {\cellcolor[HTML]{F3F0EE}} 92.5 & {\cellcolor[HTML]{F4E6D6}} 93.7 & {\cellcolor[HTML]{F3EDE7}} 93.2 & 42.7 & 274 & 0.8 & 126 & 321 \\
\color[HTML]{3771bc}{\ding{108}} \hyperlink{cite.yu_metaformer_2024}{ConvFormer-S18} & SL & 48.4 & 43.7 & 28.2 & {\cellcolor[HTML]{CBD4E4}} 22.4 & {\cellcolor[HTML]{CBD4E4}} 19.1 & {\cellcolor[HTML]{CBD4E4}} 8.3 & {\cellcolor[HTML]{BFCADF}} 46.2 & {\cellcolor[HTML]{B2C0DA}} 43.7 & {\cellcolor[HTML]{BFCADF}} 29.3 & 43.1 & 39.5 & 25.0 & {\cellcolor[HTML]{BFCADF}} 89.1 & {\cellcolor[HTML]{BFCADF}} 90.3 & {\cellcolor[HTML]{D8DEE9}} 88.4 & 43.8 & 255 & 0.4 & 38 & 168 \\
\color[HTML]{e39134}{\ding{108}} \hyperlink{cite.hassani_neighborhood_2023}{NAT-T} & SL & 48.4 & 43.9 & 28.9 & 22.7 & 19.6 & 8.6 & {\cellcolor[HTML]{CBD4E4}} 46.9 & {\cellcolor[HTML]{D8DEE9}} 44.5 & {\cellcolor[HTML]{D8DEE9}} 29.9 & 43.3 & 39.7 & 25.6 & {\cellcolor[HTML]{CBD4E4}} 89.5 & {\cellcolor[HTML]{CBD4E4}} 90.4 & {\cellcolor[HTML]{F0F1F3}} 88.5 & 47.5 & 263 & 0.6 & 40 & 184 \\
\color[HTML]{e39134}{\ding{108}} \hyperlink{cite.li_mvitv2_2022}{MViT-v2-T} & SL & 48.3 & 43.9 & 28.7 & 24.9 & 21.5 & 9.7 & 51.6 & 48.9 & 33.7 & 44.3 & 40.7 & 26.4 & 91.7 & 92.6 & 91.7 & 43.7 & 284 & 0.6 & 46 & 192 \\
\color[HTML]{02a665}{\ding{108}} \hyperlink{cite.chen_vision_2023}{ViT-Adapter-S} & SL & 48.3 & 43.3 & 28.3 & {\cellcolor[HTML]{F4E6D6}} 27.1 & {\cellcolor[HTML]{F4EADE}} 23.0 & {\cellcolor[HTML]{F5E3CD}} 10.6 & {\cellcolor[HTML]{F5E3CD}} 56.1 & {\cellcolor[HTML]{F4E6D6}} 53.1 & {\cellcolor[HTML]{F5E3CD}} 37.4 & 44.5 & 40.2 & 26.1 & 92.1 & 92.9 & 92.1 & 47.8 & 415 & 1.1 & 67 & 236 \\
\color[HTML]{e39134}{\ding{108}} \hyperlink{cite.hatamizadeh_global_2023}{GC-ViT-T} & SL & 48.2 & 43.8 & 28.6 & 24.5 & 21.1 & 9.4 & 50.9 & 48.2 & 32.7 & 44.2 & 40.7 & 26.4 & 91.6 & 92.8 & 92.1 & 48.3 & 338 & 1.6 & 56 & 258 \\
\textbf{\color[HTML]{3771bc}{\ding{108}}} \hyperlink{cite.woo_convnext_2023}{ConvNeXt-v2-T} $\ddag$ & \footnotesize \cellcolor[HTML]{FFE140} FCMAE & 48.2 & 43.7 & 28.3 & 24.2 & 20.7 & 9.1 & 50.3 & 47.3 & 32.3 & 43.8 & 40.1 & 25.6 & 90.8 & 91.8 & 90.3 & 48.1 & 267 & 0.4 & 38 & 137 \\
\color[HTML]{FCC61D}{\ding{108}} \hyperlink{cite.yang_focal_2022}{FocalNet-T} & SL & 48.1 & 43.7 & 28.6 & {\cellcolor[HTML]{F3F0EE}} 26.3 & {\cellcolor[HTML]{F3F0EE}} 22.5 & {\cellcolor[HTML]{F3F0EE}} 10.2 & 54.6 & 51.5 & 35.7 & 44.2 & 40.5 & 26.1 & 91.9 & 92.6 & 91.2 & 49.4 & 276 & 0.5 & 43 & 183 \\
\textbf{\color[HTML]{e39134}{\ding{108}}} \hyperlink{cite.bolya_window_2024}{HieraDet-T} $\ddag$ & \footnotesize \cellcolor[HTML]{FFE140} MAE+SL & 48.0 & 43.6 & 28.1 & 24.0 & 20.7 & 9.1 & 50.1 & 47.5 & 32.5 & 43.6 & 40.2 & 25.5 & 90.9 & 92.0 & 90.6 & 47.2 & 317 & 0.7 & 43 & 140 \\
\textbf{\color[HTML]{3771bc}{\ding{108}}} \hyperlink{cite.liu_more_2023}{SLaK-T} $\ddag$ & SL & 47.8 & 43.6 & 28.3 & 23.4 & 20.1 & 8.8 & 48.9 & 46.2 & 31.2 & 43.4 & 40.0 & 25.5 & 90.7 & 91.9 & 90.2 & 49.6 & 328 & 0.4 & 70 & 279 \\
\textbf{\color[HTML]{02a665}{\ding{108}}} \hyperlink{cite.duan_vision-rwkv_2025}{VRWKV-Adapter-S} $\ddag$ & SL & 47.8 & 42.9 & 27.8 & 26.0 & 22.0 & 10.0 & 54.4 & 51.4 & 36.2 & 44.2 & 40.1 & 25.8 & 92.4 & 93.5 & 92.9 & 49.6 & 365 & 0.6 & 72 & 254 \\
\textbf{\color[HTML]{e39134}{\ding{108}}} \hyperlink{cite.li_exploring_2022}{ViTDet-S (DeiT III)} $\dag \ddag$ & SL & 47.8 & 42.7 & {\cellcolor[HTML]{F0F1F3}} 27.2 & 25.6 & 21.9 & 9.8 & 53.5 & 51.2 & 35.9 & 44.3 & 40.2 & 25.5 & {\cellcolor[HTML]{F5E3CD}} 92.7 & {\cellcolor[HTML]{F5E3CD}} 94.0 & {\cellcolor[HTML]{F5E3CD}} 94.0 & 42.6 & 328 & 0.8 & 55 & 212 \\
\color[HTML]{02a665}{\ding{108}} \hyperlink{cite.chen_visformer_2021}{VisFormer-v2-S} & SL & 47.7 & 43.2 & 28.2 & {\cellcolor[HTML]{D8DEE9}} 22.5 & {\cellcolor[HTML]{D8DEE9}} 19.4 & {\cellcolor[HTML]{E4E7EE}} 8.5 & {\cellcolor[HTML]{D8DEE9}} 47.1 & {\cellcolor[HTML]{E4E7EE}} 45.0 & {\cellcolor[HTML]{E4E7EE}} 30.1 & 43.2 & 39.6 & 25.5 & 90.6 & 91.8 & 90.3 & 42.8 & 267 & 0.5 & 33 & 135 \\
\color[HTML]{3771bc}{\ding{108}} \hyperlink{cite.yu_mambaout_2025}{MambaOut-T} & SL & 47.4 & 42.8 & 27.9 & {\cellcolor[HTML]{99ACCF}} 20.1 & {\cellcolor[HTML]{99ACCF}} 17.3 & {\cellcolor[HTML]{99ACCF}} 7.4 & {\cellcolor[HTML]{8DA3CB}} 42.4 & {\cellcolor[HTML]{8DA3CB}} 40.4 & {\cellcolor[HTML]{8DA3CB}} 26.6 & {\cellcolor[HTML]{F0F1F3}} 41.7 & {\cellcolor[HTML]{F0F1F3}} 38.3 & 24.3 & {\cellcolor[HTML]{A6B7D5}} 88.0 & {\cellcolor[HTML]{A6B7D5}} 89.5 & {\cellcolor[HTML]{A6B7D5}} 87.0 & 43.1 & 267 & 0.5 & 34 & 143 \\
\textbf{\color[HTML]{A913BA}{\ding{108}}} \hyperlink{cite.alkin_vision-lstm_2025}{ViLDet-S (xLSTM)} $\dag$ & SL & 47.2 & 42.6 & 27.3 & 25.5 & 21.9 & 9.8 & 54.0 & 51.4 & 35.9 & 43.7 & 39.9 & 25.3 & {\cellcolor[HTML]{F4E6D6}} 92.6 & 93.5 & 92.9 & 45.0 & 511 & 1.4 & 138 & 621 \\
\textbf{\color[HTML]{e39134}{\ding{108}}} \hyperlink{cite.li_exploring_2022}{ViTDet-S} $\dag$ & SL & 46.9 & {\cellcolor[HTML]{CBD4E4}} 41.8 & {\cellcolor[HTML]{CBD4E4}} 26.7 & 26.2 & 22.4 & 10.2 & {\cellcolor[HTML]{F4E6D6}} 55.9 & {\cellcolor[HTML]{F6DFC5}} 53.6 & {\cellcolor[HTML]{F7D5AC}} 38.2 & 43.3 & 39.1 & 24.9 & 92.2 & {\cellcolor[HTML]{F3F0EE}} 93.5 & {\cellcolor[HTML]{F4EADE}} 93.4 & 42.6 & 328 & 0.8 & 55 & 206 \\
\hdashline
\textbf{\color[HTML]{3771bc}{\ding{108}}} \hyperlink{cite.liu_convnet_2022}{ConvNeXt-T} $\ddag$ & SL & {\cellcolor[HTML]{F0F1F3}} 46.5 & 42.5 & 27.4 & {\cellcolor[HTML]{BFCADF}} 21.9 & {\cellcolor[HTML]{BFCADF}} 18.9 & {\cellcolor[HTML]{BFCADF}} 8.2 & {\cellcolor[HTML]{E4E7EE}} 47.2 & {\cellcolor[HTML]{CBD4E4}} 44.5 & {\cellcolor[HTML]{CBD4E4}} 29.8 & 41.7 & 38.5 & {\cellcolor[HTML]{F0F1F3}} 24.2 & {\cellcolor[HTML]{F0F1F3}} 89.8 & {\cellcolor[HTML]{E4E7EE}} 90.6 & {\cellcolor[HTML]{E4E7EE}} 88.5 & 48.1 & 267 & 0.4 & 35 & 116 \\
\color[HTML]{3771bc}{\ding{108}} \hyperlink{cite.zhu_deformable_2019}{ResNet-50 + DCNv2} & SL & {\cellcolor[HTML]{E4E7EE}} 46.4 & {\cellcolor[HTML]{F0F1F3}} 42.2 & {\cellcolor[HTML]{E4E7EE}} 27.1 & {\cellcolor[HTML]{B2C0DA}} 21.4 & {\cellcolor[HTML]{B2C0DA}} 18.5 & {\cellcolor[HTML]{B2C0DA}} 7.9 & {\cellcolor[HTML]{B2C0DA}} 46.2 & {\cellcolor[HTML]{BFCADF}} 43.9 & {\cellcolor[HTML]{B2C0DA}} 29.1 & {\cellcolor[HTML]{D8DEE9}} 41.2 & {\cellcolor[HTML]{CBD4E4}} 38.0 & {\cellcolor[HTML]{D8DEE9}} 23.8 & {\cellcolor[HTML]{B2C0DA}} 88.9 & {\cellcolor[HTML]{B2C0DA}} 90.0 & {\cellcolor[HTML]{B2C0DA}} 87.7 & 45.3 & 269 & 0.4 & 27 & 98 \\
\color[HTML]{e39134}{\ding{108}} \hyperlink{cite.liu_swin_2022}{Swin-v2-T} & SL & {\cellcolor[HTML]{D8DEE9}} 46.0 & {\cellcolor[HTML]{E4E7EE}} 42.1 & 27.2 & {\cellcolor[HTML]{F0F1F3}} 22.6 & {\cellcolor[HTML]{F0F1F3}} 19.4 & {\cellcolor[HTML]{D8DEE9}} 8.5 & 49.0 & 46.1 & 31.1 & {\cellcolor[HTML]{E4E7EE}} 41.3 & {\cellcolor[HTML]{E4E7EE}} 38.2 & {\cellcolor[HTML]{E4E7EE}} 24.0 & {\cellcolor[HTML]{E4E7EE}} 89.7 & {\cellcolor[HTML]{D8DEE9}} 90.6 & {\cellcolor[HTML]{CBD4E4}} 88.2 & 47.9 & 269 & 0.5 & 38 & 143 \\
\color[HTML]{e39134}{\ding{108}} \hyperlink{cite.liu_swin_2021}{Swin-T} & SL & {\cellcolor[HTML]{CBD4E4}} 45.9 & {\cellcolor[HTML]{D8DEE9}} 42.0 & {\cellcolor[HTML]{D8DEE9}} 27.0 & {\cellcolor[HTML]{E4E7EE}} 22.5 & {\cellcolor[HTML]{E4E7EE}} 19.4 & {\cellcolor[HTML]{F0F1F3}} 8.5 & 49.1 & 46.3 & 31.5 & {\cellcolor[HTML]{B2C0DA}} 41.1 & {\cellcolor[HTML]{D8DEE9}} 38.1 & {\cellcolor[HTML]{CBD4E4}} 23.8 & {\cellcolor[HTML]{D8DEE9}} 89.5 & {\cellcolor[HTML]{F0F1F3}} 90.7 & {\cellcolor[HTML]{BFCADF}} 88.2 & 47.8 & 272 & 0.5 & 37 & 136 \\
\color[HTML]{FCC61D}{\ding{108}} \hyperlink{cite.yu_metaformer_2024}{PoolFormer-v2-S36} & SL & {\cellcolor[HTML]{BFCADF}} 45.5 & {\cellcolor[HTML]{BFCADF}} 41.4 & {\cellcolor[HTML]{BFCADF}} 26.1 & {\cellcolor[HTML]{A6B7D5}} 20.7 & {\cellcolor[HTML]{A6B7D5}} 17.8 & {\cellcolor[HTML]{A6B7D5}} 7.5 & {\cellcolor[HTML]{A6B7D5}} 45.5 & {\cellcolor[HTML]{A6B7D5}} 42.9 & {\cellcolor[HTML]{A6B7D5}} 28.6 & {\cellcolor[HTML]{99ACCF}} 40.0 & {\cellcolor[HTML]{99ACCF}} 37.0 & {\cellcolor[HTML]{99ACCF}} 22.4 & {\cellcolor[HTML]{99ACCF}} 88.0 & {\cellcolor[HTML]{99ACCF}} 89.3 & {\cellcolor[HTML]{99ACCF}} 85.9 & 50.4 & 276 & 0.4 & 46 & 176 \\
\color[HTML]{3771bc}{\ding{108}} \hyperlink{cite.wang_can_2023}{Robust-ResNet} & SL & {\cellcolor[HTML]{B2C0DA}} 45.0 & {\cellcolor[HTML]{A6B7D5}} 40.6 & {\cellcolor[HTML]{99ACCF}} 25.7 & 25.0 & 21.3 & 9.6 & {\cellcolor[HTML]{F4EADE}} 55.6 & {\cellcolor[HTML]{F4EADE}} 52.6 & {\cellcolor[HTML]{F6DFC5}} 37.6 & {\cellcolor[HTML]{BFCADF}} 41.1 & {\cellcolor[HTML]{B2C0DA}} 37.6 & {\cellcolor[HTML]{A6B7D5}} 23.3 & 91.5 & 92.5 & 90.6 & 54.2 & 267 & 0.3 & 22 & 107 \\
\bfseries \textbf{\color[HTML]{A913BA}{\ding{108}}} \hyperlink{cite.zhu_vision_2024}{Vim-S} $\dag$ & SL & {\cellcolor[HTML]{A6B7D5}} 44.6 & {\cellcolor[HTML]{8099C5}} \bfseries 40.0 & {\cellcolor[HTML]{8099C5}} \bfseries 24.9 & 26.0 & 22.1 & 10.0 & {\cellcolor[HTML]{F7D5AC}} 58.1 & {\cellcolor[HTML]{F8D2A3}} \bfseries 55.3 & {\cellcolor[HTML]{F8D2A3}} \bfseries 40.0 & {\cellcolor[HTML]{CBD4E4}} 41.2 & {\cellcolor[HTML]{A6B7D5}} 37.4 & {\cellcolor[HTML]{B2C0DA}} 23.3 & 92.3 & {\cellcolor[HTML]{F4EADE}} 93.6 & {\cellcolor[HTML]{F4E6D6}} 93.6 & 47.8 & 288 & 0.5 & 47 & 214 \\
\color[HTML]{FCC61D}{\ding{108}} \hyperlink{cite.yu_metaformer_2022}{PoolFormer-S24} & SL & {\cellcolor[HTML]{99ACCF}} 44.6 & {\cellcolor[HTML]{B2C0DA}} 40.9 & {\cellcolor[HTML]{B2C0DA}} 26.0 & {\cellcolor[HTML]{8DA3CB}} 19.4 & {\cellcolor[HTML]{8DA3CB}} 16.8 & {\cellcolor[HTML]{8DA3CB}} 7.0 & {\cellcolor[HTML]{99ACCF}} 43.5 & {\cellcolor[HTML]{99ACCF}} 41.1 & {\cellcolor[HTML]{99ACCF}} 27.1 & {\cellcolor[HTML]{8DA3CB}} 39.0 & {\cellcolor[HTML]{8DA3CB}} 36.3 & {\cellcolor[HTML]{8DA3CB}} 22.0 & {\cellcolor[HTML]{8DA3CB}} 87.3 & {\cellcolor[HTML]{8DA3CB}} 88.5 & {\cellcolor[HTML]{8DA3CB}} 84.7 & 41.0 & 244 & 0.3 & 84 & 164 \\
\bfseries \color[HTML]{3771bc}{\ding{108}} \hyperlink{cite.he_deep_2016}{ResNet-50} & SL & {\cellcolor[HTML]{8DA3CB}} 44.3 & {\cellcolor[HTML]{99ACCF}} 40.6 & {\cellcolor[HTML]{A6B7D5}} 25.9 & {\cellcolor[HTML]{8099C5}} \bfseries 16.2 & {\cellcolor[HTML]{8099C5}} \bfseries 14.1 & {\cellcolor[HTML]{8099C5}} \bfseries 5.6 & {\cellcolor[HTML]{8099C5}} \bfseries 36.5 & {\cellcolor[HTML]{8099C5}} \bfseries 34.8 & {\cellcolor[HTML]{8099C5}} \bfseries 21.6 & {\cellcolor[HTML]{8099C5}} \bfseries 38.0 & {\cellcolor[HTML]{8099C5}} \bfseries 35.4 & {\cellcolor[HTML]{8099C5}} \bfseries 21.5 & {\cellcolor[HTML]{8099C5}} \bfseries 85.7 & {\cellcolor[HTML]{8099C5}} \bfseries 87.2 & {\cellcolor[HTML]{8099C5}} \bfseries 82.9 & 44.4 & 264 & 0.3 & 22 & 71 \\
\bfseries  \color[HTML]{e39134}{\ding{108}} \hyperlink{cite.wang_pyramid_2021}{PVT-S} & SL & {\cellcolor[HTML]{8099C5}} \bfseries 44.2 & {\cellcolor[HTML]{8DA3CB}} 40.5 & {\cellcolor[HTML]{8DA3CB}} 25.5 & 25.7 & 22.2 & 9.7 & {\cellcolor[HTML]{F8D2A3}} \bfseries 58.3 & {\cellcolor[HTML]{F7D5AC}} 54.9 & {\cellcolor[HTML]{F7D9B4}} 38.0 & {\cellcolor[HTML]{A6B7D5}} 40.6 & {\cellcolor[HTML]{BFCADF}} 37.7 & {\cellcolor[HTML]{BFCADF}} 23.4 & 91.9 & 93.0 & 92.0 & 44.1 & 312 & 1.0 & 44 & 164 \\
\end{tabular}}
\end{center}
\end{table}
\egroup

\bgroup
\begin{table}[h!]
\def\arraystretch{1.25}  
\caption{\small \textbf{Additional Results III: Sama-COCO, COCO-ReM and COCO-C for small vision backbones} with Mask R-CNN. Models are sorted by $AP^b$ performance on MS COCO (not compute-normalized). $\dag$ indicates the use of SFP instead of FPN. $\ddag$ indicates the use of LLRD. Relative metrics are calculated with full precision and rounded afterwards. We highlight the top 10 (orange) and bottom 10 (blue) models for each metric. All models are trained on MS-COCO. Please note that TrVDet was pre-trained on IN-21K using a very large EVA-CLIP teacher (+). All other models are initialized from IN-1K weights, usually trained with supervised learning (SL) except for ConvNeXt-v2 and HieraDet.}
\label{tab:robust_vision_backbones_a3}
\begin{center}
\resizebox{\columnwidth}{!}{%
\begin{tabular}{l|c|ccc|ccc|ccc|cccccc|cccccc|}
 \toprule
 \multicolumn{11}{l}{\textbf{Mask R-CNN}} &
 \multicolumn{12}{r}{
 \textbf{\color[HTML]{3771bc}{\ding{108}}} \textbf{CNN} \textbf{\color[HTML]{e39134}{\ding{108}}} \textbf{ViT}  \textbf{\color[HTML]{02a665}{\ding{108}}}  \textbf{Hybrid} \textbf{\color[HTML]{FCC61D}{\ding{108}}}  \textbf{Metaformer*}  \textbf{\color[HTML]{A913BA}{\ding{108}}} \textbf{RNN or SSM}} \\
 \midrule
 \multirow{2}{*}{Backbone:} & Init. & \multicolumn{3}{c|}{MS COCO} & \multicolumn{3}{c|}{Sama COCO} & \multicolumn{3}{c|}{COCO ReM} & \multicolumn{6}{c|}{COCO-C (Sama COCO)} & \multicolumn{6}{c|}{COCO-C (COCO ReM)} \\
 & Weights & $AP^b$ & $AP^m$ & $AP^o$ & $AP^b$ & $AP^m$ & $AP^o$ & $AP^b$ & $AP^m$ & $AP^o$ & $mPC^b$ & $mPC^m$ & $mPC^o$ & $rPC^b$ & $rPC^m$ & $rPC^o$ & $mPC^b$ & $mPC^m$ & $mPC^o$ & $rPC^b$ & $rPC^m$ & $rPC^o$ \\
 \hline
\bfseries \color[HTML]{e39134}{\ding{108}} \hyperlink{cite.shi_transnext_2024}{TransNeXt-T} & SL & {\cellcolor[HTML]{F8D2A3}} \bfseries 52.1 & {\cellcolor[HTML]{F8D2A3}} \bfseries 46.5 & {\cellcolor[HTML]{F8D2A3}} \bfseries 31.1 & {\cellcolor[HTML]{F8D2A3}} \bfseries 50.9 & {\cellcolor[HTML]{F8D2A3}} \bfseries 46.0 & {\cellcolor[HTML]{F8D2A3}} \bfseries 34.1 & {\cellcolor[HTML]{F8D2A3}} \bfseries 52.4 & {\cellcolor[HTML]{F8D2A3}} \bfseries 50.7 & {\cellcolor[HTML]{F8D2A3}} \bfseries 38.3 & {\cellcolor[HTML]{F8D2A3}} \bfseries 35.4 & {\cellcolor[HTML]{F8D2A3}} \bfseries 31.2 & {\cellcolor[HTML]{F8D2A3}} \bfseries 20.2 & {\cellcolor[HTML]{F7D5AC}} 69.5 & {\cellcolor[HTML]{F7D5AC}} 68.0 & {\cellcolor[HTML]{F7D5AC}} 59.2 & {\cellcolor[HTML]{F8D2A3}} \bfseries 36.2 & {\cellcolor[HTML]{F8D2A3}} \bfseries 33.1 & {\cellcolor[HTML]{F8D2A3}} \bfseries 22.0 & {\cellcolor[HTML]{F7D5AC}} 69.0 & {\cellcolor[HTML]{F7D5AC}} 65.4 & {\cellcolor[HTML]{F7D5AC}} 57.5 \\
\bfseries \color[HTML]{e39134}{\ding{108}} \hyperlink{cite.xia_dat_2023}{DAT-T++} & SL & {\cellcolor[HTML]{F7D5AC}} 50.8 & {\cellcolor[HTML]{F7D5AC}} 45.5 & {\cellcolor[HTML]{F7D5AC}} 30.2 & {\cellcolor[HTML]{F7D5AC}} 49.7 & {\cellcolor[HTML]{F7D9B4}} 44.9 & {\cellcolor[HTML]{F7D5AC}} 33.1 & {\cellcolor[HTML]{F7D9B4}} 50.9 & {\cellcolor[HTML]{F7D9B4}} 49.6 & {\cellcolor[HTML]{F7D5AC}} 37.2 & {\cellcolor[HTML]{F7D5AC}} 34.9 & {\cellcolor[HTML]{F7D5AC}} 30.9 & {\cellcolor[HTML]{F7D5AC}} 19.7 & {\cellcolor[HTML]{F8D2A3}} \bfseries 70.3 & {\cellcolor[HTML]{F8D2A3}} \bfseries 68.7 & {\cellcolor[HTML]{F8D2A3}} \bfseries 59.5 & {\cellcolor[HTML]{F7D5AC}} 35.5 & {\cellcolor[HTML]{F7D5AC}} 32.7 & {\cellcolor[HTML]{F7D5AC}} 21.5 & {\cellcolor[HTML]{F8D2A3}} \bfseries 69.8 & {\cellcolor[HTML]{F8D2A3}} \bfseries 65.9 & {\cellcolor[HTML]{F8D2A3}} \bfseries 57.7 \\
\color[HTML]{e39134}{\ding{108}} \hyperlink{cite.zhu_biformer_2023}{BiFormer-S} & SL & {\cellcolor[HTML]{F7D9B4}} 50.7 & {\cellcolor[HTML]{F7D9B4}} 45.5 & {\cellcolor[HTML]{F7D9B4}} 30.0 & {\cellcolor[HTML]{F7D9B4}} 49.5 & {\cellcolor[HTML]{F7D5AC}} 45.0 & {\cellcolor[HTML]{F7D9B4}} 33.0 & {\cellcolor[HTML]{F7D5AC}} 51.1 & {\cellcolor[HTML]{F7D5AC}} 49.6 & {\cellcolor[HTML]{F7D9B4}} 37.1 & {\cellcolor[HTML]{F7D9B4}} 34.0 & {\cellcolor[HTML]{F7D9B4}} 30.2 & {\cellcolor[HTML]{F7D9B4}} 19.2 & {\cellcolor[HTML]{F6DFC5}} 68.6 & {\cellcolor[HTML]{F6DCBD}} 66.9 & {\cellcolor[HTML]{F6DCBD}} 58.1 & {\cellcolor[HTML]{F7D9B4}} 34.6 & {\cellcolor[HTML]{F7D9B4}} 31.9 & {\cellcolor[HTML]{F7D9B4}} 20.9 & {\cellcolor[HTML]{F6DCBD}} 67.8 & {\cellcolor[HTML]{F6DCBD}} 64.3 & {\cellcolor[HTML]{F7D9B4}} 56.2 \\
\color[HTML]{3771bc}{\ding{108}} \hyperlink{cite.wang_internimage_2023}{InternImage-T} & SL & {\cellcolor[HTML]{F6DCBD}} 50.0 & {\cellcolor[HTML]{F6DCBD}} 45.1 & {\cellcolor[HTML]{F6DCBD}} 29.7 & {\cellcolor[HTML]{F6DCBD}} 48.9 & {\cellcolor[HTML]{F6DCBD}} 44.5 & {\cellcolor[HTML]{F5E3CD}} 32.4 & {\cellcolor[HTML]{F6DFC5}} 50.3 & {\cellcolor[HTML]{F6DCBD}} 49.0 & {\cellcolor[HTML]{F6DFC5}} 36.5 & 31.4 & 27.9 & 17.4 & 64.2 & 62.7 & 53.8 & 31.9 & 29.4 & 19.0 & 63.5 & 60.1 & 51.9 \\
\color[HTML]{3771bc}{\ding{108}} \hyperlink{cite.li_moganet_2024}{MogaNet-S} & SL & {\cellcolor[HTML]{F6DFC5}} 49.9 & {\cellcolor[HTML]{F6DFC5}} 44.8 & {\cellcolor[HTML]{F6DFC5}} 29.7 & {\cellcolor[HTML]{F5E3CD}} 48.8 & {\cellcolor[HTML]{F6DFC5}} 44.3 & {\cellcolor[HTML]{F6DFC5}} 32.6 & {\cellcolor[HTML]{F5E3CD}} 50.1 & {\cellcolor[HTML]{F6DFC5}} 48.8 & {\cellcolor[HTML]{F6DCBD}} 36.7 & 31.4 & 27.9 & {\cellcolor[HTML]{F3F0EE}} 17.9 & 64.3 & 62.8 & 54.8 & 31.9 & 29.4 & {\cellcolor[HTML]{F3F0EE}} 19.4 & 63.6 & 60.3 & 53.0 \\
\color[HTML]{02a665}{\ding{108}} \hyperlink{cite.lin_scale-aware_2023}{SMT-S} & SL & {\cellcolor[HTML]{F5E3CD}} 49.8 & {\cellcolor[HTML]{F4E6D6}} 44.5 & {\cellcolor[HTML]{F4E6D6}} 29.6 & {\cellcolor[HTML]{F6DFC5}} 48.9 & {\cellcolor[HTML]{F5E3CD}} 44.2 & {\cellcolor[HTML]{F6DCBD}} 32.6 & {\cellcolor[HTML]{F6DCBD}} 50.3 & {\cellcolor[HTML]{F5E3CD}} 48.6 & {\cellcolor[HTML]{F5E3CD}} 36.4 & 31.8 & 28.1 & {\cellcolor[HTML]{F6DFC5}} 18.1 & 64.9 & 63.6 & 55.4 & 32.3 & 29.6 & {\cellcolor[HTML]{F3EDE7}} 19.5 & 64.1 & 60.9 & 53.5 \\
\color[HTML]{A913BA}{\ding{108}} \hyperlink{cite.shi_multi-scale_2024}{MSVMamba-T} & SL & {\cellcolor[HTML]{F4E6D6}} 49.8 & {\cellcolor[HTML]{F5E3CD}} 44.7 & {\cellcolor[HTML]{F5E3CD}} 29.6 & {\cellcolor[HTML]{F4E6D6}} 48.6 & {\cellcolor[HTML]{F4E6D6}} 44.0 & {\cellcolor[HTML]{F4E6D6}} 32.3 & {\cellcolor[HTML]{F4E6D6}} 49.9 & {\cellcolor[HTML]{F4EADE}} 48.5 & {\cellcolor[HTML]{F4EADE}} 36.2 & 31.7 & 28.1 & 17.8 & 65.2 & 63.7 & 55.1 & {\cellcolor[HTML]{F3F0EE}} 32.3 & 29.7 & 19.4 & 64.7 & 61.2 & 53.6 \\
\color[HTML]{A913BA}{\ding{108}} \hyperlink{cite.liu_vmamba_2024}{VMamba-T} & SL & {\cellcolor[HTML]{F4EADE}} 49.3 & {\cellcolor[HTML]{F3EDE7}} 44.4 & {\cellcolor[HTML]{F3EDE7}} 29.2 & {\cellcolor[HTML]{F4EADE}} 48.3 & {\cellcolor[HTML]{F3EDE7}} 43.8 & {\cellcolor[HTML]{F3EDE7}} 32.0 & {\cellcolor[HTML]{F4EADE}} 49.7 & {\cellcolor[HTML]{F3EDE7}} 48.5 & {\cellcolor[HTML]{F3EDE7}} 36.2 & 31.6 & 28.0 & 17.6 & 65.5 & 64.0 & 55.0 & 32.2 & 29.7 & 19.3 & 64.7 & 61.3 & 53.2 \\
\color[HTML]{e39134}{\ding{108}} \hyperlink{cite.dong_cswin_2022}{CSWin-T} & SL & {\cellcolor[HTML]{F3EDE7}} 49.2 & {\cellcolor[HTML]{F3F0EE}} 44.3 & 29.1 & {\cellcolor[HTML]{F3EDE7}} 48.1 & 43.8 & 31.9 & {\cellcolor[HTML]{F3EDE7}} 49.4 & 48.3 & 35.9 & {\cellcolor[HTML]{F6DCBD}} 33.0 & {\cellcolor[HTML]{F6DCBD}} 29.3 & {\cellcolor[HTML]{F6DCBD}} 18.4 & {\cellcolor[HTML]{F6DCBD}} 68.6 & {\cellcolor[HTML]{F7D9B4}} 67.0 & {\cellcolor[HTML]{F6DFC5}} 57.7 & {\cellcolor[HTML]{F6DCBD}} 33.6 & {\cellcolor[HTML]{F6DCBD}} 31.1 & {\cellcolor[HTML]{F6DCBD}} 20.1 & {\cellcolor[HTML]{F7D9B4}} 68.0 & {\cellcolor[HTML]{F7D9B4}} 64.3 & {\cellcolor[HTML]{F6DFC5}} 56.1 \\
\color[HTML]{02a665}{\ding{108}} \hyperlink{cite.zhou_understanding_2022}{FAN-S-Hybrid} & SL & {\cellcolor[HTML]{F3F0EE}} 49.1 & {\cellcolor[HTML]{F4EADE}} 44.4 & {\cellcolor[HTML]{F4EADE}} 29.3 & 48.1 & {\cellcolor[HTML]{F3F0EE}} 43.8 & {\cellcolor[HTML]{F4EADE}} 32.1 & {\cellcolor[HTML]{F3F0EE}} 49.3 & {\cellcolor[HTML]{F4E6D6}} 48.6 & {\cellcolor[HTML]{F4E6D6}} 36.3 & {\cellcolor[HTML]{F4EADE}} 32.0 & {\cellcolor[HTML]{F4EADE}} 28.5 & {\cellcolor[HTML]{F4E6D6}} 18.0 & 66.5 & {\cellcolor[HTML]{F3F0EE}} 65.1 & 56.1 & {\cellcolor[HTML]{F4E6D6}} 32.5 & {\cellcolor[HTML]{F4E6D6}} 30.2 & {\cellcolor[HTML]{F4E6D6}} 19.7 & 65.9 & 62.2 & 54.3 \\
\hdashline
\textbf{\color[HTML]{3771bc}{\ding{108}}} \hyperlink{cite.rao_hornet_2022}{HorNet-T} $\ddag$ & SL & 49.0 & 44.1 & 29.1 & 47.7 & 43.5 & 31.8 & 49.2 & 48.2 & 36.0 & {\cellcolor[HTML]{F3EDE7}} 31.9 & {\cellcolor[HTML]{F3F0EE}} 28.3 & {\cellcolor[HTML]{F5E3CD}} 18.0 & {\cellcolor[HTML]{F3F0EE}} 66.8 & 65.1 & {\cellcolor[HTML]{F4EADE}} 56.6 & {\cellcolor[HTML]{F4EADE}} 32.5 & {\cellcolor[HTML]{F3EDE7}} 30.1 & {\cellcolor[HTML]{F5E3CD}} 19.7 & 66.0 & 62.4 & {\cellcolor[HTML]{F3EDE7}} 54.9 \\
\textbf{\color[HTML]{02a665}{\ding{108}}} \hyperlink{cite.xia_vit-comer_2024}{ViT-CoMer-S} $\ddag$ & SL & 49.0 & 43.7 & 28.4 & 47.8 & 42.9 & 30.9 & 49.2 & 47.3 & 34.9 & 31.0 & 27.2 & 16.9 & 64.9 & 63.5 & 54.7 & 31.6 & 28.9 & 18.5 & 64.2 & 61.0 & 53.1 \\
\color[HTML]{e39134}{\ding{108}} \hyperlink{cite.hassani_dilated_2023}{DiNAT-T} & SL & 49.0 & 44.2 & {\cellcolor[HTML]{F3F0EE}} 29.1 & {\cellcolor[HTML]{F3F0EE}} 48.1 & {\cellcolor[HTML]{F4EADE}} 43.8 & {\cellcolor[HTML]{F3F0EE}} 32.0 & 49.2 & {\cellcolor[HTML]{F3F0EE}} 48.4 & {\cellcolor[HTML]{F3F0EE}} 36.2 & {\cellcolor[HTML]{F6DFC5}} 32.2 & {\cellcolor[HTML]{F6DFC5}} 28.7 & {\cellcolor[HTML]{F4EADE}} 18.0 & {\cellcolor[HTML]{F3EDE7}} 67.0 & {\cellcolor[HTML]{F3EDE7}} 65.5 & 56.2 & {\cellcolor[HTML]{F6DFC5}} 32.8 & {\cellcolor[HTML]{F5E3CD}} 30.4 & {\cellcolor[HTML]{F4EADE}} 19.7 & {\cellcolor[HTML]{F4EADE}} 66.7 & {\cellcolor[HTML]{F3EDE7}} 62.8 & 54.4 \\
\color[HTML]{e39134}{\ding{108}} \hyperlink{cite.wang_pvtv2_2022}{PVT-v2-B2} & SL & 48.8 & 44.1 & 28.9 & 47.6 & 43.5 & 31.6 & 48.8 & 47.9 & 35.5 & 31.7 & 28.3 & 17.8 & 66.7 & 65.0 & {\cellcolor[HTML]{F3F0EE}} 56.3 & 32.1 & 29.9 & 19.4 & 65.8 & 62.3 & {\cellcolor[HTML]{F3F0EE}} 54.6 \\
\color[HTML]{02a665}{\ding{108}} \hyperlink{cite.li_uniformer_2023}{UniFormer-S} & SL & 48.8 & 44.3 & 29.1 & 47.6 & 43.7 & 31.7 & 48.6 & 48.1 & 35.6 & 31.3 & 28.0 & 17.5 & 65.8 & 64.0 & 55.0 & 31.7 & 29.6 & 19.1 & 65.3 & 61.6 & 53.5 \\
\color[HTML]{02a665}{\ding{108}} \hyperlink{cite.tu_maxvit_2022}{MaxViT-T} & SL & 48.7 & 44.0 & 29.0 & 47.4 & 43.3 & 31.3 & 48.7 & 48.0 & 35.6 & {\cellcolor[HTML]{F5E3CD}} 32.2 & {\cellcolor[HTML]{F5E3CD}} 28.6 & {\cellcolor[HTML]{F3EDE7}} 17.9 & {\cellcolor[HTML]{F5E3CD}} 67.9 & {\cellcolor[HTML]{F5E3CD}} 66.2 & {\cellcolor[HTML]{F5E3CD}} 57.3 & {\cellcolor[HTML]{F5E3CD}} 32.7 & {\cellcolor[HTML]{F6DFC5}} 30.4 & {\cellcolor[HTML]{F6DFC5}} 19.7 & {\cellcolor[HTML]{F4E6D6}} 67.1 & {\cellcolor[HTML]{F4E6D6}} 63.5 & {\cellcolor[HTML]{F5E3CD}} 55.5 \\
\textbf{\color[HTML]{e39134}{\ding{108}}} \hyperlink{cite.fang_eva-02_2024}{TrVDet-S (EVA-02)} $\dag \ddag$ & \footnotesize \cellcolor[HTML]{FFE140} MIM+ & 48.6 & 42.9 & 27.5 & 47.4 & 42.4 & 30.1 & 49.1 & 46.3 & 34.0 & 30.4 & 26.6 & 16.3 & 64.1 & 62.8 & 54.2 & 31.0 & 28.0 & 17.9 & 63.2 & 60.4 & 52.6 \\
\color[HTML]{02a665}{\ding{108}} \hyperlink{cite.yu_metaformer_2024}{CAFormer-S18} & SL & 48.6 & 44.2 & 28.4 & 47.3 & 43.6 & 31.1 & 48.6 & 48.0 & 35.0 & {\cellcolor[HTML]{F3F0EE}} 31.9 & {\cellcolor[HTML]{F4E6D6}} 28.5 & 17.3 & {\cellcolor[HTML]{F4EADE}} 67.4 & {\cellcolor[HTML]{F4EADE}} 65.5 & 55.7 & 32.3 & {\cellcolor[HTML]{F4EADE}} 30.1 & 19.0 & {\cellcolor[HTML]{F3EDE7}} 66.4 & {\cellcolor[HTML]{F3F0EE}} 62.8 & 54.1 \\
\color[HTML]{02a665}{\ding{108}} \hyperlink{cite.lee_mpvit_2022}{MPViT-S} & SL & 48.6 & 43.7 & 28.5 & 47.5 & 43.1 & 31.2 & 48.7 & 47.8 & 35.5 & 31.5 & 28.0 & 17.5 & 66.3 & 64.8 & 56.0 & 32.0 & 29.6 & 19.2 & 65.6 & 62.0 & 54.1 \\
\color[HTML]{3771bc}{\ding{108}} \hyperlink{cite.yu_metaformer_2024}{ConvFormer-S18} & SL & 48.4 & 43.7 & 28.2 & 47.5 & 43.3 & 31.1 & 48.3 & 47.3 & 34.8 & 29.5 & 26.2 & 16.2 & {\cellcolor[HTML]{F0F1F3}} 62.0 & {\cellcolor[HTML]{D8DEE9}} 60.6 & {\cellcolor[HTML]{D8DEE9}} 52.1 & 29.8 & 27.6 & 17.6 & {\cellcolor[HTML]{F0F1F3}} 61.7 & {\cellcolor[HTML]{F0F1F3}} 58.4 & {\cellcolor[HTML]{D8DEE9}} 50.7 \\
\color[HTML]{e39134}{\ding{108}} \hyperlink{cite.hassani_neighborhood_2023}{NAT-T} & SL & 48.4 & 43.9 & 28.9 & 47.5 & 43.6 & 31.7 & 48.4 & 47.8 & 35.7 & 29.9 & 26.7 & 16.7 & 62.9 & 61.3 & 52.5 & 30.3 & 28.2 & 18.3 & 62.5 & 59.0 & 51.1 \\
\color[HTML]{e39134}{\ding{108}} \hyperlink{cite.li_mvitv2_2022}{MViT-v2-T} & SL & 48.3 & 43.9 & 28.7 & 47.3 & 43.3 & 31.3 & 48.4 & 47.8 & 35.4 & 30.8 & 27.6 & 17.2 & 65.1 & 63.7 & 55.1 & 31.2 & 29.2 & 18.9 & 64.5 & 61.1 & 53.4 \\
\color[HTML]{02a665}{\ding{108}} \hyperlink{cite.chen_vision_2023}{ViT-Adapter-S} & SL & 48.3 & 43.3 & 28.3 & 47.1 & 42.3 & 30.6 & 48.3 & 46.8 & 34.7 & 29.5 & 25.9 & 16.1 & 62.5 & 61.1 & 52.6 & 29.9 & 27.3 & 17.6 & 61.8 & {\cellcolor[HTML]{E4E7EE}} 58.4 & {\cellcolor[HTML]{F0F1F3}} 50.8 \\
\color[HTML]{e39134}{\ding{108}} \hyperlink{cite.hatamizadeh_global_2023}{GC-ViT-T} & SL & 48.2 & 43.8 & 28.6 & 47.3 & 43.5 & 31.4 & 48.4 & 48.0 & 35.5 & 31.5 & 28.2 & 17.5 & 66.6 & 64.9 & 55.7 & 31.9 & 29.9 & 19.2 & 66.1 & 62.3 & 54.2 \\
\textbf{\color[HTML]{3771bc}{\ding{108}}} \hyperlink{cite.woo_convnext_2023}{ConvNeXt-v2-T} $\ddag$ & \footnotesize \cellcolor[HTML]{FFE140} FCMAE & 48.2 & 43.7 & 28.3 & 47.2 & 43.0 & 31.0 & 48.2 & 47.3 & 34.9 & 30.3 & 27.0 & 16.8 & 64.2 & 62.7 & 54.1 & 30.7 & 28.5 & 18.4 & 63.7 & 60.3 & 52.7 \\
\color[HTML]{FCC61D}{\ding{108}} \hyperlink{cite.yang_focal_2022}{FocalNet-T} & SL & 48.1 & 43.7 & 28.6 & 46.7 & 42.8 & 31.1 & 48.3 & 47.6 & 35.3 & 30.8 & 27.5 & 17.1 & 65.9 & 64.3 & 55.1 & 31.4 & 29.1 & 18.8 & 65.1 & 61.2 & 53.1 \\
\textbf{\color[HTML]{e39134}{\ding{108}}} \hyperlink{cite.bolya_window_2024}{HieraDet-T} $\ddag$ & \footnotesize \cellcolor[HTML]{FFE140} MAE+SL & 48.0 & 43.6 & 28.1 & 46.6 & 42.8 & 30.4 & 48.0 & 47.3 & 34.7 & 30.0 & 26.8 & 16.4 & 64.4 & 62.7 & 53.8 & 30.4 & 28.3 & 18.0 & 63.3 & 60.0 & 51.8 \\
\textbf{\color[HTML]{3771bc}{\ding{108}}} \hyperlink{cite.liu_more_2023}{SLaK-T} $\ddag$ & SL & 47.8 & 43.6 & 28.3 & 46.7 & 42.9 & 30.9 & 47.6 & 47.1 & 34.7 & 31.7 & {\cellcolor[HTML]{F3EDE7}} 28.3 & 17.6 & {\cellcolor[HTML]{F4E6D6}} 67.8 & {\cellcolor[HTML]{F4E6D6}} 66.0 & {\cellcolor[HTML]{F4E6D6}} 56.9 & 32.1 & {\cellcolor[HTML]{F3F0EE}} 29.9 & 19.3 & {\cellcolor[HTML]{F5E3CD}} 67.4 & {\cellcolor[HTML]{F5E3CD}} 63.5 & {\cellcolor[HTML]{F4E6D6}} 55.5 \\
\textbf{\color[HTML]{02a665}{\ding{108}}} \hyperlink{cite.duan_vision-rwkv_2025}{VRWKV-Adapter-S} $\ddag$ & SL & 47.8 & 42.9 & 27.8 & 46.7 & 42.3 & 30.3 & 47.9 & 46.4 & 34.1 & {\cellcolor[HTML]{F4E6D6}} 32.1 & 28.3 & 17.6 & {\cellcolor[HTML]{F7D9B4}} 68.7 & {\cellcolor[HTML]{F6DFC5}} 66.9 & {\cellcolor[HTML]{F7D9B4}} 58.1 & {\cellcolor[HTML]{F3EDE7}} 32.4 & 29.8 & 19.1 & {\cellcolor[HTML]{F6DFC5}} 67.6 & {\cellcolor[HTML]{F6DFC5}} 64.1 & {\cellcolor[HTML]{F6DCBD}} 56.2 \\
\textbf{\color[HTML]{e39134}{\ding{108}}} \hyperlink{cite.li_exploring_2022}{ViTDet-S (DeiT III)} $\dag \ddag$ & SL & 47.8 & 42.7 & {\cellcolor[HTML]{F0F1F3}} 27.2 & 46.5 & 42.1 & {\cellcolor[HTML]{F0F1F3}} 29.7 & 48.0 & 46.1 & 33.5 & 30.4 & 26.9 & 16.3 & 65.3 & 63.8 & 55.0 & 30.9 & 28.3 & 17.9 & 64.4 & 61.4 & 53.3 \\
\color[HTML]{02a665}{\ding{108}} \hyperlink{cite.chen_visformer_2021}{VisFormer-v2-S} & SL & 47.7 & 43.2 & 28.2 & 47.0 & 42.7 & 31.0 & 47.9 & 47.1 & 35.0 & 29.2 & 26.0 & 16.2 & {\cellcolor[HTML]{E4E7EE}} 62.0 & {\cellcolor[HTML]{F0F1F3}} 60.9 & {\cellcolor[HTML]{F0F1F3}} 52.4 & 29.5 & 27.5 & 17.8 & {\cellcolor[HTML]{E4E7EE}} 61.6 & 58.5 & 50.9 \\
\color[HTML]{3771bc}{\ding{108}} \hyperlink{cite.yu_mambaout_2025}{MambaOut-T} & SL & 47.4 & 42.8 & 27.9 & 46.2 & 42.2 & 30.4 & 47.4 & 46.5 & 34.4 & {\cellcolor[HTML]{A6B7D5}} 26.3 & {\cellcolor[HTML]{A6B7D5}} 23.5 & {\cellcolor[HTML]{B2C0DA}} 14.6 & {\cellcolor[HTML]{99ACCF}} 56.8 & {\cellcolor[HTML]{99ACCF}} 55.6 & {\cellcolor[HTML]{99ACCF}} 48.0 & {\cellcolor[HTML]{B2C0DA}} 26.6 & {\cellcolor[HTML]{B2C0DA}} 24.8 & {\cellcolor[HTML]{B2C0DA}} 15.9 & {\cellcolor[HTML]{99ACCF}} 56.1 & {\cellcolor[HTML]{99ACCF}} 53.3 & {\cellcolor[HTML]{99ACCF}} 46.4 \\
\textbf{\color[HTML]{A913BA}{\ding{108}}} \hyperlink{cite.alkin_vision-lstm_2025}{ViLDet-S (xLSTM)} $\dag$ & SL & 47.2 & 42.6 & 27.3 & 46.0 & 41.9 & 29.9 & 47.1 & {\cellcolor[HTML]{F0F1F3}} 45.7 & 33.5 & 29.5 & 26.2 & 16.2 & 64.1 & 62.6 & 54.2 & 29.9 & 27.5 & 17.6 & 63.4 & 60.2 & 52.5 \\
\textbf{\color[HTML]{e39134}{\ding{108}}} \hyperlink{cite.li_exploring_2022}{ViTDet-S} $\dag$ & SL & 46.9 & {\cellcolor[HTML]{CBD4E4}} 41.8 & {\cellcolor[HTML]{CBD4E4}} 26.7 & {\cellcolor[HTML]{E4E7EE}} 45.5 & {\cellcolor[HTML]{CBD4E4}} 41.0 & {\cellcolor[HTML]{CBD4E4}} 29.0 & 47.1 & {\cellcolor[HTML]{CBD4E4}} 45.2 & {\cellcolor[HTML]{CBD4E4}} 32.9 & {\cellcolor[HTML]{E4E7EE}} 28.2 & {\cellcolor[HTML]{D8DEE9}} 24.8 & {\cellcolor[HTML]{F0F1F3}} 15.2 & {\cellcolor[HTML]{D8DEE9}} 61.9 & {\cellcolor[HTML]{E4E7EE}} 60.6 & {\cellcolor[HTML]{E4E7EE}} 52.4 & {\cellcolor[HTML]{E4E7EE}} 28.7 & {\cellcolor[HTML]{D8DEE9}} 26.2 & {\cellcolor[HTML]{F0F1F3}} 16.7 & {\cellcolor[HTML]{D8DEE9}} 61.0 & {\cellcolor[HTML]{D8DEE9}} 58.1 & {\cellcolor[HTML]{E4E7EE}} 50.7 \\
\hdashline
\textbf{\color[HTML]{3771bc}{\ding{108}}} \hyperlink{cite.liu_convnet_2022}{ConvNeXt-T} $\ddag$ & SL & {\cellcolor[HTML]{F0F1F3}} 46.5 & 42.5 & 27.4 & {\cellcolor[HTML]{F0F1F3}} 45.5 & 41.9 & 29.8 & {\cellcolor[HTML]{E4E7EE}} 46.3 & 45.9 & 33.5 & 29.0 & 26.0 & 16.0 & 63.6 & 62.1 & 53.6 & 29.2 & 27.4 & 17.4 & 63.1 & 59.6 & 51.8 \\
\color[HTML]{3771bc}{\ding{108}} \hyperlink{cite.zhu_deformable_2019}{ResNet-50 + DCNv2} & SL & {\cellcolor[HTML]{E4E7EE}} 46.4 & {\cellcolor[HTML]{F0F1F3}} 42.2 & {\cellcolor[HTML]{E4E7EE}} 27.1 & 45.6 & {\cellcolor[HTML]{F0F1F3}} 41.8 & 29.8 & {\cellcolor[HTML]{F0F1F3}} 46.4 & {\cellcolor[HTML]{E4E7EE}} 45.7 & {\cellcolor[HTML]{E4E7EE}} 33.4 & {\cellcolor[HTML]{B2C0DA}} 26.3 & {\cellcolor[HTML]{B2C0DA}} 23.6 & {\cellcolor[HTML]{A6B7D5}} 14.5 & {\cellcolor[HTML]{A6B7D5}} 57.6 & {\cellcolor[HTML]{A6B7D5}} 56.6 & {\cellcolor[HTML]{A6B7D5}} 48.7 & {\cellcolor[HTML]{A6B7D5}} 26.5 & {\cellcolor[HTML]{A6B7D5}} 24.8 & {\cellcolor[HTML]{A6B7D5}} 15.7 & {\cellcolor[HTML]{A6B7D5}} 57.2 & {\cellcolor[HTML]{A6B7D5}} 54.3 & {\cellcolor[HTML]{A6B7D5}} 47.1 \\
\color[HTML]{e39134}{\ding{108}} \hyperlink{cite.liu_swin_2022}{Swin-v2-T} & SL & {\cellcolor[HTML]{D8DEE9}} 46.0 & {\cellcolor[HTML]{E4E7EE}} 42.1 & 27.2 & {\cellcolor[HTML]{D8DEE9}} 45.0 & {\cellcolor[HTML]{E4E7EE}} 41.3 & {\cellcolor[HTML]{D8DEE9}} 29.2 & {\cellcolor[HTML]{D8DEE9}} 45.9 & 45.8 & {\cellcolor[HTML]{F0F1F3}} 33.4 & {\cellcolor[HTML]{CBD4E4}} 27.1 & {\cellcolor[HTML]{CBD4E4}} 24.3 & {\cellcolor[HTML]{D8DEE9}} 14.8 & {\cellcolor[HTML]{CBD4E4}} 60.1 & {\cellcolor[HTML]{CBD4E4}} 58.9 & {\cellcolor[HTML]{CBD4E4}} 50.5 & {\cellcolor[HTML]{CBD4E4}} 27.3 & {\cellcolor[HTML]{CBD4E4}} 25.7 & {\cellcolor[HTML]{D8DEE9}} 16.2 & {\cellcolor[HTML]{CBD4E4}} 59.5 & {\cellcolor[HTML]{CBD4E4}} 56.2 & {\cellcolor[HTML]{CBD4E4}} 48.6 \\
\color[HTML]{e39134}{\ding{108}} \hyperlink{cite.liu_swin_2021}{Swin-T} & SL & {\cellcolor[HTML]{CBD4E4}} 45.9 & {\cellcolor[HTML]{D8DEE9}} 42.0 & {\cellcolor[HTML]{D8DEE9}} 27.0 & {\cellcolor[HTML]{CBD4E4}} 44.7 & {\cellcolor[HTML]{D8DEE9}} 41.2 & {\cellcolor[HTML]{E4E7EE}} 29.3 & {\cellcolor[HTML]{CBD4E4}} 45.6 & {\cellcolor[HTML]{D8DEE9}} 45.5 & {\cellcolor[HTML]{D8DEE9}} 33.2 & {\cellcolor[HTML]{BFCADF}} 26.8 & {\cellcolor[HTML]{BFCADF}} 24.1 & {\cellcolor[HTML]{BFCADF}} 14.7 & {\cellcolor[HTML]{BFCADF}} 60.1 & {\cellcolor[HTML]{BFCADF}} 58.4 & {\cellcolor[HTML]{BFCADF}} 50.1 & {\cellcolor[HTML]{BFCADF}} 27.1 & {\cellcolor[HTML]{BFCADF}} 25.5 & {\cellcolor[HTML]{BFCADF}} 16.1 & {\cellcolor[HTML]{BFCADF}} 59.4 & {\cellcolor[HTML]{BFCADF}} 56.0 & {\cellcolor[HTML]{BFCADF}} 48.5 \\
\color[HTML]{FCC61D}{\ding{108}} \hyperlink{cite.yu_metaformer_2024}{PoolFormer-v2-S36} & SL & {\cellcolor[HTML]{BFCADF}} 45.5 & {\cellcolor[HTML]{BFCADF}} 41.4 & {\cellcolor[HTML]{BFCADF}} 26.1 & {\cellcolor[HTML]{BFCADF}} 44.4 & {\cellcolor[HTML]{BFCADF}} 40.8 & {\cellcolor[HTML]{BFCADF}} 28.4 & {\cellcolor[HTML]{BFCADF}} 45.2 & {\cellcolor[HTML]{BFCADF}} 44.6 & {\cellcolor[HTML]{BFCADF}} 32.2 & {\cellcolor[HTML]{99ACCF}} 26.2 & {\cellcolor[HTML]{99ACCF}} 23.4 & {\cellcolor[HTML]{99ACCF}} 13.9 & {\cellcolor[HTML]{B2C0DA}} 58.9 & {\cellcolor[HTML]{B2C0DA}} 57.5 & {\cellcolor[HTML]{B2C0DA}} 48.9 & {\cellcolor[HTML]{99ACCF}} 26.5 & {\cellcolor[HTML]{99ACCF}} 24.6 & {\cellcolor[HTML]{99ACCF}} 15.2 & {\cellcolor[HTML]{B2C0DA}} 58.5 & {\cellcolor[HTML]{B2C0DA}} 55.2 & {\cellcolor[HTML]{B2C0DA}} 47.1 \\
\color[HTML]{3771bc}{\ding{108}} \hyperlink{cite.wang_can_2023}{Robust-ResNet} & SL & {\cellcolor[HTML]{B2C0DA}} 45.0 & {\cellcolor[HTML]{A6B7D5}} 40.6 & {\cellcolor[HTML]{99ACCF}} 25.7 & {\cellcolor[HTML]{B2C0DA}} 43.9 & {\cellcolor[HTML]{99ACCF}} 39.9 & {\cellcolor[HTML]{99ACCF}} 28.0 & {\cellcolor[HTML]{B2C0DA}} 44.5 & {\cellcolor[HTML]{8DA3CB}} 43.5 & {\cellcolor[HTML]{99ACCF}} 31.3 & 29.3 & 26.0 & 15.8 & 66.6 & 65.1 & {\cellcolor[HTML]{F3EDE7}} 56.5 & 29.5 & 27.3 & 17.2 & {\cellcolor[HTML]{F3F0EE}} 66.3 & {\cellcolor[HTML]{F4EADE}} 62.8 & {\cellcolor[HTML]{F4EADE}} 55.0 \\
\textbf{\color[HTML]{A913BA}{\ding{108}}} \hyperlink{cite.zhu_vision_2024}{Vim-S} $\dag$ & SL & {\cellcolor[HTML]{A6B7D5}} 44.6 & {\cellcolor[HTML]{8099C5}} \bfseries 40.0 & {\cellcolor[HTML]{8099C5}} \bfseries 24.9 & {\cellcolor[HTML]{99ACCF}} 43.5 & {\cellcolor[HTML]{8099C5}} \bfseries 39.2 & {\cellcolor[HTML]{8099C5}} \bfseries 27.3 & {\cellcolor[HTML]{A6B7D5}} 44.4 & {\cellcolor[HTML]{8099C5}} \bfseries 42.7 & {\cellcolor[HTML]{8099C5}} \bfseries 30.5 & {\cellcolor[HTML]{F0F1F3}} 28.5 & {\cellcolor[HTML]{F0F1F3}} 25.1 & {\cellcolor[HTML]{E4E7EE}} 15.1 & 65.6 & 64.1 & 55.4 & {\cellcolor[HTML]{F0F1F3}} 28.8 & {\cellcolor[HTML]{E4E7EE}} 26.3 & {\cellcolor[HTML]{E4E7EE}} 16.4 & 64.8 & 61.7 & 53.7 \\
\color[HTML]{FCC61D}{\ding{108}} \hyperlink{cite.yu_metaformer_2022}{PoolFormer-S24} & SL & {\cellcolor[HTML]{99ACCF}} 44.6 & {\cellcolor[HTML]{B2C0DA}} 40.9 & {\cellcolor[HTML]{B2C0DA}} 26.0 & {\cellcolor[HTML]{A6B7D5}} 43.6 & {\cellcolor[HTML]{B2C0DA}} 40.1 & {\cellcolor[HTML]{A6B7D5}} 28.1 & {\cellcolor[HTML]{99ACCF}} 44.2 & {\cellcolor[HTML]{B2C0DA}} 44.1 & {\cellcolor[HTML]{A6B7D5}} 31.6 & {\cellcolor[HTML]{8DA3CB}} 24.4 & {\cellcolor[HTML]{8DA3CB}} 22.0 & {\cellcolor[HTML]{8DA3CB}} 13.2 & {\cellcolor[HTML]{8DA3CB}} 56.1 & {\cellcolor[HTML]{8DA3CB}} 55.0 & {\cellcolor[HTML]{8DA3CB}} 47.0 & {\cellcolor[HTML]{8DA3CB}} 24.6 & {\cellcolor[HTML]{8DA3CB}} 23.2 & {\cellcolor[HTML]{8DA3CB}} 14.4 & {\cellcolor[HTML]{8DA3CB}} 55.6 & {\cellcolor[HTML]{8DA3CB}} 52.7 & {\cellcolor[HTML]{8DA3CB}} 45.4 \\
\bfseries \color[HTML]{3771bc}{\ding{108}} \hyperlink{cite.he_deep_2016}{ResNet-50} & SL & {\cellcolor[HTML]{8DA3CB}} 44.3 & {\cellcolor[HTML]{99ACCF}} 40.6 & {\cellcolor[HTML]{A6B7D5}} 25.9 & {\cellcolor[HTML]{8DA3CB}} 43.2 & {\cellcolor[HTML]{A6B7D5}} 40.0 & {\cellcolor[HTML]{B2C0DA}} 28.2 & {\cellcolor[HTML]{8DA3CB}} 44.0 & {\cellcolor[HTML]{A6B7D5}} 43.6 & {\cellcolor[HTML]{B2C0DA}} 31.6 & {\cellcolor[HTML]{8099C5}} \bfseries 22.4 & {\cellcolor[HTML]{8099C5}} \bfseries 20.3 & {\cellcolor[HTML]{8099C5}} \bfseries 12.2 & {\cellcolor[HTML]{8099C5}} \bfseries 51.9 & {\cellcolor[HTML]{8099C5}} \bfseries 50.8 & {\cellcolor[HTML]{8099C5}} \bfseries 43.4 & {\cellcolor[HTML]{8099C5}} \bfseries 22.6 & {\cellcolor[HTML]{8099C5}} \bfseries 21.3 & {\cellcolor[HTML]{8099C5}} \bfseries 13.4 & {\cellcolor[HTML]{8099C5}} \bfseries 51.4 & {\cellcolor[HTML]{8099C5}} \bfseries 48.9 & {\cellcolor[HTML]{8099C5}} \bfseries 42.2 \\
\color[HTML]{e39134}{\ding{108}} \hyperlink{cite.wang_pyramid_2021}{PVT-S} & SL & {\cellcolor[HTML]{8099C5}} \bfseries 44.2 & {\cellcolor[HTML]{8DA3CB}} 40.5 & {\cellcolor[HTML]{8DA3CB}} 25.5 & {\cellcolor[HTML]{8099C5}} \bfseries 42.8 & {\cellcolor[HTML]{8DA3CB}} 39.5 & {\cellcolor[HTML]{8DA3CB}} 27.5 & {\cellcolor[HTML]{8099C5}} \bfseries 43.7 & {\cellcolor[HTML]{99ACCF}} 43.5 & {\cellcolor[HTML]{8DA3CB}} 31.1 & {\cellcolor[HTML]{D8DEE9}} 27.8 & {\cellcolor[HTML]{E4E7EE}} 25.0 & {\cellcolor[HTML]{CBD4E4}} 14.7 & 65.0 & 63.3 & 53.6 & {\cellcolor[HTML]{D8DEE9}} 28.1 & {\cellcolor[HTML]{F0F1F3}} 26.4 & {\cellcolor[HTML]{CBD4E4}} 16.2 & 64.3 & 60.7 & 52.0 \\
\end{tabular}}
\end{center}
\end{table}
\egroup

\bgroup
\begin{table}[h!]
\def\arraystretch{1.25}  
\caption{\small\textbf{Additional Results IV: COCO-C and OCS-COCO (objects) for detection and instance segmentation frameworks} with ResNet-50. Models are sorted by $AP^b$ performance on MS COCO (not compute-normalized). $\uparrow$ indicates bottom-up processing. Relative metrics are calculated with full precision and rounded afterwards. We highlight the top 10/3 (orange) and bottom 10/3 (blue) models for each metric. We report inference (and training) parameters for Co-DETR and disclose the used number of feature sizes for the top five methods (s). Please note that this choice has a huge effect on MACs, Acts and latency. When aligned as in \Cref{tab:query_ablation} all five methods have similar MACs and Acts and representative latency values.}
\label{tab:robust_frameworks_a1}
\begin{center}
\resizebox{\columnwidth}{!}{%
\begin{tabular}{l|ccc|cccccc|cccccc|c|c|c|c|c|}
 \toprule
 \multicolumn{2}{l}{ \textbf{ResNet-50}} &
 \multicolumn{19}{r}{
  \ding{115} One-Stage \ding{117} Two-Stage \ding{118} Multi-Stage | \textbf{\color[HTML]{3771bc}{\ding{108}}} \textbf{Anchors} \textbf{\color[HTML]{02a665}{\ding{108}}} \textbf{Keypoints} \textbf{\color[HTML]{e39134}{\ding{108}}} \textbf{Centers} \textbf{\color[HTML]{FCC61D}{\ding{108}}} \textbf{Queries} \textbf{\color[HTML]{A913BA}{\ding{108}}} \textbf{Noise}} \\
 \midrule
 \multirow{2}{*}{Backbone:} & \multicolumn{3}{c|}{MS COCO} & \multicolumn{6}{c|}{COCO-C} & \multicolumn{6}{c|}{OCS-COCO (objects)} & Params & MACs & Acts & Inf. Lat. & Train Lat. \\
 & $AP^b$ & $AP^m$ & $AP^o$ & $mPC^b$ & $mPC^m$ & $mPC^o$ & $rPC^b$ & $rPC^m$ & $rPC^o$ & $mPC^b$ & $mPC^m$ & $mPC^o$ & $rPC^b$ & $rPC^m$ & $rPC^o$ & (M) & (G) & (G) & (ms) & (ms) \\
 \hline
\textbf{\color[HTML]{FCC61D}{\ding{118}}} \textbf{\hyperlink{cite.zhang_dense_2023}{DDQ-DETR}} (5s) & {\cellcolor[HTML]{F8D2A3}} \bfseries 54.4 & -- & -- & {\cellcolor[HTML]{F8D2A3}} \bfseries 32.0 & -- & -- & {\cellcolor[HTML]{F8D2A3}} \bfseries 58.7 & -- & -- & {\cellcolor[HTML]{F8D2A3}} \bfseries 33.8 & -- & -- & {\cellcolor[HTML]{F6DCBD}} 62.0 & -- & -- & 49.0 & 862 & 2.3 & 201 & 824 \\
\textbf{\color[HTML]{FCC61D}{\ding{118}}} \hyperlink{cite.cai_align-detr_2024}{Align-DETR} (4s) & {\cellcolor[HTML]{F7D5AC}} 53.8 & -- & -- & {\cellcolor[HTML]{F7D5AC}} 31.4 & -- & -- & {\cellcolor[HTML]{F7D5AC}} 58.5 & -- & -- & {\cellcolor[HTML]{F7D5AC}} 33.3 & -- & -- & {\cellcolor[HTML]{F6DFC5}} 61.9 & -- & -- & 47.7 & 287 & 0.8 & 56 & 320 \\
\textbf{\color[HTML]{FCC61D}{\ding{118}}} \hyperlink{cite.zong_detrs_2023}{Co-DETR} (\textbf{\color[HTML]{3771bc}{\ding{115}}}, \textbf{\color[HTML]{3771bc}{\ding{117}}}) (5s) & {\cellcolor[HTML]{F7D9B4}} 53.7 & -- & -- & {\cellcolor[HTML]{F7D9B4}} 31.3 & -- & -- & {\cellcolor[HTML]{F7D9B4}} 58.2 & -- & -- & {\cellcolor[HTML]{F7D9B4}} 32.8 & -- & -- & 61.0 & -- & -- & 48.9 (65.2) & 856 & 2.3 & 148 & 882 \\
\textbf{\color[HTML]{FCC61D}{\ding{118}}} \hyperlink{cite.ouyang-zhang_nms_2022}{DETA} (5s*) & {\cellcolor[HTML]{F6DCBD}} 52.7 & -- & -- & {\cellcolor[HTML]{F6DCBD}} 30.7 & -- & -- & {\cellcolor[HTML]{F6DCBD}} 58.1 & -- & -- & {\cellcolor[HTML]{F6DFC5}} 32.3 & -- & -- & {\cellcolor[HTML]{F3EDE7}} 61.3 & -- & -- & 48.5 & 290 & 0.8 & 73 & 258 \\
\textbf{\color[HTML]{FCC61D}{\ding{118}}} \hyperlink{cite.zhang_dino_2023}{DINO} (4s) & {\cellcolor[HTML]{F6DFC5}} 52.4 & -- & -- & {\cellcolor[HTML]{F6DFC5}} 30.3 & -- & -- & {\cellcolor[HTML]{F6DFC5}} 57.8 & -- & -- & {\cellcolor[HTML]{F6DCBD}} 32.3 & -- & -- & {\cellcolor[HTML]{F4E6D6}} 61.7 & -- & -- & 47.7 & 287 & 0.8 & 56 & 309 \\
\color[HTML]{FCC61D}{\ding{118}} \hyperlink{cite.gao_adamixer_2022}{AdaMixer} & {\cellcolor[HTML]{F5E3CD}} 48.8 & -- & -- & {\cellcolor[HTML]{F4E6D6}} 27.9 & -- & -- & {\cellcolor[HTML]{F3EDE7}} 57.1 & -- & -- & {\cellcolor[HTML]{F4E6D6}} 29.9 & -- & -- & {\cellcolor[HTML]{F4EADE}} 61.3 & -- & -- & 134.8 & 131 & 0.4 & 32 & 124 \\
\bfseries \color[HTML]{FCC61D}{\ding{118}} \hyperlink{cite.fang_instances_2021}{QueryInst} & {\cellcolor[HTML]{F4E6D6}} 48.6 & {\cellcolor[HTML]{F5E5D3}} 43.1 & {\cellcolor[HTML]{F5E5D3}} 28.6 & {\cellcolor[HTML]{F5E3CD}} 28.0 & {\cellcolor[HTML]{F8CE9B}} \bfseries 24.5 & {\cellcolor[HTML]{F7DAB7}} 14.4 & {\cellcolor[HTML]{F5E3CD}} 57.7 & {\cellcolor[HTML]{F8CE9B}} \bfseries 56.8 & {\cellcolor[HTML]{F8CE9B}} \bfseries 50.5 & {\cellcolor[HTML]{F4EADE}} 29.6 & {\cellcolor[HTML]{F7DAB7}} 25.8 & {\cellcolor[HTML]{F5E5D3}} 15.7 & 60.9 & {\cellcolor[HTML]{F5E5D3}} 59.9 & {\cellcolor[HTML]{F7DAB7}} 55.0 & 172.7 & 336 & 0.5 & 43 & 230 \\
\bfseries \color[HTML]{3771bc}{\ding{118}} \hyperlink{cite.chen_hybrid_2019}{HTC} & {\cellcolor[HTML]{F4EADE}} 48.5 & {\cellcolor[HTML]{F7DAB7}} 43.4 & {\cellcolor[HTML]{F7DAB7}} 29.0 & {\cellcolor[HTML]{F3F0EE}} 26.4 & {\cellcolor[HTML]{F5E5D3}} 23.4 & {\cellcolor[HTML]{F5E5D3}} 13.7 & 54.4 & {\cellcolor[HTML]{F5E5D3}} 53.8 & {\cellcolor[HTML]{F5E5D3}} 47.3 & {\cellcolor[HTML]{F3F0EE}} 29.0 & {\cellcolor[HTML]{F8CE9B}} \bfseries 26.1 & {\cellcolor[HTML]{F7DAB7}} 16.0 & 59.9 & {\cellcolor[HTML]{F7DAB7}} 60.0 & {\cellcolor[HTML]{F8CE9B}} \bfseries 55.2 & 80.3 & 432 & 0.5 & 99 & 134 \\
\color[HTML]{3771bc}{\ding{118}} \hyperlink{cite.li_benchmarking_2021}{Cascade M. R-CNN v2} & {\cellcolor[HTML]{F3EDE7}} 48.4 & 42.3 & 27.5 & 25.9 & 22.2 & 12.6 & 53.6 & 52.5 & 45.9 & 28.1 & 24.4 & 14.3 & {\cellcolor[HTML]{F0F1F3}} 58.1 & 57.7 & 52.1 & 81.9 & 795 & 0.6 & 40 & 124 \\
\color[HTML]{3771bc}{\ding{118}} \hyperlink{cite.wu_group_2018}{Cascade M. R-CNN v2s} & {\cellcolor[HTML]{F3F0EE}} 48.3 & 42.3 & 27.7 & 25.9 & 22.2 & 12.7 & 53.5 & 52.5 & 45.9 & 28.3 & 24.7 & 14.7 & 58.6 & 58.3 & 53.1 & 82.2 & 743 & 0.6 & 39 & 125 \\
\hdashline
\bfseries \color[HTML]{A913BA}{\ding{118}} \hyperlink{cite.chen_diffusiondet_2023}{DiffusionDet} & 48.0 & -- & -- & {\cellcolor[HTML]{F4EADE}} 27.3 & -- & -- & {\cellcolor[HTML]{F3F0EE}} 56.8 & -- & -- & {\cellcolor[HTML]{F5E3CD}} 30.6 & -- & -- & {\cellcolor[HTML]{F8D2A3}} \bfseries 63.7 & -- & -- & 110.7 & 327 & 1.0 & 86 & 138 \\
\color[HTML]{FCC61D}{\ding{118}} \hyperlink{cite.zhu_deformable_2021}{Deformable DETR++} & 47.8 & -- & -- & {\cellcolor[HTML]{F3EDE7}} 27.0 & -- & -- & 56.4 & -- & -- & 28.8 & -- & -- & 60.3 & -- & -- & 41.2 & 208 & 0.6 & 44 & 238 \\
\color[HTML]{3771bc}{\ding{118}} \hyperlink{cite.cai_cascade_2019}{Cascade Mask R-CNN} & 47.5 & 41.9 & 27.2 & 25.2 & 21.9 & 12.4 & {\cellcolor[HTML]{E4E7EE}} 53.1 & 52.4 & 45.6 & 27.7 & 24.5 & 14.4 & 58.2 & 58.4 & 52.9 & 77.3 & 398 & 0.5 & 29 & 101 \\
\color[HTML]{3771bc}{\ding{115}} \hyperlink{cite.zhou_unihead_2025}{ATSS + UniHead} & 47.2 & -- & -- & 26.1 & -- & -- & 55.2 & -- & -- & 28.4 & -- & -- & 60.2 & -- & -- & 31.9 & 209 & 0.7 & 59 & 211 \\
\color[HTML]{e39134}{\ding{117}} \hyperlink{cite.zhang_varifocalnet_2021}{VarifocalNet} & 47.2 & -- & -- & 25.3 & -- & -- & 53.5 & -- & -- & 27.6 & -- & -- & 58.5 & -- & -- & 32.9 & 223 & 0.3 & 27 & 86 \\
\color[HTML]{3771bc}{\ding{115}} \hyperlink{cite.dai_dynamic_2021}{ATSS + DyHead} & 46.8 & -- & -- & 26.1 & -- & -- & 55.7 & -- & -- & {\cellcolor[HTML]{F3EDE7}} 29.3 & -- & -- & {\cellcolor[HTML]{F7D5AC}} 62.6 & -- & -- & 39.1 & 233 & 0.3 & 51 & 211 \\
\color[HTML]{3771bc}{\ding{115}} \hyperlink{cite.tan_efficientdet_2020}{EfficientDet-D5} & 46.5 & -- & -- & 24.6 & -- & -- & {\cellcolor[HTML]{BFCADF}} 52.8 & -- & -- & 27.2 & -- & -- & 58.6 & -- & -- & 31.8 & 395 & 1.5 & 62 & 183 \\
\bfseries \textbf{\color[HTML]{FCC61D}{\ding{118}}} \hyperlink{cite.cheng_masked-attention_2022}{Mask2Former} $\uparrow$ & 46.2 & {\cellcolor[HTML]{F8CE9B}} \bfseries 43.5 & {\cellcolor[HTML]{F8CE9B}} \bfseries 30.4 & 25.9 & {\cellcolor[HTML]{F7DAB7}} 24.1 & {\cellcolor[HTML]{F8CE9B}} \bfseries 15.0 & 56.1 & {\cellcolor[HTML]{F7DAB7}} 55.4 & {\cellcolor[HTML]{F7DAB7}} 49.3 & 27.4 & {\cellcolor[HTML]{F5E5D3}} 25.4 & {\cellcolor[HTML]{F8CE9B}} \bfseries 16.5 & 59.4 & 58.3 & 54.3 & 44.0 & 263 & 0.7 & 83 & 255 \\
\color[HTML]{FCC61D}{\ding{118}} \hyperlink{cite.sun_sparse_2021}{Sparse R-CNN} & 46.0 & -- & -- & 25.1 & -- & -- & 54.4 & -- & -- & 28.8 & -- & -- & {\cellcolor[HTML]{F7D9B4}} 62.5 & -- & -- & 106.3 & 172 & 0.4 & 30 & 117 \\
\color[HTML]{3771bc}{\ding{115}} \hyperlink{cite.zhang_bridging_2020}{ATSS} & 45.6 & -- & -- & 24.1 & -- & -- & {\cellcolor[HTML]{D8DEE9}} 53.0 & -- & -- & 26.5 & -- & -- & {\cellcolor[HTML]{E4E7EE}} 58.0 & -- & -- & 32.3 & 210 & 0.3 & 20 & 61 \\
\color[HTML]{e39134}{\ding{115}} \hyperlink{cite.tian_fcos_2019}{FCOS} & 45.5 & -- & -- & 24.0 & -- & -- & {\cellcolor[HTML]{B2C0DA}} 52.6 & -- & -- & 26.2 & -- & -- & {\cellcolor[HTML]{BFCADF}} 57.6 & -- & -- & 32.3 & 210 & 0.3 & 19 & 56 \\
\color[HTML]{3771bc}{\ding{117}} \hyperlink{cite.li_benchmarking_2021}{Mask R-CNN v2} & 45.2 & {\cellcolor[HTML]{C1CCE0}} 40.4 & {\cellcolor[HTML]{C1CCE0}} 25.6 & 24.0 & {\cellcolor[HTML]{C1CCE0}} 21.0 & {\cellcolor[HTML]{F0F1F3}} 11.5 & {\cellcolor[HTML]{F0F1F3}} 53.1 & {\cellcolor[HTML]{C1CCE0}} 52.0 & {\cellcolor[HTML]{C1CCE0}} 45.0 & 25.7 & {\cellcolor[HTML]{92A7CC}} \bfseries 22.9 & {\cellcolor[HTML]{92A7CC}} \bfseries 13.0 & {\cellcolor[HTML]{8DA3CB}} 56.9 & {\cellcolor[HTML]{92A7CC}} \bfseries 56.7 & {\cellcolor[HTML]{92A7CC}} \bfseries 50.8 & 46.3 & 431 & 0.4 & 31 & 81 \\
\color[HTML]{3771bc}{\ding{117}} \hyperlink{cite.zhang_dynamic_2020}{Dynamic R-CNN} & 44.3 & -- & -- & {\cellcolor[HTML]{BFCADF}} 23.1 & -- & -- & {\cellcolor[HTML]{8099C5}} \bfseries 52.2 & -- & -- & {\cellcolor[HTML]{F0F1F3}} 25.7 & -- & -- & {\cellcolor[HTML]{D8DEE9}} 58.0 & -- & -- & 41.8 & 211 & 0.3 & 21 & 62 \\
\hdashline
\bfseries \color[HTML]{3771bc}{\ding{117}} \hyperlink{cite.he_mask_2017}{Mask R-CNN} & {\cellcolor[HTML]{F0F1F3}} 44.3 & {\cellcolor[HTML]{F0F1F3}} 40.6 & {\cellcolor[HTML]{F0F1F3}} 25.9 & {\cellcolor[HTML]{D8DEE9}} 23.2 & {\cellcolor[HTML]{92A7CC}} \bfseries 20.9 & {\cellcolor[HTML]{92A7CC}} \bfseries 11.4 & {\cellcolor[HTML]{99ACCF}} 52.4 & {\cellcolor[HTML]{92A7CC}} \bfseries 51.4 & {\cellcolor[HTML]{92A7CC}} \bfseries 44.2 & {\cellcolor[HTML]{D8DEE9}} 25.4 & {\cellcolor[HTML]{C1CCE0}} 23.3 & {\cellcolor[HTML]{C1CCE0}} 13.2 & {\cellcolor[HTML]{A6B7D5}} 57.4 & {\cellcolor[HTML]{F0F1F3}} 57.4 & {\cellcolor[HTML]{C1CCE0}} 50.8 & 44.4 & 264 & 0.3 & 22 & 71 \\
\color[HTML]{02a665}{\ding{117}} \hyperlink{cite.yang_reppoints_2019}{RepPoints} & {\cellcolor[HTML]{E4E7EE}} 43.6 & -- & -- & {\cellcolor[HTML]{F0F1F3}} 23.4 & -- & -- & 53.8 & -- & -- & {\cellcolor[HTML]{E4E7EE}} 25.5 & -- & -- & 58.4 & -- & -- & 36.8 & 221 & 0.3 & 25 & 97 \\
\color[HTML]{3771bc}{\ding{117}} \hyperlink{cite.huang_mask_2019}{Mask Scoring R-CNN} & {\cellcolor[HTML]{D8DEE9}} 43.6 & 41.4 & 26.0 & {\cellcolor[HTML]{E4E7EE}} 23.3 & 21.7 & 11.8 & 53.5 & 52.5 & 45.3 & {\cellcolor[HTML]{A6B7D5}} 25.1 & 23.7 & {\cellcolor[HTML]{F0F1F3}} 13.3 & {\cellcolor[HTML]{B2C0DA}} 57.5 & {\cellcolor[HTML]{C1CCE0}} 57.3 & {\cellcolor[HTML]{F0F1F3}} 51.2 & 60.7 & 303 & 0.4 & 22 & 81 \\
\textbf{\color[HTML]{3771bc}{\ding{117}}} \hyperlink{cite.kirillov_pointrend_2020}{PointRend} (\textbf{\color[HTML]{02a665}{\ding{118}}}) & {\cellcolor[HTML]{CBD4E4}} 43.5 & 40.7 & 27.3 & {\cellcolor[HTML]{B2C0DA}} 23.0 & 21.2 & 12.3 & {\cellcolor[HTML]{CBD4E4}} 52.9 & {\cellcolor[HTML]{F0F1F3}} 52.1 & {\cellcolor[HTML]{F0F1F3}} 45.2 & {\cellcolor[HTML]{B2C0DA}} 25.1 & 23.7 & 14.5 & {\cellcolor[HTML]{CBD4E4}} 57.8 & 58.2 & 53.0 & 60.2 & 215 & 0.3 & 23 & 81 \\
\color[HTML]{e39134}{\ding{115}} \hyperlink{cite.kong_foveabox_2020}{FoveaBox} & {\cellcolor[HTML]{BFCADF}} 43.4 & -- & -- & {\cellcolor[HTML]{CBD4E4}} 23.1 & -- & -- & 53.3 & -- & -- & 25.9 & -- & -- & 59.6 & -- & -- & 38.6 & 259 & 0.3 & 24 & 72 \\
\color[HTML]{3771bc}{\ding{117}} \hyperlink{cite.ren_faster_2015}{Faster R-CNN} & {\cellcolor[HTML]{B2C0DA}} 43.2 & -- & -- & {\cellcolor[HTML]{99ACCF}} 22.6 & -- & -- & {\cellcolor[HTML]{8DA3CB}} 52.2 & -- & -- & {\cellcolor[HTML]{99ACCF}} 24.6 & -- & -- & {\cellcolor[HTML]{8099C5}} \bfseries 56.9 & -- & -- & 41.8 & 211 & 0.3 & 21 & 59 \\
\color[HTML]{3771bc}{\ding{115}} \hyperlink{cite.lin_focal_2017}{RetinaNet} & {\cellcolor[HTML]{A6B7D5}} 41.9 & -- & -- & {\cellcolor[HTML]{8099C5}} \bfseries 22.0 & -- & -- & {\cellcolor[HTML]{A6B7D5}} 52.5 & -- & -- & {\cellcolor[HTML]{8099C5}} \bfseries 24.0 & -- & -- & {\cellcolor[HTML]{99ACCF}} 57.2 & -- & -- & 38.0 & 245 & 0.3 & 18 & 51 \\
\color[HTML]{FCC61D}{\ding{118}} \hyperlink{cite.liu_dab-detr_2022}{DAB-DETR} & {\cellcolor[HTML]{99ACCF}} 41.6 & -- & -- & 23.9 & -- & -- & {\cellcolor[HTML]{F4EADE}} 57.5 & -- & -- & {\cellcolor[HTML]{CBD4E4}} 25.3 & -- & -- & 60.9 & -- & -- & 43.7 & 106 & 0.3 & 25 & 174 \\
\bfseries \textbf{\color[HTML]{e39134}{\ding{115}}} \hyperlink{cite.wang_solov2_2020}{SOLO v2} $\uparrow$ & {\cellcolor[HTML]{8DA3CB}} 40.9 & {\cellcolor[HTML]{92A7CC}} \bfseries 39.2 & {\cellcolor[HTML]{92A7CC}} \bfseries 25.0 & {\cellcolor[HTML]{8DA3CB}} 22.3 & {\cellcolor[HTML]{F0F1F3}} 21.0 & {\cellcolor[HTML]{C1CCE0}} 11.5 & 54.5 & 53.6 & 46.1 & {\cellcolor[HTML]{BFCADF}} 25.3 & {\cellcolor[HTML]{F0F1F3}} 23.7 & 13.6 & {\cellcolor[HTML]{F5E3CD}} 61.7 & {\cellcolor[HTML]{F8CE9B}} \bfseries 60.3 & {\cellcolor[HTML]{F5E5D3}} 54.4 & 46.6 & 249 & 0.3 & 22 & 74 \\
\color[HTML]{FCC61D}{\ding{118}} \hyperlink{cite.meng_conditional_2021}{Conditional DETR} & {\cellcolor[HTML]{8099C5}} \bfseries 39.3 & -- & -- & {\cellcolor[HTML]{A6B7D5}} 22.6 & -- & -- & {\cellcolor[HTML]{F4E6D6}} 57.6 & -- & -- & {\cellcolor[HTML]{8DA3CB}} 24.0 & -- & -- & {\cellcolor[HTML]{F3F0EE}} 61.2 & -- & -- & 43.5 & 104 & 0.3 & 21 & 164 \\
\end{tabular}}
\end{center}
\end{table}
\egroup

\bgroup
\begin{table}[h!]
\def\arraystretch{1.25}  
\caption{\small\textbf{Additional Results V: OCS-COCO and OCS-COCO (background) for detection and instance segmentation frameworks} with ResNet-50. Models are sorted by $AP^b$ performance on MS COCO (not compute-normalized). $\uparrow$ indicates bottom-up processing. Relative metrics are calculated with full precision and rounded afterwards. We highlight the top 10/3 (orange) and bottom 10/3 (blue) models for each metric. We report inference (and training) parameters for Co-DETR and disclose the used number of feature sizes for the top five methods (s). Please note that this choice has a huge effect on MACs, Acts and latency. When aligned as in \Cref{tab:query_ablation} all five methods have similar MACs and Acts and representative latency values.}
\label{tab:robust_frameworks_a2}
\begin{center}
\resizebox{\columnwidth}{!}{%
\begin{tabular}{l|ccc|cccccc|cccccc|c|c|c|c|c|}
 \toprule
 \multicolumn{2}{l}{ \textbf{ResNet-50}} &
 \multicolumn{19}{r}{
  \ding{115} One-Stage \ding{117} Two-Stage \ding{118} Multi-Stage | \textbf{\color[HTML]{3771bc}{\ding{108}}} \textbf{Anchors} \textbf{\color[HTML]{02a665}{\ding{108}}} \textbf{Keypoints} \textbf{\color[HTML]{e39134}{\ding{108}}} \textbf{Centers} \textbf{\color[HTML]{FCC61D}{\ding{108}}} \textbf{Queries} \textbf{\color[HTML]{A913BA}{\ding{108}}} \textbf{Noise}} \\
 \midrule
 \multirow{2}{*}{Backbone:} & \multicolumn{3}{c|}{MS COCO} & \multicolumn{6}{c|}{OCS-COCO} & \multicolumn{6}{c|}{OCS-COCO (background)} & Params & MACs & ACTs & Inf. Lat. & Train Lat. \\
 & $AP^b$ & $AP^m$ & $AP^o$ & $mPC^b$ & $mPC^m$ & $mPC^o$ & $rPC^b$ & $rPC^m$ & $rPC^o$ & $mPC^b$ & $mPC^m$ & $mPC^o$ & $rPC^b$ & $rPC^m$ & $rPC^o$ & (M) & (G) & (G) & (ms) & (ms) \\
 \hline
\textbf{\color[HTML]{FCC61D}{\ding{118}}} \textbf{\hyperlink{cite.zhang_dense_2023}{DDQ-DETR}} (5s) & {\cellcolor[HTML]{F8D2A3}} \bfseries 54.4 & -- & -- & {\cellcolor[HTML]{F8D2A3}} \bfseries 20.8 & -- & -- & {\cellcolor[HTML]{F4EADE}} 38.3 & -- & -- & {\cellcolor[HTML]{F8D2A3}} \bfseries 48.1 & -- & -- & {\cellcolor[HTML]{F3EDE7}} 88.4 & -- & -- & 49.0 & 862 & 2.3 & 201 & 824 \\
\textbf{\color[HTML]{FCC61D}{\ding{118}}} \hyperlink{cite.cai_align-detr_2024}{Align-DETR} (4s) & {\cellcolor[HTML]{F7D5AC}} 53.8 & -- & -- & {\cellcolor[HTML]{F7D5AC}} 20.5 & -- & -- & {\cellcolor[HTML]{F3F0EE}} 38.2 & -- & -- & {\cellcolor[HTML]{F7D9B4}} 47.6 & -- & -- & {\cellcolor[HTML]{F4EADE}} 88.6 & -- & -- & 47.7 & 287 & 0.8 & 56 & 320 \\
\textbf{\color[HTML]{FCC61D}{\ding{118}}} \hyperlink{cite.zong_detrs_2023}{Co-DETR} (\textbf{\color[HTML]{3771bc}{\ding{115}}}, \textbf{\color[HTML]{3771bc}{\ding{117}}}) (5s) & {\cellcolor[HTML]{F7D9B4}} 53.7 & -- & -- & {\cellcolor[HTML]{F6DCBD}} 20.4 & -- & -- & 37.9 & -- & -- & {\cellcolor[HTML]{F7D5AC}} 47.8 & -- & -- & {\cellcolor[HTML]{F5E3CD}} 88.9 & -- & -- & 48.9 (65.2) & 856 & 2.3 & 148 & 882 \\
\textbf{\color[HTML]{FCC61D}{\ding{118}}} \hyperlink{cite.ouyang-zhang_nms_2022}{DETA} (5s*) & {\cellcolor[HTML]{F6DCBD}} 52.7 & -- & -- & {\cellcolor[HTML]{F7D9B4}} 20.5 & -- & -- & {\cellcolor[HTML]{F5E3CD}} 38.8 & -- & -- & {\cellcolor[HTML]{F6DCBD}} 46.6 & -- & -- & 88.3 & -- & -- & 48.5 & 290 & 0.8 & 73 & 258 \\
\textbf{\color[HTML]{FCC61D}{\ding{118}}} \hyperlink{cite.zhang_dino_2023}{DINO} (4s) & {\cellcolor[HTML]{F6DFC5}} 52.4 & -- & -- & {\cellcolor[HTML]{F5E3CD}} 19.9 & -- & -- & 37.9 & -- & -- & {\cellcolor[HTML]{F6DFC5}} 46.3 & -- & -- & {\cellcolor[HTML]{F3F0EE}} 88.4 & -- & -- & 47.7 & 287 & 0.8 & 56 & 309 \\
\color[HTML]{FCC61D}{\ding{118}} \hyperlink{cite.gao_adamixer_2022}{AdaMixer} & {\cellcolor[HTML]{F5E3CD}} 48.8 & -- & -- & {\cellcolor[HTML]{F4EADE}} 18.6 & -- & -- & 38.0 & -- & -- & {\cellcolor[HTML]{F4E6D6}} 43.1 & -- & -- & 88.2 & -- & -- & 134.8 & 131 & 0.4 & 32 & 124 \\
\bfseries \color[HTML]{FCC61D}{\ding{118}} \hyperlink{cite.fang_instances_2021}{QueryInst} & {\cellcolor[HTML]{F4E6D6}} 48.6 & {\cellcolor[HTML]{F5E5D3}} 43.1 & {\cellcolor[HTML]{F5E5D3}} 28.6 & {\cellcolor[HTML]{F3F0EE}} 18.5 & {\cellcolor[HTML]{F7DAB7}} 15.6 & {\cellcolor[HTML]{F7DAB7}} 7.0 & 38.0 & {\cellcolor[HTML]{F7DAB7}} 36.2 & {\cellcolor[HTML]{F8CE9B}} \bfseries 24.4 & {\cellcolor[HTML]{F5E3CD}} 43.2 & {\cellcolor[HTML]{F7DAB7}} 38.6 & {\cellcolor[HTML]{F5E5D3}} 25.1 & {\cellcolor[HTML]{F6DFC5}} 88.9 & {\cellcolor[HTML]{F8CE9B}} \bfseries 89.6 & {\cellcolor[HTML]{F8CE9B}} \bfseries 87.7 & 172.7 & 336 & 0.5 & 43 & 230 \\
\bfseries \color[HTML]{3771bc}{\ding{118}} \hyperlink{cite.chen_hybrid_2019}{HTC} & {\cellcolor[HTML]{F4EADE}} 48.5 & {\cellcolor[HTML]{F7DAB7}} 43.4 & {\cellcolor[HTML]{F7DAB7}} 29.0 & 18.2 & {\cellcolor[HTML]{F8CE9B}} \bfseries 15.7 & {\cellcolor[HTML]{F8CE9B}} \bfseries 7.0 & 37.5 & {\cellcolor[HTML]{F5E5D3}} 36.1 & {\cellcolor[HTML]{F7DAB7}} 24.1 & {\cellcolor[HTML]{F3EDE7}} 42.3 & {\cellcolor[HTML]{F8CE9B}} \bfseries 38.6 & {\cellcolor[HTML]{F7DAB7}} 25.2 & 87.3 & {\cellcolor[HTML]{F5E5D3}} 89.0 & {\cellcolor[HTML]{F5E5D3}} 86.9 & 80.3 & 432 & 0.5 & 99 & 134 \\
\color[HTML]{3771bc}{\ding{118}} \hyperlink{cite.li_benchmarking_2021}{Cascade M. R-CNN v2} & {\cellcolor[HTML]{F3EDE7}} 48.4 & 42.3 & 27.5 & 18.2 & 15.2 & 6.4 & 37.6 & 36.0 & 23.3 & 42.1 & 37.3 & 23.6 & 87.1 & 88.2 & 85.9 & 81.9 & 795 & 0.6 & 40 & 124 \\
\color[HTML]{3771bc}{\ding{118}} \hyperlink{cite.wu_group_2018}{Cascade M. R-CNN v2s} & {\cellcolor[HTML]{F3F0EE}} 48.3 & 42.3 & 27.7 & 18.2 & {\cellcolor[HTML]{F5E5D3}} 15.2 & 6.5 & 37.7 & 36.0 & 23.4 & {\cellcolor[HTML]{F3F0EE}} 42.2 & 37.5 & 23.9 & 87.3 & 88.7 & 86.5 & 82.2 & 743 & 0.6 & 39 & 125 \\
\hdashline
\bfseries \color[HTML]{A913BA}{\ding{118}} \hyperlink{cite.chen_diffusiondet_2023}{DiffusionDet} & 48.0 & -- & -- & {\cellcolor[HTML]{F6DFC5}} 20.1 & -- & -- & {\cellcolor[HTML]{F8D2A3}} \bfseries 41.9 & -- & -- & {\cellcolor[HTML]{F4EADE}} 42.9 & -- & -- & {\cellcolor[HTML]{F6DCBD}} 89.4 & -- & -- & 110.7 & 327 & 1.0 & 86 & 138 \\
\color[HTML]{FCC61D}{\ding{118}} \hyperlink{cite.zhu_deformable_2021}{Deformable DETR++} & 47.8 & -- & -- & 17.4 & -- & -- & {\cellcolor[HTML]{A6B7D5}} 36.3 & -- & -- & 42.1 & -- & -- & 88.1 & -- & -- & 41.2 & 208 & 0.6 & 44 & 238 \\
\color[HTML]{3771bc}{\ding{118}} \hyperlink{cite.cai_cascade_2019}{Cascade Mask R-CNN} & 47.5 & 41.9 & 27.2 & 17.7 & 15.1 & 6.4 & 37.2 & 35.9 & 23.4 & 41.1 & 36.9 & 23.3 & {\cellcolor[HTML]{BFCADF}} 86.5 & {\cellcolor[HTML]{C1CCE0}} 88.0 & 85.5 & 77.3 & 398 & 0.5 & 29 & 101 \\
\color[HTML]{3771bc}{\ding{115}} \hyperlink{cite.zhou_unihead_2025}{ATSS + UniHead} & 47.2 & -- & -- & 18.1 & -- & -- & {\cellcolor[HTML]{F3EDE7}} 38.2 & -- & -- & 41.3 & -- & -- & 87.4 & -- & -- & 31.9 & 209 & 0.7 & 59 & 211 \\
\color[HTML]{e39134}{\ding{117}} \hyperlink{cite.zhang_varifocalnet_2021}{VarifocalNet} & 47.2 & -- & -- & 17.3 & -- & -- & {\cellcolor[HTML]{D8DEE9}} 36.6 & -- & -- & 40.9 & -- & -- & {\cellcolor[HTML]{D8DEE9}} 86.6 & -- & -- & 32.9 & 223 & 0.3 & 27 & 86 \\
\color[HTML]{3771bc}{\ding{115}} \hyperlink{cite.dai_dynamic_2021}{ATSS + DyHead} & 46.8 & -- & -- & {\cellcolor[HTML]{F4E6D6}} 19.2 & -- & -- & {\cellcolor[HTML]{F7D5AC}} 41.1 & -- & -- & 41.2 & -- & -- & 88.1 & -- & -- & 39.1 & 233 & 0.3 & 51 & 211 \\
\color[HTML]{3771bc}{\ding{115}} \hyperlink{cite.tan_efficientdet_2020}{EfficientDet-D5} & 46.5 & -- & -- & 17.3 & -- & -- & 37.2 & -- & -- & 40.5 & -- & -- & 87.2 & -- & -- & 31.8 & 395 & 1.5 & 62 & 183 \\
\bfseries \textbf{\color[HTML]{FCC61D}{\ding{118}}} \hyperlink{cite.cheng_masked-attention_2022}{Mask2Former} $\uparrow$ & 46.2 & {\cellcolor[HTML]{F8CE9B}} \bfseries 43.5 & {\cellcolor[HTML]{F8CE9B}} \bfseries 30.4 & {\cellcolor[HTML]{E4E7EE}} 16.3 & 14.6 & {\cellcolor[HTML]{F5E5D3}} 6.8 & {\cellcolor[HTML]{8099C5}} \bfseries 35.4 & {\cellcolor[HTML]{92A7CC}} \bfseries 33.6 & 22.4 & 40.9 & {\cellcolor[HTML]{F5E5D3}} 38.4 & {\cellcolor[HTML]{F8CE9B}} \bfseries 26.6 & {\cellcolor[HTML]{F4E6D6}} 88.7 & 88.4 & {\cellcolor[HTML]{F7DAB7}} 87.5 & 44.0 & 263 & 0.7 & 83 & 255 \\
\color[HTML]{FCC61D}{\ding{118}} \hyperlink{cite.sun_sparse_2021}{Sparse R-CNN} & 46.0 & -- & -- & {\cellcolor[HTML]{F3EDE7}} 18.5 & -- & -- & {\cellcolor[HTML]{F6DCBD}} 40.1 & -- & -- & 40.6 & -- & -- & 88.1 & -- & -- & 106.3 & 172 & 0.4 & 30 & 117 \\
\color[HTML]{3771bc}{\ding{115}} \hyperlink{cite.zhang_bridging_2020}{ATSS} & 45.6 & -- & -- & 16.6 & -- & -- & {\cellcolor[HTML]{B2C0DA}} 36.4 & -- & -- & 39.8 & -- & -- & 87.3 & -- & -- & 32.3 & 210 & 0.3 & 20 & 61 \\
\color[HTML]{e39134}{\ding{115}} \hyperlink{cite.tian_fcos_2019}{FCOS} & 45.5 & -- & -- & 16.6 & -- & -- & {\cellcolor[HTML]{BFCADF}} 36.4 & -- & -- & 39.7 & -- & -- & 87.1 & -- & -- & 32.3 & 210 & 0.3 & 19 & 56 \\
\color[HTML]{3771bc}{\ding{117}} \hyperlink{cite.li_benchmarking_2021}{Mask R-CNN v2} & 45.2 & {\cellcolor[HTML]{C1CCE0}} 40.4 & {\cellcolor[HTML]{C1CCE0}} 25.6 & 16.7 & {\cellcolor[HTML]{C1CCE0}} 14.3 & {\cellcolor[HTML]{C1CCE0}} 5.7 & 37.0 & 35.3 & {\cellcolor[HTML]{C1CCE0}} 22.1 & 39.3 & {\cellcolor[HTML]{F0F1F3}} 35.6 & {\cellcolor[HTML]{F0F1F3}} 21.7 & {\cellcolor[HTML]{F0F1F3}} 86.9 & 88.1 & {\cellcolor[HTML]{C1CCE0}} 84.6 & 46.3 & 431 & 0.4 & 31 & 81 \\
\color[HTML]{3771bc}{\ding{117}} \hyperlink{cite.zhang_dynamic_2020}{Dynamic R-CNN} & 44.3 & -- & -- & {\cellcolor[HTML]{D8DEE9}} 16.3 & -- & -- & {\cellcolor[HTML]{E4E7EE}} 36.7 & -- & -- & {\cellcolor[HTML]{F0F1F3}} 38.0 & -- & -- & {\cellcolor[HTML]{A6B7D5}} 85.9 & -- & -- & 41.8 & 211 & 0.3 & 21 & 62 \\
\hdashline
\bfseries \color[HTML]{3771bc}{\ding{117}} \hyperlink{cite.he_mask_2017}{Mask R-CNN} & {\cellcolor[HTML]{F0F1F3}} 44.3 & {\cellcolor[HTML]{F0F1F3}} 40.6 & {\cellcolor[HTML]{F0F1F3}} 25.9 & {\cellcolor[HTML]{CBD4E4}} 16.2 & {\cellcolor[HTML]{92A7CC}} \bfseries 14.1 & {\cellcolor[HTML]{92A7CC}} \bfseries 5.6 & {\cellcolor[HTML]{CBD4E4}} 36.5 & {\cellcolor[HTML]{C1CCE0}} 34.8 & {\cellcolor[HTML]{92A7CC}} \bfseries 21.6 & {\cellcolor[HTML]{E4E7EE}} 38.0 & {\cellcolor[HTML]{C1CCE0}} 35.4 & {\cellcolor[HTML]{92A7CC}} \bfseries 21.5 & {\cellcolor[HTML]{99ACCF}} 85.7 & {\cellcolor[HTML]{92A7CC}} \bfseries 87.2 & {\cellcolor[HTML]{92A7CC}} \bfseries 82.9 & 44.4 & 264 & 0.3 & 22 & 71 \\
\color[HTML]{02a665}{\ding{117}} \hyperlink{cite.yang_reppoints_2019}{RepPoints} & {\cellcolor[HTML]{E4E7EE}} 43.6 & -- & -- & 16.5 & -- & -- & 37.8 & -- & -- & {\cellcolor[HTML]{CBD4E4}} 37.7 & -- & -- & {\cellcolor[HTML]{B2C0DA}} 86.3 & -- & -- & 36.8 & 221 & 0.3 & 25 & 97 \\
\color[HTML]{3771bc}{\ding{117}} \hyperlink{cite.huang_mask_2019}{Mask Scoring R-CNN} & {\cellcolor[HTML]{D8DEE9}} 43.6 & 41.4 & 26.0 & {\cellcolor[HTML]{BFCADF}} 16.1 & 14.6 & {\cellcolor[HTML]{F0F1F3}} 5.8 & 36.9 & 35.2 & {\cellcolor[HTML]{F0F1F3}} 22.3 & 38.2 & 36.7 & 22.1 & 87.5 & 88.6 & {\cellcolor[HTML]{F0F1F3}} 84.8 & 60.7 & 303 & 0.4 & 22 & 81 \\
\textbf{\color[HTML]{3771bc}{\ding{117}}} \hyperlink{cite.kirillov_pointrend_2020}{PointRend} (\textbf{\color[HTML]{02a665}{\ding{118}}}) & {\cellcolor[HTML]{CBD4E4}} 43.5 & 40.7 & 27.3 & {\cellcolor[HTML]{A6B7D5}} 16.0 & {\cellcolor[HTML]{F0F1F3}} 14.3 & 6.1 & {\cellcolor[HTML]{F0F1F3}} 36.9 & {\cellcolor[HTML]{F0F1F3}} 35.2 & 22.5 & {\cellcolor[HTML]{BFCADF}} 37.6 & 35.9 & 23.4 & {\cellcolor[HTML]{CBD4E4}} 86.5 & {\cellcolor[HTML]{F0F1F3}} 88.0 & 85.7 & 60.2 & 215 & 0.3 & 23 & 81 \\
\color[HTML]{e39134}{\ding{115}} \hyperlink{cite.kong_foveabox_2020}{FoveaBox} & {\cellcolor[HTML]{BFCADF}} 43.4 & -- & -- & {\cellcolor[HTML]{F0F1F3}} 16.4 & -- & -- & 37.7 & -- & -- & {\cellcolor[HTML]{D8DEE9}} 37.7 & -- & -- & {\cellcolor[HTML]{E4E7EE}} 86.9 & -- & -- & 38.6 & 259 & 0.3 & 24 & 72 \\
\color[HTML]{3771bc}{\ding{117}} \hyperlink{cite.ren_faster_2015}{Faster R-CNN} & {\cellcolor[HTML]{B2C0DA}} 43.2 & -- & -- & {\cellcolor[HTML]{99ACCF}} 15.6 & -- & -- & {\cellcolor[HTML]{8DA3CB}} 36.0 & -- & -- & {\cellcolor[HTML]{99ACCF}} 37.0 & -- & -- & {\cellcolor[HTML]{8DA3CB}} 85.5 & -- & -- & 41.8 & 211 & 0.3 & 21 & 59 \\
\color[HTML]{3771bc}{\ding{115}} \hyperlink{cite.lin_focal_2017}{RetinaNet} & {\cellcolor[HTML]{A6B7D5}} 41.9 & -- & -- & {\cellcolor[HTML]{8099C5}} \bfseries 15.2 & -- & -- & {\cellcolor[HTML]{99ACCF}} 36.3 & -- & -- & {\cellcolor[HTML]{8DA3CB}} 35.8 & -- & -- & {\cellcolor[HTML]{8099C5}} \bfseries 85.4 & -- & -- & 38.0 & 245 & 0.3 & 18 & 51 \\
\color[HTML]{FCC61D}{\ding{118}} \hyperlink{cite.liu_dab-detr_2022}{DAB-DETR} & {\cellcolor[HTML]{99ACCF}} 41.6 & -- & -- & {\cellcolor[HTML]{B2C0DA}} 16.1 & -- & -- & {\cellcolor[HTML]{F4E6D6}} 38.6 & -- & -- & {\cellcolor[HTML]{B2C0DA}} 37.2 & -- & -- & {\cellcolor[HTML]{F7D9B4}} 89.4 & -- & -- & 43.7 & 106 & 0.3 & 25 & 174 \\
\bfseries \textbf{\color[HTML]{e39134}{\ding{115}}} \hyperlink{cite.wang_solov2_2020}{SOLO v2} $\uparrow$ & {\cellcolor[HTML]{8DA3CB}} 40.9 & {\cellcolor[HTML]{92A7CC}} \bfseries 39.2 & {\cellcolor[HTML]{92A7CC}} \bfseries 25.0 & 16.5 & 14.9 & 5.9 & {\cellcolor[HTML]{F7D9B4}} 40.3 & {\cellcolor[HTML]{F8CE9B}} \bfseries 38.1 & {\cellcolor[HTML]{F5E5D3}} 23.8 & {\cellcolor[HTML]{A6B7D5}} 37.1 & {\cellcolor[HTML]{92A7CC}} \bfseries 35.0 & {\cellcolor[HTML]{C1CCE0}} 21.7 & {\cellcolor[HTML]{F8D2A3}} \bfseries 90.7 & {\cellcolor[HTML]{F7DAB7}} 89.3 & 86.7 & 46.6 & 249 & 0.3 & 22 & 74 \\
\color[HTML]{FCC61D}{\ding{118}} \hyperlink{cite.meng_conditional_2021}{Conditional DETR} & {\cellcolor[HTML]{8099C5}} \bfseries 39.3 & -- & -- & {\cellcolor[HTML]{8DA3CB}} 15.3 & -- & -- & {\cellcolor[HTML]{F6DFC5}} 39.0 & -- & -- & {\cellcolor[HTML]{8099C5}} \bfseries 35.2 & -- & -- & {\cellcolor[HTML]{F7D5AC}} 89.7 & -- & -- & 43.5 & 104 & 0.3 & 21 & 164 \\
\end{tabular}}
\end{center}
\end{table}
\egroup

\bgroup
\begin{table}[h!]
\def\arraystretch{1.25}  
\caption{\small\textbf{Additional Results VI: Sama-COCO, COCO-ReM and COCO-C for detection and instance segmentation frameworks} with ResNet-50. Models are sorted by $AP^b$ performance on MS COCO (not compute-normalized). $\uparrow$ indicates bottom-up processing. Relative metrics are calculated with full precision and rounded afterwards. We highlight the top 10/3 (orange) and bottom 10/3 (blue) models for each metric. All models are trained on MS-COCO.}
\label{tab:robust_frameworks_a3}
\begin{center}
\resizebox{\columnwidth}{!}{%
\begin{tabular}{l|ccc|ccc|ccc|cccccc|cccccc|}
 \toprule
 \multicolumn{2}{l}{ \textbf{ResNet-50}} &
 \multicolumn{20}{r}{
  \ding{115} One-Stage \ding{117} Two-Stage \ding{118} Multi-Stage | \textbf{\color[HTML]{3771bc}{\ding{108}}} \textbf{Anchors} \textbf{\color[HTML]{02a665}{\ding{108}}} \textbf{Keypoints} \textbf{\color[HTML]{e39134}{\ding{108}}} \textbf{Centers} \textbf{\color[HTML]{FCC61D}{\ding{108}}} \textbf{Queries} \textbf{\color[HTML]{A913BA}{\ding{108}}} \textbf{Noise}} \\
 \midrule
 \multirow{2}{*}{Backbone:} & \multicolumn{3}{c|}{MS COCO} & \multicolumn{3}{c|}{Sama COCO} & \multicolumn{3}{c|}{COCO ReM} & \multicolumn{6}{c|}{COCO-C (Sama COCO)} & \multicolumn{6}{c|}{COCO-C (COCO ReM)} \\
 & $AP^b$ & $AP^m$ & $AP^o$ & $AP^b$ & $AP^m$ & $AP^o$ & $AP^b$ & $AP^m$ & $AP^o$ & $mPC^b$ & $mPC^m$ & $mPC^o$ & $rPC^b$ & $rPC^m$ & $rPC^o$ & $mPC^b$ & $mPC^m$ & $mPC^o$ & $rPC^b$ & $rPC^m$ & $rPC^o$ \\
 \hline
\textbf{\color[HTML]{FCC61D}{\ding{118}}} \textbf{\hyperlink{cite.zhang_dense_2023}{DDQ-DETR}} (5s) & {\cellcolor[HTML]{F8D2A3}} \bfseries 54.4 & -- & -- & {\cellcolor[HTML]{F8D2A3}} \bfseries 53.6 & -- & -- & {\cellcolor[HTML]{F8D2A3}} \bfseries 55.3 & -- & -- & {\cellcolor[HTML]{F8D2A3}} \bfseries 31.1 & -- & -- & {\cellcolor[HTML]{F8D2A3}} \bfseries 58.0 & -- & -- & {\cellcolor[HTML]{F8D2A3}} \bfseries 31.8 & -- & -- & {\cellcolor[HTML]{F8D2A3}} \bfseries 57.5 & -- & -- \\
\textbf{\color[HTML]{FCC61D}{\ding{118}}} \hyperlink{cite.cai_align-detr_2024}{Align-DETR} (4s) & {\cellcolor[HTML]{F7D5AC}} 53.8 & -- & -- & {\cellcolor[HTML]{F7D5AC}} 53.1 & -- & -- & {\cellcolor[HTML]{F7D9B4}} 54.1 & -- & -- & {\cellcolor[HTML]{F7D5AC}} 30.7 & -- & -- & {\cellcolor[HTML]{F7D5AC}} 57.8 & -- & -- & {\cellcolor[HTML]{F7D9B4}} 31.0 & -- & -- & {\cellcolor[HTML]{F7D5AC}} 57.3 & -- & -- \\
\textbf{\color[HTML]{FCC61D}{\ding{118}}} \hyperlink{cite.zong_detrs_2023}{Co-DETR} (\textbf{\color[HTML]{3771bc}{\ding{115}}}, \textbf{\color[HTML]{3771bc}{\ding{117}}}) (5s) & {\cellcolor[HTML]{F7D9B4}} 53.7 & -- & -- & {\cellcolor[HTML]{F7D9B4}} 52.8 & -- & -- & {\cellcolor[HTML]{F7D5AC}} 54.3 & -- & -- & {\cellcolor[HTML]{F7D9B4}} 30.4 & -- & -- & {\cellcolor[HTML]{F7D9B4}} 57.6 & -- & -- & {\cellcolor[HTML]{F7D5AC}} 31.0 & -- & -- & {\cellcolor[HTML]{F7D9B4}} 57.2 & -- & -- \\
\textbf{\color[HTML]{FCC61D}{\ding{118}}} \hyperlink{cite.ouyang-zhang_nms_2022}{DETA} (5s*) & {\cellcolor[HTML]{F6DCBD}} 52.7 & -- & -- & {\cellcolor[HTML]{F6DCBD}} 52.3 & -- & -- & {\cellcolor[HTML]{F6DCBD}} 53.0 & -- & -- & {\cellcolor[HTML]{F6DCBD}} 29.9 & -- & -- & {\cellcolor[HTML]{F6DFC5}} 57.2 & -- & -- & {\cellcolor[HTML]{F6DCBD}} 30.1 & -- & -- & {\cellcolor[HTML]{F6DCBD}} 56.8 & -- & -- \\
\textbf{\color[HTML]{FCC61D}{\ding{118}}} \hyperlink{cite.zhang_dino_2023}{DINO} (4s) & {\cellcolor[HTML]{F6DFC5}} 52.4 & -- & -- & {\cellcolor[HTML]{F6DFC5}} 51.6 & -- & -- & {\cellcolor[HTML]{F6DFC5}} 53.0 & -- & -- & {\cellcolor[HTML]{F6DFC5}} 29.4 & -- & -- & {\cellcolor[HTML]{F4E6D6}} 57.0 & -- & -- & {\cellcolor[HTML]{F6DFC5}} 30.0 & -- & -- & {\cellcolor[HTML]{F5E3CD}} 56.6 & -- & -- \\
\color[HTML]{FCC61D}{\ding{118}} \hyperlink{cite.gao_adamixer_2022}{AdaMixer} & {\cellcolor[HTML]{F5E3CD}} 48.8 & -- & -- & {\cellcolor[HTML]{F3EDE7}} 47.6 & -- & -- & {\cellcolor[HTML]{F4E6D6}} 49.3 & -- & -- & {\cellcolor[HTML]{F5E3CD}} 27.0 & -- & -- & {\cellcolor[HTML]{F3EDE7}} 56.7 & -- & -- & {\cellcolor[HTML]{F4E6D6}} 27.6 & -- & -- & {\cellcolor[HTML]{F3EDE7}} 56.1 & -- & -- \\
\bfseries \color[HTML]{FCC61D}{\ding{118}} \hyperlink{cite.fang_instances_2021}{QueryInst} & {\cellcolor[HTML]{F4E6D6}} 48.6 & {\cellcolor[HTML]{F5E5D3}} 43.1 & {\cellcolor[HTML]{F5E5D3}} 28.6 & {\cellcolor[HTML]{F3F0EE}} 47.0 & {\cellcolor[HTML]{F5E5D3}} 42.2 & {\cellcolor[HTML]{F5E5D3}} 30.8 & {\cellcolor[HTML]{F4EADE}} 49.1 & {\cellcolor[HTML]{F5E5D3}} 46.7 & {\cellcolor[HTML]{F5E5D3}} 34.7 & {\cellcolor[HTML]{F4E6D6}} 26.9 & {\cellcolor[HTML]{F8CE9B}} \bfseries 23.7 & {\cellcolor[HTML]{F7DAB7}} 15.3 & {\cellcolor[HTML]{F6DCBD}} 57.2 & {\cellcolor[HTML]{F8CE9B}} \bfseries 56.1 & {\cellcolor[HTML]{F8CE9B}} \bfseries 49.6 & {\cellcolor[HTML]{F5E3CD}} 27.7 & {\cellcolor[HTML]{F7DAB7}} 25.2 & {\cellcolor[HTML]{F7DAB7}} 16.7 & {\cellcolor[HTML]{F4EADE}} 56.5 & {\cellcolor[HTML]{F8CE9B}} \bfseries 54.0 & {\cellcolor[HTML]{F8CE9B}} \bfseries 48.2 \\
\bfseries \color[HTML]{3771bc}{\ding{118}} \hyperlink{cite.chen_hybrid_2019}{HTC} & {\cellcolor[HTML]{F4EADE}} 48.5 & {\cellcolor[HTML]{F7DAB7}} 43.4 & {\cellcolor[HTML]{F7DAB7}} 29.0 & {\cellcolor[HTML]{F4EADE}} 47.7 & {\cellcolor[HTML]{F8CE9B}} \bfseries 43.3 & {\cellcolor[HTML]{F7DAB7}} 32.1 & {\cellcolor[HTML]{F3EDE7}} 48.9 & {\cellcolor[HTML]{F7DAB7}} 47.5 & {\cellcolor[HTML]{F7DAB7}} 36.1 & {\cellcolor[HTML]{F3F0EE}} 25.6 & {\cellcolor[HTML]{F5E5D3}} 22.9 & {\cellcolor[HTML]{F5E5D3}} 14.9 & 53.7 & {\cellcolor[HTML]{F5E5D3}} 52.9 & {\cellcolor[HTML]{F5E5D3}} 46.3 & 26.0 & {\cellcolor[HTML]{F5E5D3}} 24.3 & {\cellcolor[HTML]{F5E5D3}} 16.3 & 53.2 & 51.1 & {\cellcolor[HTML]{F5E5D3}} 45.1 \\
\color[HTML]{3771bc}{\ding{118}} \hyperlink{cite.li_benchmarking_2021}{Cascade M. R-CNN v2} & {\cellcolor[HTML]{F3EDE7}} 48.4 & 42.3 & 27.5 & {\cellcolor[HTML]{F5E3CD}} 47.9 & 42.2 & 30.5 & {\cellcolor[HTML]{F3F0EE}} 48.8 & 45.9 & 34.0 & 25.3 & 21.8 & 13.7 & 52.8 & 51.7 & 44.9 & 25.6 & 22.9 & 14.9 & 52.4 & 49.9 & 43.7 \\
\color[HTML]{3771bc}{\ding{118}} \hyperlink{cite.wu_group_2018}{Cascade M. R-CNN v2s} & {\cellcolor[HTML]{F3F0EE}} 48.3 & 42.3 & 27.7 & {\cellcolor[HTML]{F4E6D6}} 47.8 & 42.2 & 30.8 & 48.6 & 46.0 & 34.3 & 25.2 & 21.8 & 13.8 & 52.8 & 51.6 & 44.9 & 25.5 & 22.9 & 15.0 & 52.4 & 49.8 & 43.7 \\
\hdashline
\bfseries \color[HTML]{A913BA}{\ding{118}} \hyperlink{cite.chen_diffusiondet_2023}{DiffusionDet} & 48.0 & -- & -- & 46.8 & -- & -- & 48.2 & -- & -- & {\cellcolor[HTML]{F4EADE}} 26.4 & -- & -- & {\cellcolor[HTML]{F3F0EE}} 56.5 & -- & -- & {\cellcolor[HTML]{F3EDE7}} 26.8 & -- & -- & {\cellcolor[HTML]{F3F0EE}} 55.6 & -- & -- \\
\color[HTML]{FCC61D}{\ding{118}} \hyperlink{cite.zhu_deformable_2021}{Deformable DETR++} & 47.8 & -- & -- & 46.9 & -- & -- & 48.2 & -- & -- & {\cellcolor[HTML]{F3EDE7}} 26.1 & -- & -- & 55.8 & -- & -- & {\cellcolor[HTML]{F3F0EE}} 26.7 & -- & -- & 55.3 & -- & -- \\
\color[HTML]{3771bc}{\ding{118}} \hyperlink{cite.cai_cascade_2019}{Cascade Mask R-CNN} & 47.5 & 41.9 & 27.2 & 46.8 & 41.7 & 30.1 & 47.6 & 45.5 & 33.6 & 24.5 & 21.5 & 13.5 & {\cellcolor[HTML]{E4E7EE}} 52.4 & 51.6 & 44.7 & 24.8 & 22.6 & 14.6 & {\cellcolor[HTML]{E4E7EE}} 52.0 & 49.6 & 43.5 \\
\color[HTML]{3771bc}{\ding{115}} \hyperlink{cite.zhou_unihead_2025}{ATSS + UniHead} & 47.2 & -- & -- & 46.7 & -- & -- & 46.7 & -- & -- & 25.4 & -- & -- & 54.5 & -- & -- & 25.3 & -- & -- & 54.2 & -- & -- \\
\color[HTML]{e39134}{\ding{117}} \hyperlink{cite.zhang_varifocalnet_2021}{VarifocalNet} & 47.2 & -- & -- & 46.7 & -- & -- & 47.5 & -- & -- & 24.7 & -- & -- & 52.9 & -- & -- & 24.8 & -- & -- & 52.3 & -- & -- \\
\color[HTML]{3771bc}{\ding{115}} \hyperlink{cite.dai_dynamic_2021}{ATSS + DyHead} & 46.8 & -- & -- & 46.2 & -- & -- & 46.8 & -- & -- & 25.4 & -- & -- & 54.9 & -- & -- & 25.6 & -- & -- & 54.7 & -- & -- \\
\color[HTML]{3771bc}{\ding{115}} \hyperlink{cite.tan_efficientdet_2020}{EfficientDet-D5} & 46.5 & -- & -- & 45.7 & -- & -- & 46.2 & -- & -- & 23.8 & -- & -- & {\cellcolor[HTML]{B2C0DA}} 52.1 & -- & -- & 24.0 & -- & -- & {\cellcolor[HTML]{D8DEE9}} 52.0 & -- & -- \\
\bfseries \textbf{\color[HTML]{FCC61D}{\ding{118}}} \hyperlink{cite.cheng_masked-attention_2022}{Mask2Former} $\uparrow$ & 46.2 & {\cellcolor[HTML]{F8CE9B}} \bfseries 43.5 & {\cellcolor[HTML]{F8CE9B}} \bfseries 30.4 & 45.1 & {\cellcolor[HTML]{F7DAB7}} 43.1 & {\cellcolor[HTML]{F8CE9B}} \bfseries 34.4 & {\cellcolor[HTML]{F5E3CD}} 49.9 & {\cellcolor[HTML]{F8CE9B}} \bfseries 48.2 & {\cellcolor[HTML]{F8CE9B}} \bfseries 38.6 & 25.1 & {\cellcolor[HTML]{F7DAB7}} 23.7 & {\cellcolor[HTML]{F8CE9B}} \bfseries 16.7 & 55.7 & {\cellcolor[HTML]{F7DAB7}} 54.9 & {\cellcolor[HTML]{F7DAB7}} 48.3 & {\cellcolor[HTML]{F4EADE}} 27.1 & {\cellcolor[HTML]{F8CE9B}} \bfseries 25.4 & {\cellcolor[HTML]{F8CE9B}} \bfseries 18.2 & 54.3 & {\cellcolor[HTML]{F7DAB7}} 52.7 & {\cellcolor[HTML]{F7DAB7}} 47.1 \\
\color[HTML]{FCC61D}{\ding{118}} \hyperlink{cite.sun_sparse_2021}{Sparse R-CNN} & 46.0 & -- & -- & 44.8 & -- & -- & 46.2 & -- & -- & 24.2 & -- & -- & 54.0 & -- & -- & 24.6 & -- & -- & 53.3 & -- & -- \\
\color[HTML]{3771bc}{\ding{115}} \hyperlink{cite.zhang_bridging_2020}{ATSS} & 45.6 & -- & -- & 44.9 & -- & -- & 45.7 & -- & -- & 23.5 & -- & -- & {\cellcolor[HTML]{F0F1F3}} 52.4 & -- & -- & 23.7 & -- & -- & {\cellcolor[HTML]{BFCADF}} 51.8 & -- & -- \\
\color[HTML]{e39134}{\ding{115}} \hyperlink{cite.tian_fcos_2019}{FCOS} & 45.5 & -- & -- & 44.7 & -- & -- & 45.8 & -- & -- & 23.3 & -- & -- & {\cellcolor[HTML]{CBD4E4}} 52.1 & -- & -- & 23.5 & -- & -- & {\cellcolor[HTML]{A6B7D5}} 51.4 & -- & -- \\
\color[HTML]{3771bc}{\ding{117}} \hyperlink{cite.li_benchmarking_2021}{Mask R-CNN v2} & 45.2 & {\cellcolor[HTML]{C1CCE0}} 40.4 & {\cellcolor[HTML]{C1CCE0}} 25.6 & 44.5 & {\cellcolor[HTML]{F0F1F3}} 40.2 & {\cellcolor[HTML]{C1CCE0}} 28.2 & 45.0 & {\cellcolor[HTML]{F0F1F3}} 43.8 & {\cellcolor[HTML]{F0F1F3}} 31.7 & 23.3 & {\cellcolor[HTML]{C1CCE0}} 20.5 & {\cellcolor[HTML]{C1CCE0}} 12.4 & {\cellcolor[HTML]{D8DEE9}} 52.3 & {\cellcolor[HTML]{C1CCE0}} 51.1 & {\cellcolor[HTML]{C1CCE0}} 44.0 & 23.4 & {\cellcolor[HTML]{F0F1F3}} 21.6 & {\cellcolor[HTML]{F0F1F3}} 13.6 & {\cellcolor[HTML]{F0F1F3}} 52.0 & {\cellcolor[HTML]{C1CCE0}} 49.3 & {\cellcolor[HTML]{C1CCE0}} 42.9 \\
\color[HTML]{3771bc}{\ding{117}} \hyperlink{cite.zhang_dynamic_2020}{Dynamic R-CNN} & 44.3 & -- & -- & 43.6 & -- & -- & {\cellcolor[HTML]{F0F1F3}} 43.7 & -- & -- & {\cellcolor[HTML]{D8DEE9}} 22.5 & -- & -- & {\cellcolor[HTML]{8DA3CB}} 51.5 & -- & -- & {\cellcolor[HTML]{B2C0DA}} 22.4 & -- & -- & {\cellcolor[HTML]{8DA3CB}} 51.2 & -- & -- \\
\hdashline
\bfseries \color[HTML]{3771bc}{\ding{117}} \hyperlink{cite.he_mask_2017}{Mask R-CNN} & {\cellcolor[HTML]{F0F1F3}} 44.3 & {\cellcolor[HTML]{F0F1F3}} 40.6 & {\cellcolor[HTML]{F0F1F3}} 25.9 & {\cellcolor[HTML]{F0F1F3}} 43.2 & {\cellcolor[HTML]{C1CCE0}} 40.0 & {\cellcolor[HTML]{92A7CC}} \bfseries 28.2 & 44.0 & {\cellcolor[HTML]{C1CCE0}} 43.6 & {\cellcolor[HTML]{C1CCE0}} 31.6 & {\cellcolor[HTML]{BFCADF}} 22.4 & {\cellcolor[HTML]{92A7CC}} \bfseries 20.3 & {\cellcolor[HTML]{92A7CC}} \bfseries 12.2 & {\cellcolor[HTML]{A6B7D5}} 51.9 & {\cellcolor[HTML]{92A7CC}} \bfseries 50.8 & {\cellcolor[HTML]{92A7CC}} \bfseries 43.4 & {\cellcolor[HTML]{CBD4E4}} 22.6 & {\cellcolor[HTML]{C1CCE0}} 21.3 & {\cellcolor[HTML]{92A7CC}} \bfseries 13.4 & {\cellcolor[HTML]{99ACCF}} 51.4 & {\cellcolor[HTML]{92A7CC}} \bfseries 48.9 & {\cellcolor[HTML]{92A7CC}} \bfseries 42.2 \\
\color[HTML]{02a665}{\ding{117}} \hyperlink{cite.yang_reppoints_2019}{RepPoints} & {\cellcolor[HTML]{E4E7EE}} 43.6 & -- & -- & {\cellcolor[HTML]{D8DEE9}} 42.7 & -- & -- & {\cellcolor[HTML]{CBD4E4}} 43.1 & -- & -- & {\cellcolor[HTML]{F0F1F3}} 22.8 & -- & -- & 53.4 & -- & -- & {\cellcolor[HTML]{D8DEE9}} 22.7 & -- & -- & 52.7 & -- & -- \\
\color[HTML]{3771bc}{\ding{117}} \hyperlink{cite.huang_mask_2019}{Mask Scoring R-CNN} & {\cellcolor[HTML]{D8DEE9}} 43.6 & 41.4 & 26.0 & {\cellcolor[HTML]{CBD4E4}} 42.7 & 40.8 & {\cellcolor[HTML]{F0F1F3}} 28.5 & {\cellcolor[HTML]{E4E7EE}} 43.4 & 44.3 & 31.8 & {\cellcolor[HTML]{E4E7EE}} 22.5 & 21.1 & {\cellcolor[HTML]{F0F1F3}} 12.7 & 52.8 & 51.7 & 44.5 & {\cellcolor[HTML]{E4E7EE}} 22.7 & 22.1 & 13.7 & 52.4 & 49.9 & 43.2 \\
\textbf{\color[HTML]{3771bc}{\ding{117}}} \hyperlink{cite.kirillov_pointrend_2020}{PointRend} (\textbf{\color[HTML]{02a665}{\ding{118}}}) & {\cellcolor[HTML]{CBD4E4}} 43.5 & 40.7 & 27.3 & {\cellcolor[HTML]{E4E7EE}} 42.7 & 40.7 & 30.8 & {\cellcolor[HTML]{D8DEE9}} 43.1 & 44.6 & 34.5 & {\cellcolor[HTML]{B2C0DA}} 22.3 & 20.9 & 13.6 & {\cellcolor[HTML]{BFCADF}} 52.1 & {\cellcolor[HTML]{F0F1F3}} 51.2 & {\cellcolor[HTML]{F0F1F3}} 44.3 & {\cellcolor[HTML]{A6B7D5}} 22.3 & 22.0 & 14.8 & {\cellcolor[HTML]{CBD4E4}} 51.9 & {\cellcolor[HTML]{F0F1F3}} 49.3 & {\cellcolor[HTML]{F0F1F3}} 42.9 \\
\color[HTML]{e39134}{\ding{115}} \hyperlink{cite.kong_foveabox_2020}{FoveaBox} & {\cellcolor[HTML]{BFCADF}} 43.4 & -- & -- & {\cellcolor[HTML]{B2C0DA}} 42.4 & -- & -- & {\cellcolor[HTML]{B2C0DA}} 42.9 & -- & -- & {\cellcolor[HTML]{CBD4E4}} 22.5 & -- & -- & 52.9 & -- & -- & {\cellcolor[HTML]{BFCADF}} 22.5 & -- & -- & 52.4 & -- & -- \\
\color[HTML]{3771bc}{\ding{117}} \hyperlink{cite.ren_faster_2015}{Faster R-CNN} & {\cellcolor[HTML]{B2C0DA}} 43.2 & -- & -- & {\cellcolor[HTML]{BFCADF}} 42.6 & -- & -- & {\cellcolor[HTML]{A6B7D5}} 42.9 & -- & -- & {\cellcolor[HTML]{A6B7D5}} 21.9 & -- & -- & {\cellcolor[HTML]{8099C5}} \bfseries 51.5 & -- & -- & {\cellcolor[HTML]{99ACCF}} 21.9 & -- & -- & {\cellcolor[HTML]{8099C5}} \bfseries 51.1 & -- & -- \\
\color[HTML]{3771bc}{\ding{115}} \hyperlink{cite.lin_focal_2017}{RetinaNet} & {\cellcolor[HTML]{A6B7D5}} 41.9 & -- & -- & {\cellcolor[HTML]{A6B7D5}} 41.1 & -- & -- & {\cellcolor[HTML]{99ACCF}} 41.3 & -- & -- & {\cellcolor[HTML]{8099C5}} \bfseries 21.3 & -- & -- & {\cellcolor[HTML]{99ACCF}} 51.9 & -- & -- & {\cellcolor[HTML]{8099C5}} \bfseries 21.2 & -- & -- & {\cellcolor[HTML]{B2C0DA}} 51.4 & -- & -- \\
\color[HTML]{FCC61D}{\ding{118}} \hyperlink{cite.liu_dab-detr_2022}{DAB-DETR} & {\cellcolor[HTML]{99ACCF}} 41.6 & -- & -- & {\cellcolor[HTML]{8DA3CB}} 40.6 & -- & -- & {\cellcolor[HTML]{8DA3CB}} 40.8 & -- & -- & 23.2 & -- & -- & {\cellcolor[HTML]{F5E3CD}} 57.1 & -- & -- & 23.0 & -- & -- & {\cellcolor[HTML]{F4E6D6}} 56.5 & -- & -- \\
\textbf{\color[HTML]{e39134}{\ding{115}}} \hyperlink{cite.wang_solov2_2020}{SOLO v2} $\uparrow$ & {\cellcolor[HTML]{8DA3CB}} 40.9 & {\cellcolor[HTML]{92A7CC}} \bfseries 39.2 & {\cellcolor[HTML]{92A7CC}} \bfseries 25.0 & {\cellcolor[HTML]{99ACCF}} 40.8 & {\cellcolor[HTML]{92A7CC}} \bfseries 39.5 & 29.2 & {\cellcolor[HTML]{BFCADF}} 43.0 & {\cellcolor[HTML]{92A7CC}} \bfseries 41.5 & {\cellcolor[HTML]{92A7CC}} \bfseries 30.7 & {\cellcolor[HTML]{99ACCF}} 21.9 & {\cellcolor[HTML]{F0F1F3}} 20.8 & 13.1 & 53.6 & 52.7 & 45.0 & {\cellcolor[HTML]{F0F1F3}} 22.8 & {\cellcolor[HTML]{92A7CC}} \bfseries 21.3 & {\cellcolor[HTML]{C1CCE0}} 13.5 & 52.9 & {\cellcolor[HTML]{F5E5D3}} 51.2 & 43.9 \\
\color[HTML]{FCC61D}{\ding{118}} \hyperlink{cite.meng_conditional_2021}{Conditional DETR} & {\cellcolor[HTML]{8099C5}} \bfseries 39.3 & -- & -- & {\cellcolor[HTML]{8099C5}} \bfseries 38.3 & -- & -- & {\cellcolor[HTML]{8099C5}} \bfseries 37.9 & -- & -- & {\cellcolor[HTML]{8DA3CB}} 21.8 & -- & -- & {\cellcolor[HTML]{F4EADE}} 57.0 & -- & -- & {\cellcolor[HTML]{8DA3CB}} 21.5 & -- & -- & {\cellcolor[HTML]{F6DFC5}} 56.7 & -- & -- \\
\end{tabular}}
\end{center}
\end{table}
\egroup

\end{document}